\documentclass[11pt]{article}

\usepackage[T1]{fontenc}
\usepackage[margin=1in]{geometry}
\usepackage{graphicx}
\usepackage{amsmath,amssymb}
\usepackage{booktabs}
\usepackage{siunitx}
\usepackage[hidelinks]{hyperref}
\usepackage{xcolor}
\usepackage{adjustbox}
\usepackage[super,comma,sort&compress]{natbib}   %
\usepackage{pifont}   %

\graphicspath{{figures/}}

\title{Sixteen electrodes approximate full-vest electrocardiographic imaging in real-world clinical recordings}
\author{\parbox{0.92\linewidth}{\centering
Fuping~Wu\textsuperscript{1,$^{*}$}, Hong~Shen~Wong\textsuperscript{1}, Keenan~Saleh\textsuperscript{1}, Akriti~Naraen\textsuperscript{1}, Jack~Samways\textsuperscript{1}, Nadine~Ali\textsuperscript{1}, Ji-Jian~Chow\textsuperscript{1},
Johanna~Tonko\textsuperscript{1}, Rahul~Ghelani\textsuperscript{1}, 
Xiahai~Zhuang\textsuperscript{2}, Choon~Hwai~Yap\textsuperscript{3}, Prapa~Kanagaratnam\textsuperscript{1}, Matthew~Shun-Shin\textsuperscript{1}, Zachary~Whinnett\textsuperscript{1}, Ahran~Arnold\textsuperscript{1,$^{*}$}\\[4pt]
\small \textsuperscript{1}National Heart and Lung Institute, Imperial College London, Hammersmith Hospital, London, United Kingdom\\
\textsuperscript{2}School of Data Science, Fudan University, Shanghai, China\\
\textsuperscript{3}Department of Bioengineering, Imperial College London, London, United Kingdom}}
\date{}

\newcommand{\nKeepChan}{252}
\newcommand{\missInternal}{0.260}
\newcommand{\missExternal}{0.005}

\begin{document}
\maketitle
{\renewcommand{\thefootnote}{}\footnotetext{$^{*}$\,Corresponding author: \href{mailto:ahran.arnold@imperial.ac.uk}{ahran.arnold@imperial.ac.uk};\href{mailto:f.wu1@imperial.ac.uk}{f.wu1@imperial.ac.uk}}}

\begin{abstract}
Electrocardiographic imaging (ECGi) maps cardiac activation noninvasively. Accurate maps have required a single-use
vest of $\sim$250 electrodes, whose cost, application time and channel loss limit ECGi to specialised centres. Here,
we show that 16 electrodes can approximate the vest for activation mapping. A position-queried masked autoencoder
(PosQ-MAE) completes the body-surface potentials from a few electrodes at known torso positions before a standard
inverse solution. We use $1{,}392$ clinical vest recordings from $266$ patients, including a held-out cohort for
testing, and emulate the 16-electrode condition by masking the other vest channels. The error of the 16-electrode
activation maps against the commercial reference is within $2$\,ms of that of the full-vest maps. For clinical
measures of conduction delay and dyssynchrony, the mean difference from the full vest is within pre-specified
equivalence margins (intraclass correlation $0.72$--$0.98$). The completion is more accurate in activation time than
interpolation and three other learned methods. It remains accurate at electrode positions not used in training and
is no more sensitive to channel loss than the full vest.
\end{abstract}

Noninvasive electrocardiographic imaging (ECGi) reconstructs epicardial potentials from body-surface potential maps and
patient-specific torso--heart geometry. It provides activation and repolarisation maps that otherwise require
invasive catheter mapping\citep{ramanathan2004noninvasive,rudy2013noninvasive}. In routine use, the main barrier is
the recording hardware. The commercial system uses a single-use vest of $252$ electrodes (more than US\$2,000 each
in this study). The vest must be applied, imaged and processed in a specialised centre, so ECGi
is usually performed once and is not repeated at the bedside or at follow-up. Reusable dense vests reduce the
consumable cost but not the application effort\citep{webber2023reusable}. A small set of standard electrodes would
reduce both.

We asked whether a small, fixed subset of electrodes can replace the full vest. Two difficulties arise. First, the ECGi inverse problem is ill-posed: with a few tens of electrodes the inverse solution loses accuracy, even with regularisation tuned for that number (Results). We therefore complete the missing body-surface potentials before
inversion. Second, a learned completion must work on real clinical recordings, which contain many missing channels, acquisition noise and differences between cohorts, whereas most learned ECGi methods have been developed on curated or simulated data\citep{bacoyannis2021deep,verardo2024reducing}.

A few suitably placed electrodes are known to contain most of the body-surface information. Linear
estimators reconstruct full maps from a few tens of leads\citep{barr1971selection,lux1978limited}, and reduced-lead
systems reconstruct the 12-lead ECG\citep{nelwan2004reconstruction}. Missing ECGi electrodes are filled
by spatial interpolation\citep{oostendorp1989interpolation,bookstein1989principal,dogrusoz2019effects}.
Deep networks reconstruct the 12-lead ECG from a single lead\citep{chen2024multichannel} or a
body-surface map from the 12 leads\citep{banerjee2023reconstruction}, and masked signal
modelling\citep{he2022masked,na2024guiding} has been applied to the standard leads. None of these methods has been
validated through the ECGi inverse problem. For ECGi itself, completion from few electrodes has been reported only
with a variational autoencoder trained on one subject\citep{rubio2019matrix}, in a patented
extrapolation pipeline\citep{mansi2022patent} and with reduced-lead inverse solutions evaluated on simulated or
forward-computed data\citep{gharbalchi2020reduced}. To our knowledge, no learned completion has been validated
on dense torso recordings of hundreds of patients, through the inverse problem, on epicardial maps and clinical
summary measures.

\begin{figure}[tp]
\centering
\includegraphics[width=\linewidth]{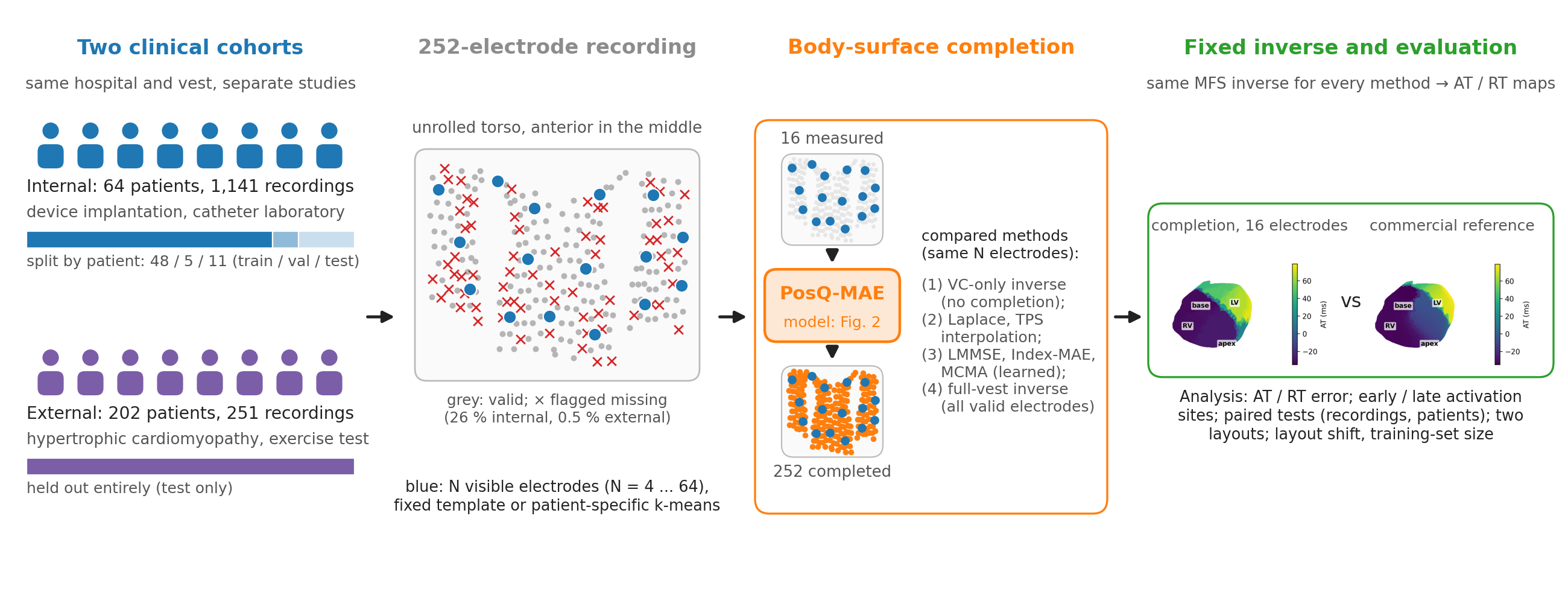}
\caption{Study design. Two real-world cohorts were recorded with a $252$-electrode vest at one hospital in separate
clinical studies. The internal cohort (cardiac device implantation) is split by patient into training, validation and
test sets. The external cohort (hypertrophic cardiomyopathy after an exercise test) is used only for testing. The
recording is shown as the unrolled electrode map of the mean training geometry, with channels flagged by the
missing-channel detector (red crosses, illustrative) and the $N{=}16$ visible electrodes of the fixed template layout
(blue). The full field is completed from the visible electrodes by PosQ-MAE (Fig.~\ref{fig:arch}) or by a compared
method. The same MFS inverse then gives the epicardial activation maps, which are evaluated with the analyses listed
(here one internal test recording: completion from $16$ electrodes against the commercial reference).}
\label{fig:design}
\end{figure}

Our completion method is a position-queried masked autoencoder (PosQ-MAE). A Transformer encoder takes only the measured electrodes as input, each with a physical position embedding computed from its 3D torso coordinates, and a decoder reconstructs the signal at any queried torso position by cross-attention to the encoded electrodes\citep{vaswani2017attention,jaegle2022perceiver,santos2023senseiver,kim2019attentive,fu2025crossmae}.
The network identifies an electrode only by its position, so the model is not tied to one electrode layout and can be
evaluated at any position on the torso. The physics-based inverse solution is unchanged, so the epicardial maps are
computed as in the full-vest pipeline. The main contribution is the clinical validation: on $1{,}392$ clinical recordings from $266$ patients, $16$ electrodes give activation maps whose error against the commercial reference is within $2$\,ms of that of the full vest.

\begin{table}[tp]
\centering
\caption{Study cohorts. Counts refer to unique patients and recordings (body-surface potential clips of at least
$5$\,s over the $252$ geometry-registered vest electrodes). Clinical characteristics are given for the patients in whom
they were recorded (clinical studies and further characteristics in Supplementary Note 1). The internal cohort was
split by patient, and the external cohort was used only for testing. The channel loss of these clinical recordings is
described by the fraction of electrodes flagged as missing or bad by the automatic detector and by the resulting
number of valid electrodes per recording.}
\label{tab:cohort}
\small
\begin{adjustbox}{max width=\linewidth}
\begin{tabular}{p{0.24\linewidth}p{0.38\linewidth}p{0.32\linewidth}}
\toprule
 & Internal cohort & External cohort \\
\midrule
Patients & 64 & 202 \\
Recordings & 1,141 & 251 \\
Role & training / validation / internal test: 48 / 5 / 11 patients, 760 / 106 / 275 recordings & external test only (not used to train or select any model) \\
Acquisition period & 2019--2022 and 2023--2025 (the two source studies) & 2018--2024 \\
Clinical setting & cardiac device implantation (resynchronisation or pacing indication); catheter laboratory, intrinsic rhythm and temporary pacing at several sites & hypertrophic cardiomyopathy; supine recording $10$\,min into recovery (208) and immediately after peak treadmill exercise (43) \\
Clinical indication & resynchronisation therapy (44); bradycardia or atrioventricular conduction disease (15); atrioventricular-node ablation (3); other (2) & intermediate-to-high risk of sudden cardiac death (197); low risk (5) \\
Age, years (mean $\pm$ SD) & $71.8\pm9.1$ & $51.4\pm13.1$ \\
Sex (male / female) & 46 / 18 & 162 / 40 \\
Recording length, s (median, range) & 6.7 (5.0--24.7) & 7.1 (5.0--11.5) \\
Electrodes flagged missing or bad (mean fraction) & 0.26 (train / val / test: 0.275 / 0.192 / 0.248) & 0.005 \\
Valid electrodes per recording (median [IQR], range) & 187 [169, 205] (range 106--239) & 252 [251, 252] (range 180--252) \\
\bottomrule
\end{tabular}
\end{adjustbox}
\end{table}

\section{Results}
\label{sec:results}

\subsection{Study design and evaluation framework}
\label{sec:design}
\begin{figure}[tp]
\centering
\includegraphics[width=0.92\linewidth]{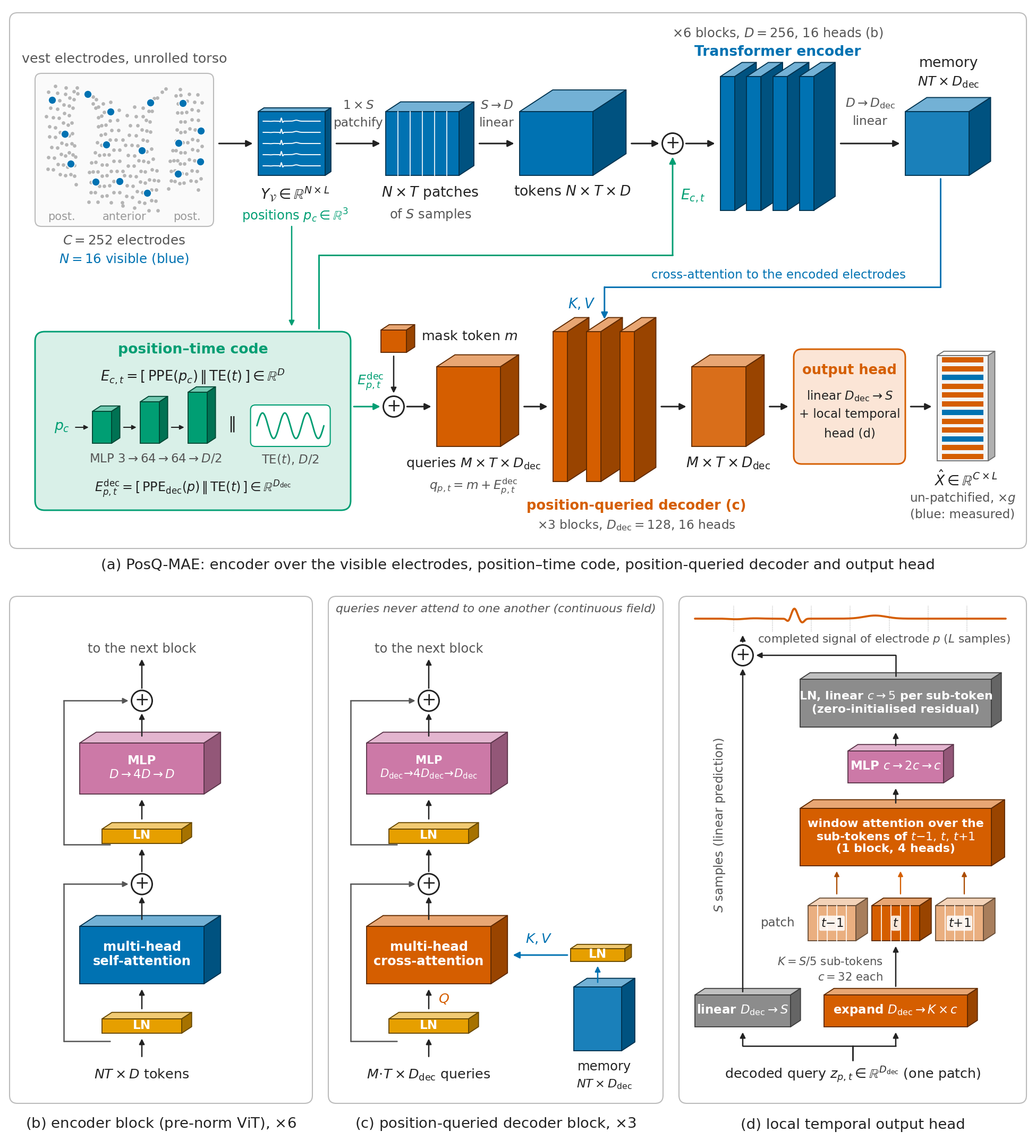}
\caption{PosQ-MAE. \textbf{a}, The signals $Y_{\mathcal{V}}$ of the $N$ visible electrodes (blue on the unrolled torso)
are cut into $N\times T$ patches of $S$ samples, embedded and summed with the position--time code $E_{c,t}$. The
encoder processes only these tokens. The decoder forms one query per (position $p$, time patch $t$) from a learned mask
token $m$ and the decoder code $E^{\text{dec}}_{p,t}$, reconstructs it by cross-attention to the encoded electrodes and
maps it to its $S$ samples. Un-patchifying and rescaling by $g$ gives the completed field $\hat{X}$ ($M$ queried
positions: the missing electrodes, or any points on the torso). The loss is applied to the masked active electrodes.
The inverse (epicardial potentials $\hat{\phi}_H$, AT/RT) is used for evaluation only. \textbf{b}, Encoder block.
\textbf{c}, Position-queried decoder block: the queries attend to the memory and not to one another. \textbf{d},
Local temporal output head: $K{=}S/5$ sub-tokens per patch attend to those of the same and of the two neighbouring
patches of the same electrode and add a zero-initialised residual to the linear prediction.}
\label{fig:arch}
\end{figure}

Body-surface potentials were recorded with a $252$-electrode ECGi vest at one hospital in two separate clinical
studies (Fig.~\ref{fig:design}; Table~\ref{tab:cohort}). The \emph{internal} cohort ($64$ patients, $1{,}141$
recordings; cardiac device implantation) was split by patient into training, validation and test sets. The
\emph{external} cohort ($202$ patients, $251$ recordings; hypertrophic cardiomyopathy after treadmill exercise) was
used only for testing. We emulated the few-electrode condition by keeping $N\in\{4,8,16,32,64\}$ of the valid
electrodes of each recording visible and masking all other channels. The results reported here use a \emph{fixed
template layout}, in which one set of $N$ vest positions is shared by all patients. \emph{Patient-specific placement}
by $k$-means on each recording's valid electrodes gives the same conclusions, except for the comparison with LMMSE
at $N{=}4$ (Supplementary Note 13). PosQ-MAE (Fig.~\ref{fig:arch}; Methods) completes the $252$-channel field from
the $N$ visible electrodes. Every completed field is passed through the same method-of-fundamental-solutions (MFS)
inverse to obtain epicardial potentials. Activation times (AT) and repolarisation times (RT) are extracted at each
vertex and compared with the commercial system's maps of the same recording (Methods).

The \emph{VC-only inverse} uses the $N$ visible channels alone, without completion. Unless stated otherwise, its regularisation weight is set by the L-curve rule. The \emph{full-vest inverse}
uses all valid electrodes of the vest and is the comparator for the PosQ-MAE completion (hereafter, \emph{the
completion}) throughout. PosQ-MAE is also compared with Laplacian and thin-plate-spline (TPS) interpolation and with three learned completions (Methods): a population linear minimum-mean-square-error estimator (LMMSE), a masked autoencoder with a learned per-channel index embedding (Index-MAE) and a convolutional channel-masked autoencoder (MCMA).

The commercial reference is itself a regularised inverse solution. Its activation maps and those of our full-vest
inverse (hereafter, the two full-vest solutions) show no systematic offset, but they differ by $14.7$\,ms internally
and $7.9$\,ms externally (Supplementary Note 2). We therefore report two quantities. The first is the change in error
against the commercial reference when the full vest is replaced by $16$ electrodes (Table~\ref{tab:n16}). The second
is the \emph{agreement}: the direct difference between the maps of the completion and of the full-vest inverse.
Errors are absolute differences between two maps, averaged over the vertices with a usable signal in the reference
(gated vertices) and then over recordings (Methods).

\subsection{Sixteen electrodes approximate the full vest}
\label{sec:main}
\begin{figure}[tp]
\centering
\includegraphics[width=\linewidth]{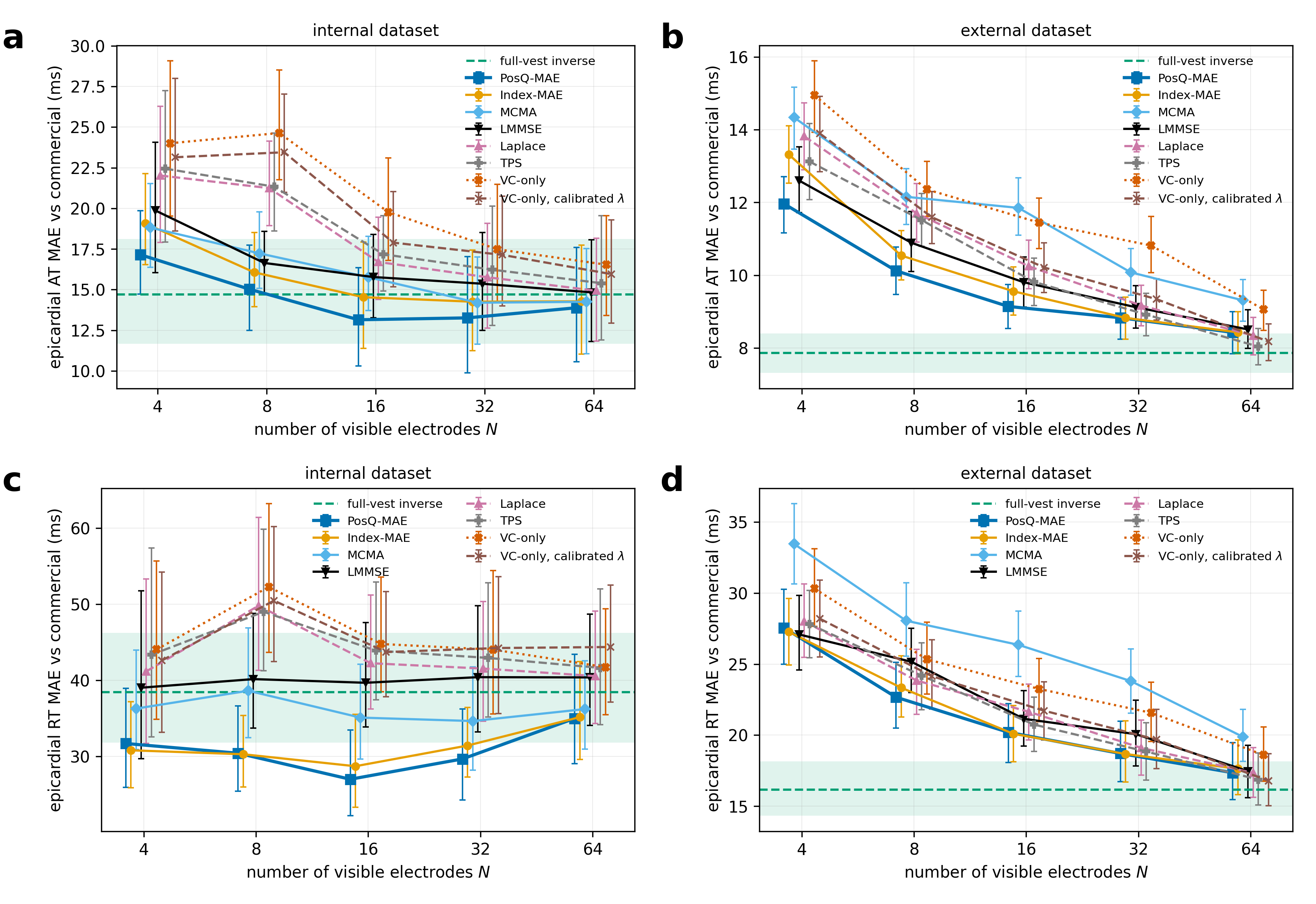}
\caption{Downstream accuracy versus the number of visible electrodes $N$ for all compared methods. Fixed template
layout; mean over recordings of the per-recording mean absolute error against the commercial reference.
\textbf{a},\textbf{b}, Activation time and \textbf{c},\textbf{d}, repolarisation time on the internal (\textbf{a},\textbf{c};
$275$ recordings, $11$ patients) and external (\textbf{b},\textbf{d}; $251$ recordings, $202$ patients; repolarisation
$248$ recordings, $199$ patients) test cohorts for $N\in\{4,8,16,32,64\}$. The dashed line is the full-vest inverse,
which uses every valid electrode of the $252$-electrode vest. Learned completions: PosQ-MAE, Index-MAE\citep{na2024guiding},
MCMA\citep{chen2024multichannel} and LMMSE\citep{lux1978limited,nelwan2004reconstruction}. Non-learned methods: Laplacian
and thin-plate-spline (TPS) interpolation and the VC-only inverse, which uses the $N$ visible electrodes alone, with the
L-curve rule and with a regularisation weight $\lambda$ calibrated per $N$ on the validation split. Error bars are
$95\%$ confidence intervals of the cohort mean from a bootstrap over patients ($1{,}000$ resamples; the recordings of a
resampled patient enter together). The shaded band around the dashed line is the same interval for the full-vest
inverse. The formal comparisons are the paired tests of Table~\ref{tab:n16}.
The same curves under patient-specific $k$-means placement and the body- and heart-surface fidelity of every method
are given in Supplementary Notes 9 and 13. Source data are provided as a Source Data file.}
\label{fig:baselines}
\end{figure}

\begin{table}[tp]
\centering
\caption{Paired comparison of PosQ-MAE with every alternative at $N{=}16$. Fixed template layout. The VC-only inverse
is given with the L-curve rule (the comparator of the primary superiority hypothesis) and, as a sensitivity analysis,
with a regularisation weight $\lambda$ calibrated per $N$ on the validation split. MAE: mean over recordings of the
per-recording mean absolute error against the commercial reference (ms).
PosQ-MAE $-$ alt.: mean over patients of the paired differences of these errors after averaging the recordings of each
patient, with its $t$-based $95\%$ confidence interval ($n_{\mathrm{pat}}-1$ degrees of freedom). A negative value
means that PosQ-MAE is closer to the commercial reference than the alternative; --, not applicable. For the full-vest
inverse, an interval that includes zero means that no difference between the $16$-electrode completion and
the full vest was detected. An interval whose upper bound is below $2$\,ms meets the non-inferiority margin (activation
time; one-sided $t$ test of $H_0$: mean difference $\ge2$\,ms, $P<0.025$). The hypotheses and the margin were fixed
after the main comparisons had been inspected (Methods). Activation times are evaluated on the QRS-gated and
repolarisation times on the T-gated vertex sets of the reference. Repolarisation rows use the recordings whose
reference T-gate holds at least three vertices (all internal recordings; $248$ of the $251$ external recordings, $199$
patients). Recording-level medians with Wilcoxon signed-rank tests, the full $N$ grid, the activation--recovery
interval and the patient-specific $k$-means layout are given in Supplementary Notes 3 and 6. Exact $P$ values for
every entry are provided in Supplementary Data~1.}
\label{tab:n16}
\small
\begin{adjustbox}{max width=\linewidth}
\begin{tabular}{lcccc}
\toprule
 & \multicolumn{2}{c}{internal test ($275$ recordings, $11$ patients)} & \multicolumn{2}{c}{external test ($251$ recordings, $202$ patients)} \\
\cmidrule(lr){2-3}\cmidrule(lr){4-5}
Method & MAE & PosQ-MAE $-$ alt. [95\% CI] & MAE & PosQ-MAE $-$ alt. [95\% CI] \\
\midrule
\multicolumn{5}{l}{\emph{Activation time, ms}} \\
PosQ-MAE ($16$ electrodes) & 13.1 & -- & 9.1 & -- \\
full-vest inverse (all valid electrodes) & 14.7 & $-1.5$ [$-3.6$, $+0.6$] & 7.9 & $+1.3$ [$+0.9$, $+1.7$] \\
VC-only inverse & 19.8 & $-6.4$ [$-8.7$, $-4.2$] & 11.4 & $-2.2$ [$-2.8$, $-1.6$] \\
VC-only inverse, calibrated $\lambda$ & 17.9 & $-4.8$ [$-6.8$, $-2.8$] & 10.2 & $-1.1$ [$-1.5$, $-0.6$] \\
Laplace interpolation & 16.7 & $-3.7$ [$-5.3$, $-2.2$] & 10.2 & $-1.1$ [$-1.6$, $-0.6$] \\
TPS interpolation & 17.2 & $-4.0$ [$-5.7$, $-2.4$] & 9.8 & $-0.7$ [$-1.2$, $-0.2$] \\
LMMSE & 15.8 & $-2.8$ [$-4.5$, $-1.1$] & 9.8 & $-0.7$ [$-1.2$, $-0.2$] \\
Index-MAE (ST-MEM-style) & 14.5 & $-1.5$ [$-2.5$, $-0.6$] & 9.6 & $-0.4$ [$-0.7$, $-0.1$] \\
MCMA & 15.8 & $-2.8$ [$-4.6$, $-1.1$] & 11.8 & $-2.6$ [$-3.2$, $-2.1$] \\
\midrule
\multicolumn{5}{l}{\emph{Repolarisation time, ms}} \\
PosQ-MAE ($16$ electrodes) & 27.0 & -- & 20.2 & -- \\
full-vest inverse (all valid electrodes) & 38.5 & $-9.5$ [$-17.5$, $-1.5$] & 16.2 & $+4.1$ [$+3.1$, $+5.2$] \\
VC-only inverse & 44.8 & $-18.4$ [$-23.1$, $-13.6$] & 23.3 & $-3.0$ [$-4.4$, $-1.6$] \\
VC-only inverse, calibrated $\lambda$ & 43.7 & $-17.5$ [$-22.1$, $-13.0$] & 21.7 & $-1.5$ [$-2.8$, $-0.3$] \\
Laplace interpolation & 42.3 & $-15.8$ [$-19.7$, $-11.8$] & 21.6 & $-1.6$ [$-2.7$, $-0.4$] \\
TPS interpolation & 43.9 & $-17.1$ [$-20.8$, $-13.4$] & 20.7 & $-0.6$ [$-1.7$, $+0.5$] \\
LMMSE & 39.7 & $-13.5$ [$-18.7$, $-8.3$] & 21.2 & $-0.9$ [$-2.2$, $+0.3$] \\
Index-MAE (ST-MEM-style) & 28.7 & $-1.9$ [$-3.2$, $-0.7$] & 20.1 & $+0.1$ [$-0.7$, $+1.0$] \\
MCMA & 35.1 & $-8.3$ [$-13.5$, $-3.1$] & 26.4 & $-6.1$ [$-8.0$, $-4.1$] \\
\bottomrule
\end{tabular}
\end{adjustbox}
\end{table}

The activation error of PosQ-MAE changes little beyond $N{=}16$ (Fig.~\ref{fig:baselines}). Internally it is
$13.1$\,ms at $N{=}16$ and does not improve at larger $N$. Externally it is $9.1$\,ms at $N{=}16$ and $8.4$\,ms at
$N{=}64$. The full-vest inverse has an error of $14.7$\,ms internally and $7.9$\,ms externally
(Table~\ref{tab:n16}). PosQ-MAE is more accurate than the VC-only inverse at every $N$. At $N\le16$ the difference
in cohort-mean error is $6.6$--$9.6$\,ms internally and $2.2$--$3.0$\,ms externally.

For the agreement, the activation maps of the completion and of the full-vest inverse differ by $10.9$\,ms
internally and $4.3$\,ms externally. These values are about three quarters and about half of the differences between
the two full-vest solutions (Supplementary Note 4).

Two primary hypotheses were tested at the patient level (Methods; Table~\ref{tab:n16}): non-inferiority of the
completion to the full-vest inverse in activation time, with a margin of $2$\,ms, and superiority over the VC-only
inverse. Internally, the mean paired difference to the full-vest inverse is $-1.5$\,ms ($95\%$ CI $-3.6$ to
$+0.6$\,ms), and the interval includes zero. Externally it is $+1.3$\,ms ($+0.9$ to $+1.7$\,ms), a significantly
higher error. Both upper confidence bounds are below $2$\,ms (one-sided $P{=}0.002$ and $P<0.001$), so
non-inferiority is met in both cohorts. The difference to the VC-only inverse is $-6.4$\,ms ($-8.7$ to $-4.2$\,ms)
internally and $-2.2$\,ms ($-2.8$ to $-1.6$\,ms) externally (one-sided $P<0.001$). With a regularisation weight calibrated per $N$, the differences are $-4.8$ and $-1.1$\,ms (both $P<0.001$; Supplementary Note 19). Among all compared methods, only PosQ-MAE meets the
non-inferiority test in both cohorts (Supplementary Note 3).

In these analyses, a template electrode that failed in a recording was replaced by its nearest valid neighbour
(Methods). Without this substitution, as in a physically sparse array, the error of the completion is $14.5$\,ms internally and $9.1$\,ms externally. The upper confidence bound is then below the margin externally but not internally ($+2.02$\,ms; Supplementary Note 19). A second internal hold-out of nine patients (the
\emph{replication split}), evaluated with a model retrained without them, is consistent with both primary results
(Supplementary Note 16).

The results for repolarisation differ between the cohorts (Fig.~\ref{fig:baselines}c,d; Table~\ref{tab:n16}).
Internally, the completion is closer to the reference than the full-vest inverse at every $N$ (patient-level mean
difference $-9.5$\,ms at $N{=}16$; $95\%$ CI $-17.5$ to $-1.5$\,ms). Externally, it is more accurate than the VC-only
inverse at every $N$ but less accurate than the full vest ($+4.1$\,ms at $N{=}16$; $95\%$ CI $+3.1$ to $+5.2$\,ms).
Sensitivity analyses of the reference, training seeds and templates, vertex gating, QRS search window, time base
and filtering do not change the main comparisons at $N{=}16$ (Supplementary Notes 3--5 and 19).

\begin{figure}[tp]
\centering
\includegraphics[width=\linewidth]{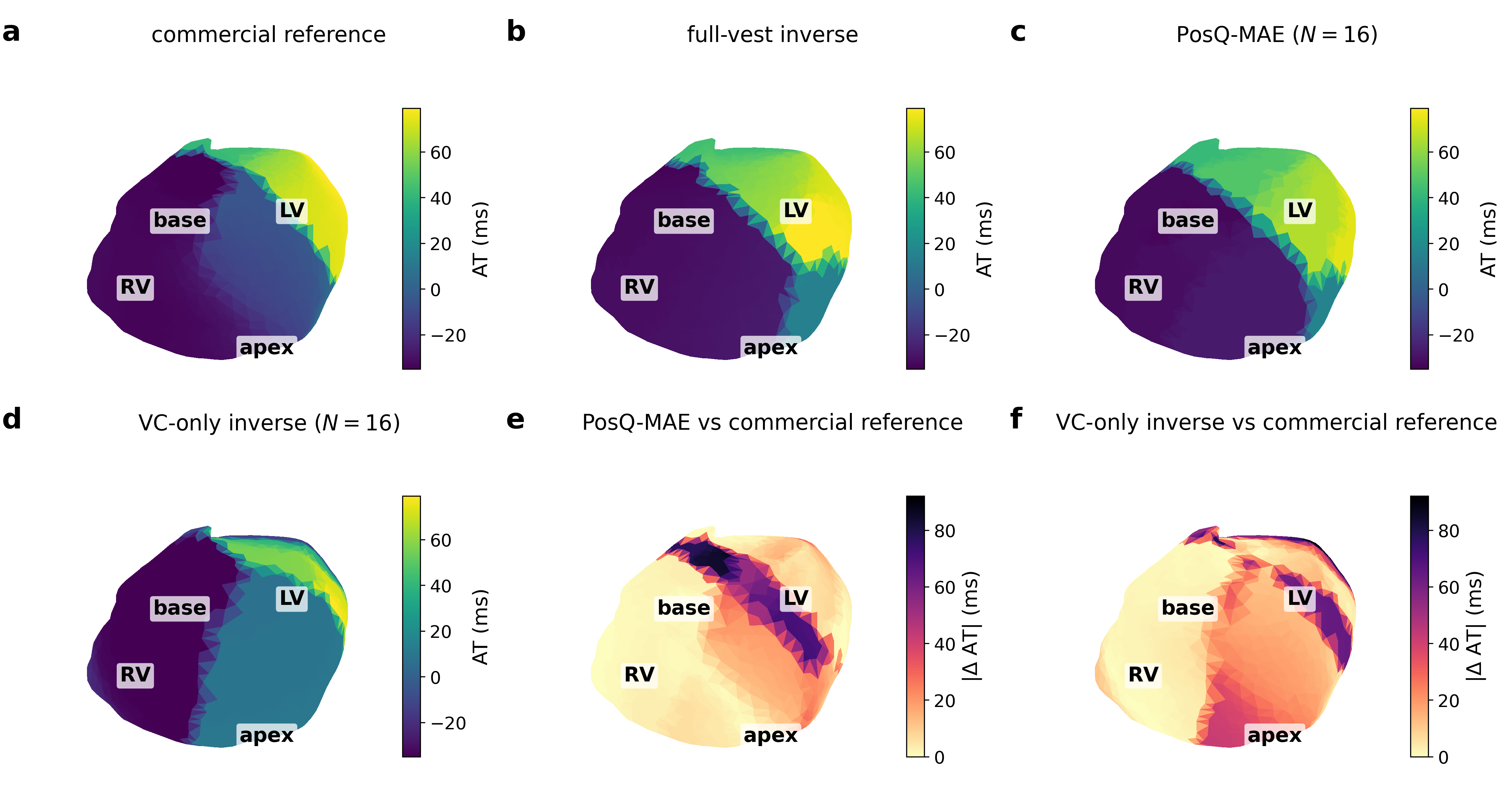}
\caption{Single-case illustration. One internal test recording, selected by a fixed rule; fixed template layout,
$N{=}16$. The rule considers the internal test recordings with an analysable T wave on at least the cohort-median
fraction of vertices and a full-vest inverse that agrees with the commercial map at least as well as the cohort
median. Among these, it takes the recording whose AT and RT errors of PosQ-MAE at $N{=}16$ are closest to the cohort
medians. Epicardial activation-time maps of one signal-averaged cardiac cycle are shown on the ventricular mesh in an
anterior oblique view (the patient's left is on the viewer's right). The apex, the base (valve plane) and the right-
(RV) and left-ventricular (LV) free walls are labelled. \textbf{a}, Commercial reference. \textbf{b}, Full-vest
inverse. \textbf{c}, PosQ-MAE from $16$ electrodes. \textbf{d}, VC-only inverse from the same $16$ electrodes;
\textbf{a}--\textbf{d} share one colour scale. \textbf{e},\textbf{f}, Absolute activation-time difference to
the commercial reference for PosQ-MAE (\textbf{e}) and for the VC-only inverse (\textbf{f}), on a shared scale.
For this recording the activation error against the commercial reference is $10.3$\,ms for PosQ-MAE and $29.2$\,ms
for the VC-only inverse. The panels show a single recording ($n{=}1$); the cohort-level
statistics are those of Fig.~\ref{fig:baselines} and Table~\ref{tab:n16}. The completed body-surface signals, the
repolarisation maps and a representative external recording are shown in Supplementary Note 8. Source data are
provided as a Source Data file.}
\label{fig:case}
\end{figure}

\subsection{Comparison with interpolation and learned baselines}
\label{sec:baselines}
Interpolation removes part of the error of the VC-only inverse, but PosQ-MAE is more accurate at the electrode counts
targeted here (Fig.~\ref{fig:baselines}). Internally, PosQ-MAE is more accurate than both interpolation methods at
every $N$ (AT $13.1$ against $16.7$ and $17.2$\,ms at $N{=}16$; RT $27.0$ against $42.3$ and $43.9$\,ms). On the external cohort, which has few missing channels, its activation advantage is present at $N\le16$. From $N{=}32$, the interpolation methods are within $0.4$\,ms of PosQ-MAE, and TPS is slightly more accurate at $N{=}64$. Among the learned methods, PosQ-MAE is the most
accurate in activation, or tied with the most accurate, at every $N$ (Table~\ref{tab:n16}; Supplementary Notes 6 and
9). MCMA is less accurate on every measure. Index-MAE is less accurate in activation internally (median paired difference $0.3$--$1.5$\,ms) and tied or less
accurate in repolarisation.

\subsection{Localisation and spatial structure of the maps}
\label{sec:spatial}
Internally, the centroids of the earliest- and latest-activating $10\%$ of the gated vertices lie a median of $23$
and $17$\,mm from those of the commercial map for the completion. The distances are $23$ and $19$\,mm for the
full-vest inverse and $30$ and $33$\,mm for the VC-only inverse. Externally, the completion is $0.8$--$1.2$\,mm
farther from the commercial map than the full vest ($P<0.02$; Supplementary Note 11). We also checked the apparent conduction velocity, which requires no reference. The completed maps contain about as many implausibly slow regions as the full-vest maps at the $2$-cm scale but are less smooth at the $1$-cm scale (Supplementary Note 14).
Figure~\ref{fig:case} and Supplementary Note 8 show one internal recording selected by a fixed rule.

\subsection{Clinical measures and within-patient pacing decisions}
\label{sec:clinical}
\begin{figure}[tp]
\centering
\includegraphics[width=\linewidth]{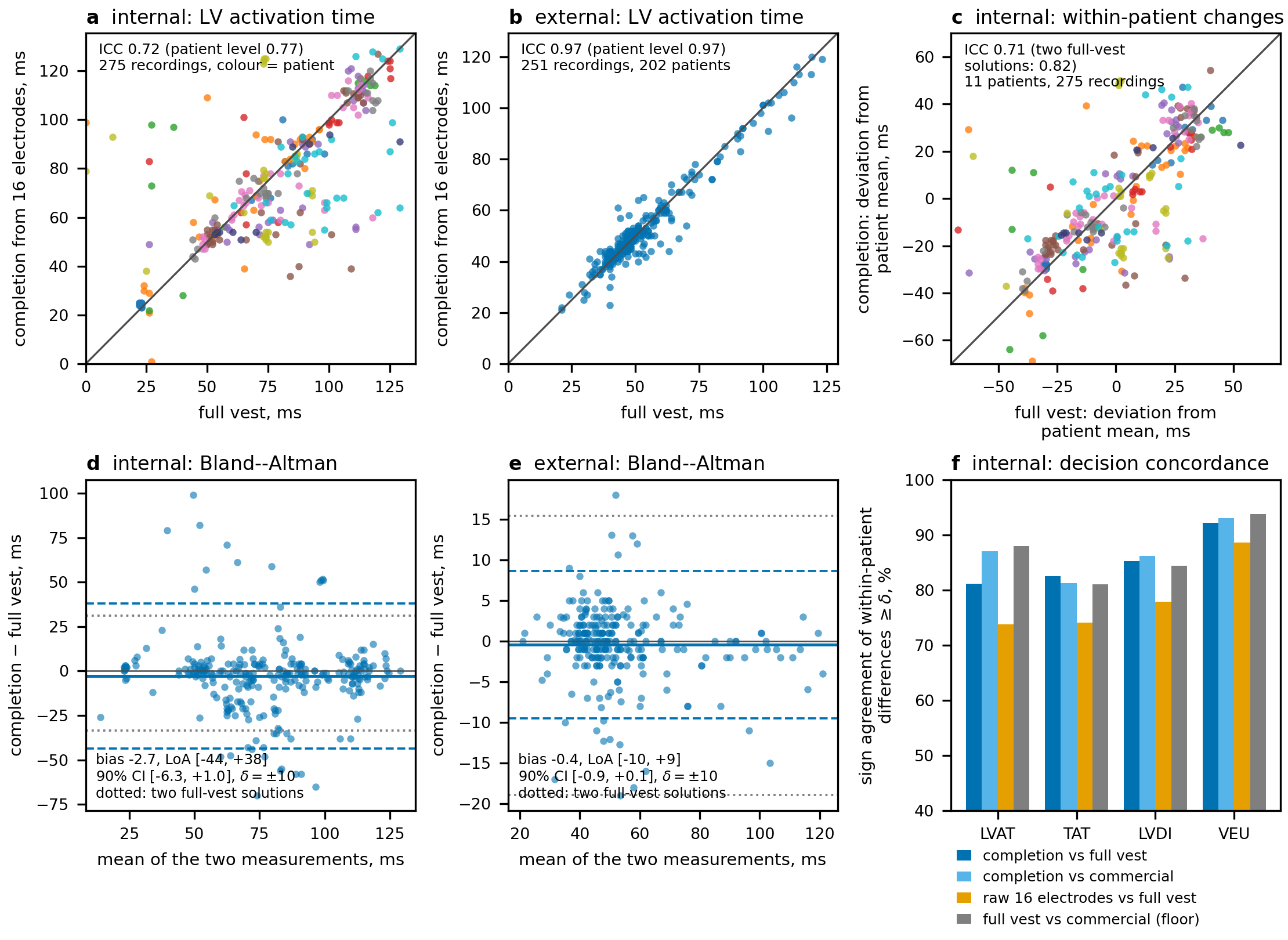}
\caption{Clinical measures and within-patient pacing decisions from $16$ electrodes. Fixed template layout.
\textbf{a},\textbf{b}, Left-ventricular activation time ($95$th percentile of the left-ventricular sector relative to
the activation onset) from the $16$-electrode completion against the same measure from the full-vest
inverse, on the internal (\textbf{a}; $275$ recordings, $11$ patients, colour = patient) and external (\textbf{b};
$251$ recordings, $202$ patients) cohort. The identity line and the intraclass correlation (ICC) at the recording
and the patient level are shown. \textbf{c}, Internal cohort: deviation of each recording's measure from its patient's
mean, completion against full vest. The ICC of these within-patient changes is given next to that between the two
full-vest solutions (our full-vest inverse and the commercial reference). \textbf{d},\textbf{e}, Bland--Altman plots of
the same measure: difference against mean, with the bias (solid), the limits of agreement (LoA, dashed) and the
patient-level bootstrap $90\%$ confidence interval of the bias against the $\pm10$\,ms margin $\delta$. Dotted lines
are the limits of agreement between the two full-vest solutions. \textbf{f}, Internal cohort: fraction of pairs of
recordings ranked in the same order by two sources, for every pair of recordings of a patient whose reference
measures differ by at least the margin. The four comparisons are the completion and the full vest, the completion
and the commercial reference, the VC-only inverse (raw $16$ electrodes) and the full vest, and the two full-vest
solutions. LVAT, left-ventricular activation time; TAT, total activation time; LVDI, left-ventricular dyssynchrony
index; VEU, ventricular electrical uncoupling. Measures and statistics are defined in Methods. Further measures are
in Supplementary Note 17 and the $k$-means layout in Supplementary Data~1. Source data are provided as a Source Data
file.}
\label{fig:clinical}
\end{figure}

For every recording and source, we computed measures used to assess conduction delay, dyssynchrony and
repolarisation in studies of resynchronisation and conduction-system pacing. These are the left-ventricular and the total activation time, the left-ventricular dyssynchrony index, ventricular electrical
uncoupling and the mean activation--recovery interval. We compared the values from the completion with those
from the full vest (Extended Data Table~\ref{tab:clinical}; Fig.~\ref{fig:clinical}). The references were the
disagreement between the two full-vest solutions and pre-specified equivalence margins ($\pm5$\,ms for the
dyssynchrony index and $\pm10$\,ms for the other measures; Methods).

Externally, the $16$-electrode measures agree with the full-vest measures with an intraclass correlation (ICC) of
$0.95$--$0.98$. For the activation times, the bias is within $0.4$\,ms and the limits of agreement are
$\pm8$--$9$\,ms. This agreement is closer than that between the two full-vest solutions (ICC $0.87$--$0.94$; limits
$\pm15$--$17$\,ms). Internally, the completion gives slightly shorter activation times than the full vest (bias
$-2.7$\,ms for the left-ventricular and $-3.5$\,ms for the total activation time). The scatter and the ICC are about
equal to those between the two full-vest solutions, except for the left-ventricular activation time. For this
measure, the completion agrees less well with the full vest (ICC $0.72$; $95\%$ CI $0.55$--$0.84$) than the commercial
system does ($0.83$; $0.72$--$0.90$). The four activation measures are equivalent within the margins in both cohorts.
The mean activation--recovery interval is $5.6$\,ms longer than with the full vest internally ($90\%$ CI $+1.5$ to
$+10.3$\,ms), so its equivalence is not established. The VC-only inverse agrees less well with the full vest on every
measure (ICC $0.47$--$0.75$ internally for these five measures; Supplementary Note 17). The agreement therefore
results from the completion and not from the $16$ electrodes alone.

These measures are used to compare pacing states within a patient. Each of the $11$ internal test patients has
$10$--$38$ recordings under different pacing states. No ground truth identifies the best state, so we tested whether
the $16$-electrode maps lead to the same comparisons as the full-vest maps. First, for the deviation of each recording from its patient's mean, the ICC between the completion and the full vest is $0.71$--$0.92$ across the four activation measures, against $0.72$--$0.90$ between the two full-vest solutions (Fig.~\ref{fig:clinical}c). Second, for every pair of recordings of a patient whose full-vest values differ by at least the equivalence margin, the completion ranks the two recordings in the same order as the full vest in $81$--$92\%$ of the pairs. The two full-vest solutions agree in $81$--$94\%$ of the pairs, and the VC-only inverse
agrees with the full vest in $74$--$89\%$ (Fig.~\ref{fig:clinical}f). No pair of systems, including the two
full-vest solutions, consistently selects the same best recording, because several recordings of a patient differ
by only a few milliseconds. Both results are reproduced in the replication split, and the ranking
also holds between the pacing states labelled in the procedure logs (Supplementary Note 17).

\subsection{Robustness and dependence on training data}
\label{sec:robust}
\begin{figure}[tp]
\centering
\includegraphics[width=\linewidth]{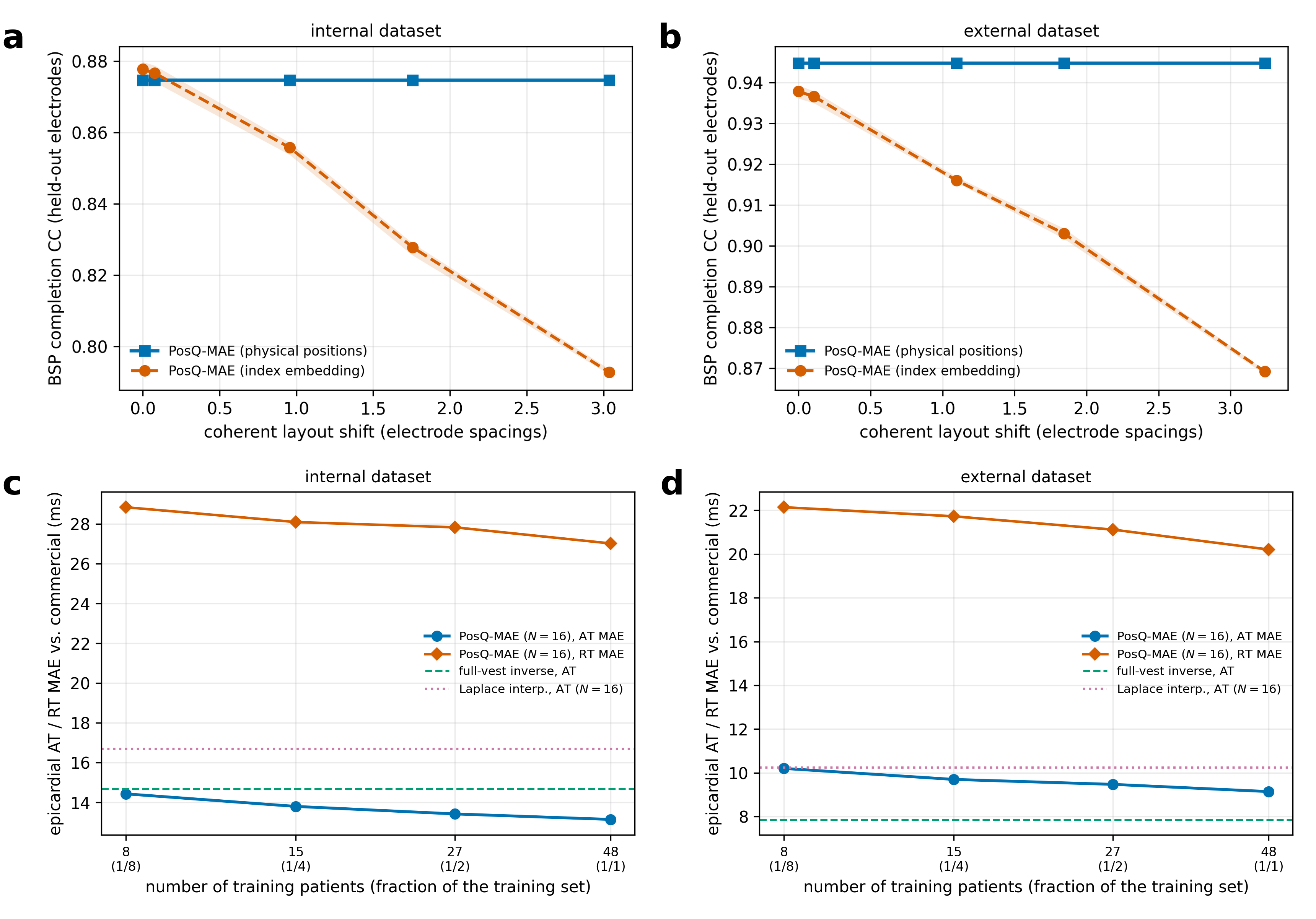}
\caption{Robustness of the physical position embedding and dependence on training data. $N{=}16$, fixed template layout.
\textbf{a},\textbf{b}, Layout-shift test on $60$ recordings per cohort (internal, external). The body-surface
completion correlation on the held-out electrodes is shown when the electrode-to-channel assignment is shifted
coherently by a permutation derived from a rotation of the electrode cloud, while the geometry registration keeps the
true positions. The abscissa is the mean displacement in electrode spacings (one spacing $\approx3$\,cm) for rotation
angles of $0$, $5$, $10$, $20$ and $40^\circ$, computed on each cohort's own geometries. Each curve is the mean over
three training seeds; their range (shaded) does not exceed $0.005$ in correlation. PosQ-MAE (physical positions) is
permutation-equivariant by construction. PosQ-MAE (index embedding) is PosQ-MAE-index, the same architecture with a
learned per-electrode index embedding in place of the physical position embedding. \textbf{c},\textbf{d}, Learning
curves over the number of training patients (log axis; nominal fraction of the training set in parentheses):
activation- and repolarisation-time error of PosQ-MAE on the internal (\textbf{c}) and external (\textbf{d}) cohort,
one run per training-set size. The full-vest inverse and Laplacian interpolation at $N{=}16$ are shown as references.
The per-recording $k$-means layout supports the same conclusion (Supplementary Note 13). Source data are provided as a
Source Data file.}
\label{fig:robust}
\end{figure}

In PosQ-MAE-index, the physical position embedding of PosQ-MAE is replaced by a learned per-electrode \emph{index}
embedding; unlike Index-MAE, this variant keeps the position-queried decoder. On the fixed, registered
template, the two embeddings give the same average activation accuracy (Supplementary Note 5). They differ when the
assignment of channels to positions is shifted coherently, as with a vest that is worn rotated or displaced. We relabelled the
channels of each recording with a permutation derived from a rotation of the electrode cloud, while the registration
kept the true positions (Fig.~\ref{fig:robust}a,b). PosQ-MAE was not affected, whereas the completion correlation of PosQ-MAE-index fell from $0.88$ to $0.79$ internally and from $0.94$ to $0.87$
externally at a shift of about three electrode spacings.

The physical position embedding is not restricted to the vest positions. Decoding the field at $512$ or $1{,}024$
uniformly distributed torso points changes the activation error by a median of $\le0.2$\,ms. A model trained on a
random half of the vest positions and applied to $16$ electrodes from the other half is within $0.3$\,ms in
activation error of the model trained on all positions (Supplementary Note 13). Displacing the recorded position of
every measured electrode by up to $20$\,mm changes the activation error by a median of $\le0.1$\,ms (Supplementary
Note 18).

The accuracy increases with the amount of training data (Fig.~\ref{fig:robust}c,d). We retrained the model on $8$,
$15$ and $27$ of the $48$ training patients. The activation error falls at every step, from $14.4$ to $13.1$\,ms internally and from $10.2$ to $9.1$\,ms externally, which suggests that the learning curve has not saturated.

When a further $25$, $50$ or $75\%$ of the active channels are removed at random, the errors of the completion and
of the full-vest inverse increase by similar amounts (Supplementary Note 15). Internally, as the mean number of valid electrodes falls from $190$ to $47$, the error of the
full-vest inverse rises from $14.7$ to $18.3$\,ms and that of the completion from $13.1$ to $16.7$\,ms.

The final model depends on the signal reference of the vest, which a sparse device cannot reproduce, and it passes
input noise to the completed channels. A variant trained with inputs referenced to the mean of the visible electrodes
and with noise augmentation reduces both sensitivities without loss of accuracy on clean recordings (AT $12.6$
against $13.1$\,ms internally; Supplementary Note 19). The disagreement between the activation maps of
three training seeds is larger for less accurate completions and can help to identify them without a reference
(Supplementary Note 18).

\subsection{Ablations}
\label{sec:ablations}
The ablation starts from a masked autoencoder with a self-attention decoder over all electrode--time tokens
(Supplementary Note 12). The position-queried decoder does not change the accuracy, and it makes training about four times and inference about ten times faster. The local temporal output head lowers the activation error in
both cohorts ($13.1$ against $13.9$\,ms and $9.1$ against $9.5$\,ms; $P<10^{-5}$).

\subsection{Explanatory analyses and simulated ground truth}
\label{sec:mechanism}
Under the L-curve rule, the epicardial potentials of the VC-only inverse have only $1$--$2\%$ of the reference
amplitude for $N\le16$ (Supplementary Note 9). A regularisation weight calibrated per $N$ restores the amplitude and lowers the error, but not to the level of the completion (Table~\ref{tab:n16}). Even with the best weight for each recording, chosen with knowledge of the reference, the error of the VC-only inverse ($15.5$\,ms internally, $9.3$\,ms externally) remains above that of the completion (Supplementary Note 19).

The internal repolarisation advantage over the full vest is obtained mainly when the measured channels are also
replaced by the model output. It is smaller where the two full-vest solutions agree better: $11.5$\,ms in the
internal test set and about $1$\,ms (not significant) in the replication split. In the external cohort the
completion is $4.0$\,ms less accurate than the full vest (Supplementary Notes 10, 16 and 19).

Simulated recordings with a known epicardial ground truth provide a consistency check of the pipeline, not a physiological validation. On $408$ recordings simulated on the test
geometries (Methods; Supplementary Note 10), the AT error is $15.8$\,ms for the full-vest inverse, $17.9$\,ms for the
$16$-electrode completion and $19.8$\,ms for the VC-only inverse.

\section{Discussion}
\label{sec:discussion}
In the two cohorts studied, a position-queried masked autoencoder allowed $16$ electrodes to approximate a
$252$-electrode ECGi vest with a small loss of activation accuracy. Two comparisons put this loss in context. The
first is the disagreement between two full-vest inverse solutions, ours and that of the commercial system ($14.7$ and
$7.9$\,ms). The error of the completion against the commercial reference is not larger than that of the full-vest
inverse internally and is $1.3$\,ms larger externally. The $16$-electrode map also differs less from our full-vest
map than the two full-vest solutions differ from each other. The second comparison is the accuracy of ECGi itself.
Against invasive epicardial contact mapping, full-vest ECGi activation times showed a mean error of
$20.4\pm8.6$\,ms in $55$ patients\citep{duchateau2019performance} and a median root-mean-square error of $24$\,ms in $8$
patients\citep{graham2019simultaneous}. That error and the $1$--$2$\,ms found here are different quantities, but the
second is an order of magnitude smaller than the first. For repolarisation the result is less favourable:
externally, the error of the $16$-electrode maps is $4$\,ms higher than that of the full vest, a quarter of the
full-vest error.

For the summary measures examined here, the mean differences between the $16$-electrode and the full-vest maps are
within the pre-specified margins, except for the mean activation--recovery interval internally. Agreement of the
means does not imply that single measurements are interchangeable. A suitable reference is the agreement between the
two full-vest solutions. Externally, the $16$-electrode maps agree with the full vest better than this reference for
every measure. Internally, the agreement is similar to this reference except for the left-ventricular activation time, for which the limits of agreement are wider ($\pm41$ against $\pm32$\,ms) and the within-patient concordance is lower (ICC $0.71$ against $0.82$).

The advantage of the learned completion over the VC-only inverse is partly understood. With a few tens of electrodes,
the inverse problem is so under-constrained that even interpolated body-surface potentials improve the solution. The
learned completion is more accurate than interpolation, which suggests that it recovers signal components that a
smoothness assumption does not. The internal repolarisation advantage over the full vest is not understood. It is consistent with a denoising effect of the learned completion, but also with a reference bias: the output of a learned model may resemble the smoother commercial repolarisation maps more closely than the noisier full-vest
inverse does. We therefore do not interpret it as a benefit of the method.

This study has several limitations. No invasive epicardial mapping was available, so all errors measure
agreement with a commercial reference that is itself a regularised inverse solution.
Both cohorts were recorded at a single hospital with one mapping system and one vest layout, so transfer to other electrode systems, centres and diseases remains to be shown. The internal test set has only $11$ patients, so its
patient-level tests have limited power. The few-electrode condition, electrode positions outside the vest grid,
position errors and heavier channel loss were all emulated on full-vest recordings. No haemodynamic or outcome measure identifies the best pacing state, so the decision analysis shows
concordance between systems and not correctness. The validation covers global and ventricular summary measures and
not local, electrogram-based substrate characterisation, such as the delineation of scar or border zone. Conclusions on repolarisation are based on the $58\%$ (internal) and $32\%$ (external) of the vertices
that pass the T-wave gate. Further limitations are described in the Supplementary Discussion.

\section{Outlook}
\label{sec:outlook}
Sixteen electrodes could be provided by reusable strips or patches or by dry textile
electrodes\citep{webber2023reusable}. The completion and the inverse together process a $5$-s recording in
$1.8$--$2.5$\,s on a workstation GPU or on eight CPU threads (Supplementary Note 7). Two requirements remain. First,
patient-specific electrode positions and torso--heart geometry are still needed, so the imaging step remains.
Position errors of up to $20$\,mm had little effect on the activation error, which suggests that photogrammetric
localisation of a sparse array may be sufficient. Second, the model must be trained on dense recordings, so
vest-based data collection is needed before sparse deployment. Because the error was still decreasing at the full
training set, more training data may improve the accuracy further. Within these requirements, sparse reusable arrays
could make repeated ECGi practical at the bedside and at follow-up. A prospective study with physically sparse,
repositionable electrodes is the next step.

\section{Methods}
\label{sec:methods}

\subsection{Study population, acquisition and preprocessing}
\label{sec:data}
Two clinical cohorts were used, both recorded at Hammersmith Hospital (Imperial College Healthcare NHS Trust, London, United Kingdom) with the same mapping system. The recordings come from prospective clinical studies sponsored
by Imperial College London and approved by UK National Health Service Research Ethics Committees (RECs). The
\emph{internal} cohort comes from two studies of cardiac device therapy (REC references 19/YH/0174 and 23/WS/0122,
sponsor reference 23HH8267; ClinicalTrials.gov NCT04221763 and NCT07009834). The \emph{external} cohort comes from a
research programme on arrhythmic risk stratification in patients with hypertrophic cardiomyopathy (REC references
14/LO/1318, 17/LO/1660 and 18/LO/0049; ClinicalTrials.gov NCT03992677 and NCT04157205). All participants gave written
informed consent, and the studies were conducted in accordance with the Declaration of Helsinki. The consent and the
approvals cover the secondary use of the de-identified recordings and geometries for the development of analysis
methods. No protocol was prepared for this secondary analysis, and it was not registered. The source studies are
registered as listed above. Patients and the public were not involved in the design, conduct or reporting of this
analysis.

In the internal cohort, ECGi was recorded throughout the implant procedure in the catheter laboratory, during
intrinsic conduction and during temporary His-bundle, left-bundle-branch-area, right-ventricular and biventricular
pacing. The pacing state of each recording was read from the procedure logs where available (Supplementary Note 20).
In the external cohort, the patient exercised to peak effort on a treadmill while wearing the vest and was then
recorded in the supine position\citep{chow2024arrhythmic}. Recordings were taken $10$\,min into recovery ($208$
recordings) and, in $42$ patients, immediately after peak exercise ($43$ recordings). The recordings are clips
exported by the study teams, not continuous recordings. Externally, one ten-beat clip at peak exercise and one clip
$10$\,min into recovery were exported per examination. Internally, the clips cover the rhythms and pacing
configurations that were tested. Clips shorter than $5$\,s were excluded. This removed $167$ of the $210$
peak-exercise clips, because ten beats at the peak heart rate last a median of $4.2$\,s. The studies, the patient
characteristics and the data curation are described in Supplementary Note 1.

Body-surface potentials were recorded with the CardioInsight noninvasive 3D mapping system (Medtronic, Minneapolis,
MN, USA) and its single-use vest of $C{=}252$ torso electrodes at a sampling rate of $1$\,kHz. The patient-specific
torso and ventricular epicardial geometries, including the 3D electrode positions, were obtained from a thoracic
computed-tomography scan. The commercial epicardial reference maps were computed by the mapping system's own software
and exported with each recording. Recordings of at least $5$\,s that were paired with a patient-specific geometry
were included. The internal cohort ($64$ patients, $1{,}141$ recordings) was split by patient into training,
validation and test sets. The external cohort ($202$ patients, $251$ recordings) was used only for testing
(Table~\ref{tab:cohort}). As a sensitivity analysis, we held out nine of the $48$ training patients ($129$
recordings; reserved for a separate study). The final configuration was retrained on the remaining $39$ patients (the
\emph{replication split}; Supplementary Note 16). The primary analyses were not stratified by sex or age. Both cohorts contain more men than women, and a post-hoc comparison of the change in error by sex and age group is given in Supplementary Note 20.

Missing or bad channels are flagged automatically on the $1$\,Hz high-pass-filtered signal of each channel. A channel
is flagged when it is dead, an amplitude outlier or spatially incoherent (criteria and thresholds in the
Supplementary Methods). The number of valid electrodes per recording ranges from $106$ to $252$
(Table~\ref{tab:cohort}; Supplementary Note 1). Every recording (in the inverse evaluation, its $5$-s analysis
window) is then filtered once, on its valid channels only, with the standard ECGi chain. The chain consists of a
zero-phase high-pass filter with \SI{1}{\hertz} cut-off (a $0.5$-Hz cut-off is examined in Supplementary Note 19),
Savitzky--Golay smoothing and zero-phase notch filters at \SI{50}{\hertz} and \SI{60}{\hertz}. The same chain,
without the notch filters, is applied to the commercial reference potentials before any comparison (Supplementary
Methods). Some channels carry signal but lack a registered position. This occurs in $105$ of the $251$ external
recordings ($1.8$ channels per external recording on average) and in a minority of the internal training recordings.
These channels are not selected as inputs and do not constrain the inverse, but they are kept as completion targets with a learned ``unknown-position'' embedding (Supplementary Methods).

\subsection{Electrode subsets and deployment layouts}
\label{sec:select}
The 3D position of each electrode is normalised for body size. The centroid of all registered electrodes is
subtracted, and the result is divided by the mean electrode-to-centroid distance. Two electrodes at the same
anatomical position on patients of different body sizes therefore receive similar coordinates. In this dataset, the
torso surface exported by the mapping system is the cloud of the vest electrodes. The normalisation, the query
positions and the outer sources of the inverse are therefore all defined by that surface. In a sparse deployment, the
same surface would be taken from the computed-tomography segmentation of the torso.

Exactly $N$ active electrodes are selected as visible inputs from their normalised coordinates, and every other
channel is masked. One model is trained for each electrode count $N\in\{4,8,16,32,64\}$. The model analysed
throughout is the $N{=}16$ model. It is also used, without retraining, where the number of visible electrodes differs
from $16$ (the all-visible and cross-completion variants of Supplementary Note 19 and the variant without electrode
substitution). During training, we use greedy farthest-point sampling (a $k$-centre
heuristic\citep{gonzalez1985clustering}), restarted from a random electrode in every epoch. The visible set therefore
varies across epochs, which acts as an augmentation of the electrode selection.

For validation and testing, which represent deployment, two placement protocols are used. The primary protocol is a
\emph{fixed template layout}: one set of $N$ vest positions shared by all patients. It is defined once as the
$k$-means medoids of the mean normalised electrode positions of the training geometries. A template electrode that is
missing (as flagged by the detector on the full vest) or unregistered in a recording is replaced by the nearest
available active electrode. On average, $3.3$ of $16$ electrodes are replaced per internal recording and $0.2$ per
external recording. Exactly $N$ electrodes are therefore always visible, and the position embedding uses the real
position of the substitute. A deployment without substitution, in which a failed template electrode is omitted, is
examined in Supplementary Note 19. The second protocol is \emph{patient-specific spread placement}: $k$-means with
$k{=}N$ on the active-electrode coordinates of the recording, keeping the medoid of each cluster.

The selection used during training is examined in Supplementary Note 12. Selection by $k$-means or of a uniformly
random subset performs comparably to farthest-point sampling, whereas a contiguous patch of $N$ neighbouring
electrodes degrades the completion. For decoding at torso points other than the vest positions, $Q{=}512$ or
$1{,}024$ approximately uniform torso points are obtained by farthest-point sampling of the twice midpoint-subdivided
torso mesh (the $16$ measured electrodes are retained). The field is decoded at these points and passed through the
same inverse, with the regularisation floor re-calibrated per density on validation recordings. TPS interpolation of
the $16$ electrodes to the same points serves as the control (Supplementary Note 13).

\subsection{PosQ-MAE}
\label{sec:model}
The task is whole-channel masked completion. Of the $C$ vest electrodes, exactly $N$ are selected as visible from
their 3D positions, and every other channel is masked. The network completes the full $C$-channel body-surface field.
PosQ-MAE (Fig.~\ref{fig:arch}) operates on an input of $C$ channels by $L$ time samples: a Transformer encoder reads only the tokens of the visible electrodes, a decoder reconstructs the signal of every (position, time-patch) query by cross-attention to the encoded electrodes, and a local temporal head refines the waveform within and across patches.

\subsection{Amplitude normalisation and tokens}
At test time, nothing is known about the masked channels. In addition, the inverse requires the amplitude ratios
between the channels of the completed field to be physically meaningful. The recording is therefore scaled by a
single factor that preserves these ratios and is computed from the visible channels alone. This factor, $g$, is the
median over the visible channels of the temporal standard deviation within the window. The input and the training
targets are divided by $g$, and predictions are mapped back to physical units by multiplication with $g$
(Supplementary Methods). The model takes windows of $L{=}5000$ samples ($5$\,s); the window position is drawn at random in every training epoch, and the central window is used at test time. After normalisation, each channel is
split into non-overlapping temporal patches of $S{=}50$ samples, which gives $T{=}L/S{=}100$ tokens per electrode. A
linear patch embedding maps each patch to the model width $D$. Only the $N\times T$ tokens of the visible electrodes
are passed to the encoder, so the encoder cost scales with $N$ and not with the size of the vest.

\subsection{Physical position embedding}
An embedding learned per channel index would tie the model to one vest layout and would contain no geometric
information. The channel axis therefore receives a \emph{physical position embedding} (PPE) computed from the
normalised 3D coordinates of the electrode. Electrodes that are spatially close thus receive similar embeddings
across patients of different anatomy. The time axis receives a fixed 1D sinusoidal
embedding\citep{vaswani2017attention} over the $T$ patch positions. The token at channel $c$ and temporal patch
$t\in\{1,\dots,T\}$ receives the code
\begin{equation}
E_{c,t}=\big[\,\mathrm{PPE}(p_c)\ \big\Vert\ \mathrm{TE}(t)\,\big]\in\mathbb{R}^{D},
\qquad
\mathrm{PPE}(p)=W_3\,\sigma\!\big(W_2\,\sigma(W_1p+b_1)+b_2\big)+b_3\ \in\mathbb{R}^{D/2},
\label{eq:ppe}
\end{equation}
where $p_c\in\mathbb{R}^3$ is the electrode's normalised coordinate vector, $[\cdot\,\Vert\,\cdot]$ denotes
concatenation and $\sigma$ is the GELU non-linearity\citep{hendrycks2016gaussian}. The weights are
$W_1\in\mathbb{R}^{64\times3}$, $W_2\in\mathbb{R}^{64\times64}$ and $W_3\in\mathbb{R}^{D/2\times64}$ (with biases
$b_1,b_2,b_3$). The fixed sinusoidal time embedding is $\mathrm{TE}(t)\in\mathbb{R}^{D/2}$, with
$\mathrm{TE}(t)_{2i}=\sin\big(t/10000^{4i/D}\big)$ and $\mathrm{TE}(t)_{2i+1}=\cos\big(t/10000^{4i/D}\big)$ for
$i=0,\dots,D/4-1$. The code $E_{c,t}$ is added to the encoder tokens. The decoder forms its queries from a code of
the same form, $E^{\text{dec}}_{c,t}$. This code is computed by a separate MLP (hidden width $32$, output dimension
$D_{\text{dec}}/2$, where $D_{\text{dec}}$ is the decoder width) and the sinusoidal time embedding of width
$D_{\text{dec}}/2$.

\subsection{Encoder and position-queried decoder}
The encoder is a ViT-style Transformer\citep{vaswani2017attention,dosovitskiy2021image} over the $N\times T$ visible
tokens and a class token (width $D{=}256$, $6$ blocks, $16$ heads). Its output is projected to the decoder width
$D_{\text{dec}}{=}128$ and augmented with the decoder's position--time code. It then forms a memory of $1+NT$
vectors. The decoder does not insert mask tokens into a joint self-attention over all $C\times T$ positions. Instead,
it reconstructs each target as an independent \emph{query}. For electrode position $p$ and temporal patch $t$, the
query is $q_{p,t}=m+E^{\text{dec}}_{p,t}$, where $m$ is a learned mask token. Each of the $3$ decoder blocks ($16$
heads) applies pre-norm cross-attention from the queries to the memory, followed by a feed-forward layer. The queries
do not attend to one another. A linear head maps each decoded query to the $S$ samples of its patch.

Three properties follow. First, the completed signal at a position depends only on the visible electrodes and not on
which other positions are queried. The model therefore defines a continuous field over the torso that can be
evaluated at any position. Second, the cost is linear, and not quadratic, in the number of queried positions. Third,
no accuracy is lost by removing the interactions among masked tokens. In a self-attention decoder, these tokens draw
nearly all their information from the visible tokens (Supplementary Note 12), as CrossMAE found for
images\citep{fu2025crossmae}.

\subsection{Local temporal output head}
A patch-wise linear head maps every decoded query independently to the $S$ samples of its patch. It does not model
how the potential evolves within a patch and across patch boundaries. With such a head, the completed waveform showed
a discontinuity at the patch boundaries. The mean absolute first difference of the completed signal between the last
sample of one patch and the first sample of the next was $2.3$ times that between neighbouring samples inside a
patch. For measured signals, this ratio is $1.0$. The output head therefore expands each decoded query into
$K{=}S/5$ sub-tokens of $5$ samples ($32$ dimensions each, with a learned slot embedding). It applies attention
between the sub-tokens of a patch and those of the same and of the two neighbouring patches of the same electrode
(one block, $4$ heads). It then maps every sub-token back to its $5$ samples. The result is added to the linear
prediction as a zero-initialised residual. Un-patchifying yields the completed $C\times L$ field, which is rescaled
to physical units by $g$. The head reduces the discontinuity (the ratio falls to $1.1$) and improves the downstream
activation times. Supplementary Note 12 examines the alternatives considered (a convolutional refinement head,
intra-patch attention or a convolutional stem on the input side, and temporal self-attention inside the decoder) and
the encoder and decoder capacity. The model sizes are listed in Supplementary Note 7.

\subsection{Training}
\label{sec:train}
With $\mathcal{M}$ the set of active masked patches, $\hat{x}$ the prediction and $x$ the $g$-scaled target, the loss
is
\begin{equation}
\mathcal{L}
=\frac{1}{|\mathcal{M}|\,S}\sum_{p\in\mathcal{M}}\bigl\lVert \hat{x}_p-x_p\bigr\rVert_1
\;+\;
w_t\,\mathcal{L}_{\text{temp}},
\qquad
\mathcal{L}_{\text{temp}}
=\frac{1}{|\mathcal{P}|\,(L{-}1)}\sum_{c\in\mathcal{P}}\sum_{t}
\bigl(\tilde{x}_c(t{+}1)-\tilde{x}_c(t)\bigr)^2 ,
\label{eq:loss}
\end{equation}
where $\tilde{x}$ is the \emph{assembled} field (measured signal on visible channels, prediction elsewhere) and
$\mathcal{P}$ the completed channels (active $\wedge$ masked). The temporal term penalises the first-difference energy
of the completed field. Its weight is increased linearly from $0$ to $w_t{=}3$ over the first $100$ epochs, because
the penalty is large for an untrained network and would otherwise dominate early training. Optimisation uses
AdamW\citep{loshchilov2019decoupled} (learning rate $10^{-3}$, weight decay $0.05$, $(\beta_1,\beta_2){=}(0.9,0.95)$,
cosine decay, $80$-epoch linear warm-up), batch size $64$ (two accumulated batches of $32$) and $800$ epochs. The
model is validated every $20$ epochs, and the checkpoint with the lowest validation completion MAE under the fixed
template layout is selected. Model selection therefore matches the intended use.

The final model has $5.46$\,M parameters. Training takes $7.3$\,h on one NVIDIA RTX 5000 Ada GPU ($32$\,GB). Inference
takes $39$\,ms per recording on the GPU (batches of $32$), $4.5$\,s on one thread of an AMD EPYC 9124 CPU or $0.8$\,s
on eight threads. With the MFS inverse (median $1.7$\,s per recording on the CPU) and the marker extraction, a $5$-s
recording is processed end to end in about $1.8$\,s on the GPU and $2.5$\,s on eight CPU threads (Supplementary
Note 7).

Two variants of the final model were trained with the same settings for the robustness analyses (Supplementary
Note 19). In the first variant, the input and the targets are re-referenced to the mean of the visible electrodes,
and noise is added to the visible channels of half of the training samples. The noise is white or band-limited to
$5$--$45$\,Hz with equal probability. Its signal-to-noise ratio is drawn uniformly between $5$ and $30$\,dB relative
to the median standard deviation of the visible channels, and the targets stay clean. In the second variant, the
number of visible electrodes is drawn log-uniformly between $4$ and $64$ in every batch (validation at $N{=}16$).

\subsection{Compared methods}
\label{sec:compared}
All compared methods receive the same $N$ visible electrodes as PosQ-MAE. Their outputs pass through the same inverse,
regularisation calibration, vertex gating and aggregation.

(i) \emph{Inverses without completion}. The VC-only inverse uses the $N$ visible electrodes alone. It is computed with
the L-curve rule of the inverse (the comparator of the primary superiority hypothesis) and, as a sensitivity
analysis, with a regularisation weight calibrated per $N$ on the validation split. The full-vest inverse uses every
valid electrode of the vest.

(ii) \emph{Non-learned completions}. These are mesh-Laplacian interpolation on the torso-mesh graph
Laplacian\citep{oostendorp1989interpolation} and thin-plate-spline (TPS) interpolation on the electrode
coordinates\citep{bookstein1989principal}. Gaussian-process (kriging) interpolation with a calibrated stationary
covariance performs like TPS at every $N$ and is reported in Supplementary Note 6.

(iii) \emph{Learned completions}. Each tests one design decision of our method, and all are fitted on our training
split. The networks use the same electrode selection, loss and schedule as PosQ-MAE (the checkpoints of Index-MAE and
MCMA are chosen under the $k$-means layout). The population linear-MMSE estimator (LMMSE) is the classical
limited-lead reconstruction\citep{lux1978limited,nelwan2004reconstruction} and tests whether a nonlinear model is
needed. Index-MAE keeps the defining choice of ST-MEM\citep{na2024guiding}, a learned per-channel index embedding in
place of a physical position embedding. It uses the masked-autoencoder backbone of the baseline design with a
self-attention decoder and tests the role of physical positions against an index-embedding architecture (it is not
the published 12-lead model). MCMA is a convolutional channel-masked autoencoder\citep{chen2024multichannel} adapted
to the vest and tests the architecture family under our protocol. PosQ-MAE-index is used in the comparison of the
embeddings and in the layout-shift analysis. It replaces only the physical position embedding of PosQ-MAE by a
learned embedding per vest electrode. The estimator and the adaptations are specified in the Supplementary Methods.

\subsection{Inverse solution and reference maps}
\label{sec:inverse}
Downstream accuracy is assessed on the epicardial potentials computed from each body-surface field by a meshless
method-of-fundamental-solutions (MFS) inverse\citep{wang2006application}. The inverse uses zeroth-order Tikhonov regularisation\citep{tikhonov1977solutions}, with a regularisation weight selected per recording and source on the L-curve\citep{hansen1993use} above a floor $\lambda_{\text{floor}}$. The thorax is treated as a source-free,
homogeneous volume conductor. The fundamental solutions are placed on a deflated copy of the epicardium and an
inflated copy of the torso surface. A Dirichlet and a homogeneous Neumann condition are imposed at each active torso
electrode (Supplementary Methods). The solver is assembled once per patient geometry and applied to every method by changing only the electrode field and its active-channel mask. For the completion, the mask is that of the
full-vest inverse. The completion and the full-vest inverse therefore constrain the same rows and differ only in the
values at the masked valid electrodes.

The three hyper-parameters of the inverse (the two source scaling factors and the floor) were calibrated once on
$15$ validation recordings. The calibration minimised the sum of the medians over recordings of the epicardial AT and
RT mean absolute errors of the full-vest inverse against the commercial reference (Supplementary Methods;
Supplementary Note 2). Re-calibrating the floor of the L-curve search per electrode count for the VC-only inverse
improves its errors by at most $0.9$\,ms in activation and $2.0$\,ms in repolarisation. Replacing the L-curve rule by
one fixed weight per $N$, calibrated on the validation split, gives the calibrated VC-only inverse of
Table~\ref{tab:n16} (Supplementary Note 19).

The inverse maps each body-surface field to an epicardial field $\phi^{\text{src}}$ on the vendor's ventricular
epicardium. This field is compared with two reference fields: the commercial epicardial potential supplied with the
recording and the MFS inverse computed from all valid electrodes. The agreement of the potentials is quantified per
vertex over time by the mean absolute error and the Pearson correlation (HSP CC). Both are aggregated over the
epicardium and over recordings by the two-stage scheme described under Statistical analysis. The correlation does not depend on the amplitude, whereas the error does, which matters because the VC-only inverse loses most of its amplitude under the L-curve rule (Supplementary Note 9). The commercial system computes its maps with its own
solver. The formulation, regularisation and channel handling of this solver are not documented in the export and may
differ from ours. Its agreement with our full-vest inverse is quantified in Supplementary Note 2. Every compared
method passes through the same inverse, so the differences between methods are not confounded by the solver. Their
sensitivity to the solver settings is examined in Supplementary Note 19.

\subsection{Activation and repolarisation markers}
\label{sec:markers}
Per-vertex activation time (AT), repolarisation time (RT) and activation--recovery interval (ARI) are extracted from
each epicardial field with a signal-averaged Wyatt procedure\citep{wyatt1981estimation,haws1990correlation}. Beats are
detected automatically on the root-mean-square trace across the vertices of each source's own epicardial field and
are averaged to one beat $\phi_v(t)$ per vertex $v$. A QRS search window $W_{\text{QRS}}$ and a heart-rate-adaptive
T-wave window $W_T$ are placed around the R peak of the averaged beat (Supplementary Methods). Then
\begin{equation}
\mathrm{AT}_v=\operatorname*{arg\,max}_{t\in W_{\text{QRS}}}\frac{d\big(-\phi_v\big)}{dt},\qquad
\mathrm{RT}_v=\operatorname*{arg\,max}_{t\in W_{T}}\frac{d\tilde\phi_v}{dt},\qquad
\mathrm{ARI}_v=\mathrm{RT}_v-\mathrm{AT}_v,
\end{equation}
where $\tilde\phi_v$ is $\phi_v$ after Savitzky--Golay smoothing. AT is thus the time of the steepest intrinsic
downstroke within the QRS, and RT is the time of the steepest upstroke within the T wave. Activation time is the primary outcome measure. Repolarisation time and the activation--recovery interval are secondary measures, because the repolarisation
markers are extracted from a signal of lower amplitude, on fewer gated vertices and with lower beat-to-beat
repeatability. Beats are detected on each source's own field so that every source, including the commercial
reference, is treated identically. Beat-detection rules, the handling of pacing artefacts, a shared time base, a wider
or earlier QRS window and the fraction of markers that fall on a window boundary are given in the Supplementary
Methods and Supplementary Note 19.

\subsection{Evaluation metrics and vertex gating}
\label{sec:eval}
Body-surface completion accuracy is measured on the \emph{held-out} valid electrodes, that is, the active electrodes
that are not given to the model as inputs. For a recording with held-out electrode set $\mathcal{C}$, completed signal
$\hat{x}_c(t)$ and target $x_c(t)$ (in the per-recording normalised scale used for training), we report
\begin{align}
\mathrm{MAE} &= \frac{1}{|\mathcal{C}|\,L}\sum_{c\in\mathcal{C}}\sum_{t=1}^{L}\big\lvert \hat{x}_c(t)-x_c(t)\big\rvert,\qquad
\mathrm{CC} = \frac{1}{|\mathcal{C}|}\sum_{c\in\mathcal{C}}\rho\big(\hat{x}_c,\,x_c\big),
\end{align}
where $\rho$ is the Pearson correlation over time. Each metric gives one value per recording, and these values are
averaged over the recordings of the cohort.

AT and RT are evaluated only on vertices that carry a usable QRS complex and, for RT and ARI, an analysable T wave.
Both vertex sets are determined from the reference field alone, by percentile and ratio rules on the amplitude and the
steepest slope of the averaged beat (Supplementary Methods). Every method is therefore scored on the same vertices. On
the test cohorts the commercial-reference gate retains on average $87\%$ and $88\%$ (internal and external) of the
vertices for AT and $58\%$ and $32\%$ for RT. A recording contributes to the repolarisation comparisons against a
reference only if the T gate of that reference contains at least three vertices. This holds for all internal
recordings, for $248$ of the $251$ external recordings with the commercial reference and for $221$ with the
full-vest reference. A recording is excluded only when signal averaging fails or fewer than four active electrodes
remain. Against the commercial reference, it is also excluded when no usable commercial map exists ($21$ of the
$129$ replication recordings). Earlier uses of such gating are cited in the Supplementary Methods. The retained vertex
fractions and a re-analysis without gating are given in Supplementary Note 3.

\subsection{Localisation and wavefront measures}
\label{sec:localisation}
For every recording and source, the centroids of the earliest- and of the latest-activating $10\%$ of the
commercial-gated vertices are computed on the patient's epicardial mesh. The localisation measure is the distance
between the centroid of a source and that of the commercial map. The wavefront organisation is summarised on
cohort-mean maps in a patient-independent epicardial coordinate system (circumferential angle $\times$ apex-to-base
position, $36\times20$ bins, averaged recording $\to$ patient $\to$ cohort). The summary measures are the centroids of
the early- and late-activating regions and the spatial pattern correlation between two maps. The plausibility check,
which requires no reference, estimates the apparent conduction velocity from a least-squares plane fitted to the
activation times around each vertex at a $1$-cm and a $2$-cm scale. It reports the fraction of vertices with a
velocity below $0.2$\,m/s and the fraction of mesh edges with an activation-time jump above $10$\,ms or with identical
activation samples. Definitions are given in the Supplementary Methods.

\subsection{Clinical measures and decision concordance}
\label{sec:clinical-methods}
Summary measures used clinically to assess conduction delay and dyssynchrony were derived from every activation map
(completion from $16$ electrodes, full-vest inverse, VC-only inverse and commercial reference) on the commercial-gated
QRS vertices of the recording. The onset is the $5$th percentile of the activation times over all gated vertices. The
left-ventricular activation time is the $95$th percentile of the activation times of the left-ventricular sector
relative to the onset. The total activation time is the $95$th percentile over all gated vertices relative to the
onset. The right-ventricular activation time is defined in the same way for the right-ventricular sector. The
left-ventricular dyssynchrony index is the standard deviation of the left-ventricular activation
times\citep{ghosh2011electrophysiologic}. Ventricular electrical uncoupling is the mean left-ventricular minus the
mean right-ventricular activation time\citep{ploux2013noninvasive}. The activation dispersion is the standard
deviation over all gated vertices. On the commercial-gated T vertices, we computed the mean and the dispersion of the
repolarisation time and of the activation--recovery interval. The vendor mesh has no ventricle labels, so the
ventricles were defined as angular sectors of the patient-independent heart frame. Each measure requires at least
$20$ gated vertices and $10$ in each sector used (Supplementary Methods).

Agreement between two sources was summarised by the bias and the limits of agreement (mean $\pm1.96$\,SD of the paired
differences\citep{bland1986statistical}) and by the intraclass correlation coefficient for absolute agreement (two-way
random effects, single measures, ICC(2,1)\citep{koo2016guideline}). Both were computed at the recording level and
after averaging each patient's recordings. The $95\%$ confidence intervals of the recording-level statistics were
obtained by a patient-cluster bootstrap, following the GRRAS recommendations\citep{kottner2011grras}. Equivalence was
tested with two one-sided tests\citep{schuirmann1987comparison}. The mean difference is considered equivalent when
its $90\%$ confidence interval, obtained by resampling patients with replacement ($2{,}000$ resamples), lies within a
pre-specified margin. The margin is $\pm10$\,ms for the activation-time measures, the difference between a paced and a native conduction interval that the electrocardiographic criteria for left bundle branch capture allow for measurement imprecision\citep{jastrzebski2021physiology}. It is $\pm5$\,ms for the dispersion indices, half the activation-time margin and about half the standard deviation of the dyssynchrony index over the internal test recordings ($9.6$\,ms). The mean repolarisation time and the mean
activation--recovery interval use the $\pm10$-ms margin. All margins were fixed before the agreement statistics were
computed.

Decision concordance was assessed on the cohorts with several recordings per patient. The uncoupling was taken as its
absolute value throughout. The first analysis used no pacing-state labels and had three parts. The deviations of each
recording from its patient's mean were compared between two sources by ICC. For every pair of recordings of a patient
whose reference measures differ by at least the margin, agreement in the sign of the difference was counted. The
recording with the best value of a measure (the lowest value, or the smallest absolute value for the signed
uncoupling) chosen from one source was compared with the choice from the reference. For this comparison we report the
agreement and the regret, which is the reference measure of the chosen recording minus the minimum of the reference.
The second analysis used the pacing state of each logged recording, read from the procedure logs of the device studies
(Supplementary Note 20). The measures were averaged per patient and state, and the sign and best-state comparisons
were made between the states of a patient.

Repeatability (Supplementary Note 17) was estimated by splitting the beats of every test recording. Beats were
detected once on the full-vest epicardial potentials. The maps were then re-extracted from the odd and from the even
beats for the completion, the full-vest inverse and the VC-only inverse. The SD of the odd-minus-even difference of a measure, divided by $\sqrt{2}$, estimates the SD of the difference between two independent full-length measurements
of the same recording by the same system. The reason is that each half-recording measure averages half the beats and
therefore has twice the variance of a full-length measure.

\subsection{Simulated cohort}
\label{sec:sim}
To obtain recordings with a known epicardial ground truth, $1{,}552$ recordings were simulated on the patient
geometries with a surface-source model similar to that of ECGSIM\citep{vanoosterom2004ecgsim}. A scenario specifies
activation times on the closed epicardial surface as shortest-path arrival times from one or more breakthrough sites
with heterogeneous conduction velocity. There are six scenario types, from sinus-like to bundle-branch-block-like and
ectopic activation, and a quarter of the scenarios contain scars. A scenario also specifies repolarisation times from
a rate-adapted, spatially modulated action-potential duration, and a templated transmembrane potential. The
body-surface and ground-truth epicardial potentials are computed with an equivalent-double-layer forward
model\citep{geselowitz1989theory} and the boundary-element method of Barr et al.\citep{barr1977relating} for the
insulated torso.

An inverse crime is the use of the same model to generate the data and to invert them\citep{kaipio2007statistical}.
It is avoided in three ways: the forward operator differs from that of the MFS inverse; the true geometry is perturbed, while the completion model and the inverse use the registered geometry; and measurement noise and spatially correlated missing channels, drawn from the clinical statistics of missing channels, are added. The simulated
recordings follow the clinical patient split ($1{,}024$ training, $120$ validation and $408$ test recordings with
stored ground truth). They pass through the same detector, preprocessing and normalisation as the clinical recordings
and are scored against the ground truth with the same markers and gates. Four training protocols were compared
(Supplementary Note 10): clinical only, simulated only, simulated $\to$ clinical and simulated $+$ clinical. The
source and forward models, the noise model and the protocols are specified in the Supplementary Methods. The
simulator is deliberately simple (a homogeneous torso, no atria and no His--Purkinje system).

\subsection{Statistical analysis}
\label{sec:stats}
For a quantity $\xi\in\{\mathrm{AT},\mathrm{RT},\mathrm{ARI}\}$, the per-vertex absolute difference to the reference
is $e_{r,v}=\lvert\xi^{\text{src}}_{r,v}-\xi^{\text{ref}}_{r,v}\rvert$. It is averaged over the gated vertices of
recording $r$ and then over the recordings of a cohort (mean--mean). This gives the conventional mean absolute error,
which is reported in the curves and tables for comparability with the ECGi literature. The per-vertex errors are
strongly right-skewed. A robust alternative, the median over recordings of each recording's median absolute error
(median--median), is therefore several times smaller. For PosQ-MAE at $N{=}16$, it is $4.0$ and $4.0$\,ms for AT and
$8.0$ and $6.0$\,ms for RT (internal and external).

Methods are compared pairwise on the same recordings. Every method, including the full-vest inverse treated as a
competing source, is scored against the same reference, which gives one error value $E_{\text{m}}(r)$ per recording.
The median over recordings of the paired difference $E_{\text{PosQ-MAE}}(r)-E_{\text{alt}}(r)$ is reported together
with a two-sided Wilcoxon signed-rank test on the same pairs (Supplementary Notes 3 and 6). The median is used because
the paired differences are skewed and heavy-tailed. Table~\ref{tab:n16} reports the patient-level mean paired
difference with its $t$-based $95\%$ confidence interval for every alternative. The recordings of one patient were
acquired under different conditions and are distinct tests of the completion. However, they share the patient's
geometry, vest fit and missing-channel pattern. The comparison with every alternative at $N{=}16$ was therefore
repeated at the patient level, with each patient's recordings averaged before pairing. This averaging defines only
the unit of inference: every recording is completed and scored on its own, and the comparison by pacing state is given
in Supplementary Note 20. With eleven internal test patients, the smallest attainable two-sided Wilcoxon $P$ is
$0.001$, and differences below about $1$\,ms cannot be resolved by that test.

The electrode count $N{=}16$ was chosen as the primary condition on the validation set. The other electrode counts are
secondary. Two hypotheses were then designated as primary, after the main
comparisons had been inspected and before the tests were run. The first is non-inferiority of the $16$-electrode
completion to the full-vest inverse in activation time, within a margin of $\delta{=}2$\,ms. This margin is $14\%$
and $25\%$ of the $14.7$ and $7.9$\,ms by which the two full-vest solutions differ, internally and externally. The
second is superiority over the VC-only inverse under the L-curve rule, the baseline used throughout. Both are tested
at the patient level with one-sided $t$ tests on the per-patient mean paired differences ($n_{\mathrm{pat}}-1$
degrees of freedom) and reported with two-sided $95\%$ confidence intervals. The hypotheses and the margin were fixed
after the main comparisons had been inspected. They are therefore post hoc, and the estimates with their confidence
intervals are the primary result. Non-inferiority is reported as met when the upper bound of the interval lies below
$\delta$, that is, at one-sided $P<0.025$. This is the convention of the CONSORT extension for non-inferiority
trials\citep{piaggio2012reporting}. The same non-inferiority test is applied to every compared method against the
full-vest inverse (Supplementary Note 3). Three sensitivity analyses are reported: the VC-only inverse with a
regularisation weight calibrated per $N$ (Supplementary Note 19), a linear mixed model with a patient random
intercept fitted to the recording-level differences, and a patient-cluster bootstrap (both in Supplementary Note 3).

All other comparisons are exploratory. The test cohorts were evaluated under many model variants and sensitivity
analyses. The $P$ values of these comparisons are therefore reported without correction for multiple comparisons, are
descriptive and are read together with the effect sizes. A sub-millisecond difference is not interpreted as
equivalence unless a non-inferiority bound supports it. No formal sample-size calculation was performed. All
recordings available from the source studies that met the inclusion criteria (Supplementary Note 1) were analysed,
and precision is reported as patient-level confidence intervals. Where several training seeds were run, the spread
between seeds is reported as the run-to-run variation of the corresponding comparison (Supplementary Note 5). Standard
deviations are given as mean $\pm$ SD or mean (SD), and square brackets give interquartile ranges, confidence
intervals or limits of agreement, as labelled. Exact $P$ values for every test reported in the main text, the tables
and the Supplementary Information are provided in Supplementary Data~1. Supplementary Table 1 lists the analyses that
support each result.

\subsection{Channel-loss and position-error analyses}
\label{sec:robust-methods}
Two analyses examine the completion as a function of channel loss. First, the \emph{observed} loss of the test
recordings was stratified by the number of valid electrodes found by the detector (quartiles of the internal test
set; fixed cuts at $180$, $240$ and $251$ valid electrodes for the external cohort). Within each stratum, we report
the cohort means of every method at $N{=}16$ and the paired comparison of the completion with the full-vest inverse.
Second, heavier loss was \emph{emulated}. For every test recording, an additional $25$, $50$ or $75\%$ of its active
channels, drawn at random with a fixed seed, were flagged as missing before preprocessing and electrode selection, as
if the detector had rejected them. Three sources were then scored against the unchanged commercial reference: the
inverse of the reduced vest (from all remaining valid electrodes), the VC-only inverse and the completion from $16$
electrodes selected among the remaining channels (Supplementary Note 15).

To test the sensitivity to errors in the recorded electrode positions, the coordinate of every visible electrode given
to the model was displaced before the position embedding was computed. The displacement was a random
three-dimensional vector of fixed length ($5$, $10$, $20$ or $40$\,mm), with a direction drawn independently for each
electrode (one draw per recording and level). The query positions, the inverse and the vertex gating were left
unchanged. This test used $80$ evenly spaced recordings per cohort (Supplementary Note 18).

The seed-disagreement analysis of Results uses the three training seeds of the final configuration. For every
recording, the seed disagreement $\sigma_{\mathrm{seed}}$ is the mean over the commercial-gated QRS vertices of the
standard deviation of the three seeds' activation times. Its relation to the activation error of the primary model
(seed $42$) is assessed in three ways: by Spearman correlation, by a Mann--Whitney test between the recordings above and below the $80$th percentile of $\sigma_{\mathrm{seed}}$, and by the area under the ROC curve of $\sigma_{\mathrm{seed}}$ for identifying the recordings in the worst decile of error (Supplementary Note 18).

\subsection{Reporting summary}
Further information on research design is available in the Nature Portfolio Reporting Summary linked to this article.

\section*{Data availability}
The clinical vest recordings, the commercial epicardial maps and the patient-specific torso and heart geometries are
patient data collected under the research ethics approvals listed in Methods. They cannot be made publicly available.
Fully anonymised data can be made available for non-commercial research on reasonable request to the corresponding
author, with the permission of the sponsor and under a data-sharing agreement. The simulated recordings were
generated on the same patient geometries and are available under the same conditions. The aggregate values and exact
$P$ values underlying every figure and table, except the results by sex and age group (Supplementary Note 20), are provided as Supplementary Data~1.
Source data are provided with this paper.

\section*{Code availability}
The code is available under the MIT licence at \url{https://github.com/FupingWu90/posq-mae-ecgi}. It covers the
body-surface completion (PosQ-MAE and the compared learned and non-learned completions), the missing-channel detector,
the preprocessing, the MFS inverse, the activation and repolarisation markers, the evaluation and the simulator. The
repository also contains the configuration of every reported experiment and the trained weights of the final model and
of its noise-robust variant. The release used for this article (v1.1.0) is archived at Zenodo
(\url{https://doi.org/10.5281/zenodo.23573242})\citep{wu2026posqmae_code}.

\section*{Acknowledgements}
This study was funded by a British Heart Foundation Imperial Centre of Research Excellence Award (RE/24/130023).
A.A. and F.W. are supported by the Medical Research Foundation (MRF-FEL-AI-24-105). 

\section*{Author contributions}
F.W. designed the study, developed the method, conducted the experiments and the analyses and wrote the draft; H.S.W.,
K.S., A.N., J.S., N.A., J.-J.C., J.T., R.G., P.K., M.S.-S., Z.W. and A.A. collected the data and revised the
paper; A.A. also supervised the design and the analysis of the study; C.H.Y. and X.Z. supervised the methodology of the study and revised the paper.

\section*{Competing interests}
The authors declare no competing interests.

\clearpage
\section*{Extended Data}
\setcounter{table}{0}
\renewcommand{\tablename}{Extended Data Table}
\renewcommand{\theHtable}{ED.\arabic{table}}

\begin{table}[htp]
\centering
\caption{Clinical measures from the maps of the $16$-electrode completion against the full vest (fixed template
layout; commercial-gated vertices). Full vest: mean (SD) over recordings of the measure from the full-vest inverse.
Completion minus full vest: bias with limits of agreement (LoA; bias $\pm1.96$\,SD of the paired per-recording
differences, the range expected to contain $95\%$ of them), the intraclass correlation coefficient for absolute
agreement between single measurements (two-way random-effects model, ICC(2,1)) and the patient-level bootstrap
$90\%$ confidence interval of the bias. $^{\dagger}$ marks equivalence within the pre-specified margin ($\pm10$\,ms for
the activation-time measures and the mean ARI, $\pm5$\,ms for the dyssynchrony index). Two full-vest solutions: bias
and ICC between our full-vest inverse and the commercial reference, which serve as the reference level for the
comparison. Measures are defined in Methods. The complete set of measures, the VC-only inverse and the replication
split are tabulated in Supplementary Note 17, and the $k$-means layout in Supplementary Data~1.}
\label{tab:clinical}
\footnotesize
\begin{adjustbox}{max width=\linewidth}
\begin{tabular}{llrrrrr}
\toprule
Cohort & Measure & Full vest, mean (SD) & \multicolumn{3}{c}{completion from $16$ electrodes $-$ full vest} & Two full-vest solutions \\
\cmidrule(lr){4-6}\cmidrule(lr){7-7}
 & & & bias [LoA] & ICC & 90\% CI of the bias & bias [LoA] / ICC \\
\midrule
internal & LV activation time (95th pct) & 78.9 (28.4) & $-2.7$ [$-43.5$, $+38.1$] & 0.72 & [$-6.3$, $+1.0$]$^{\dagger}$ & $-1.1$ [$-33.4$, $+31.3$] / 0.83 \\
 & total activation time & 81.1 (26.9) & $-3.5$ [$-37.4$, $+30.5$] & 0.77 & [$-6.3$, $-0.4$]$^{\dagger}$ & $-1.2$ [$-35.5$, $+33.0$] / 0.78 \\
 & LV dyssynchrony index (SD) & 22.6 (9.6) & $-0.5$ [$-12.4$, $+11.4$] & 0.81 & [$-1.5$, $+0.6$]$^{\dagger}$ & $-1.3$ [$-13.7$, $+11.1$] / 0.77 \\
 & ventricular electrical uncoupling & 30.6 (25.0) & $+0.1$ [$-22.6$, $+22.8$] & 0.88 & [$-1.5$, $+1.6$]$^{\dagger}$ & $+0.2$ [$-24.4$, $+24.8$] / 0.88 \\
 & mean ARI & 239.6 (34.0) & $+5.6$ [$-48.1$, $+59.2$] & 0.68 & [$+1.5$, $+10.3$] & $-1.9$ [$-62.6$, $+58.8$] / 0.61 \\
\midrule
external & LV activation time (95th pct) & 53.7 (19.0) & $-0.4$ [$-9.5$, $+8.7$] & 0.97 & [$-0.9$, $+0.1$]$^{\dagger}$ & $-1.8$ [$-19.0$, $+15.4$] / 0.90 \\
 & total activation time & 54.7 (18.7) & $+0.1$ [$-7.8$, $+8.0$] & 0.98 & [$-0.4$, $+0.5$]$^{\dagger}$ & $-1.9$ [$-16.8$, $+13.0$] / 0.92 \\
 & LV dyssynchrony index (SD) & 18.1 (6.8) & $+0.0$ [$-4.0$, $+4.0$] & 0.95 & [$-0.2$, $+0.2$]$^{\dagger}$ & $-0.3$ [$-7.1$, $+6.5$] / 0.87 \\
 & ventricular electrical uncoupling & 12.0 (17.0) & $+0.1$ [$-6.8$, $+6.9$] & 0.98 & [$-0.3$, $+0.5$]$^{\dagger}$ & $+0.8$ [$-10.7$, $+12.3$] / 0.94 \\
 & mean ARI & 248.3 (36.1) & $+2.6$ [$-16.0$, $+21.2$] & 0.96 & [$+1.6$, $+3.6$]$^{\dagger}$ & $+2.6$ [$-27.7$, $+32.8$] / 0.90 \\
\bottomrule
\end{tabular}
\end{adjustbox}
\end{table}

\clearpage
\begin{center}
{\LARGE\bfseries Supplementary Information}\\[8pt]
{\large Sixteen electrodes approximate full-vest electrocardiographic imaging in real-world clinical recordings}
\end{center}
\bigskip
\setcounter{secnumdepth}{3}
\setcounter{section}{0}\setcounter{figure}{0}\setcounter{table}{0}\setcounter{equation}{0}
\renewcommand{\thesection}{Supplementary Note \arabic{section}}
\renewcommand{\thesubsection}{\arabic{section}.\arabic{subsection}}
\renewcommand{\thetable}{\arabic{table}}
\renewcommand{\tablename}{Supplementary Table}
\renewcommand{\thefigure}{\arabic{figure}}
\renewcommand{\figurename}{Supplementary Fig.}
\renewcommand{\theequation}{S\arabic{equation}}
\renewcommand{\theHsection}{SI.\arabic{section}}
\renewcommand{\theHsubsection}{SI.\arabic{section}.\arabic{subsection}}
\renewcommand{\theHtable}{SI.\arabic{table}}
\renewcommand{\theHfigure}{SI.\arabic{figure}}
\renewcommand{\theHequation}{SI.\arabic{equation}}
\noindent\textbf{Contents.} Supplementary Methods (missing-channel detector, preprocessing, amplitude normalisation, compared methods, inverse formulation, marker
extraction, spatial statistics, simulator); Supplementary Notes~1--20 with Supplementary Figs.~1--14 and Supplementary
Tables~1--44; Supplementary Discussion; description of Supplementary Data~1; Supplementary References.

\medskip
\noindent\emph{Conventions.} Abbreviations follow the main text: AT, activation time; RT, repolarisation time; ARI,
activation--recovery interval; BSP, body-surface potential; HSP, heart-surface (epicardial) potential; CC, Pearson
correlation; MAE, mean absolute error. \emph{VC-only} denotes the inverse computed from the $N$ visible channels only, without completion. \emph{Full vest} is the same inverse computed from every valid electrode. Unless
stated otherwise, every result refers to $N{=}16$ visible electrodes under the fixed template layout, scored against the
commercial reference, with the mean--mean aggregation of the main text. Paired comparisons report the median paired
difference over recordings with a two-sided Wilcoxon signed-rank test ($^{*}P<0.05$, $^{**}P<10^{-2}$,
$^{***}P<10^{-3}$, ns = not significant) or, where stated, the mean paired difference; patient-level estimates are
means of the per-patient mean paired differences with $t$-based $95\%$ confidence intervals unless stated otherwise. Repolarisation and
recovery-interval values are reported only where the reference T-gate holds at least three vertices. The two primary
hypotheses (non-inferiority to the full-vest inverse within $2$\,ms and superiority over the VC-only inverse,
activation time, $N{=}16$) are tested in \ref{supp:eval}; every other comparison is exploratory. Exact $P$ values and
every aggregate value, including the results under the patient-specific $k$-means layout that are not tabulated here,
are provided in Supplementary Data~1.

\begin{table}[h]
\centering
\caption{Where each conclusion of the main text is supported.}
\label{tab:index}
\small
\begin{tabular}{p{0.56\linewidth}p{0.38\linewidth}}
\toprule
Conclusion & Evidence \\
\midrule
Cohorts, detector, inverse calibration and evaluation conventions & Supplementary Methods; \ref{supp:data} to \ref{supp:eval} \\
Change in error with $16$ electrodes; non-inferiority and superiority tests & Fig.~3, Table~2; \ref{supp:eval}, \ref{supp:allmeans} \\
Agreement between the $16$-electrode and the full-vest maps & \ref{supp:mfs}, \ref{supp:ref2} \\
Advantage over the VC-only inverse, interpolation and learned baselines & Table~2; \ref{supp:allmeans}, \ref{supp:amplitude} \\
Independence from calibration, reference, seed and layout choices & \ref{supp:ref2}, \ref{supp:robust}, \ref{supp:layouts}, \ref{supp:sensitivity} \\
Clinical measures, decision concordance and repeatability & Extended Data Table~1, Fig.~5; \ref{supp:clinical} \\
Localisation, wavefront organisation and plausibility of the maps & \ref{supp:spatial}, \ref{supp:plausibility} \\
Physical position embedding: layout shift, decoding beyond the vest, untrained positions, position error & Fig.~6; \ref{supp:robust}, \ref{supp:layouts}, \ref{supp:jitter-reliability} \\
Channel loss, observed and emulated & \ref{supp:channel-loss} \\
Training-set size and simulated data & Fig.~6; \ref{supp:sim}, \ref{supp:layouts} \\
Replication split & \ref{supp:replication} \\
Architecture: ablations, pilots, runtime & \ref{supp:cost}, \ref{supp:pilots} \\
Mechanism: amplitude degeneracy, repolarisation effect, noise, denoising & \ref{supp:amplitude}, \ref{supp:sim}, \ref{supp:sensitivity} \\
Seed disagreement and completion error & \ref{supp:jitter-reliability} \\
Change in error by sex, age and pacing state & \ref{supp:subgroups} \\
\bottomrule
\end{tabular}
\end{table}

\clearpage
\section*{Supplementary Methods}
\addcontentsline{toc}{section}{Supplementary Methods}

\subsection*{Missing-channel detector}
\label{supp:detector}
\begin{figure}[t]
\centering
\includegraphics[width=\linewidth]{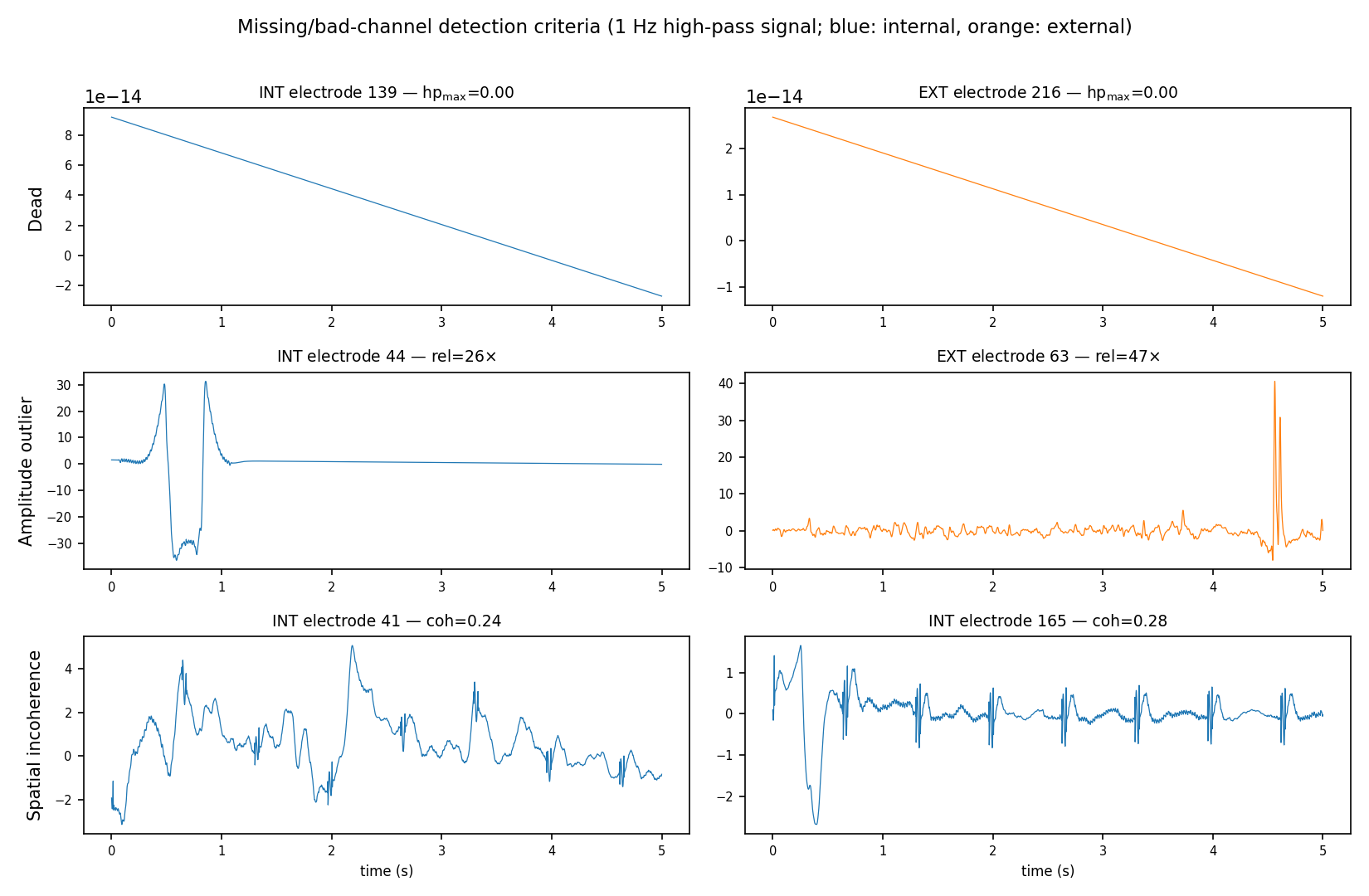}
\caption{Representative channels detected by each criterion on the high-pass--filtered signal (blue: internal; orange:
external). Top: dead (flat/ramp $\to 0$); middle: amplitude outliers (high-amplitude noise, drift and step
transients); bottom: spatial incoherence (moderate-amplitude broadband noise that the amplitude criterion does not
detect). The lag tolerance prevents false spatial-incoherence detections, which occurred on external
recordings without it.
Annotations: hp$_{\max}$ denotes $\max|x|$, the peak absolute amplitude of the channel after the \SI{1}{\hertz}
high-pass filter (thresholded by criteria 1 and 2); coh denotes the lag-tolerant maximum absolute correlation with the
nearest good electrodes (thresholded by criterion 3).}
\label{fig:detector}
\end{figure}

Missing or bad channels are flagged automatically on the $1$\,Hz high-pass-filtered signal $x$ of each channel. Three
criteria are used, and a channel is flagged if any of them is met. The last two criteria are gain-invariant. (i)
\emph{Dead}: $\max|x|<0.02$\,mV (in the units of the exported potentials) or a near-constant signal, which indicates a
disconnected or zero lead. This absolute threshold is deliberately not gain-invariant, because a disconnected lead
gives a near-zero signal at any gain. (ii) \emph{Amplitude outlier}: $\max|x|$ exceeds eight times the median peak
amplitude of the channels of the same recording. This criterion detects amplifier saturation, step-like baseline
jumps, drift transients and extreme broadband noise. The threshold is relative to the same recording, so recordings
with a larger overall amplitude are not flagged. (iii) \emph{Spatial incoherence}: the lag-tolerant maximum absolute
correlation with the nearest electrodes that passed the first two criteria is below $0.30$. The maximum is taken over
individual neighbours, because a mean would cancel across the dipolar polarity transition. A shift of $\pm40$\,ms is
allowed, to account for the conduction delay between adjacent electrodes. The thresholds were set by visual inspection
of flagged and unflagged channels on recordings of both cohorts, including external test recordings. The detector uses
only the body-surface signals and has not been validated against manual annotation. Supplementary
Fig.~\ref{fig:detector} shows representative channels flagged by each criterion. Because the affected channels vary
from recording to recording, the model uses a fixed $252$-electrode input with a per-recording missing mask rather
than a variable input width.

\subsection*{Preprocessing}
\label{supp:preproc}
Every recording is filtered once, on its active (non-missing) channels only. The high-pass filter is a $601$-tap
finite-impulse-response filter with a $1$\,Hz cut-off (Hamming window; impulse response $\approx0.6$\,s), applied
forward and backward. Its transition band is wide: the two-pass gain is $0.29$ at $1$\,Hz, $0.63$ at $2$\,Hz and
$0.92$ at $3$\,Hz ($-3$\,dB at $2.2$\,Hz), so the lowest-frequency content of the T wave is attenuated. The same
high-pass filter is applied to the commercial reference potentials, so all sources are compared on equally filtered
signals. Absolute repolarisation values may have a filter-dependent bias of the order of $1$--$2$\,ms
(\ref{supp:sensitivity}). The Savitzky--Golay smoother fits a $4$th-order polynomial in a sliding $61$-sample window.
Zero-phase notch filters at $50$ and $60$\,Hz remove powerline interference. The model takes windows of $L{=}5000$
samples from each filtered recording. During training, the window position is drawn uniformly at random in every
epoch. Validation and testing use the deterministic centre crop, which the inverse evaluation filters as a separate
window. A retained channel can carry signal but lack a registered position for a particular patient. This occurs
mostly in the external cohort ($105$ of $251$ recordings, on average $1.8$ channels per recording) and in a minority
of the internal training recordings. Such channels are not selected as visible inputs and do not constrain the
inverse. They are kept as completion targets. For this purpose they receive the zero coordinate vector, which the
position-embedding MLP maps to a learned ``unknown-position'' embedding.

\subsection*{Amplitude normalisation}
\label{supp:normalisation}
At test time nothing is known about the masked channels, so no per-channel statistic of the full recording is
available. The inverse also requires physically meaningful amplitude ratios between the channels of the completed
field, and a per-channel standardisation would remove them. We therefore use a single per-recording scale that
preserves these ratios and is computed from the visible channels alone,
\begin{equation}
g=\operatorname{median}_{c\in\mathcal{V}}\ \sigma_c ,
\label{eq:g}
\end{equation}
where $\mathcal{V}$ is the visible set and $\sigma_c$ is the temporal standard deviation of visible channel $c$ in
the window. The model input is the signal of the visible channels divided by $g$. The training target is the measured
signal of the active masked channels with the same scaling. Predictions are converted back to physical units by
multiplication with $g$. The body-surface completion errors of the main text are reported in this normalised scale.
The field metrics in physical units and the scale ratio of the recovered epicardial fields are given in
\ref{supp:amplitude}.

\subsection*{Compared methods}
\label{supp:compared}
All compared methods receive the same $N$ visible electrodes as PosQ-MAE. Their outputs pass through the same inverse,
regularisation calibration, vertex gating and aggregation. \emph{Mesh-Laplacian interpolation} solves the Dirichlet
problem on the torso-mesh graph Laplacian with the $N$ visible electrodes as boundary
values\citep{S-oostendorp1989interpolation}. \emph{Thin-plate-spline interpolation} is a 3D radial-basis interpolation
on the electrode coordinates\citep{S-bookstein1989principal}. \emph{Gaussian-process interpolation} is ordinary kriging
with a Mat\'ern-$5/2$ kernel, a common-average mean and a nugget term, calibrated per $N$ on the validation
recordings. It is described and evaluated in \ref{supp:allmeans}. The learned completions were all trained on our
training split with the same electrode selection, loss and schedule. Checkpoints were chosen on the validation split,
under the $k$-means layout for Index-MAE and MCMA. The \emph{population linear-MMSE estimator} (LMMSE) is the
classical limited-lead reconstruction\citep{S-lux1978limited,S-nelwan2004reconstruction}. It pools the $252\times252$
spatial covariance $\Sigma$ over the training recordings, each divided by its own scale $g$. The covariance is
estimated pairwise-complete, over the recordings in which both channels are active. At deployment every channel is
predicted from the visible set $\mathcal{V}$ as
$\hat{x}=\Sigma_{:,\mathcal{V}}(\Sigma_{\mathcal{V},\mathcal{V}}+\lambda I)^{-1}x_{\mathcal{V}}$, with a ridge weight
$\lambda$ calibrated per $N$ on the validation split. The ridge term restores the positive semi-definiteness that
pairwise estimation does not guarantee. For a linear estimator the per-recording scale cancels. \emph{Index-MAE} keeps
the defining choice of ST-MEM\citep{S-na2024guiding}, a learned per-channel index embedding in place of a physical
position embedding. It uses the masked-autoencoder backbone of the baseline design with a self-attention decoder,
whole-electrode masking and a joint decoder over all tokens, because a lead-wise decoder cannot decode an entirely
masked electrode. It is not the published 12-lead model. \emph{MCMA} is a convolutional channel-masked
autoencoder\citep{S-chen2024multichannel} adapted to the vest, with a channel-preserving zero-filled $252$-channel input
and a 1-D U-Net over time ($5.8$\,M parameters). \emph{PosQ-MAE-index}, the variant used in the layout-shift analysis,
replaces only the physical position embedding of PosQ-MAE by a learned embedding per vest electrode. The model sizes
and runtimes are listed in \ref{supp:cost}.

\subsection*{Method-of-fundamental-solutions inverse}
\label{supp:mfs-formulation}
The thorax between the epicardium and the body surface is treated as a source-free, homogeneous, isotropic volume
conductor in which the potential satisfies Laplace's equation. We follow the dual-surface convention of Wang and
Rudy\citep{S-wang2006application}. The potential is represented as a superposition of fundamental solutions
$G(x,y)=1/(4\pi\lVert x-y\rVert)$ placed at inner and outer sources. The inner sources are the epicardial vertices
deflated towards the heart centroid by a factor $\alpha_{\text{in}}<1$. The outer sources are the torso vertices
inflated about the torso centroid by $\alpha_{\text{out}}>1$. At each active torso electrode a Dirichlet condition
(the measured or completed potential) and a homogeneous Neumann condition (no current leaves the skin) are imposed.
This gives a linear system $Ac=b$ for the source amplitudes $c$. Only active electrodes contribute rows, so the system
of the VC-only inverse has fewer rows than that of the full-vest inverse. For the completion, the active-channel mask
is that of the full-vest inverse. The completed values enter at the masked valid electrodes, and electrodes flagged as
missing contribute no row for any source. The completion and the full-vest inverse therefore use the same rows and
differ only in the values. A common-average reference is applied across the active electrodes before solving and to
the reconstructed epicardial map afterwards. The ill-posed system is solved by zeroth-order Tikhonov
regularisation\citep{S-tikhonov1977solutions}, $c(\lambda)=\arg\min_c\lVert Ac-b\rVert_2^2+\lambda\lVert c\rVert_2^2$.
The solution is computed in SVD-filtered form from a compact SVD of the active rows of each recording. The epicardial
potential is $\phi_{\text{heart}}=G_h\,c(\lambda)$, where $G_h$ is the source-to-epicardium transfer matrix. It is
evaluated on the vendor's ventricular epicardial mesh, which has $V{=}1{,}509$--$4{,}207$ vertices per patient (median
$1{,}777$ internal and $1{,}803$ external) and whose valve openings are capped by the vendor's valve surfaces. The
weight $\lambda$ is selected per recording at the corner of the L-curve\citep{S-hansen1993use}, on a logarithmic grid of
$13$ points restricted to $[\lambda_{\text{floor}},1]$. The floor is needed because, for many of the noisier internal
recordings, the unconstrained corner selects a very small $\lambda$ that under-regularises the inverse. The three
hyper-parameters were selected by grid search on the validation split. The criterion was the sum of the medians, over
$15$ validation recordings, of the per-recording AT and RT mean absolute errors of the full-vest inverse against the
commercial reference. The grid was $\alpha_{\text{in}}\in\{0.90,0.95\}$, $\alpha_{\text{out}}\in\{1.8,2.2,2.6\}$ and
$\lambda_{\text{floor}}\in\{10^{-3},3\times10^{-3},10^{-2}\}$ (ceiling $1.0$; $13$ L-curve grid points). The selected
values were $(\alpha_{\text{in}},\alpha_{\text{out}},\lambda_{\text{floor}})=(0.9,2.2,3\times10^{-3})$
(\ref{supp:mfs}). \ref{supp:sensitivity} examines whether this shared calibration is fair to the sources with few
electrodes, by re-calibrating the floor per electrode count. It also examines the VC-only inverse with a calibrated
weight and with the best weight for each recording.

\subsection*{Beat detection, search windows and vertex gating}
\label{supp:markers}
\begin{figure}[t]
\centering
\includegraphics[width=\linewidth]{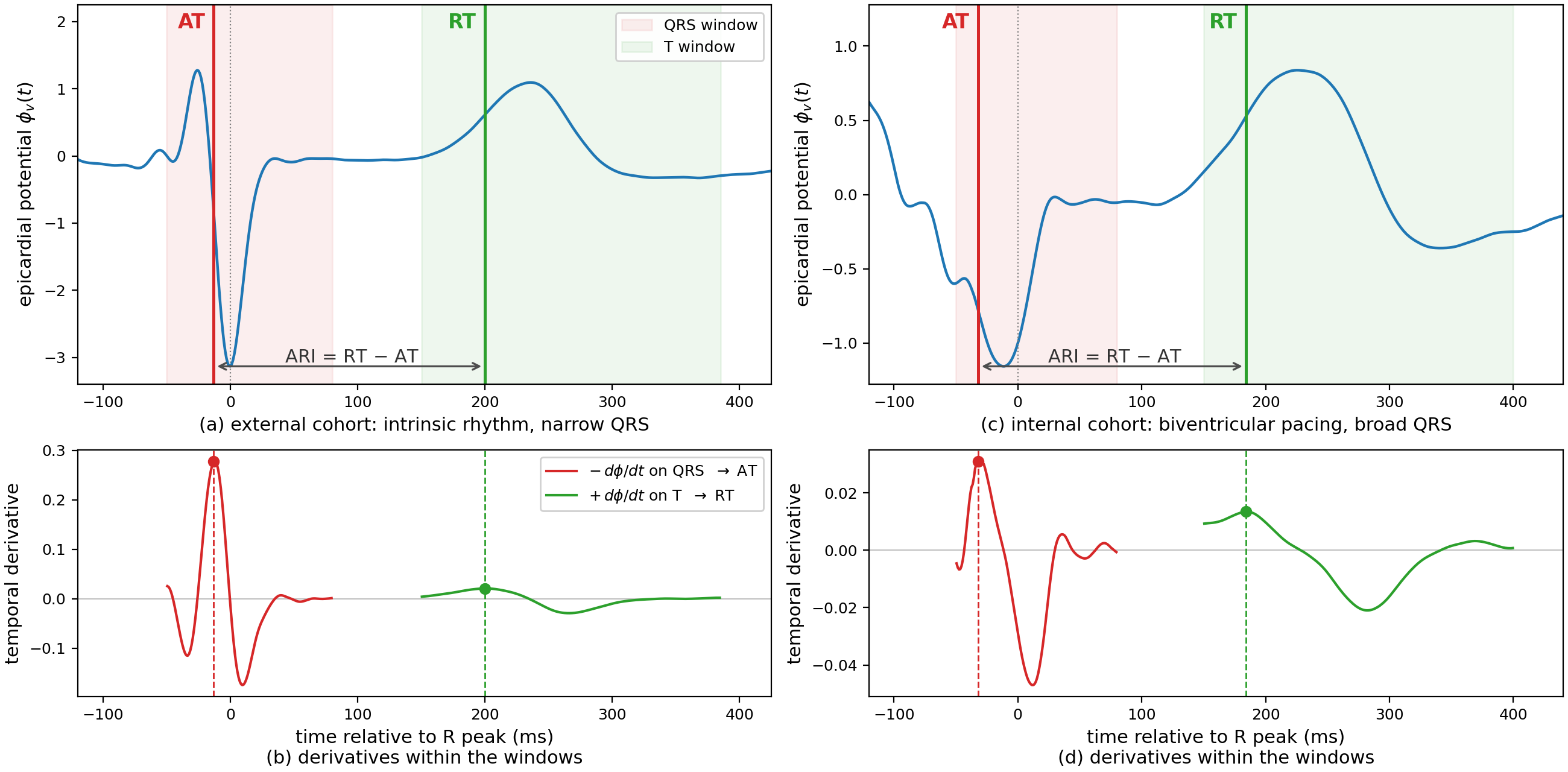}
\caption{AT/RT/ARI extraction on signal-averaged epicardial beats (one representative vertex each). (a) External recording in
intrinsic rhythm with a narrow QRS. (c) Internal recording during biventricular pacing with a broad QRS. Both panels
show the epicardial potential $\phi_v(t)$ with the QRS (red) and heart-rate-adaptive T (green) search windows shaded.
AT and RT are marked, and their difference is the activation--recovery interval. (b), (d) The sign-flipped temporal
derivatives restricted to each window: AT is the $\arg\max$ of $-d\phi/dt$ over the QRS and RT is the $\arg\max$ of
$+d\phi/dt$ over the T-wave (Wyatt method; $\phi$ Savitzky--Golay smoothed for the T-wave derivative). The QRS window
is fixed relative to the R peak of the averaged beat. In (a) it contains the whole QRS deflection. In the broad paced
complex (c) the first deflection precedes its start (Supplementary Methods; an earlier start is examined in
\ref{supp:sensitivity}). The examples were chosen by fixed rules. Panel (c) is the second internal test recording, and
(a) is the first external test recording whose activation onset is not truncated. In each recording, the vertex shown
has the largest T/QRS amplitude ratio among the T-usable vertices; in (a) the choice is restricted to the vertices
whose potential is flat where the QRS window starts.}
\label{fig:atrt}
\end{figure}

Beats are detected from the root-mean-square trace across the vertices of each source's own epicardial field, as local
maxima at least $400$\,ms apart with a prominence of at least half the standard deviation of that trace. Each beat
contributes a window $[R-120,\,R+480]$\,ms. Beats whose window would exceed the clip are discarded rather than
zero-padded. The retained beats are averaged to one beat per vertex. Let $R$ be the R-peak index of the averaged beat
and $\mathrm{RR}$ the median beat interval. The search windows are $W_{\text{QRS}}=[R-50,\,R+80]$\,ms and
$W_T=[R+150,\,\min(R+400,\,R+0.55\,\mathrm{RR})]$\,ms. The end of the T window adapts to the heart rate, so that at
fast heart rates the steepest-slope search does not select the TP segment or the next beat. The QRS window is placed
relative to the R peak of the averaged epicardial beat and not relative to the onset of the QRS complex. In broad
paced complexes it can therefore start after the earliest local deflection. On the internal test recordings, $3.5\%$
of the commercial-gated vertices have their activation time at the start of the window. In $20\%$ of these recordings,
none of which is in intrinsic rhythm, the 5th percentile of the activation times is at the start of the window; this
percentile is the onset used by the clinical measures. The corresponding values for the external cohort are $0.8\%$
and $6\%$. An earlier start is examined in \ref{supp:sensitivity}. For the RT derivative the averaged beat is
Savitzky--Golay smoothed (window $51$, order $3$). No pacing-spike blanking is applied. The smoothing attenuates the
stimulus artefact, and the same extraction is applied to every source, including the commercial reference.
Supplementary Fig.~\ref{fig:atrt} illustrates the extraction on two representative beats, a narrow QRS in intrinsic
rhythm and a broad paced QRS. A shared time base, the per-recording time shift between sources and a wider QRS window
are examined in \ref{supp:sensitivity}.

Let $a^{\text{QRS}}_v$ and $a^{T}_v$ be the peak-to-peak amplitudes of the averaged beat at vertex $v$ within
$W_{\text{QRS}}$ and $W_T$, let $g^{\text{QRS}}_v$ and $g^{T}_v$ be the corresponding steepest slopes, and let
$P_{10}(\cdot)$ be the $10$th percentile over vertices. A vertex is \emph{QRS-usable} if $a^{\text{QRS}}_v\ge
P_{10}(a^{\text{QRS}})$ and $g^{\text{QRS}}_v\ge P_{10}(g^{\text{QRS}})$. These vertices form the AT vertex set
$\Omega_{\text{QRS}}$. A QRS-usable vertex is also \emph{T-usable} if $a^{T}_v\ge P_{10}(a^{T})$,
$a^{T}_v/a^{\text{QRS}}_v\ge0.15$ and $g^{T}_v\ge0.10\,g^{\text{QRS}}_v$. These vertices form the set
$\Omega_T\subseteq\Omega_{\text{QRS}}$, on which RT and ARI are evaluated. The amplitude- and slope-ratio tests
exclude flat or paced repolarisation segments, on which the steepest upstroke would otherwise return a noise sample or
the window edge. Both sets are computed from the reference field alone, so that every method is scored on the same
vertices. Restricting the comparison to sites with a usable signal follows established practice in electrogram-based
repolarisation mapping. The Wyatt marker is defined only where a T wave with adequate amplitude and slope
exists\citep{S-haws1990correlation,S-coronel2006monophasic,S-stoks2023understanding,S-tonko2024highdensity}. Validation
studies of invasive and noninvasive mapping exclude electrograms with flat or low-amplitude repolarisation waves or an
insufficient signal-to-noise
ratio\citep{S-srinivasan2016ventricular,S-orini2018invivo,S-child2015activation,S-vanderwaal2021exvivo,S-cluitmans2021noninvasive}.
Such studies also remove the valve plane and the artificial ventricular base before computing AT and
RT\citep{S-graham2019simultaneous,S-duchateau2019performance,S-orini2019jaha}. The effect of the gate is quantified in
\ref{supp:eval}. A numerically constant trace has zero variance, so its Pearson correlation is undefined. Such
channels are skipped in the CC average. This case does not occur for target channels, because a constant channel is a
dead channel, which the detector flags as missing.

\subsection*{Spatial statistics of the activation maps}
\label{supp:spatial-methods}
Per-vertex errors and activation times are mapped into a patient-independent epicardial coordinate system. Its
coordinates are the apex-to-base position along the anatomical long axis, which runs from the centroid of the vendor's
valve surfaces to the apex, and the circumferential angle $\theta$ from the anterior direction. The long axis is
tilted only ${\approx}36^\circ$ from the left--right body axis, so the patient's left projects to
$\theta\approx+137^\circ$. The right-ventricular free wall therefore occupies roughly
$\theta\in(-120^\circ,+30^\circ)$ and the left-ventricular free wall $\theta\in(+60^\circ,180^\circ]$. The ventricles
are not labelled in the vendor mesh, so these sectors are geometric approximations. A clinical summary measure
(\ref{supp:clinical}) is computed only when the recording has at least $20$ gated vertices and at least $10$ in each
sector it uses. For the wavefront analysis, the activation times of every recording are expressed relative to the
recording mean over the commercial-gated vertices. They are binned on a cylindrical grid ($36$ circumferential by $20$
apex-to-base bins) and averaged first within each recording, then within each patient and then over the cohort. Bins
with fewer than three patients are masked. Each cohort-mean map is summarised by four quantities. The early- and
late-region centroids are the centroids of the bins whose mean relative timing is in the lowest and in the highest
decile of the map (circular mean for $\theta$, arithmetic mean for $z$). The apico-basal gradient is the map mean over
the basal third of the long axis minus that over the apical third. The spatial pattern correlation between two maps is
the Pearson correlation of their bin values over the bins defined in both. The fourth quantity is the spatial standard
deviation of a map. The localisation measure is the distance between the centroid of the earliest-activating (or
latest-activating) $10\%$ of the commercial-gated vertices of a source and the corresponding centroid of the
commercial map, on the patient's own mesh. The total activation time is the $95$th minus the $5$th percentile of the
activation times over the gated vertices. It is compared as an absolute difference. The reference-free plausibility
check fits a least-squares plane to the activation times of the $k$-ring neighbourhood of each vertex ($k{=}2$:
$\approx1$\,cm, $k{=}4$: $\approx2$\,cm; median mesh edge length $0.56$\,cm). The apparent conduction velocity
$v=1/\lVert\nabla T\rVert$ is taken from the gradient of this plane. The check reports three fractions: the vertices
with a velocity below a physiological lower bound of $0.2$\,m/s, the mesh edges across which the activation time
changes by more than $10$\,ms, and the edges whose two vertices have the same activation sample.

\subsection*{Simulator}
\label{supp:sim-model}
\paragraph{Source model.} The ventricular epicardial mesh of each patient is closed by capping its valve openings,
which gives a closed source surface $S$. A scenario specifies an activation time and a repolarisation time at every
vertex. The activation time is the shortest-path arrival time\citep{S-dijkstra1959note} from one or more breakthrough
sites. The per-vertex conduction velocity has a smooth log-normal heterogeneity (standard deviation $15\%$). The
repolarisation time is $\mathrm{RT}=\mathrm{AT}+\mathrm{APD}$. Six scenario types are drawn at random. (i) Sinus-like
activation, with three or four breakthrough sites on the anterior right ventricle, the left-ventricular free wall and
the apex (apparent epicardial velocity $1.0$--$2.2$\,m/s). (ii) Single-site pacing from a random site
($0.7$--$1.2$\,m/s). (iii) Left bundle-branch-block-like activation, with breakthrough only on the right-ventricular
free wall. (iv) Right bundle-branch-block-like activation, with breakthrough on the left-ventricular free wall and the
apex. (v) Two ectopic origins, the second delayed by $10$--$60$\,ms. (vi) A fast single ectopic focus (cycle length
$330$--$480$\,ms), resembling ventricular tachycardia. In a quarter of the scenarios, one or two scars (geodesic
radius $1.5$--$3.5$\,cm) slow conduction to $20$--$45\%$ and reduce the action-potential amplitude to $30$--$60\%$.
Half of the scars have a non-excitable core. All velocities are apparent velocities of propagation over the epicardial
surface. The simulator has no transmural or His--Purkinje conduction. The spread from the breakthrough sites over the
surface therefore has to be faster than myocardial conduction, so that the activation duration of a simulated beat
(median $142$\,ms in the test set; Supplementary Table~\ref{tab:sim-stats}) is comparable to clinical QRS durations.
The action-potential duration combines a rate-adapted base value ($180$--$250$\,ms at a cycle length of $600$\,ms,
changing by $0.18$\,ms per millisecond of cycle length), an apex-to-base gradient ($0$--$20$\,ms), an
anterior--posterior modulation ($\pm12$\,ms), a negative coupling to the activation time (coefficient $0.5$--$0.9$)
and a smooth random field (standard deviation $3$--$10$\,ms). The transmembrane potential follows a template with a
sigmoidal upstroke at the activation time (time constant $2.5$--$4.5$\,ms), a plateau that declines linearly by $10\%$
and a sigmoidal repolarisation centred on the repolarisation time (time constant $15$--$35$\,ms), between $-85$ and
$+30$\,mV.
\paragraph{Forward model.} In an infinite homogeneous medium the source generates the potential of an equivalent
double layer\citep{S-geselowitz1989theory}, $\phi_\infty(x,t)=-\tfrac{\kappa}{4\pi}\sum_{f\in S}\Omega_f(x)\,V_m^f(t)$,
where $\Omega_f(x)$ is the solid angle subtended by triangle $f$ at $x$\citep{S-vanoosterom1983solid}, $V_m^f$ the mean
transmembrane potential of its vertices and $\kappa=0.4$. The torso is a homogeneous conductor bounded by the closed
surface of the vest electrodes and insulated from the air. The effect of this boundary is computed with the
boundary-element method of Barr et al.\citep{S-barr1977relating}, with collocation at the electrode vertices. The
implementation was verified against the analytic solution of a dipole in an insulated sphere: the relative error
decreased from $20\%$ to $6\%$ with mesh refinement. Body-surface potentials are evaluated at the electrodes. The
ground-truth epicardial potential is the exterior limit of the potential on $S$, evaluated $0.5$\,mm outside the
surface. The map from the transmembrane potential to both potentials is linear and is assembled once per perturbed
geometry.
\paragraph{Inverse crime and realism.} Three measures avoid an inverse crime\citep{S-kaipio2007statistical}. First, the
forward operator differs from that of the MFS inverse. Second, the true geometry of every simulated recording is
perturbed, whereas the completion model and the inverse use the registered geometry. The electrode positions are
perturbed by Gaussian noise with a standard deviation of $2$\,mm, and the heart by a rotation of up to $5^\circ$ and a
translation with a standard deviation of $3$\,mm. Third, measurement noise and missing channels are added. A simulated
beat is repeated to form a recording of $7$\,s. The cycle length is $520$--$900$\,ms ($330$--$480$\,ms for the fast
ectopic scenarios), with a beat-to-beat variation of $3\%$ in cycle length and amplitude and a respiratory amplitude
modulation of $\pm5\%$. The recording is scaled so that its median per-channel standard deviation follows that of the
clinical recordings, and the same gain is applied to the ground truth. Missing channels are drawn from the per-channel
missing ratio of the clinical training recordings, multiplied by a per-recording severity factor. They are sampled
with spatial correlation (a Gaussian copula with an exponential kernel of $5$\,cm over the electrode positions), so
that missing channels form clusters as they do on the vest. The active channels receive baseline wander, white and
pink noise (per-channel standard deviation log-normally distributed around \SI{8}{\micro\volt}), powerline
interference, electromyographic bursts on about $10\%$ of the channels and an electrode gain variation of $8\%$. Up to
two channels are converted into amplitude outliers and up to four into noise-only channels. The result is written in
the recording format of the mapping system and passes through the same missing-channel detector, preprocessing and
normalisation as the clinical recordings. The simulator is deliberately simple: it has no atria (hence no P waves), no
transmural or endocardial sources, no His--Purkinje system (the bundle-branch-block scenarios are imposed as
epicardial breakthrough patterns), no ST-segment injury currents and a homogeneous torso without lungs.
\paragraph{Cohort, training protocols and evaluation.} The simulated recordings follow the clinical patient split, so
that no simulated training recording uses the geometry of a test patient. There are $1{,}024$ training recordings on
the geometries of the $48$ training patients, $120$ validation recordings on those of the $5$ validation patients, and
$408$ test recordings with stored ground truth on the geometries of the $11$ internal test patients and $39$ external
patients (composition in \ref{supp:sim}). Four training protocols were compared at $N{=}16$, with the final
configuration and the training settings of the main text. \emph{Clinical only} is the model of the main text.
\emph{Simulated only} is trained on the $1{,}024$ simulated training recordings, and its checkpoint is selected on the
simulated validation set, so that no clinical recording enters its training or model selection. \emph{Simulated $\to$
clinical} is initialised with the simulated-only weights and then trained on the clinical training set with unchanged
settings. \emph{Simulated $+$ clinical} is trained jointly on the union of both training sets. For the low-data
experiment the simulated $\to$ clinical protocol was repeated on the patient subsets of the training-set-size
experiment ($8$, $15$ and $27$ patients, with the same compute-matched augmentation) and compared with training from
random initialisation on the same subsets. On the clinical test sets the models are evaluated as in the main text,
against the commercial reference. On the simulated test set every source is scored against the ground truth with the
same markers and gates, and the gates are computed from the ground-truth field. On average, $84\%$ of the vertices
pass the QRS gate and $19\%$ pass the T gate. As for the clinical cohorts, the $64$ recordings whose T gate holds
fewer than three vertices have no repolarisation value.

\section{Clinical studies, cohorts and channel loss}
\label{supp:data}
Both cohorts were recorded at Hammersmith Hospital (Imperial College Healthcare NHS Trust, London, United Kingdom)
with the same mapping system, in separate clinical studies conducted by different research groups and sponsored by
Imperial College London. The \emph{internal} cohort combines two prospective studies of cardiac device therapy in
which ECGi was recorded throughout the implant procedure in the catheter laboratory. Study (i), ``Evaluation of
Mechanisms and Innovations in Cardiac Resynchronization Therapy'', compares His-bundle, left-bundle-branch-area and
biventricular pacing in patients with heart failure referred for cardiac resynchronisation therapy (ClinicalTrials.gov
NCT04221763; Yorkshire \& The Humber -- Sheffield Research Ethics Committee (REC), reference 19/YH/0174, favourable
opinion in July 2019; study period 2019--2022). Study (ii), ``Solutions to the Challenges of Conduction System
Pacing'', is an observational study in patients with a ventricular pacing indication, in whom intrinsic conduction,
right-ventricular septal pacing and conduction-system pacing were recorded (ClinicalTrials.gov NCT07009834; West of
Scotland REC~4, reference 23/WS/0122, sponsor reference 23HH8267, favourable opinion in September 2023; procedures
between November 2023 and November 2025). The \emph{external} cohort was collected within a research programme on
arrhythmic risk stratification with ECGi that comprises three studies approved by the London -- Fulham REC:
``Predicting Risk Using ECVUE: Detection of Activation Changes during Physiological Stress that Indicate a Critical
Substrate for Ventricular Fibrillation'' (PREDICT-VF; 14/LO/1318, August 2014), ``Feasibility of Improving Risk
Stratification in Brugada Syndrome'' (FIRST-BrS; 17/LO/1660, November 2017; ClinicalTrials.gov NCT03992677) and
``Prospective Evaluation of Exercise-Induced Cardiac Conduction Instability in Predicting Ventricular Fibrillation
Events in Hypertrophic Cardiomyopathy'' (PREDICT-VF~2; 18/LO/0049, March 2018; ClinicalTrials.gov NCT04157205). All
$202$ patients of the external cohort have hypertrophic cardiomyopathy. Of these, $197$ were enrolled in PREDICT-VF~2,
which recruited patients at intermediate or high risk of sudden cardiac death at nine UK centres. Every ECGi
acquisition took place at the hospital named above, between May 2018 and August 2024, and followed the protocol of
Chow et al.\citep{S-chow2024arrhythmic}. Wearing the vest, the patient exercised to peak effort on a treadmill (Bruce
protocol) and was then recorded in the supine position. The cohort contains $208$ recordings taken $10$\,min into
recovery ($202$ patients) and $43$ recordings of $5$--$8$\,s taken immediately after peak exercise ($42$ patients, all
of whom also have a recovery recording). The two states are identified by the export folder of the study. The median
heart rate is $105$\,bpm at peak exercise and $84$\,bpm in recovery. All participants gave written informed consent.

\paragraph{Patient characteristics.} Table~1 of the main text summarises both cohorts (age range $50$--$86$ years
internally and $23$--$77$ years externally). Supplementary Table~\ref{tab:cohort-clinical} adds the clinical
characteristics recorded in the study tables. Because the source studies recorded different characteristics, the table
separates the variables recorded in both cohorts from those recorded in one cohort or study only. Scar on cardiac MRI
was present in $28$ of the $29$ patients of study (i) who had MRI. This information was not available for the other
studies, so no analysis could be stratified by scar. The internal cohort is a heart-failure population with a wide QRS
and a reduced ejection fraction, in which left bundle-branch block is the most frequent baseline conduction pattern.
The recordings cover intrinsic conduction and temporary pacing in several configurations. In study (ii), the procedure
logs give the acquisition state of $256$ of the $312$ recordings: $29$ are in intrinsic rhythm (including one atrially
paced and one ectopic recording) and $227$ are paced. The external cohort consists of younger patients with
hypertrophic cardiomyopathy, predominantly in intrinsic rhythm, recorded after exercise. The two cohorts therefore
differ in patient population, acquisition setting and study protocol. They share the hospital, the mapping system and
the vest layout.

\begin{table}[h]
\centering
\caption{Clinical characteristics of the two cohorts from the study records (medians [interquartile range] or counts; $n$ =
patients with the variable recorded). The source studies recorded different characteristics. The upper block lists the
variables recorded in both cohorts, and the lower block those recorded in one cohort or study only (not available: not
in the study records available for this analysis; not applicable: descriptor of hypertrophic cardiomyopathy).
Internal: QRS duration and LVEF from both clinical studies; NYHA class, cardiomyopathy aetiology and scar on cardiac
MRI as recorded in study (i), ischaemic aetiology in study (ii). External: surface-ECG QRS duration and QTc at the two
acquisition states ($190$ of the $202$ patients could be matched to the study record); LVEF, hypertrophy distribution
and maximal wall thickness for the $20$ patients with echocardiographic detail (LVEF in $18$).}
\label{tab:cohort-clinical}
\small
\setlength{\tabcolsep}{4pt}
\begin{adjustbox}{max width=\linewidth}
\begin{tabular}{p{0.26\linewidth}p{0.33\linewidth}p{0.33\linewidth}}
\toprule
 & Internal & External \\
\midrule
\multicolumn{3}{l}{\emph{Recorded in both cohorts}} \\
QRS duration, ms (median [IQR]) & 146 [119, 164] ($n{=}63$); $\ge120$\,ms in 47/63 & recovery 99 [90, 116] ($n{=}190$); peak exercise 91 [80, 104] ($n{=}190$); $\ge120$\,ms in 40/190 \\
LVEF, \% (median [IQR]) & 32 [25, 38] ($n{=}55$); $\le35$\% in 40/55 & 60 [60, 68] ($n{=}18$), echocardiographic subset \\
\midrule
\multicolumn{3}{l}{\emph{Recorded in one cohort or study only}} \\
Aetiology & ischaemic 18, non-ischaemic 42 ($n{=}60$) & hypertrophic cardiomyopathy (all patients) \\
NYHA class & study (i): II (23), III (8) & not available \\
Scar on cardiac MRI & study (i): 28/29 of the patients with MRI; study (ii): not available & not available \\
QTc, ms (median [IQR]) & not available & recovery 429 [400, 451] ($n{=}189$); peak exercise 375 [350, 403] ($n{=}190$) \\
Hypertrophy distribution & not applicable & asymmetric septal (15), symmetric (3), apical (2) (echocardiographic subset, $n{=}20$) \\
Maximal wall thickness, mm (median [IQR]) & not applicable & 21 [19, 24] ($n{=}20$), echocardiographic subset \\
\bottomrule
\end{tabular}
\end{adjustbox}
\end{table}

\paragraph{Data curation.} All recordings exported from the mapping system for the patients of the studies above were
considered. These are the clips that the study teams exported for analysis (Methods), not continuous recordings. A
recording was included if it comprised at least $5000$ samples ($5$\,s), the input window of the model. Shorter
exports were discarded: $1{,}368$ of the $1{,}881$ internal and $251$ of the $419$ external exported files were
retained. The internal exclusions are almost all single-beat exports shorter than $1.5$\,s ($492$ of $513$). The
external exclusions are $167$ of the $210$ ten-beat clips taken at peak exercise, which last a median of $4.2$\,s at
the peak heart rate, and one $4.99$-s clip taken in recovery. Of the $1{,}368$ retained internal files, $227$ are
byte-identical copies of another file of the same patient, exported to a second folder or under a second name. Each
recording is counted once, which gives the $1{,}141$ recordings of Table~1 of the main text, and no copy crosses
patients or data splits. Patients without an eligible recording were not included. Of the $256$ exported channels, the
$\nKeepChan$ channels that carry a vest electrode were retained. A retained channel may still lack a registered
position in the geometry of an individual patient (Supplementary Methods). Every recording was paired with the
torso--heart geometry of its patient. Patient identity was established from the study records and the patient-specific
geometry, and all counts refer to unique patients and recordings. The data were split at the patient level. All $30$
patients of study (ii) and $18$ randomly drawn patients of study (i) form the training set. Of the other patients of
study (i), $5$ form the validation set and the remaining $11$ the internal test set. All $202$ external patients are
used for testing only.

\begin{figure}[t]
\centering
\includegraphics[width=\linewidth]{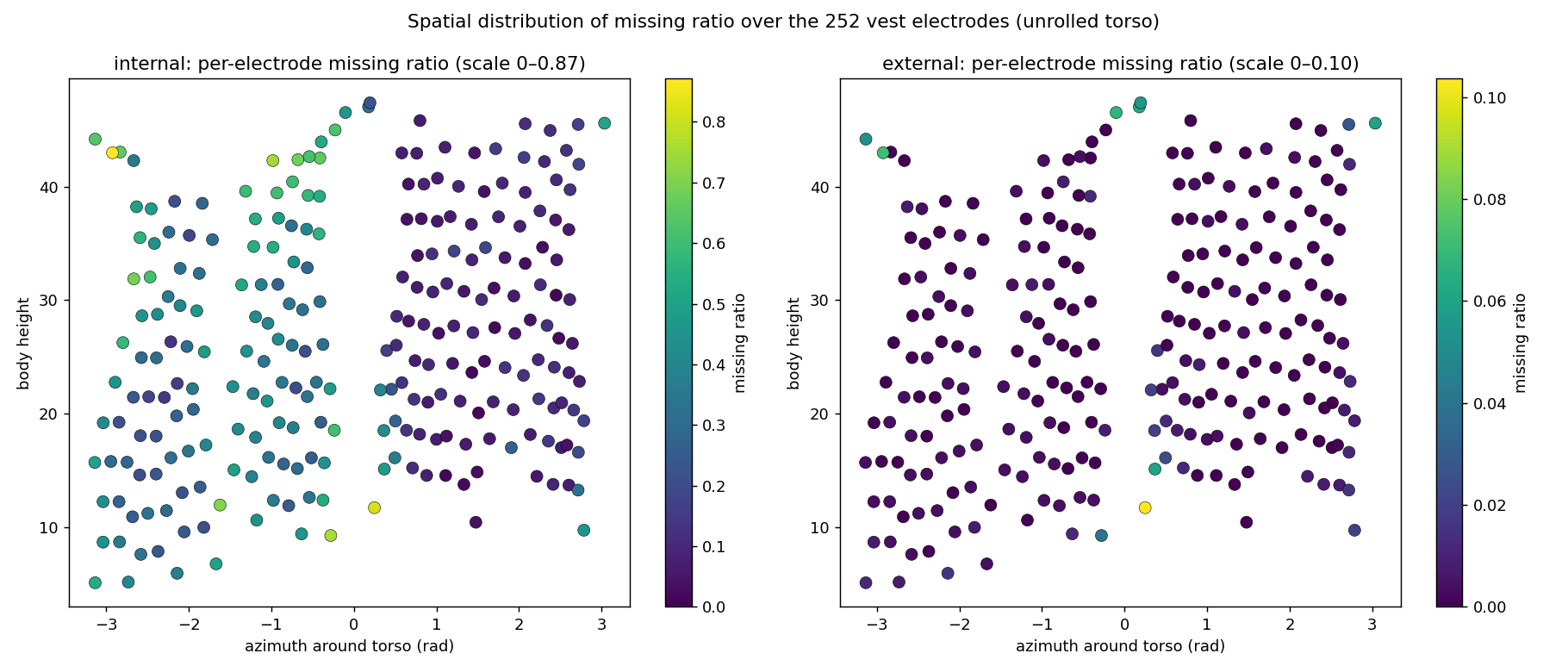}
\caption{Spatial distribution of the per-electrode missing ratio on the unrolled torso (left: internal; right: external).
Electrodes are plotted on the unrolled torso surface. The horizontal axis is the circumferential angle around the body
(azimuth, $-\pi$ to $\pi$\,rad), that is, the angular position around the torso when the 3D electrode layout is
``unrolled'' onto a flat 2D plane. The vertical axis is body height. Colour scales are per panel (internal
$0$--$0.87$, external $0$--$0.10$). The spatial patterns overlap partly (per-electrode correlation $0.35$), and the
external missing ratios are lower.}
\label{fig:miss-spatial}
\end{figure}

\paragraph{Channel loss.} The number of valid (non-missing) electrodes per recording ranges from $106$ to $252$.
Internally the distribution is broad ($106$--$239$ valid electrodes, mean $186$). Externally the recordings are nearly
complete ($180$--$252$, median $252$). The mean fraction of flagged electrodes is \missInternal{} internally and
\missExternal{} externally. Supplementary Fig.~\ref{fig:miss-spatial} maps the missing ratio onto the unrolled torso.
The most frequently missing electrodes partly coincide in the two cohorts, and the rates are lower externally. The
cohorts thus share part of the spatial pattern of electrode loss, which is consistent with the same vest geometry and
the same anatomically difficult regions, but they differ in the amount of loss. The external cohort therefore tests
generalisation to an unseen patient population, acquisition setting and study protocol, and not to a higher rate of
missing channels.

\section{The MFS inverse: calibration and agreement with the commercial system}
\label{supp:mfs}
The formulation of the inverse, its regularisation and the calibration grid are given in the Supplementary Methods.
The selected hyper-parameters are
$(\alpha_{\text{in}},\alpha_{\text{out}},\lambda_{\text{floor}})=(0.9,2.2,3\times10^{-3})$. The commercial reference
potentials are processed in the same way as the input signals ($1$\,Hz high-pass, Savitzky--Golay smoothing with
window $61$ and order $4$, common-average reference) before any comparison. Supplementary Table~\ref{tab:invagree}
quantifies the agreement of the full-vest MFS inverse with the epicardial maps of the commercial system on the test
recordings. These values are the reference against which the results with few electrodes are interpreted. At a typical
vertex the two activation maps differ by $3$--$4$\,ms (median--median). Of the gated vertices, $67\%$ (internal) and
$81\%$ (external) agree within $10$\,ms. The median signed difference is $0$\,ms on both cohorts, so there is no
systematic offset. The mean--mean AT difference is larger ($14.7$ and $7.9$\,ms), because a minority of the vertices
have large differences. For the $16$-electrode completion (second rows of the table), the corresponding median is
$4.0$\,ms on both cohorts, and $71\%$ and $77\%$ of the gated vertices agree within $10$\,ms. The maps of the
completion differ from the full-vest maps by a median of $3.0$ and $2.0$\,ms (third rows). The activation times of the
commercial maps span $82$ and $57$\,ms between their 5th and 95th percentiles (cohort means). The agreement is lower
for repolarisation, in particular on the internal cohort. Our inverse gives a larger amplitude than the commercial one
(scale ratio $1.65$ and $1.32$). The export does not document how the commercial software treats unusable channels
(operator exclusion, interpolation or both). We therefore cannot verify whether its exclusions coincide with those of
our detector. The two software versions ($3.5$ internal, $3.1$ external) may also differ in this respect, which may
contribute to the difference in agreement between the cohorts.

\begin{table}[t]
\centering
\caption{Agreement between epicardial maps at the vertex and the map level on the test recordings (fixed template layout,
$N{=}16$): the MFS inverse computed from all valid electrodes against the maps of the commercial system (the reference
for the few-electrode results), the $16$-electrode completion against the commercial maps, and the completion against
the full-vest inverse. Per recording, the absolute difference between the two maps is taken at every gated vertex
(commercial QRS and T gates; full-vest gates for the completion $-$ full vest rows; repolarisation on the recordings
whose gate holds at least three vertices). MAE: mean over the vertices of a recording and then over the recordings
(mean--mean, as in the main text); median: median over the recordings of the per-recording median, with the
interquartile range over recordings; map CC: spatial correlation of the two maps over the gated vertices, median
[interquartile range] over recordings; $\le$10\,ms: fraction of the gated vertices whose times differ by at most
$10$\,ms, averaged over recordings. The epicardial potentials of the full-vest inverse correlate with the commercial
ones with an HSP CC of $0.68$ and $0.78$ (internal, external) at a scale ratio of $1.65$ and $1.32$
(\ref{supp:amplitude}).}
\label{tab:invagree}
\small
\setlength{\tabcolsep}{4.5pt}
\begin{adjustbox}{max width=\linewidth}
\begin{tabular}{llcccccccc}
\toprule
 & & \multicolumn{4}{c}{activation time} & \multicolumn{4}{c}{repolarisation time} \\
\cmidrule(lr){3-6}\cmidrule(lr){7-10}
Cohort & Comparison & MAE & median [IQR] & map CC [IQR] & $\le$10\,ms (\%) & MAE & median [IQR] & map CC [IQR] & $\le$10\,ms (\%) \\
\midrule
internal & full vest $-$ commercial & 14.7 & 4.0 [3.0, 9.0] & 0.75 [0.41, 0.88] & 67 & 38.5 & 15.0 [7.5, 29.5] & 0.48 [0.14, 0.70] & 40 \\
 & completion $-$ commercial & 13.1 & 4.0 [3.0, 7.0] & 0.78 [0.50, 0.88] & 71 & 27.0 & 8.0 [5.0, 12.5] & 0.68 [0.44, 0.82] & 55 \\
 & completion $-$ full vest & 10.9 & 3.0 [2.0, 5.0] & 0.86 [0.64, 0.93] & 77 & 34.8 & 9.0 [5.0, 27.0] & 0.50 [0.28, 0.71] & 49 \\
\midrule
external & full vest $-$ commercial & 7.9 & 3.0 [2.0, 4.0] & 0.73 [0.62, 0.83] & 81 & 16.2 & 4.0 [3.0, 7.5] & 0.77 [0.51, 0.91] & 72 \\
 & completion $-$ commercial & 9.1 & 4.0 [3.0, 5.0] & 0.71 [0.58, 0.80] & 77 & 20.2 & 6.0 [4.0, 11.0] & 0.67 [0.37, 0.83] & 63 \\
 & completion $-$ full vest & 4.3 & 2.0 [1.0, 2.0] & 0.91 [0.85, 0.95] & 91 & 8.0 & 2.0 [1.0, 4.0] & 0.97 [0.86, 1.00] & 86 \\
\bottomrule
\end{tabular}
\end{adjustbox}
\end{table}

\section{Evaluation details: vertex gating and patient-level tests}
\label{supp:eval}

\paragraph{Source-independent vertex sets.} If each source were gated with its own mask, each source would be scored
on a different vertex set. This would confound the comparison, because the overlap of the reference mask with the mask
of the completion generally differs from its overlap with the mask of the VC-only inverse. The gating masks
$\Omega_{\text{QRS}}$ and $\Omega_T$ are therefore computed from the reference field alone (Supplementary Methods). On
the test cohorts, the commercial-reference gate retains on average $87\%/88\%$ (internal/external) of the epicardial
vertices for AT and $58\%/32\%$ for RT and ARI. The full-vest-reference gate retains $86\%/88\%$ and $69\%/29\%$. The
T gate is small because an analysable T wave is present on only part of the epicardium, especially in the external
cohort. Supplementary Table~\ref{tab:gate-sens} shows that the gate changes the magnitudes but not the conclusions.
Without the gate, the AT MAE of every method is higher by ${\approx}1$\,ms and the RT MAE by $3$--$7$\,ms, by similar
amounts for all methods. Every significant recording-level comparison with the VC-only and full-vest inverses,
Index-MAE and MCMA keeps its sign and its significance on both cohorts. The same result is obtained under the
$k$-means layout (Supplementary Data~1). The only comparison that is not significant, PosQ-MAE against Index-MAE on
external RT, is not significant with or without the gate.

\begin{table}[h]
\centering
\caption{Gating sensitivity at $N{=}16$ (fixed template layout; vs.\ the commercial reference; cohort means of the
per-recording spatial-mean MAE, ms). Gated = the reference-gated vertex sets used throughout the paper (AT on
$\Omega_{\text{QRS}}$, RT on $\Omega_T$); RT$_{\text{QRS}}$ = RT on the QRS-gated set $\Omega_{\text{QRS}}$ without
the T-wave gate; all = no exclusion. $\Delta$ = median paired difference PosQ-MAE $-$ alternative with Wilcoxon stars
as in the Conventions. Recordings whose T-gate holds fewer than three vertices (three external recordings, none
internal) have no T-gated RT value for any source, as throughout the paper. They are included in the RT$_{\text{QRS}}$
and all-vertex columns.}
\label{tab:gate-sens}
\small
\setlength{\tabcolsep}{4pt}
\begin{adjustbox}{max width=\linewidth}
\begin{tabular}{llccccc}
\toprule
 & & \multicolumn{2}{c}{AT MAE} & \multicolumn{3}{c}{RT MAE} \\
\cmidrule(lr){3-4}\cmidrule(lr){5-7}
Cohort & Source & gated & all & gated & RT$_{\text{QRS}}$ & all \\
\midrule
internal & PosQ-MAE & 13.15 & 14.45 & 27.02 & 30.21 & 31.02 \\
 & Index-MAE & 14.54 & 15.69 & 28.73 & 31.95 & 32.78 \\
 & MCMA & 15.77 & 16.82 & 35.12 & 37.72 & 38.48 \\
 & VC-only & 19.77 & 20.85 & 44.79 & 47.75 & 48.43 \\
 & full vest & 14.70 & 15.97 & 38.48 & 41.87 & 42.54 \\
 & $\Delta$ PosQ-MAE$-$VC-only & $-4.9$$^{***}$ & $-4.9$$^{***}$ & $-11.5$$^{***}$ & $-11.3$$^{***}$ & $-11.2$$^{***}$ \\
 & $\Delta$ PosQ-MAE$-$full vest & $-0.2$$^{*}$ & $-0.3$$^{**}$ & $-8.1$$^{***}$ & $-8.4$$^{***}$ & $-8.3$$^{***}$ \\
\midrule
external & PosQ-MAE & 9.14 & 10.01 & 20.21 & 24.89 & 26.51 \\
 & Index-MAE & 9.56 & 10.40 & 20.10 & 24.94 & 26.57 \\
 & MCMA & 11.85 & 12.61 & 26.35 & 30.45 & 31.87 \\
 & VC-only & 11.45 & 12.29 & 23.25 & 28.36 & 29.94 \\
 & full vest & 7.87 & 8.79 & 16.17 & 21.34 & 23.04 \\
 & $\Delta$ PosQ-MAE$-$VC-only & $-1.7$$^{***}$ & $-1.7$$^{***}$ & $-2.3$$^{***}$ & $-2.6$$^{***}$ & $-2.6$$^{***}$ \\
 & $\Delta$ PosQ-MAE$-$full vest & $+1.1$$^{***}$ & $+1.0$$^{***}$ & $+2.6$$^{***}$ & $+2.8$$^{***}$ & $+2.7$$^{***}$ \\
\bottomrule
\end{tabular}
\end{adjustbox}
\end{table}

\begin{figure}[h]
\centering
\includegraphics[width=\linewidth]{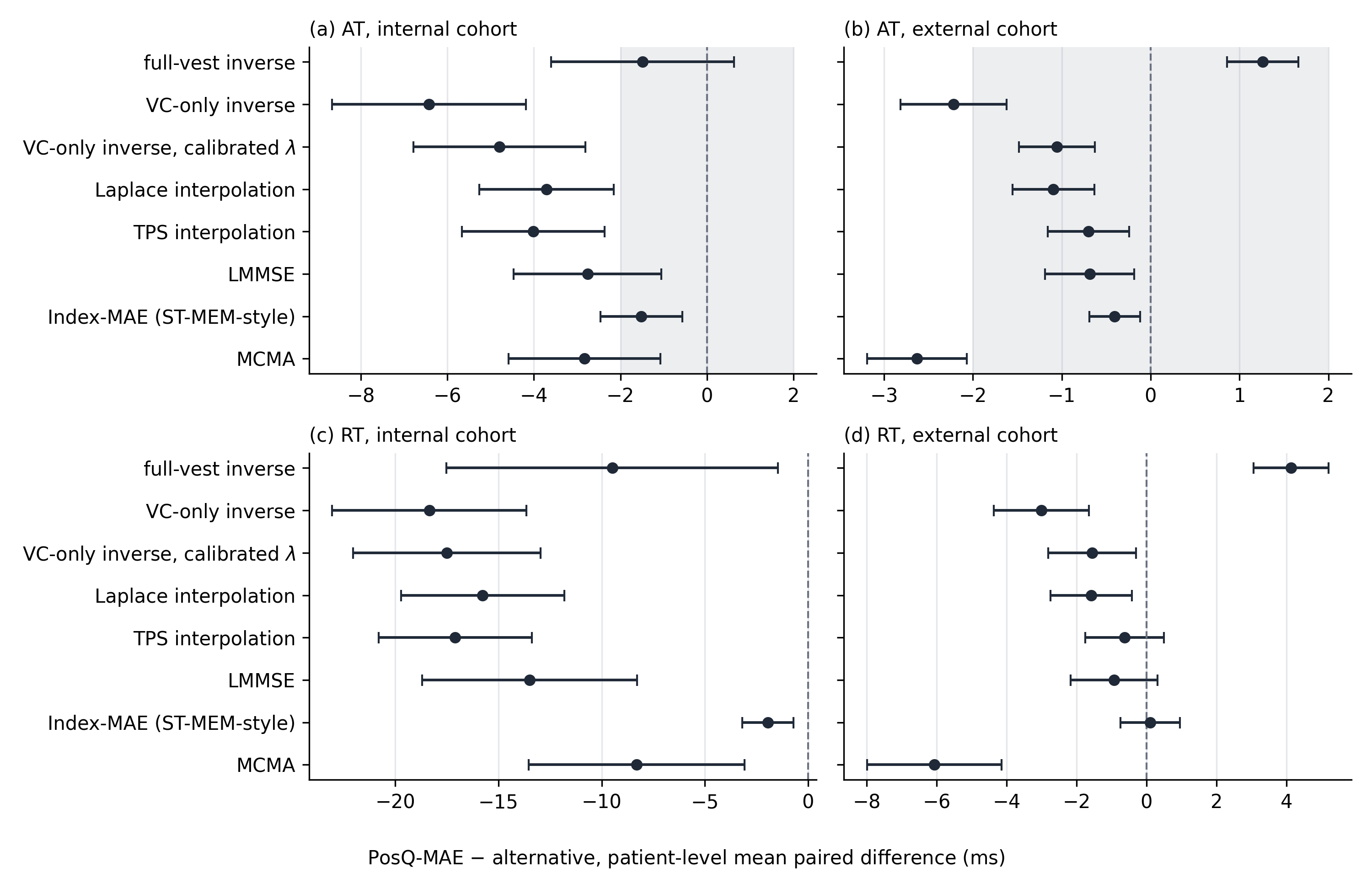}
\caption{Patient-level paired differences PosQ-MAE $-$ alternative at $N{=}16$ (fixed template layout; MAE against
the commercial reference): mean over patients with $t$-based $95\%$ confidence interval for (a,b) activation and (c,d)
repolarisation time on the internal (a,c; $11$ patients) and external (b,d; $202$ patients, $199$ for repolarisation)
cohort. Negative values favour PosQ-MAE; the dashed line marks zero and the grey band the $\pm2$\,ms non-inferiority
margin for activation time.}
\label{fig:forest}
\end{figure}

\paragraph{Primary hypotheses, patient-level estimates and non-inferiority.} The recordings of one patient were
acquired under different conditions (intrinsic rhythm and pacing at different sites) and are distinct tests of the
completion. However, they share the patient's geometry, vest fit and missing-channel pattern, so the per-recording
Wilcoxon tests overstate the number of independent observations: the $275$ internal test recordings come from $11$
patients and the $251$ external recordings from $202$. The primary analysis therefore treats the patient as the unit.
For every alternative, the paired per-recording difference of the errors (PosQ-MAE $-$ alternative, $N{=}16$, fixed
template layout, commercial reference) is averaged per patient. It is summarised by the mean over patients with a
$t$-based $95\%$ confidence interval ($n_{\mathrm{pat}}-1$ degrees of freedom; Supplementary
Table~\ref{tab:noninferiority}, Supplementary Fig.~\ref{fig:forest}). The electrode count $N{=}16$ was chosen as the
primary condition on the validation set. Two hypotheses were designated as primary after the main comparisons had
been inspected and before the tests were run. The first is non-inferiority of the completion to the full-vest inverse
in activation time within $\delta{=}2$\,ms. It is reported as met when the upper bound of the two-sided $95\%$
confidence interval of the mean is below $\delta$ (one-sided $P<0.025$ against $H_0$: mean difference $\ge\delta$).
The second is superiority over the VC-only inverse under the L-curve rule, the baseline used throughout ($H_0$: mean
difference $\ge0$). The VC-only inverse with a regularisation weight calibrated per $N$ is a sensitivity analysis of
this comparison (\ref{supp:sensitivity}). Because the hypotheses and the margin are post hoc in this sense, the
estimates with their intervals are the primary result. Internally the mean difference to the full-vest inverse is
$-1.5$\,ms ($95\%$ CI $-3.6$ to $+0.6$\,ms; non-inferiority $P{=}0.002$; the interval includes zero). Externally it is
$+1.3$\,ms ($+0.9$ to $+1.7$\,ms; non-inferiority $P<0.001$). The difference to the VC-only inverse is $-6.4$\,ms
($-8.7$ to $-4.2$\,ms) internally and $-2.2$\,ms ($-2.8$ to $-1.6$\,ms) externally, both one-sided $P<0.001$. Against
the calibrated version it is $-4.8$ and $-1.1$\,ms, both $P<0.001$. The continuation of Supplementary
Table~\ref{tab:noninferiority} applies the same non-inferiority test to every compared method against the full-vest
inverse. Only PosQ-MAE meets the margin on both cohorts. Index-MAE meets it internally ($0.0$\,ms, upper bound
$+1.8$\,ms) but not externally ($+1.7$\,ms, upper bound $+2.1$\,ms, $P{=}0.08$). LMMSE ($+1.3$ and $+1.9$\,ms, upper
bounds $+2.8$ and $+2.5$\,ms), MCMA, the interpolations and both VC-only inverses meet it on neither cohort.
Repolarisation is a secondary outcome measure. No margin with a clinical basis is available for it, so only
estimates are reported. The repolarisation error of the completion is
lower than that of the full vest internally ($-9.5$\,ms, $-17.5$ to $-1.5$\,ms) and higher externally ($+4.1$\,ms,
$+3.1$ to $+5.2$\,ms). Both intervals exclude zero. Two sensitivity analyses give the same conclusions. The first is a
linear mixed model with a patient random intercept fitted to the recording-level differences. Its Wald intervals use
the normal approximation, and Kenward--Roger corrections were not applied, which is why the patient-level $t$ test is
the primary analysis. The second is a patient-cluster bootstrap of the recording-weighted mean ($2{,}000$ resamples).
With eleven internal patients the smallest attainable two-sided Wilcoxon $P$ is $0.001$, and that test cannot resolve
differences below ${\approx}1$\,ms. The external cohort resolves the $+1.1$-ms median difference to the full vest and
the $0.2$-ms differences in activation error to Index-MAE and LMMSE. In every comparison with the VC-only inverses,
the learned baselines and the interpolations, the completion has the lower activation error in $9$--$11$ of the $11$
internal patients and in $115$--$176$ of the $202$ external patients (Supplementary Data~1). All comparisons other
than the two primary ones are exploratory and uncorrected for multiplicity. The test cohorts were evaluated under many
model variants and sensitivity analyses, so their $P$ values are descriptive.

\begin{table}[h]
\centering
\caption{Patient-level estimates of the paired difference PosQ-MAE $-$ alternative at $N{=}16$ (fixed template layout;
MAE against the commercial reference, ms): mean over patients with $t$-based $95\%$ confidence interval; linear
mixed model with a patient random intercept (Wald $95\%$ interval); one-sided $P$ of the primary test (NI =
non-inferiority within $\delta$, $H_0$: mean $\ge\delta$; sup.\ = superiority, $H_0$: mean $\ge0$); and the
recording-level median with Wilcoxon stars as in the Conventions. Activation time is the primary outcome measure
($\delta{=}2$\,ms; non-inferiority declared at one-sided $P<0.025$); repolarisation is a secondary outcome measure
reported as estimates only against the full-vest inverse. The hypotheses and the margin were fixed after the main comparisons had been inspected (post hoc; Methods). The continuation below applies the non-inferiority test to every compared method.}
\label{tab:noninferiority}
\scriptsize
\begin{adjustbox}{max width=\linewidth}
\begin{tabular}{llrrrr}
\toprule
Measure, cohort & Alternative & patient-level mean [95\% CI] & mixed model [95\% CI] & one-sided $P$ & rec.\ median ($P$) \\
\midrule
AT, internal & full-vest inverse & $-1.5$ [$-3.6$, $+0.6$] & $-1.5$ [$-3.4$, $+0.5$] & NI ($\delta{=}2$): $0.002$ & $-0.2$$^{*}$ \\
 & VC-only inverse & $-6.4$ [$-8.7$, $-4.2$] & $-6.5$ [$-8.5$, $-4.4$] & sup.: $<0.001$ & $-4.9$$^{***}$ \\
 & VC-only inverse, calibrated $\lambda$ & $-4.8$ [$-6.8$, $-2.8$] & $-4.8$ [$-6.6$, $-2.9$] & sup.: $<0.001$ & $-3.1$$^{***}$ \\
 & Laplace interpolation & $-3.7$ [$-5.3$, $-2.2$] & $-3.6$ [$-5.0$, $-2.2$] & sup.: $<0.001$ & $-2.6$$^{***}$ \\
 & TPS interpolation & $-4.0$ [$-5.7$, $-2.4$] & $-4.0$ [$-5.4$, $-2.5$] & sup.: $<0.001$ & $-2.8$$^{***}$ \\
 & LMMSE & $-2.8$ [$-4.5$, $-1.1$] & $-2.7$ [$-4.3$, $-1.1$] & sup.: $0.002$ & $-1.0$$^{***}$ \\
 & Index-MAE (ST-MEM-style) & $-1.5$ [$-2.5$, $-0.6$] & $-1.5$ [$-2.3$, $-0.7$] & sup.: $0.002$ & $-0.9$$^{***}$ \\
 & MCMA & $-2.8$ [$-4.6$, $-1.1$] & $-2.8$ [$-4.3$, $-1.2$] & sup.: $0.002$ & $-2.0$$^{***}$ \\
\midrule
AT, external & full-vest inverse & $+1.3$ [$+0.9$, $+1.7$] & $+1.3$ [$+0.9$, $+1.7$] & NI ($\delta{=}2$): $<0.001$ & $+1.1$$^{***}$ \\
 & VC-only inverse & $-2.2$ [$-2.8$, $-1.6$] & $-2.3$ [$-2.8$, $-1.7$] & sup.: $<0.001$ & $-1.7$$^{***}$ \\
 & VC-only inverse, calibrated $\lambda$ & $-1.1$ [$-1.5$, $-0.6$] & $-1.1$ [$-1.5$, $-0.6$] & sup.: $<0.001$ & $-0.8$$^{***}$ \\
 & Laplace interpolation & $-1.1$ [$-1.6$, $-0.6$] & $-1.1$ [$-1.5$, $-0.7$] & sup.: $<0.001$ & $-0.7$$^{***}$ \\
 & TPS interpolation & $-0.7$ [$-1.2$, $-0.2$] & $-0.7$ [$-1.1$, $-0.3$] & sup.: $0.001$ & $-0.4$$^{***}$ \\
 & LMMSE & $-0.7$ [$-1.2$, $-0.2$] & $-0.7$ [$-1.2$, $-0.2$] & sup.: $0.004$ & $-0.2$$^{**}$ \\
 & Index-MAE (ST-MEM-style) & $-0.4$ [$-0.7$, $-0.1$] & $-0.4$ [$-0.7$, $-0.1$] & sup.: $0.003$ & $-0.2$$^{***}$ \\
 & MCMA & $-2.6$ [$-3.2$, $-2.1$] & $-2.7$ [$-3.3$, $-2.1$] & sup.: $<0.001$ & $-1.9$$^{***}$ \\
\midrule
RT, internal & full-vest inverse & $-9.5$ [$-17.5$, $-1.5$] & $-9.8$ [$-16.8$, $-2.8$] & estimate only & $-8.1$$^{***}$ \\
 & VC-only inverse & $-18.4$ [$-23.1$, $-13.6$] & $-18.0$ [$-22.2$, $-13.9$] & sup.: $<0.001$ & $-11.5$$^{***}$ \\
 & VC-only inverse, calibrated $\lambda$ & $-17.5$ [$-22.1$, $-13.0$] & $-17.0$ [$-20.7$, $-13.2$] & sup.: $<0.001$ & $-9.7$$^{***}$ \\
 & Laplace interpolation & $-15.8$ [$-19.7$, $-11.8$] & $-15.3$ [$-18.5$, $-12.2$] & sup.: $<0.001$ & $-10.2$$^{***}$ \\
 & TPS interpolation & $-17.1$ [$-20.8$, $-13.4$] & $-16.9$ [$-20.2$, $-13.6$] & sup.: $<0.001$ & $-11.5$$^{***}$ \\
 & LMMSE & $-13.5$ [$-18.7$, $-8.3$] & $-12.9$ [$-16.9$, $-8.9$] & sup.: $<0.001$ & $-6.4$$^{***}$ \\
 & Index-MAE (ST-MEM-style) & $-1.9$ [$-3.2$, $-0.7$] & $-1.7$ [$-2.7$, $-0.7$] & sup.: $0.003$ & $-0.8$$^{***}$ \\
 & MCMA & $-8.3$ [$-13.5$, $-3.1$] & $-8.2$ [$-12.4$, $-3.9$] & sup.: $0.003$ & $-5.6$$^{***}$ \\
\midrule
RT, external & full-vest inverse & $+4.1$ [$+3.1$, $+5.2$] & $+4.1$ [$+3.1$, $+5.1$] & estimate only & $+2.6$$^{***}$ \\
 & VC-only inverse & $-3.0$ [$-4.4$, $-1.6$] & $-3.0$ [$-4.3$, $-1.8$] & sup.: $<0.001$ & $-2.3$$^{***}$ \\
 & VC-only inverse, calibrated $\lambda$ & $-1.5$ [$-2.8$, $-0.3$] & $-1.5$ [$-2.7$, $-0.4$] & sup.: $0.008$ & $-1.0$$^{***}$ \\
 & Laplace interpolation & $-1.6$ [$-2.7$, $-0.4$] & $-1.4$ [$-2.5$, $-0.4$] & sup.: $0.004$ & $-0.8$$^{***}$ \\
 & TPS interpolation & $-0.6$ [$-1.7$, $+0.5$] & $-0.5$ [$-1.6$, $+0.5$] & sup.: $0.137$ & $-0.4$$^{*}$ \\
 & LMMSE & $-0.9$ [$-2.2$, $+0.3$] & $-0.9$ [$-2.1$, $+0.2$] & sup.: $0.071$ & $-0.6$$^{**}$ \\
 & Index-MAE (ST-MEM-style) & $+0.1$ [$-0.7$, $+1.0$] & $+0.1$ [$-0.7$, $+0.9$] & sup.: $0.601$ & $-0.2$$^{\mathrm{ns}}$ \\
 & MCMA & $-6.1$ [$-8.0$, $-4.1$] & $-6.1$ [$-7.9$, $-4.4$] & sup.: $<0.001$ & $-3.9$$^{***}$ \\
\bottomrule
\end{tabular}
\end{adjustbox}
\end{table}
\begin{table}[htp]
\centering
\addtocounter{table}{-1}
\caption{(continued) The same non-inferiority test applied to every compared method against the full-vest inverse
(alternative $-$ full-vest inverse, ms; $N{=}16$, fixed template layout, commercial reference): mean over patients of
the per-patient mean paired difference with its $t$-based $95\%$ confidence interval and the one-sided $P$ of the
non-inferiority test ($H_0$: mean $\ge\delta$, $\delta{=}2$\,ms; ``met'' marks an upper confidence bound below
$\delta$). A positive value is a larger error than the full-vest inverse. Repolarisation is reported as estimates
only. Computed from the per-recording values in the Source Data (Table~2 sheet).}
\scriptsize
\begin{adjustbox}{max width=0.85\linewidth}
\begin{tabular}{llrr}
\toprule
Measure, cohort & Method & patient-level mean [95\% CI] & one-sided $P$, NI ($\delta{=}2$\,ms) \\
\midrule
AT, internal ($n{=}11$) & PosQ-MAE & $-1.5$ [$-3.6$, $+0.6$] & $0.002$ (met) \\
 & Index-MAE (ST-MEM-style) & $0.0$ [$-1.8$, $+1.8$] & $0.017$ (met) \\
 & MCMA & $+1.3$ [$-0.8$, $+3.5$] & $0.260$ \\
 & LMMSE & $+1.3$ [$-0.3$, $+2.8$] & $0.159$ \\
 & Laplace interpolation & $+2.2$ [$+0.7$, $+3.7$] & $0.624$ \\
 & TPS interpolation & $+2.5$ [$+0.9$, $+4.2$] & $0.751$ \\
 & VC-only inverse & $+4.9$ [$+4.0$, $+5.9$] & $1.000$ \\
 & VC-only inverse, calibrated $\lambda$ & $+3.3$ [$+1.7$, $+4.9$] & $0.951$ \\
\midrule
AT, external ($n{=}202$) & PosQ-MAE & $+1.3$ [$+0.9$, $+1.7$] & $<0.001$ (met) \\
 & Index-MAE (ST-MEM-style) & $+1.7$ [$+1.2$, $+2.1$] & $0.082$ \\
 & MCMA & $+3.9$ [$+3.2$, $+4.5$] & $1.000$ \\
 & LMMSE & $+1.9$ [$+1.4$, $+2.5$] & $0.426$ \\
 & Laplace interpolation & $+2.4$ [$+1.8$, $+2.9$] & $0.913$ \\
 & TPS interpolation & $+2.0$ [$+1.5$, $+2.4$] & $0.428$ \\
 & VC-only inverse & $+3.5$ [$+2.9$, $+4.1$] & $1.000$ \\
 & VC-only inverse, calibrated $\lambda$ & $+2.3$ [$+1.9$, $+2.7$] & $0.923$ \\
\midrule
RT, internal ($n{=}11$) & PosQ-MAE & $-9.5$ [$-17.5$, $-1.5$] & estimate only \\
 & Index-MAE (ST-MEM-style) & $-7.5$ [$-15.7$, $+0.7$] & estimate only \\
 & MCMA & $-1.2$ [$-6.7$, $+4.3$] & estimate only \\
 & LMMSE & $+4.0$ [$-3.4$, $+11.4$] & estimate only \\
 & Laplace interpolation & $+6.3$ [$-1.5$, $+14.1$] & estimate only \\
 & TPS interpolation & $+7.6$ [$0.0$, $+15.2$] & estimate only \\
 & VC-only inverse & $+8.9$ [$+0.9$, $+16.8$] & estimate only \\
 & VC-only inverse, calibrated $\lambda$ & $+8.0$ [$+0.2$, $+15.9$] & estimate only \\
\midrule
RT, external ($n{=}199$) & PosQ-MAE & $+4.1$ [$+3.1$, $+5.2$] & estimate only \\
 & Index-MAE (ST-MEM-style) & $+4.0$ [$+2.9$, $+5.1$] & estimate only \\
 & MCMA & $+10.2$ [$+8.1$, $+12.3$] & estimate only \\
 & LMMSE & $+5.1$ [$+3.7$, $+6.4$] & estimate only \\
 & Laplace interpolation & $+5.7$ [$+4.4$, $+7.0$] & estimate only \\
 & TPS interpolation & $+4.8$ [$+3.6$, $+6.0$] & estimate only \\
 & VC-only inverse & $+7.1$ [$+5.8$, $+8.5$] & estimate only \\
 & VC-only inverse, calibrated $\lambda$ & $+5.7$ [$+4.4$, $+7.0$] & estimate only \\
\bottomrule
\end{tabular}
\end{adjustbox}
\end{table}

\section{Using the full-vest inverse as the reference}
\label{supp:ref2}
All comparisons in the main text are scored against the commercial reference. The same analysis against the inverse
computed from all valid electrodes (Supplementary Table~\ref{tab:all-sig-ref2}; cohort means in Supplementary Data~1)
answers a different question. The commercial map is an \emph{independent} estimate of epicardial activity, whereas the
full-vest inverse is the \emph{same} MFS operator applied to the measured potentials. Agreement with the full-vest
inverse therefore measures how closely a method reproduces the solution computed from the measured potentials, not its
accuracy. By construction it favours any method that leaves the measured electrodes unchanged: at $N{=}252$ every
completion coincides with the reference. Three observations follow. (i) The advantage over the VC-only inverse is also
present with this reference. Internally the completion is significantly closer to the full-vest inverse at every $N$
(median paired AT difference $-0.7$ to $-6.3$\,ms, $P<10^{-3}$; RT $-3.3$ to $-10.1$\,ms). Externally it is closer at
every $N\le32$ (AT $-1.8$ to $-3.1$\,ms, RT $-1.3$ to $-2.6$\,ms), and at $N{=}64$ the two do not differ. (ii) Against
interpolation the advantage is smaller at large $N$ and reverses in some comparisons. Internally the completion
remains closer for AT at $N\le32$ ($-0.6$ to $-3.1$\,ms) and for RT at every $N$ ($-1.2$ to $-5.6$\,ms), whereas at
$N{=}64$ Laplacian interpolation is closer by $+0.4$\,ms. Externally TPS is closer from $N{=}32$ (AT
$+0.4$--$0.7$\,ms) and Laplacian interpolation at $N{=}64$. This reversal is expected. An interpolant that passes
through the measured electrodes converges to the full-vest field by construction as $N$ grows. The learned model
replaces the masked channels by its own prediction at every $N$, so its solution does not converge to the full-vest
inverse in the same way. (iii) For every $N\ge8$ the completion is significantly closer to the full-vest inverse than
the commercial map is (internal AT $-2.1$ to $-6.1$\,ms, RT $-3.4$ to $-15.5$\,ms; external AT $-2.3$ to $-5.1$\,ms,
RT $-2.5$ to $-7.8$\,ms; all $P<10^{-7}$). Internally the two references differ from each other (AT $14.7$\,ms, RT
$38.5$\,ms) more than either differs from the completion (AT $13.1$ and $10.9$\,ms, RT $27.0$ and $34.8$\,ms against
the commercial map and the full-vest inverse). The completion is therefore closer to each reference than the two
references are to each other. Externally the completion is closer to the full-vest inverse ($4.3$ and $8.0$\,ms) than
the two references are to each other ($7.9$ and $16.2$\,ms), but further from the commercial map ($9.1$ and
$20.2$\,ms). The comparisons with the learned baselines agree with those against the commercial reference. PosQ-MAE is
closer than MCMA on every measure and both cohorts (all $P<10^{-3}$). It is closer than Index-MAE in AT at every $N$
($-0.2$ to $-1.7$\,ms). In RT it does not differ significantly from Index-MAE internally at any $N$ or externally at
$N{=}16$ and $32$. Against LMMSE it does not differ significantly or is slightly closer in AT, and it is closer in RT
wherever the difference is significant. The correlation of the epicardial solution of PosQ-MAE with the full-vest
solution increases from $0.65$ at $N{=}4$ to $0.94$ at $N{=}64$ internally and from $0.83$ to $0.99$ externally. Its
correlation with the commercial reference is highest at intermediate $N$ internally and then decreases (Supplementary
Fig.~\ref{fig:fidelity}). As more measured electrodes enter, the completed field thus approaches the full-vest
inverse, while on the internal cohort its agreement with the independent reference decreases. We therefore treat the
commercial reference as primary and report the results against the full-vest inverse as a self-consistency check.
Similarity to a smooth regularised inverse also favours smooth completions.

\begin{table}[htp]
\centering
\caption{Paired comparison of PosQ-MAE against every alternative
with the \emph{full-vest inverse} as the reference (median paired
per-recording MAE difference, PosQ-MAE $-$ alternative, ms; Wilcoxon signed-rank
stars as in the Conventions; negative = PosQ-MAE closer to the full-vest inverse; fixed template layout; external RT and ARI on the $221$ recordings whose full-vest T-gate holds at least three vertices).
The last column uses the commercial map as a competing source. Internal and
external cohorts form the row super-blocks.}
\label{tab:all-sig-ref2}
\footnotesize
\setlength{\tabcolsep}{4.0pt}
\begin{adjustbox}{max width=\linewidth}
\begin{tabular}{lccccccc}
\toprule
$N$ & vs.\ Index-MAE & vs.\ MCMA & vs.\ LMMSE & vs.\ Laplace & vs.\ TPS & vs.\ VC-only & vs.\ commercial \\
\midrule
\multicolumn{8}{l}{\emph{internal --- AT}} \\
4 & $-1.7$$^{***}$ & $-1.3$$^{***}$ & $-0.1$$^{\mathrm{ns}}$ & $-2.2$$^{***}$ & $-2.1$$^{***}$ & $-4.1$$^{***}$ & $+1.4$$^{***}$ \\
8 & $-1.4$$^{***}$ & $-2.3$$^{***}$ & $-0.1$$^{\mathrm{ns}}$ & $-3.1$$^{***}$ & $-2.0$$^{***}$ & $-6.3$$^{***}$ & $-2.1$$^{***}$ \\
16 & $-0.9$$^{***}$ & $-2.7$$^{***}$ & $-0.2$$^{*}$ & $-0.6$$^{***}$ & $-1.1$$^{***}$ & $-3.0$$^{***}$ & $-3.3$$^{***}$ \\
32 & $-0.6$$^{***}$ & $-1.9$$^{***}$ & $-0.3$$^{*}$ & $-0.8$$^{***}$ & $-0.7$$^{***}$ & $-3.3$$^{***}$ & $-4.7$$^{***}$ \\
64 & $-0.3$$^{***}$ & $-1.4$$^{***}$ & $+0.2$$^{\mathrm{ns}}$ & $+0.4$$^{*}$ & $+0.2$$^{\mathrm{ns}}$ & $-0.7$$^{***}$ & $-6.1$$^{***}$ \\
\midrule
\multicolumn{8}{l}{\emph{internal --- RT}} \\
4 & $+0.1$$^{\mathrm{ns}}$ & $-2.9$$^{***}$ & $-2.0$$^{**}$ & $-3.3$$^{***}$ & $-3.5$$^{***}$ & $-4.9$$^{***}$ & $+2.2$$^{***}$ \\
8 & $-0.1$$^{\mathrm{ns}}$ & $-3.7$$^{***}$ & $-1.5$$^{**}$ & $-5.6$$^{***}$ & $-5.6$$^{***}$ & $-10.1$$^{***}$ & $-3.4$$^{***}$ \\
16 & $-0.1$$^{\mathrm{ns}}$ & $-3.5$$^{***}$ & $-1.8$$^{***}$ & $-3.2$$^{***}$ & $-4.4$$^{***}$ & $-6.5$$^{***}$ & $-4.5$$^{***}$ \\
32 & $-0.1$$^{\mathrm{ns}}$ & $-3.0$$^{***}$ & $-2.2$$^{***}$ & $-3.1$$^{***}$ & $-3.9$$^{***}$ & $-8.3$$^{***}$ & $-8.3$$^{***}$ \\
64 & $+0.1$$^{\mathrm{ns}}$ & $-1.7$$^{***}$ & $-0.6$$^{*}$ & $-1.2$$^{**}$ & $-2.3$$^{***}$ & $-3.3$$^{***}$ & $-15.5$$^{***}$ \\
\midrule
\multicolumn{8}{l}{\emph{internal --- ARI}} \\
4 & $-0.9$$^{\mathrm{ns}}$ & $-2.6$$^{***}$ & $-1.3$$^{*}$ & $-2.4$$^{***}$ & $-2.4$$^{***}$ & $-5.1$$^{***}$ & $+1.8$$^{***}$ \\
8 & $-0.7$$^{\mathrm{ns}}$ & $-3.8$$^{***}$ & $-1.3$$^{**}$ & $-6.6$$^{***}$ & $-5.7$$^{***}$ & $-11.7$$^{***}$ & $-4.7$$^{***}$ \\
16 & $-0.6$$^{*}$ & $-3.4$$^{***}$ & $-2.8$$^{***}$ & $-3.6$$^{***}$ & $-5.1$$^{***}$ & $-6.7$$^{***}$ & $-5.1$$^{***}$ \\
32 & $-0.3$$^{\mathrm{ns}}$ & $-4.4$$^{***}$ & $-2.6$$^{***}$ & $-3.7$$^{***}$ & $-4.4$$^{***}$ & $-9.5$$^{***}$ & $-9.7$$^{***}$ \\
64 & $-0.1$$^{\mathrm{ns}}$ & $-2.5$$^{***}$ & $-0.7$$^{\mathrm{ns}}$ & $-0.9$$^{*}$ & $-2.3$$^{***}$ & $-3.5$$^{***}$ & $-17.1$$^{***}$ \\
\midrule
\multicolumn{8}{l}{\emph{external --- AT}} \\
4 & $-1.3$$^{***}$ & $-2.4$$^{***}$ & $-0.1$$^{\mathrm{ns}}$ & $-2.0$$^{***}$ & $-0.2$$^{*}$ & $-3.1$$^{***}$ & $-0.1$$^{\mathrm{ns}}$ \\
8 & $-0.8$$^{***}$ & $-2.8$$^{***}$ & $-0.1$$^{**}$ & $-0.4$$^{***}$ & $-0.4$$^{**}$ & $-2.0$$^{***}$ & $-2.3$$^{***}$ \\
16 & $-0.6$$^{***}$ & $-3.3$$^{***}$ & $-0.3$$^{***}$ & $-0.5$$^{***}$ & $+0.0$$^{\mathrm{ns}}$ & $-2.3$$^{***}$ & $-3.2$$^{***}$ \\
32 & $-0.3$$^{***}$ & $-2.1$$^{***}$ & $-0.1$$^{*}$ & $-0.1$$^{\mathrm{ns}}$ & $+0.4$$^{***}$ & $-1.8$$^{***}$ & $-4.0$$^{***}$ \\
64 & $-0.2$$^{***}$ & $-1.9$$^{***}$ & $-0.0$$^{\mathrm{ns}}$ & $+0.4$$^{***}$ & $+0.7$$^{***}$ & $+0.0$$^{\mathrm{ns}}$ & $-5.1$$^{***}$ \\
\midrule
\multicolumn{8}{l}{\emph{external --- RT}} \\
4 & $-1.4$$^{***}$ & $-5.5$$^{***}$ & $+0.5$$^{\mathrm{ns}}$ & $-0.2$$^{\mathrm{ns}}$ & $-0.1$$^{\mathrm{ns}}$ & $-2.6$$^{***}$ & $+0.5$$^{\mathrm{ns}}$ \\
8 & $-0.8$$^{***}$ & $-6.8$$^{***}$ & $-1.2$$^{***}$ & $-0.3$$^{\mathrm{ns}}$ & $+0.2$$^{\mathrm{ns}}$ & $-1.3$$^{***}$ & $-2.5$$^{***}$ \\
16 & $-0.3$$^{\mathrm{ns}}$ & $-5.5$$^{***}$ & $-0.5$$^{***}$ & $-0.4$$^{*}$ & $+0.0$$^{\mathrm{ns}}$ & $-1.9$$^{***}$ & $-3.3$$^{***}$ \\
32 & $-0.1$$^{\mathrm{ns}}$ & $-5.0$$^{***}$ & $-0.4$$^{***}$ & $-0.1$$^{\mathrm{ns}}$ & $+0.5$$^{***}$ & $-1.5$$^{***}$ & $-6.0$$^{***}$ \\
64 & $-0.2$$^{***}$ & $-4.0$$^{***}$ & $-0.2$$^{***}$ & $+0.3$$^{***}$ & $+0.5$$^{***}$ & $+0.0$$^{\mathrm{ns}}$ & $-7.8$$^{***}$ \\
\midrule
\multicolumn{8}{l}{\emph{external --- ARI}} \\
4 & $-2.1$$^{***}$ & $-4.8$$^{***}$ & $+0.5$$^{\mathrm{ns}}$ & $+0.2$$^{\mathrm{ns}}$ & $+0.8$$^{\mathrm{ns}}$ & $-1.7$$^{***}$ & $+0.7$$^{\mathrm{ns}}$ \\
8 & $-1.4$$^{***}$ & $-7.2$$^{***}$ & $-1.8$$^{***}$ & $-0.3$$^{\mathrm{ns}}$ & $+0.0$$^{\mathrm{ns}}$ & $-1.7$$^{***}$ & $-3.0$$^{***}$ \\
16 & $-0.6$$^{**}$ & $-7.0$$^{***}$ & $-0.5$$^{***}$ & $-0.3$$^{\mathrm{ns}}$ & $+0.6$$^{**}$ & $-1.7$$^{***}$ & $-5.9$$^{***}$ \\
32 & $-0.2$$^{*}$ & $-6.5$$^{***}$ & $-0.5$$^{***}$ & $-0.3$$^{**}$ & $+0.8$$^{***}$ & $-2.3$$^{***}$ & $-8.7$$^{***}$ \\
64 & $-0.2$$^{***}$ & $-4.8$$^{***}$ & $-0.2$$^{***}$ & $+0.6$$^{***}$ & $+0.9$$^{***}$ & $+0.0$$^{\mathrm{ns}}$ & $-10.2$$^{***}$ \\
\bottomrule
\end{tabular}
\end{adjustbox}
\end{table}

\section{Seed, template and deployment robustness}
\label{supp:robust}
\paragraph{Selection seed and template.} The deployment layout involves an arbitrary choice at two levels. Under the
patient-specific protocol, the $k$-means medoids depend on the random seed. Under the fixed protocol, the template
depends on how it was built, that is, on the medoid seed and on the training geometries that define the mean electrode
cloud. We re-evaluated every method on $80$ evenly spaced recordings per cohort.
The $k$-means protocol was evaluated under three
selection seeds ($42$, $7$, $123$). The fixed protocol was evaluated under five templates: the template of the paper
(medoid seed $42$ on the mean of the training geometries), two further medoid seeds ($7$, $123$) and two templates
built from disjoint halves of the training geometries. The alternatives are different layouts. The three seeds produce
almost disjoint electrode sets (median pairwise overlap $3$--$4$ of $16$), and the alternative templates share only
$1$--$5$ of their $16$ electrodes with the template of the paper. Across the three seeds, the SD of the cohort means
is at most $0.9$\,ms AT and $2.0$\,ms RT for every method ($0.34/1.8$\,ms internally and $0.17/0.86$\,ms externally
for PosQ-MAE). Across the five templates, it is at most $2.2$\,ms AT and $4.0$\,ms RT for the non-learned methods, and
$0.5/1.9$\,ms (internal) and $0.2/0.4$\,ms (external) for PosQ-MAE. PosQ-MAE is thus less sensitive to the template
than the VC-only inverse (SD $2.2/2.8$ and $0.9/2.5$\,ms), whose internal AT error increases by $4.6$\,ms under one of
the half-geometry templates. For PosQ-MAE these SDs are several times smaller than its difference to the VC-only
inverse in Table~2 of the main text. The sign of the paired difference between PosQ-MAE and each of MCMA, LMMSE,
Laplacian, TPS and the VC-only inverse (AT and RT) is the same for every seed and every template on both cohorts. Only
the external difference between PosQ-MAE and Index-MAE, which is close to zero, changes sign with the layout (AT
$-0.6$ to $+0.1$\,ms; RT $-0.9$ to $+0.2$\,ms). The per-condition means are listed in Supplementary Data~1.

\paragraph{Training seed.} To estimate the variability of training itself, the final configuration (PosQ-MAE, physical
positions) and its index-embedding variant (PosQ-MAE-index) were retrained with two further training seeds ($43$,
$44$). The training seed controls weight initialisation, mini-batch order, augmentation and the restarts of the greedy
training selection. The patient split and the deployment electrodes remain those of seed $42$ (Supplementary
Table~\ref{tab:train-seed}). The training-seed SD of the cohort means of PosQ-MAE is at most $0.17$\,ms AT and
$0.48$\,ms RT (internal) and $0.14$ and $0.17$\,ms (external). These SDs are smaller than the differences between
PosQ-MAE and the other methods in Table~2 of the main text, except for the external repolarisation difference to
Index-MAE, which is not significant. The index-embedding variant is less stable in repolarisation (internal RT SD
$1.30$ and $1.06$\,ms under the two protocols). The seed-$42$ model reported throughout is not a systematically
favourable draw. Under the template, its internal AT ($13.15$\,ms) is within $0.1$\,ms of the other two seeds, and its
external AT ($9.14$\,ms) is the lowest of the three by $0.16$--$0.27$\,ms. Under $k$-means it has the highest internal
AT of the three seeds. For every seed, the internal AT error is more than $1.3$\,ms below that of the full-vest
inverse ($14.70$\,ms). Compared with the index-embedding variant, PosQ-MAE has the lower internal RT MAE, the higher
internal HSP CC and the higher external BSP CC for every seed under both protocols. For seeds $42/43/44$, the median
paired RT difference PosQ-MAE $-$ index is $-0.82/-0.42/-1.09$\,ms internally under the template
($P{=}10^{-4}/0.09/2\times10^{-5}$) and $-0.76/-0.61/-0.64$\,ms under $k$-means ($P\le0.03$). The paired AT difference
is not significant for any of the twelve seed--cohort--protocol combinations ($|$median$|\le0.10$\,ms, $P\ge0.10$).
The equal activation accuracy of the two embeddings reported in the main text and this repolarisation advantage are
therefore not specific to a single training run.

\paragraph{Slot jitter of the channel indices.} Across patients, the normalised position of a given channel index
deviates from its population-mean position by a median of $1.05$ electrode spacings (internal test cohort) and $0.94$
(external), with $90$th percentiles of $2.0$ and $1.7$ spacings. One spacing is the median nearest-neighbour
inter-electrode distance (${\approx}3$\,cm), a scale at which body-surface potentials are spatially smooth. On the
external cohort, the mean jitter of a recording is not related to the paired differences between the physical position
embedding and the index embedding (Spearman $|\rho|\le0.06$, ns). Internally the relation is weak and inconsistent
($|\rho|\le0.36$). Slot jitter therefore has at most a weak influence on the comparison.

\begin{table}[h]
\centering
\caption{Training-seed variability ($N{=}16$; all test recordings;
fixed template layout and per-recording $k$-means layout,
both with selection seed $42$): cohort means of the BSP CC on held-out
electrodes, the HSP CC, and the AT/RT MAE vs.\ the commercial reference
(mean--mean, ms) for three training seeds of the final
configuration (PosQ-MAE, physical positions) and of its index-embedding variant
(PosQ-MAE-index). Seed $42$ is the model reported in the main text; SD =
sample SD over the three seeds.}
\label{tab:train-seed}
\footnotesize
\setlength{\tabcolsep}{3pt}
\begin{adjustbox}{max width=\linewidth}
\begin{tabular}{llcccccccc}
\toprule
 & & \multicolumn{4}{c}{fixed template layout} & \multicolumn{4}{c}{per-recording $k$-means layout} \\
\cmidrule(lr){3-6}\cmidrule(lr){7-10}
Model & Seed & BSP CC & HSP CC & AT & RT & BSP CC & HSP CC & AT & RT \\
\midrule
\multicolumn{10}{l}{\emph{internal cohort}} \\
PosQ-MAE (physical positions) & 42 & 0.874 & 0.797 & 13.15 & 27.02 & 0.877 & 0.782 & 13.30 & 27.89 \\
 & 43 & 0.874 & 0.795 & 13.15 & 27.72 & 0.877 & 0.781 & 13.00 & 27.96 \\
 & 44 & 0.873 & 0.793 & 13.23 & 27.95 & 0.877 & 0.779 & 13.27 & 28.62 \\
 & mean $\pm$ SD & 0.873$\pm$0.001 & 0.795$\pm$0.002 & 13.18$\pm$0.05 & 27.56$\pm$0.48 & 0.877$\pm$0.000 & 0.780$\pm$0.002 & 13.19$\pm$0.17 & 28.16$\pm$0.40 \\
PosQ-MAE-index & 42 & 0.878 & 0.780 & 13.18 & 28.18 & 0.879 & 0.770 & 13.12 & 28.90 \\
 & 43 & 0.876 & 0.782 & 13.32 & 27.82 & 0.878 & 0.776 & 12.85 & 28.63 \\
 & 44 & 0.875 & 0.775 & 13.53 & 30.24 & 0.877 & 0.766 & 13.35 & 30.59 \\
 & mean $\pm$ SD & 0.876$\pm$0.002 & 0.779$\pm$0.004 & 13.35$\pm$0.18 & 28.75$\pm$1.30 & 0.878$\pm$0.001 & 0.771$\pm$0.005 & 13.11$\pm$0.25 & 29.37$\pm$1.06 \\
\midrule
\multicolumn{10}{l}{\emph{external cohort}} \\
PosQ-MAE (physical positions) & 42 & 0.944 & 0.721 & 9.14 & 20.21 & 0.948 & 0.728 & 9.23 & 19.86 \\
 & 43 & 0.944 & 0.721 & 9.30 & 20.44 & 0.948 & 0.728 & 9.19 & 19.99 \\
 & 44 & 0.944 & 0.720 & 9.41 & 20.54 & 0.948 & 0.729 & 9.26 & 20.11 \\
 & mean $\pm$ SD & 0.944$\pm$0.000 & 0.721$\pm$0.001 & 9.29$\pm$0.14 & 20.39$\pm$0.17 & 0.948$\pm$0.000 & 0.728$\pm$0.000 & 9.23$\pm$0.03 & 19.99$\pm$0.13 \\
PosQ-MAE-index & 42 & 0.939 & 0.720 & 9.19 & 19.91 & 0.945 & 0.726 & 9.07 & 20.15 \\
 & 43 & 0.939 & 0.719 & 9.23 & 20.54 & 0.945 & 0.725 & 9.10 & 20.56 \\
 & 44 & 0.936 & 0.716 & 9.24 & 21.36 & 0.943 & 0.723 & 9.06 & 20.46 \\
 & mean $\pm$ SD & 0.938$\pm$0.002 & 0.718$\pm$0.002 & 9.22$\pm$0.03 & 20.60$\pm$0.73 & 0.944$\pm$0.001 & 0.725$\pm$0.001 & 9.08$\pm$0.02 & 20.39$\pm$0.21 \\
\bottomrule
\end{tabular}
\end{adjustbox}
\end{table}

\paragraph{Half-torso deployment and training in the region.} A reusable sparse array may cover only one side of the
chest. The final model was therefore also deployed with the $16$ electrodes confined to the anterior or the posterior
half of the torso (half-spaces through the electrode centroid along the antero-posterior axis). Both protocols were
used: a half-torso template ($k$-means medoids of the mean training geometry restricted to that half, with the usual
nearest-valid substitution) and a half-restricted patient-specific $k$-means selection (Supplementary
Table~\ref{tab:region-deploy}). Coverage affects the accuracy. Relative to the torso-spanning layout of the same
protocol, an anterior-only array increases the error by $+1.8/+0.7$\,ms AT and $+6.3/+1.7$\,ms RT (internal/external,
median paired differences under the template; $+1.8/+0.9$ and $+5.2/+2.2$\,ms under $k$-means; all $P<10^{-6}$). A
posterior-only array increases the AT error three to four times as much ($+5.7/+3.3$\,ms). The heart is closer to the
anterior chest, so posterior electrodes are expected to contain less activation information, and the VC-only inverse
shows the same asymmetry on the external cohort. The anterior-only completion from $16$ electrodes is nevertheless
more accurate in AT than the full-torso VC-only inverse internally ($15.5$ vs.\ $19.8$\,ms), and its internal RT error
is lower than that of the full-vest inverse ($35.3$ vs.\ $38.5$\,ms). Among the half-torso layouts, only the anterior
template requires frequent substitution on the internal cohort ($6.2$ of $16$ electrodes per recording on average),
because electrodes of the device cohort are most often missing on the anterior chest. The patient-specific selection
avoids substitution and gives a similar increase in error (internally $+1.8$\,ms AT and $+5.2$\,ms RT, against $+1.8$
and $+6.3$\,ms under the template). The increase is therefore due to coverage and not to substitution. A network
trained for a one-sided array is more accurate. The final configuration was retrained with the greedy training
selection confined to the same half (one run per half, checkpoints selected on the half-torso template). On the
anterior half, this raises the completion CC of the held-out electrodes from $0.76/0.86$ to $0.85/0.91$ and lowers the
AT and RT errors by $0.7/0.3$ and $2.1/0.8$\,ms (median paired differences, template; all $P<0.01$). On the posterior
half, the errors are lower by $2.7/1.5$ and $5.7/2.4$\,ms ($P<10^{-6}$). Retraining thus removes $40$--$47\%$ of the
increase in AT error of either array. It does not remove the effect of coverage. Relative to the same model trained
and deployed on the full torso, the AT error of the anterior-trained model is still $0.8/0.5$\,ms higher and that of
the posterior-trained model $3.1/1.7$\,ms higher (template; all $P<0.01$). The ordering anterior $<$ posterior
therefore reflects the information content of the electrodes and not a mismatch between training and deployment, and a
one-sided array should be used with a network trained for it.

\begin{table}[h]
\centering
\caption{Deployment of the final model ($N{=}16$) with the $16$ electrodes confined to one torso half under both protocols
(half-torso template; half-restricted patient-specific $k$-means selection) (BSP CC on held-out electrodes; HSP CC;
AT/RT/ARI MAE vs.\ the commercial reference, mean--mean, ms; $\Delta$ = median paired difference to the torso-spanning
deployment of the same protocol with Wilcoxon stars). The VC-only rows use the same restricted electrodes without
completion. Lower block: the final configuration retrained with the greedy training selection confined to the same
half and deployed in that half under both protocols. Here $\Delta$ is the median paired difference to the
full-torso-trained model on the same electrodes (upper block), negative when training in the half helps.}
\label{tab:region-deploy}
\small
\begin{adjustbox}{max width=\linewidth}
\begin{tabular}{llccccccc}
\toprule
Cohort & Deployment & BSP CC & HSP CC & AT & $\Delta$AT & RT & $\Delta$RT & ARI \\
\midrule
internal & full torso (paper) & 0.874 & 0.797 & 13.15 & -- & 27.02 & -- & 33.42 \\
 & anterior template & 0.762 & 0.717 & 15.50 & $+1.8$$^{***}$ & 35.32 & $+6.3$$^{***}$ & 41.59 \\
 & VC-only, anterior template & -- & 0.451 & 23.06 & & 54.31 & & 61.16 \\
 & posterior template & 0.746 & 0.660 & 19.20 & $+5.7$$^{***}$ & 36.24 & $+9.1$$^{***}$ & 42.09 \\
 & VC-only, posterior template & -- & 0.591 & 19.11 & & 42.75 & & 46.71 \\
 & full torso ($k$-means) & 0.877 & 0.782 & 13.30 & -- & 27.89 & -- & 34.20 \\
 & anterior half, $k$-means & 0.744 & 0.706 & 15.47 & $+1.8$$^{***}$ & 37.24 & $+5.2$$^{***}$ & 43.06 \\
 & VC-only, anterior half, $k$-means & -- & 0.462 & 22.81 & & 54.40 & & 60.79 \\
 & posterior half, $k$-means & 0.741 & 0.667 & 18.77 & $+5.4$$^{***}$ & 33.60 & $+6.4$$^{***}$ & 40.11 \\
 & VC-only, posterior half, $k$-means & -- & 0.583 & 20.55 & & 43.46 & & 48.14 \\
\midrule
external & full torso (paper) & 0.944 & 0.721 & 9.14 & -- & 20.21 & -- & 23.44 \\
 & anterior template & 0.861 & 0.697 & 10.91 & $+0.7$$^{***}$ & 22.72 & $+1.7$$^{***}$ & 26.13 \\
 & VC-only, anterior template & -- & 0.629 & 12.88 & & 27.54 & & 29.84 \\
 & posterior template & 0.745 & 0.538 & 13.99 & $+3.3$$^{***}$ & 32.34 & $+7.6$$^{***}$ & 35.47 \\
 & VC-only, posterior template & -- & 0.521 & 14.44 & & 34.39 & & 37.07 \\
 & full torso ($k$-means) & 0.948 & 0.728 & 9.23 & -- & 19.86 & -- & 23.31 \\
 & anterior half, $k$-means & 0.843 & 0.692 & 10.81 & $+0.9$$^{***}$ & 23.10 & $+2.2$$^{***}$ & 26.03 \\
 & VC-only, anterior half, $k$-means & -- & 0.630 & 12.64 & & 26.39 & & 29.04 \\
 & posterior half, $k$-means & 0.742 & 0.539 & 14.00 & $+3.7$$^{***}$ & 32.06 & $+8.6$$^{***}$ & 34.81 \\
 & VC-only, posterior half, $k$-means & -- & 0.516 & 14.52 & & 34.84 & & 37.37 \\
\midrule
\multicolumn{9}{l}{\emph{Final configuration retrained with the training selection confined to the same half ($\Delta$ vs.\ the full-torso-trained model on the same electrodes)}} \\
\midrule
internal & anterior-trained, anterior template & 0.846 & 0.741 & 14.23 & $-0.7$$^{***}$ & 32.01 & $-2.1$$^{***}$ & 38.09 \\
 & anterior-trained, anterior half, $k$-means & 0.845 & 0.746 & 13.94 & $-0.8$$^{***}$ & 31.82 & $-3.1$$^{***}$ & 37.62 \\
 & posterior-trained, posterior template & 0.814 & 0.735 & 16.08 & $-2.7$$^{***}$ & 29.41 & $-5.7$$^{***}$ & 36.48 \\
 & posterior-trained, posterior half, $k$-means & 0.811 & 0.731 & 16.56 & $-2.1$$^{***}$ & 29.31 & $-3.4$$^{***}$ & 35.97 \\
\midrule
external & anterior-trained, anterior template & 0.910 & 0.712 & 9.98 & $-0.3$$^{***}$ & 22.26 & $-0.8$$^{**}$ & 25.68 \\
 & anterior-trained, anterior half, $k$-means & 0.907 & 0.716 & 9.98 & $-0.5$$^{***}$ & 20.73 & $-1.5$$^{***}$ & 24.87 \\
 & posterior-trained, posterior template & 0.872 & 0.647 & 11.68 & $-1.5$$^{***}$ & 26.75 & $-2.4$$^{***}$ & 30.48 \\
 & posterior-trained, posterior half, $k$-means & 0.873 & 0.642 & 11.93 & $-1.3$$^{***}$ & 27.19 & $-2.5$$^{***}$ & 30.69 \\
\bottomrule
\end{tabular}
\end{adjustbox}
\end{table}

\section{Complete per-electrode-count results}
\label{supp:allmeans}
Supplementary Table~\ref{tab:all-sig-full} gives the paired comparison of PosQ-MAE with every alternative on the full
$N$ grid under the fixed template layout. Its $N{=}16$ rows are the recording-level counterpart of Table~2 of the main
text. The cohort means of every compared method and every metric are the numbers behind the curves of Fig.~3 of the
main text. The metrics are the BSP CC on the held-out electrodes, the HSP CC, and the mean--mean AT, RT and ARI MAEs
on the reference-gated vertex sets. They are provided in Supplementary Data~1 (sheet ``all statistics'', keys
\texttt{means/method|N|cohort|metric}, for both layouts). The full-vest inverse has an AT MAE of $14.70/7.87$\,ms, an RT MAE of $38.48/16.17$\,ms and an ARI MAE of
$44.21/19.88$\,ms (internal/external). The results for ARI are similar to those for RT. Internally PosQ-MAE has a
significantly lower ARI error than every alternative at every $N$, including the full-vest inverse ($-1.8$ to
$-7.2$\,ms). The only exception is Index-MAE at $N{=}64$, where the difference is not significant. Externally its ARI
error is significantly lower than that of MCMA at every $N$, than those of the VC-only inverse and the linear
estimator from $N{\ge}8$ (at $N{=}4$ the error of the linear estimator is $1.3$\,ms lower) and than that of Laplacian
interpolation at $N{=}8$--$32$. It is lower than that of Index-MAE by $0.2$--$2.1$\,ms (significant except at
$N{=}32$). Compared with TPS the difference is not significant, except at $N{=}8$ and $16$ ($-0.9$ and $-0.4$\,ms, in
favour of PosQ-MAE) and at $N{=}64$ ($+0.2$\,ms, in favour of TPS). The ARI comparisons and the same results under the
patient-specific $k$-means layout are provided in Supplementary Data~1.

\begin{table}[htp]
\centering
\caption{Paired comparison of PosQ-MAE against \emph{every} alternative: the learned baselines (Index-MAE
(ST-MEM-style)\citep{S-na2024guiding}, MCMA\citep{S-chen2024multichannel},
LMMSE\citep{S-lux1978limited,S-nelwan2004reconstruction}), the non-learned completions (Laplace, TPS), the VC-only
inverse, and the full-vest inverse used as a competing source. All methods are scored against the commercial
reference. Each entry is the median over recordings of the paired difference of the per-recording MAEs (PosQ-MAE $-$
alternative, ms; level-1 mean over the reference-gated vertices, level-2 median over recordings; see Methods of the
main text for why the median, not the mean, is used). A negative value therefore means that PosQ-MAE is closer to the
commercial reference. Stars: Wilcoxon signed-rank test on the same pairs, $^{*}P<0.05$, $^{**}P<10^{-2}$,
$^{***}P<10^{-3}$, ns = not significant. Internal and external cohorts form the row super-blocks; AT is evaluated on
the QRS-gated, RT on the T-gated vertex sets (absolute RT values are therefore not comparable with the AT blocks; the
signs and the significance are the relevant information). A non-significant ``vs.\ full-vest'' entry means that no
difference between the $N$-electrode completion and the full $252$-electrode array was detected. All comparisons are
evaluated on the common doubling grid $N\in\{4,8,16,32,64\}$ under the fixed template layout; the cohort means of
every method and metric, the same table under patient-specific $k$-means placement and the ARI comparisons are
provided in Supplementary Data~1.}
\label{tab:all-sig-full}
\footnotesize
\setlength{\tabcolsep}{4.0pt}
\begin{adjustbox}{max width=\linewidth}
\begin{tabular}{lccccccc}
\toprule
$N$ & vs.\ Index-MAE & vs.\ MCMA & vs.\ LMMSE & vs.\ Laplace & vs.\ TPS & vs.\ VC-only & vs.\ full vest \\
\midrule
\multicolumn{8}{l}{\emph{internal --- AT}} \\
4 & $-1.5$$^{***}$ & $-0.8$$^{**}$ & $-0.9$$^{***}$ & $-3.0$$^{***}$ & $-2.3$$^{***}$ & $-4.4$$^{***}$ & $+3.1$$^{***}$ \\
8 & $-0.7$$^{***}$ & $-1.8$$^{***}$ & $-0.6$$^{***}$ & $-4.4$$^{***}$ & $-4.2$$^{***}$ & $-6.3$$^{***}$ & $+0.9$$^{**}$ \\
16 & $-0.9$$^{***}$ & $-2.0$$^{***}$ & $-1.0$$^{***}$ & $-2.6$$^{***}$ & $-2.8$$^{***}$ & $-4.9$$^{***}$ & $-0.2$$^{*}$ \\
32 & $-0.7$$^{***}$ & $-1.1$$^{***}$ & $-1.2$$^{***}$ & $-1.7$$^{***}$ & $-1.7$$^{***}$ & $-3.0$$^{***}$ & $-0.4$$^{***}$ \\
64 & $-0.3$$^{***}$ & $-0.6$$^{***}$ & $-0.5$$^{***}$ & $-0.4$$^{***}$ & $-0.6$$^{***}$ & $-1.4$$^{***}$ & $-0.3$$^{***}$ \\
\midrule
\multicolumn{8}{l}{\emph{internal --- RT}} \\
4 & $+0.3$$^{\mathrm{ns}}$ & $-3.3$$^{***}$ & $-2.1$$^{***}$ & $-4.3$$^{***}$ & $-5.2$$^{***}$ & $-7.4$$^{***}$ & $-4.6$$^{***}$ \\
8 & $-0.7$$^{\mathrm{ns}}$ & $-6.4$$^{***}$ & $-6.2$$^{***}$ & $-13.5$$^{***}$ & $-12.4$$^{***}$ & $-18.4$$^{***}$ & $-5.1$$^{***}$ \\
16 & $-0.8$$^{***}$ & $-5.6$$^{***}$ & $-6.4$$^{***}$ & $-10.2$$^{***}$ & $-11.5$$^{***}$ & $-11.5$$^{***}$ & $-8.1$$^{***}$ \\
32 & $-1.5$$^{***}$ & $-4.2$$^{***}$ & $-5.4$$^{***}$ & $-7.0$$^{***}$ & $-8.7$$^{***}$ & $-10.5$$^{***}$ & $-5.7$$^{***}$ \\
64 & $-0.1$$^{\mathrm{ns}}$ & $-1.5$$^{***}$ & $-3.2$$^{***}$ & $-2.7$$^{***}$ & $-3.3$$^{***}$ & $-3.7$$^{***}$ & $-1.0$$^{***}$ \\
\midrule
\multicolumn{8}{l}{\emph{external --- AT}} \\
4 & $-1.0$$^{***}$ & $-2.0$$^{***}$ & $-0.2$$^{*}$ & $-1.6$$^{***}$ & $-0.3$$^{**}$ & $-2.4$$^{***}$ & $+3.3$$^{***}$ \\
8 & $-0.3$$^{***}$ & $-1.6$$^{***}$ & $-0.3$$^{***}$ & $-1.0$$^{***}$ & $-0.9$$^{***}$ & $-1.7$$^{***}$ & $+1.8$$^{***}$ \\
16 & $-0.2$$^{***}$ & $-1.9$$^{***}$ & $-0.2$$^{**}$ & $-0.7$$^{***}$ & $-0.4$$^{***}$ & $-1.7$$^{***}$ & $+1.1$$^{***}$ \\
32 & $-0.1$$^{\mathrm{ns}}$ & $-1.0$$^{***}$ & $-0.2$$^{***}$ & $-0.2$$^{***}$ & $+0.0$$^{\mathrm{ns}}$ & $-1.4$$^{***}$ & $+0.7$$^{***}$ \\
64 & $-0.0$$^{\mathrm{ns}}$ & $-0.9$$^{***}$ & $-0.1$$^{**}$ & $+0.0$$^{\mathrm{ns}}$ & $+0.2$$^{***}$ & $-0.4$$^{***}$ & $+0.4$$^{***}$ \\
\midrule
\multicolumn{8}{l}{\emph{external --- RT}} \\
4 & $-1.4$$^{**}$ & $-4.5$$^{***}$ & $-0.2$$^{\mathrm{ns}}$ & $-0.5$$^{\mathrm{ns}}$ & $-0.8$$^{*}$ & $-2.6$$^{***}$ & $+7.0$$^{***}$ \\
8 & $-0.3$$^{\mathrm{ns}}$ & $-4.5$$^{***}$ & $-1.6$$^{***}$ & $-0.4$$^{*}$ & $-0.7$$^{**}$ & $-1.5$$^{***}$ & $+4.2$$^{***}$ \\
16 & $-0.2$$^{\mathrm{ns}}$ & $-3.9$$^{***}$ & $-0.6$$^{**}$ & $-0.8$$^{***}$ & $-0.4$$^{*}$ & $-2.3$$^{***}$ & $+2.6$$^{***}$ \\
32 & $+0.0$$^{\mathrm{ns}}$ & $-3.6$$^{***}$ & $-0.8$$^{***}$ & $-0.3$$^{**}$ & $+0.1$$^{\mathrm{ns}}$ & $-2.2$$^{***}$ & $+1.3$$^{***}$ \\
64 & $-0.1$$^{*}$ & $-2.0$$^{***}$ & $-0.3$$^{*}$ & $-0.0$$^{\mathrm{ns}}$ & $+0.2$$^{*}$ & $-0.7$$^{***}$ & $+0.5$$^{***}$ \\
\bottomrule
\end{tabular}
\end{adjustbox}
\end{table}

\paragraph{External cohort by acquisition state and QRS duration.} The external recordings fall into two acquisition
states, identified by the export folder of the study. The first comprises $43$ clips of $5$--$8$\,s taken immediately
after peak exercise (median heart rate $105$\,bpm; $42$ patients, all of whom also have a recovery recording). The
second comprises $208$ recordings taken $10$\,min into recovery (median $84$\,bpm; $202$ patients). Supplementary
Table~\ref{tab:external-strata} splits the $N{=}16$ results by state and, for the recovery recordings, by the
surface-ECG QRS duration of the study record ($190$ of the $202$ patients matched). The error of the completion does
not differ significantly between the states (within the $42$ paired patients, peak minus recovery: AT $+0.7$\,ms,
$P{=}0.07$; RT $+0.2$\,ms, $P{=}0.77$). Its difference to the full-vest inverse is similar at peak exercise and in
recovery (median $+1.1$\,ms over patients in both states; paired change $-0.04$\,ms, $P{=}0.73$). For every method,
the activation error is highest in the stratum with the longest QRS duration. For QRS durations below $100$,
$100$--$119$ and $\ge120$\,ms, it is $7.8$, $8.9$ and $11.7$\,ms for PosQ-MAE and $6.7$, $7.4$ and $9.8$\,ms for the
full vest (Spearman $\rho{=}0.34$ between QRS duration and the per-patient error of PosQ-MAE, $P<10^{-5}$). The
difference to the full vest increases only slightly (median $+1.1$, $+1.3$ and $+1.6$\,ms; $\rho{=}0.11$, $P{=}0.13$).
The external difference to the full vest is therefore not concentrated in patients with a wide QRS. As a
population-level check of the repolarisation timing, we correlated the median epicardial repolarisation time of the
recovery recordings with the surface-ECG QTc of the study record. The correlation is $\rho{=}0.26$ ($P<10^{-3}$,
$n{=}180$) for the commercial maps and $\rho{=}0.22$ ($P{=}0.002$) for the $16$-electrode completion. The
repolarisation timing of the completion correlates with that of the commercial map with $\rho{=}0.78$.

\begin{table}[h]
\centering
\caption{External cohort at $N{=}16$ (fixed template layout, commercial reference) by acquisition state and, for the recovery
recordings, by surface-ECG QRS duration (per-patient means; $190$ of the $202$ patients matched to the study record).
Cohort means over recordings (state) or over patients (QRS duration); BSP CC on the held-out electrodes.}
\label{tab:external-strata}
\footnotesize
\setlength{\tabcolsep}{4pt}
\begin{adjustbox}{max width=\linewidth}
\begin{tabular}{lcccccccc}
\toprule
 & & & BSP CC & \multicolumn{3}{c}{AT MAE (ms)} & \multicolumn{2}{c}{RT MAE (ms)} \\
\cmidrule(lr){5-7}\cmidrule(lr){8-9}
Stratum & patients & recordings & PosQ-MAE & PosQ-MAE & full vest & VC-only & PosQ-MAE & full vest \\
\midrule
\multicolumn{9}{l}{\emph{Acquisition state}} \\
$10$\,min into recovery & 202 & 208 & 0.945 & 8.9 & 7.7 & 11.4 & 20.0 & 16.2 \\
immediately after peak exercise & 42 & 43 & 0.939 & 10.1 & 8.6 & 11.8 & 21.2 & 16.2 \\
\midrule
\multicolumn{9}{l}{\emph{QRS duration (recovery recordings; per-patient means)}} \\
$<$100\,ms & 98 & -- & 0.945 & 7.8 & 6.7 & 10.4 & 19.3 & 15.6 \\
100--119\,ms & 52 & -- & 0.946 & 8.9 & 7.4 & 10.5 & 20.6 & 16.0 \\
$\ge$120\,ms & 40 & -- & 0.950 & 11.7 & 9.8 & 14.6 & 22.2 & 17.4 \\
\bottomrule
\end{tabular}
\end{adjustbox}
\end{table}

\paragraph{A position-aware linear baseline: Gaussian-process interpolation.} Thin-plate-spline interpolation has no
free smoothness parameter, and the LMMSE estimator learns an empirical covariance from the training recordings.
Ordinary kriging is intermediate between the two. It is the best linear predictor under a stationary spatial
covariance: a Gaussian process with a Mat\'ern-$5/2$ kernel on the normalised electrode coordinates, a common-average
mean and a nugget term. Its length-scale and nugget are chosen per $N$ on the $20$ validation recordings by the
held-out body-surface error. The selected length-scale decreases from $6$ electrode spacings at $N{=}4$ to $1$ at
$N{=}64$. Supplementary Table~\ref{tab:gp-baseline} evaluates it under the protocol of the other non-learned
completions. The accuracy of the Gaussian process is similar to that of TPS at every $N$ on both cohorts (within
$0.6$\,ms in activation and $2.3$\,ms in repolarisation time). It is less accurate than LMMSE in activation
internally. It is less accurate than PosQ-MAE at every $N$ internally ($+1.1$ to $+5.8$\,ms in activation and $+6.3$
to $+18.1$\,ms in repolarisation time, all $P<0.001$) and at $N\le16$ externally ($+0.5$ to $+1.6$\,ms in activation,
$P<0.01$), with no difference from $N{=}32$ onwards. Its held-out body-surface correlation at $N{=}16$ is $0.79$ and
$0.88$, against $0.87$ and $0.94$ for PosQ-MAE. A calibrated stationary covariance therefore does not change the
conclusions. The learned completion is more accurate where electrodes are few, and the interpolation methods reach a
similar accuracy at large $N$ on the external cohort, which has few missing channels.

\begin{table}[htp]
\centering
\caption{Gaussian-process (ordinary kriging) interpolation of the $N$ template electrodes (fixed template layout) against
the commercial reference, beside thin-plate-spline (TPS) and LMMSE completion and PosQ-MAE at the same $N$ (cohort
mean over recordings of the per-recording mean absolute error, ms). BSP CC: held-out body-surface correlation of
the Gaussian-process field. Mat\'ern-$5/2$ kernel on the normalised electrode coordinates with a common-average
mean; the length-scale (in units of the median electrode spacing) and the nugget (relative to the unit signal
variance) are chosen per $N$ on the validation recordings: $6$ and $0.01$ ($N{=}4$), $3$ and $0.001$ ($N{=}8$),
$2$ and $0.1$ ($N{=}16$), $1.5$ and $0.1$ ($N{=}32$), $1$ and $0.1$ ($N{=}64$). In parentheses: mean paired
difference from PosQ-MAE over recordings with a two-sided Wilcoxon signed-rank test ($^{***}$ $P<0.001$, $^{**}$
$P<0.01$, $^{*}$ $P<0.05$, ns $P\ge0.05$). The full-vest inverse is $14.7$ and $38.5$\,ms internally and $7.9$
and $16.2$\,ms externally (Table~2 of the main text).}
\label{tab:gp-baseline}
\scriptsize
\begin{adjustbox}{max width=\linewidth}
\begin{tabular}{llccccccccc}
\toprule
 & & BSP CC & \multicolumn{4}{c}{AT MAE (ms)} & \multicolumn{4}{c}{RT MAE (ms)} \\
\cmidrule(lr){4-7}\cmidrule(lr){8-11}
Cohort & $N$ & GP & TPS & LMMSE & GP & PosQ-MAE & TPS & LMMSE & GP & PosQ-MAE \\
\midrule
internal & 4 & 0.718 & 22.4 & 19.9 & 21.9 ($+4.73^{***}$) & 17.2 & 43.4 & 39.1 & 41.1 ($+9.39^{***}$) & 31.7 \\
 & 8 & 0.762 & 21.3 & 16.6 & 20.9 ($+5.83^{***}$) & 15.0 & 49.0 & 40.2 & 48.5 ($+18.08^{***}$) & 30.4 \\
 & 16 & 0.787 & 17.2 & 15.8 & 16.9 ($+3.78^{***}$) & 13.1 & 43.9 & 39.7 & 41.9 ($+14.85^{***}$) & 27.0 \\
 & 32 & 0.812 & 16.2 & 15.4 & 15.7 ($+2.48^{***}$) & 13.3 & 43.0 & 40.4 & 42.0 ($+12.26^{***}$) & 29.7 \\
 & 64 & 0.828 & 15.4 & 14.8 & 15.0 ($+1.13^{***}$) & 13.9 & 41.7 & 40.4 & 41.4 ($+6.34^{***}$) & 35.0 \\
\midrule
external & 4 & 0.837 & 13.1 & 12.6 & 13.6 ($+1.62^{***}$) & 12.0 & 27.8 & 27.1 & 27.6 ($-0.00^{\mathrm{ns}}$) & 27.6 \\
 & 8 & 0.879 & 11.5 & 10.9 & 11.6 ($+1.48^{***}$) & 10.1 & 24.2 & 25.2 & 23.3 ($+0.65^{\mathrm{ns}}$) & 22.7 \\
 & 16 & 0.882 & 9.8 & 9.8 & 9.6 ($+0.49^{**}$) & 9.1 & 20.7 & 21.2 & 20.5 ($+0.32^{\mathrm{ns}}$) & 20.2 \\
 & 32 & 0.907 & 8.9 & 9.1 & 8.8 ($-0.07^{\mathrm{ns}}$) & 8.8 & 18.8 & 20.1 & 18.7 ($-0.05^{\mathrm{ns}}$) & 18.7 \\
 & 64 & 0.909 & 8.0 & 8.5 & 8.3 ($-0.15^{\mathrm{ns}}$) & 8.4 & 16.9 & 17.5 & 16.9 ($-0.49^{\mathrm{ns}}$) & 17.4 \\
\bottomrule
\end{tabular}
\end{adjustbox}
\end{table}

\section{Model complexity and runtime}
\label{supp:cost}
Supplementary Table~\ref{tab:cost} summarises the size of every completion method and its runtime on one recording (a
$5$-s, $252\times5000$ clip at $N{=}16$ visible electrodes). GPU times are the logged test-time means of the
CUDA-synchronised forward pass of the model (including un-patching) on a single NVIDIA RTX 5000 Ada GPU ($32$\,GB).
CPU times are medians of repeated forward passes of the deployed implementation on the same recording, with one and
with eight threads of an AMD EPYC 9124 CPU. The non-learned completions and the linear estimator were timed on one
core. The query decoder processes one query per (position, time patch), and the encoder processes only the $N\times T$
visible tokens. The completion by PosQ-MAE therefore takes $39$\,ms on the GPU and $0.8$\,s on eight CPU threads. The
self-attention decoder of the baseline design, which always processes all $252\times100$ tokens, takes $376$\,ms and
$7.8$\,s. Two runtimes are shared by all methods and are not included in the table: the deployment selection of the
$N$ electrodes (${\le}3.4$\,ms) and the MFS inverse with its floored $13$-point L-curve search ($0.5$--$2.5$\,s per
recording on CPU, median $\approx1.7$\,s, plus $\approx0.5$\,s per patient for the solver assembly, which is cached
across recordings). In total, an epicardial map from sparse electrodes is produced in $\approx1.8$\,s per $5$-s
recording with a GPU and in $\approx2.5$\,s on eight CPU threads. This is faster than real time on eight CPU threads
but not on a single thread ($\approx6$\,s). With the baseline design the CPU-only pipeline takes $\approx9.5$\,s.
Training for $800$ epochs on the same GPU took $7.3$\,h (PosQ-MAE), $28.6$\,h (the self-attention design), $26.9$\,h
(Index-MAE) and $1.0$\,h (MCMA).

\begin{table}[h]
\centering
\caption{Learnable parameters, completion time per $5$-s recording ($N{=}16$; GPU = logged test-time mean on an RTX 5000 Ada;
CPU = measured median with one and with eight threads; `--' = not applicable or not deployed on that device) and
training time for $800$ epochs. The shared electrode-selection and MFS-inverse runtimes are given in the text.}
\label{tab:cost}
\small
\begin{adjustbox}{max width=\linewidth}
\begin{tabular}{lccccc}
\toprule
Method & Learnable parameters & GPU (ms) & CPU, 1 thread (ms) & CPU, 8 threads (ms) & Training (h) \\
\midrule
PosQ-MAE & $5.46$\,M & 39 & 4,461 & 775 & 7.3 \\
baseline design (self-attention decoder) & $5.40$\,M & 376 & 56,576 & 7,803 & 28.6 \\
Index-MAE & $5.44$\,M & 360 & -- & -- & 26.9 \\
MCMA U-Net & $5.80$\,M & 1.0 & -- & -- & 1.0 \\
LMMSE & $63{,}504$ (fitted covariance) & -- & 13 & -- & -- \\
Laplace interpolation & -- & -- & 26 & -- & -- \\
TPS interpolation & -- & -- & 127 & -- & -- \\
\bottomrule
\end{tabular}
\end{adjustbox}
\end{table}

\section{Single-case illustrations}
\label{supp:excase}
\begin{figure}[t]
\centering
\includegraphics[width=0.75\linewidth]{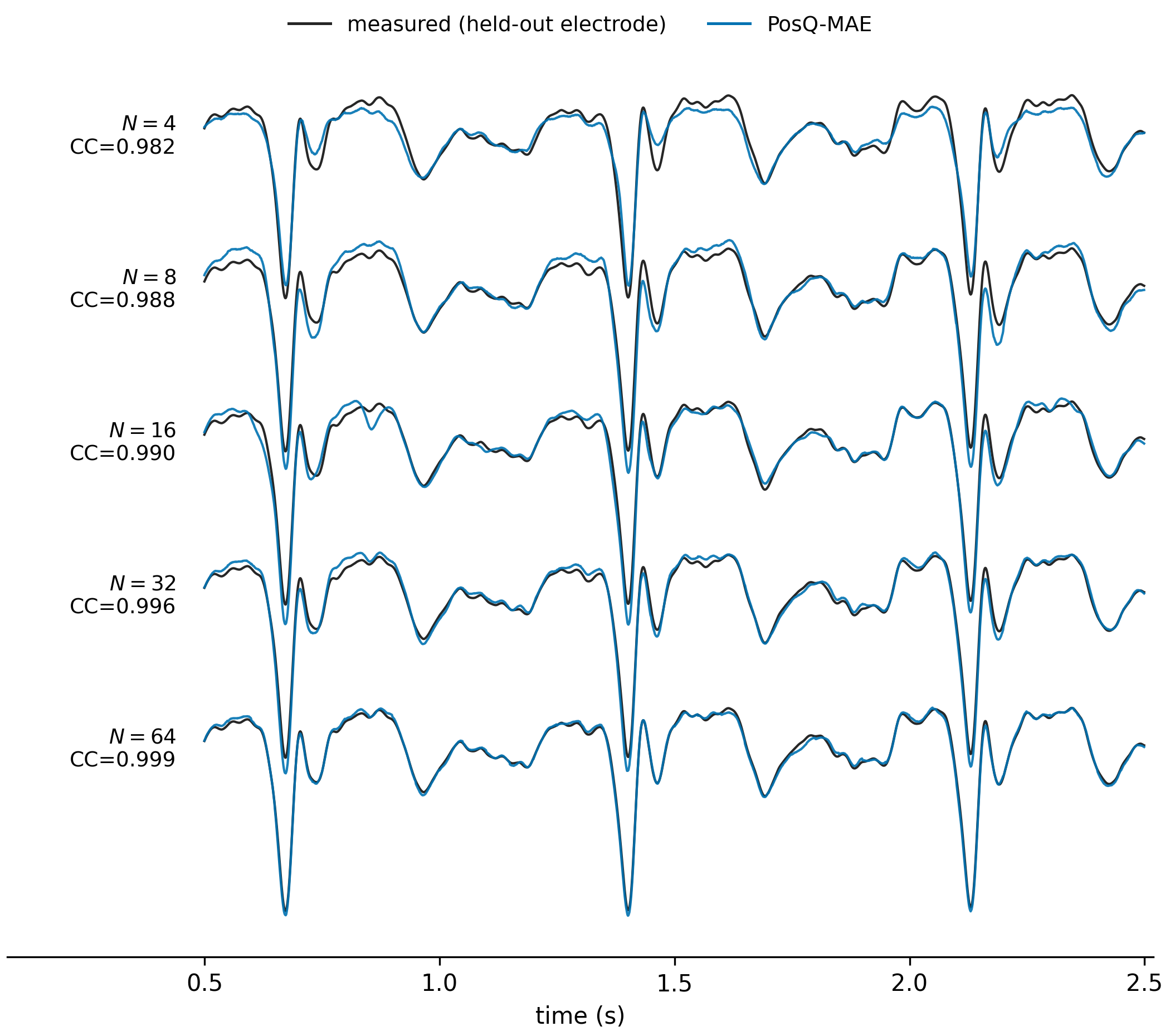}
\caption{Same-instance comparison, body surface: measured signal of one
held-out electrode (black) and its completion (blue) for
$N\in\{4,8,16,32,64\}$ visible electrodes (internal-dataset example; fixed template layout; $2$-s
excerpt; CC computed over the full window). The panels show a single recording; the cohort-level statistics are those of Fig.~3 and
Table~2 of the main text.}
\label{fig:ex-bsp}
\end{figure}

\begin{figure}[ht!]
\centering
\begin{minipage}{0.24\linewidth}\includegraphics[width=\linewidth]{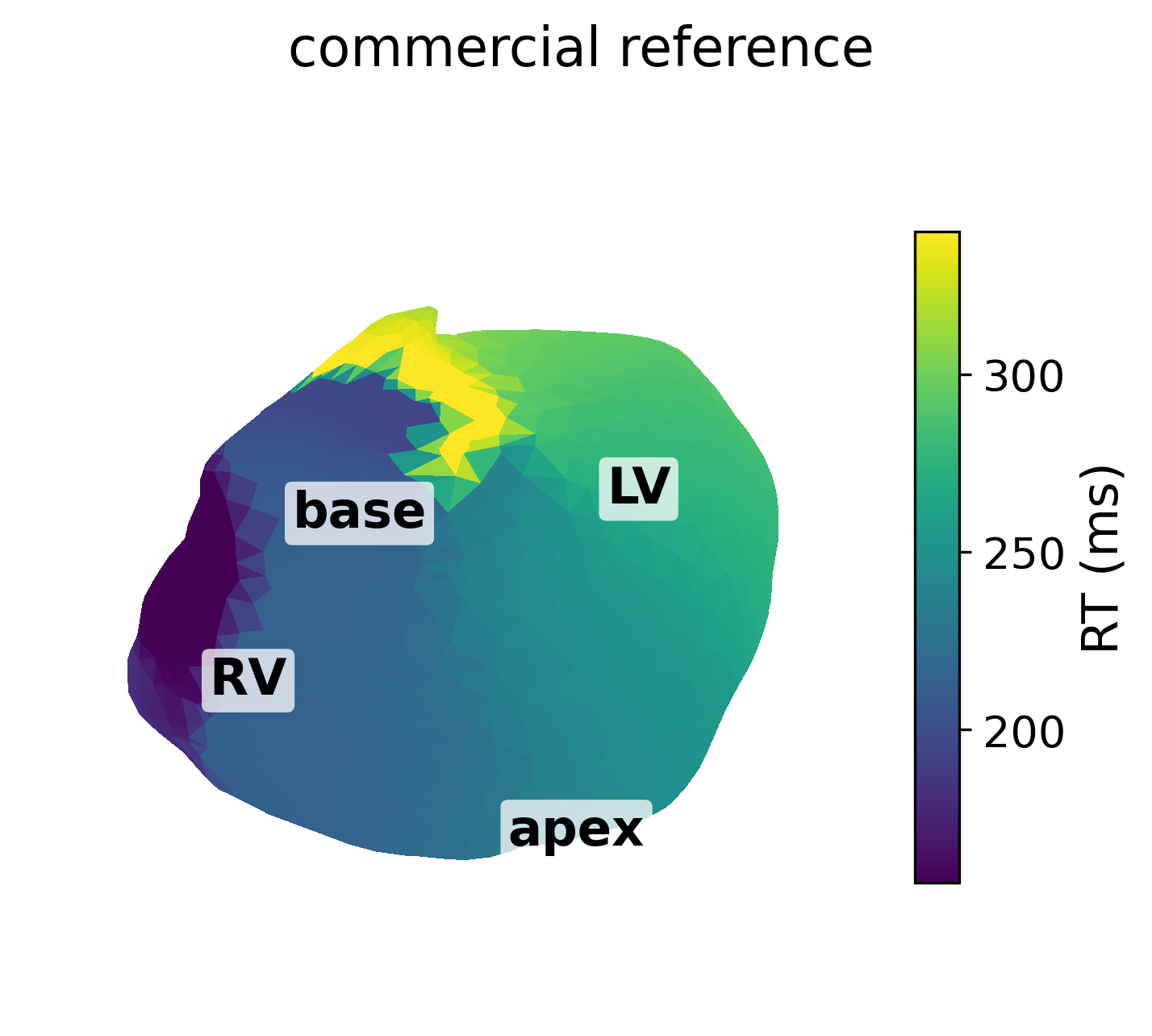}\end{minipage}\hfill
\begin{minipage}{0.24\linewidth}\includegraphics[width=\linewidth]{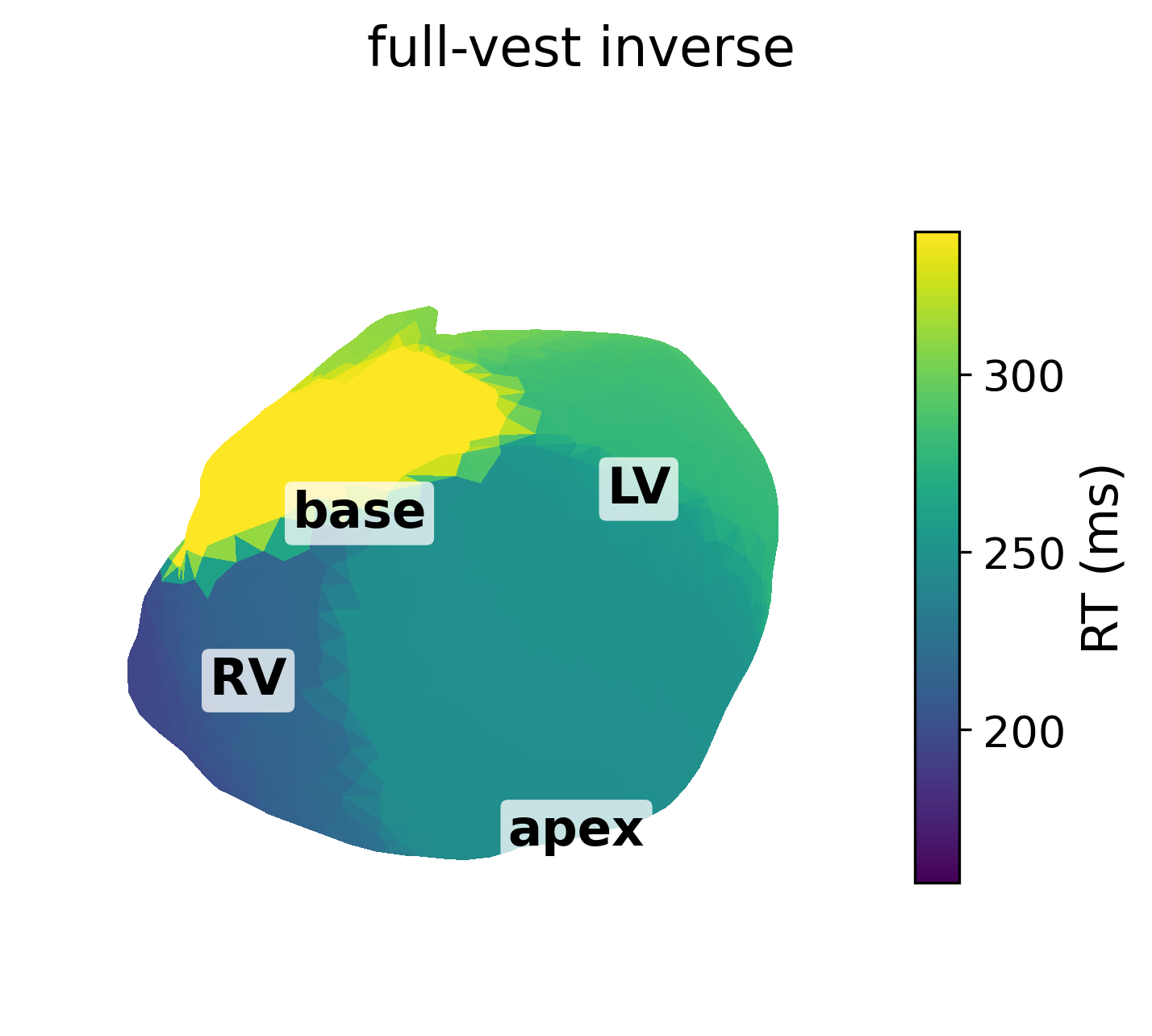}\end{minipage}\hfill
\begin{minipage}{0.24\linewidth}\includegraphics[width=\linewidth]{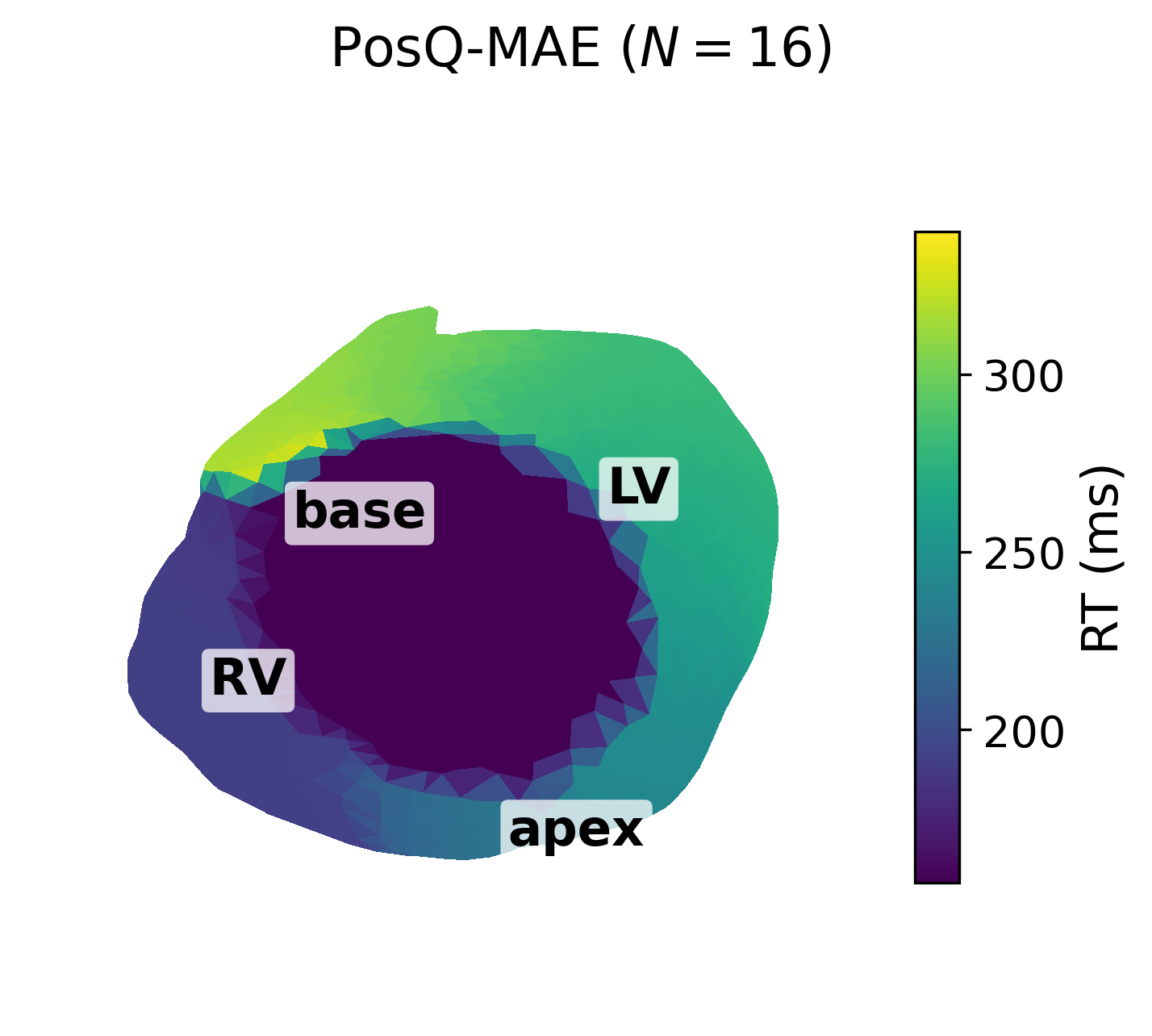}\end{minipage}\hfill
\begin{minipage}{0.24\linewidth}\includegraphics[width=\linewidth]{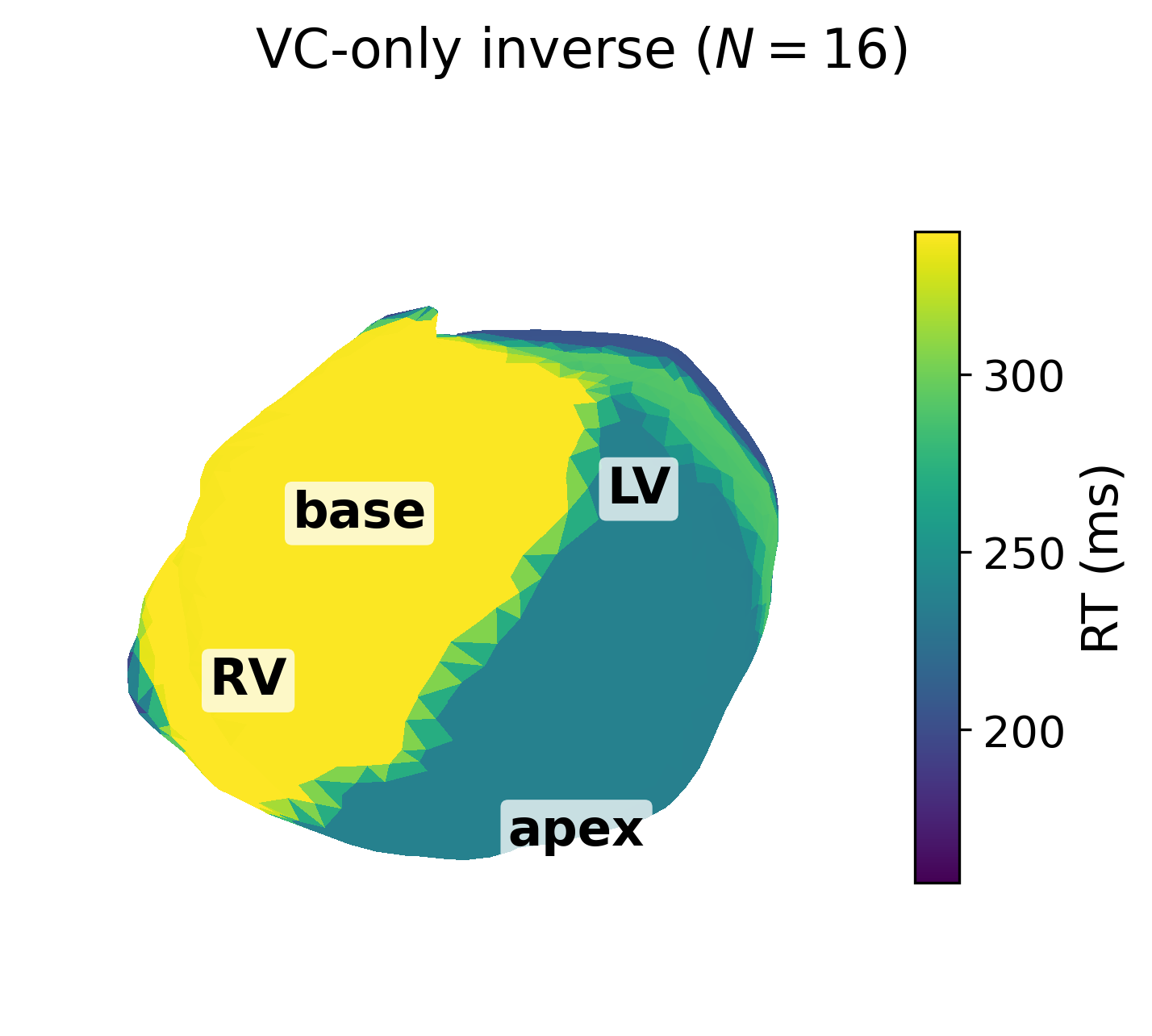}\end{minipage}\\[2pt]
\begin{minipage}{0.24\linewidth}\hfill\end{minipage}\hfill
\begin{minipage}{0.24\linewidth}\hfill\end{minipage}\hfill
\begin{minipage}{0.24\linewidth}\includegraphics[width=\linewidth]{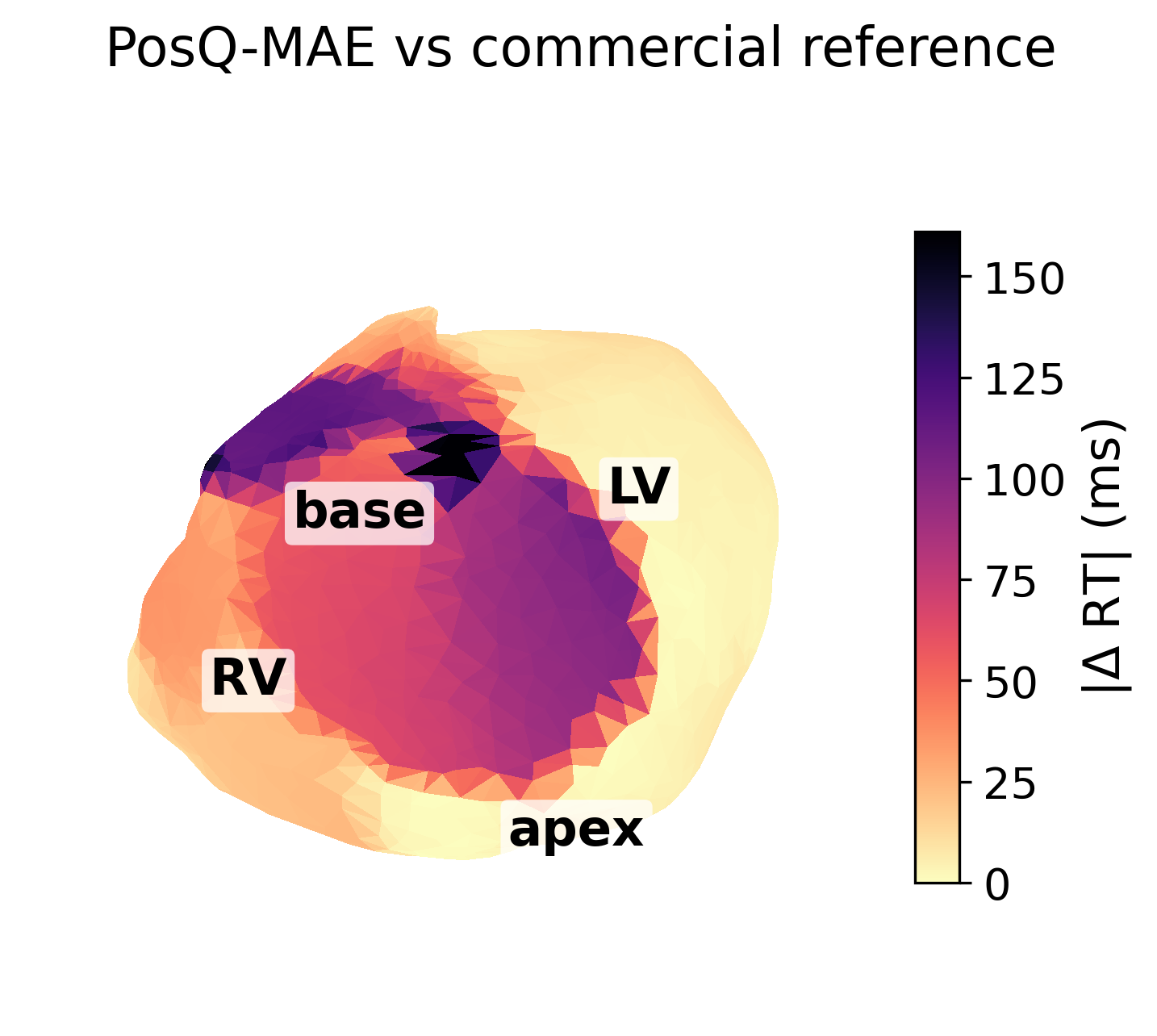}\end{minipage}\hfill
\begin{minipage}{0.24\linewidth}\includegraphics[width=\linewidth]{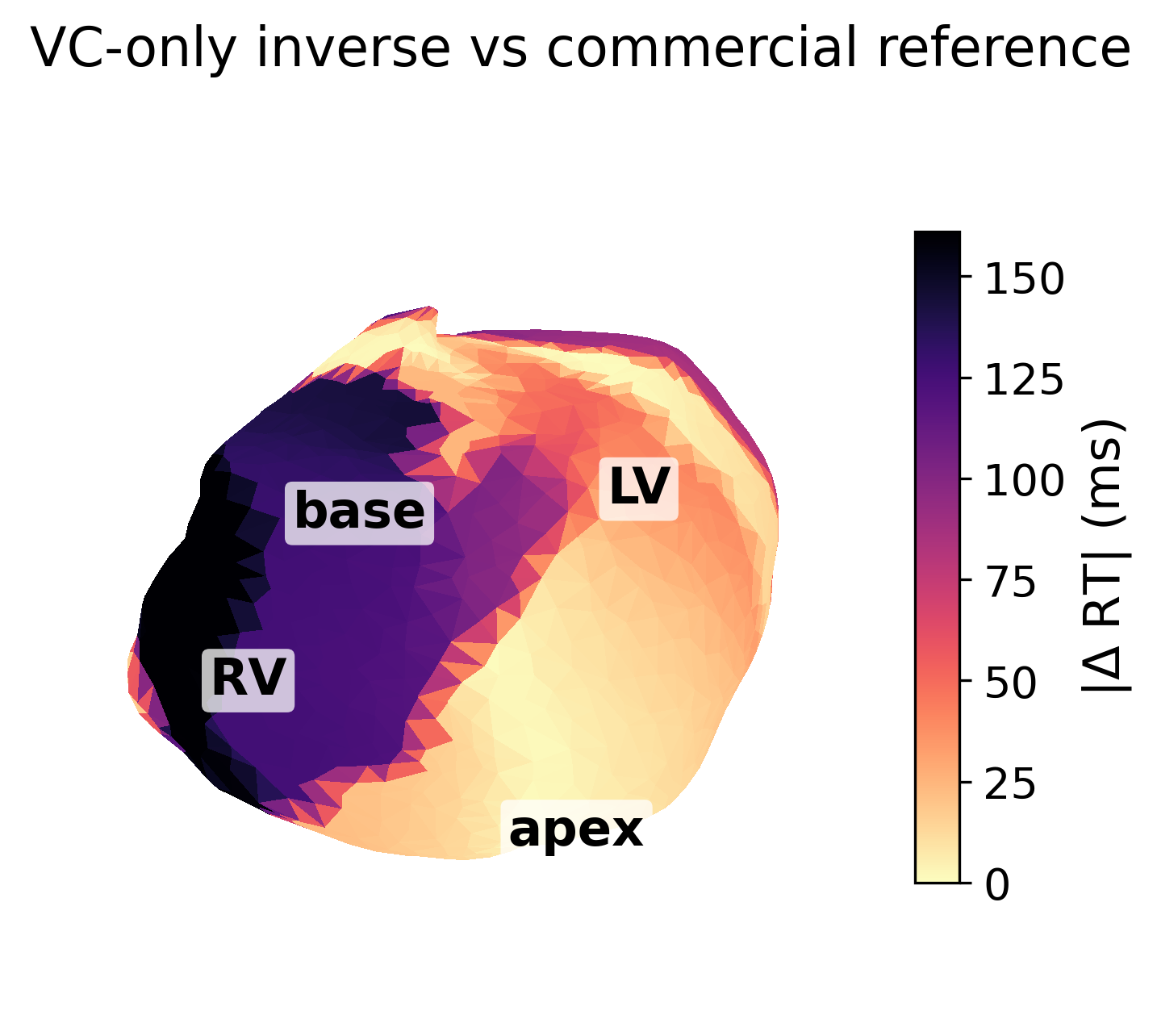}\end{minipage}
\caption{Repolarisation-time maps of the internal recording whose
activation-time maps are shown in the main text (T-gated vertex set); same view and labels.
Top row, left to right: commercial reference, full-vest inverse, PosQ-MAE
($N{=}16$) and VC-only inverse on a shared colour scale. Bottom row:
absolute RT difference to the commercial reference for PosQ-MAE and the
VC-only inverse on a shared scale. For this case the RT error against
the commercial reference improves from $64.7$\,ms (VC-only) to
$21.8$\,ms (PosQ-MAE). The panels show a single recording; the cohort-level statistics are those of Fig.~3 and
Table~2 of the main text.}
\label{fig:ex-rt3d}
\end{figure}

\begin{figure}[t]
\centering
\begin{minipage}{0.24\linewidth}\includegraphics[width=\linewidth]{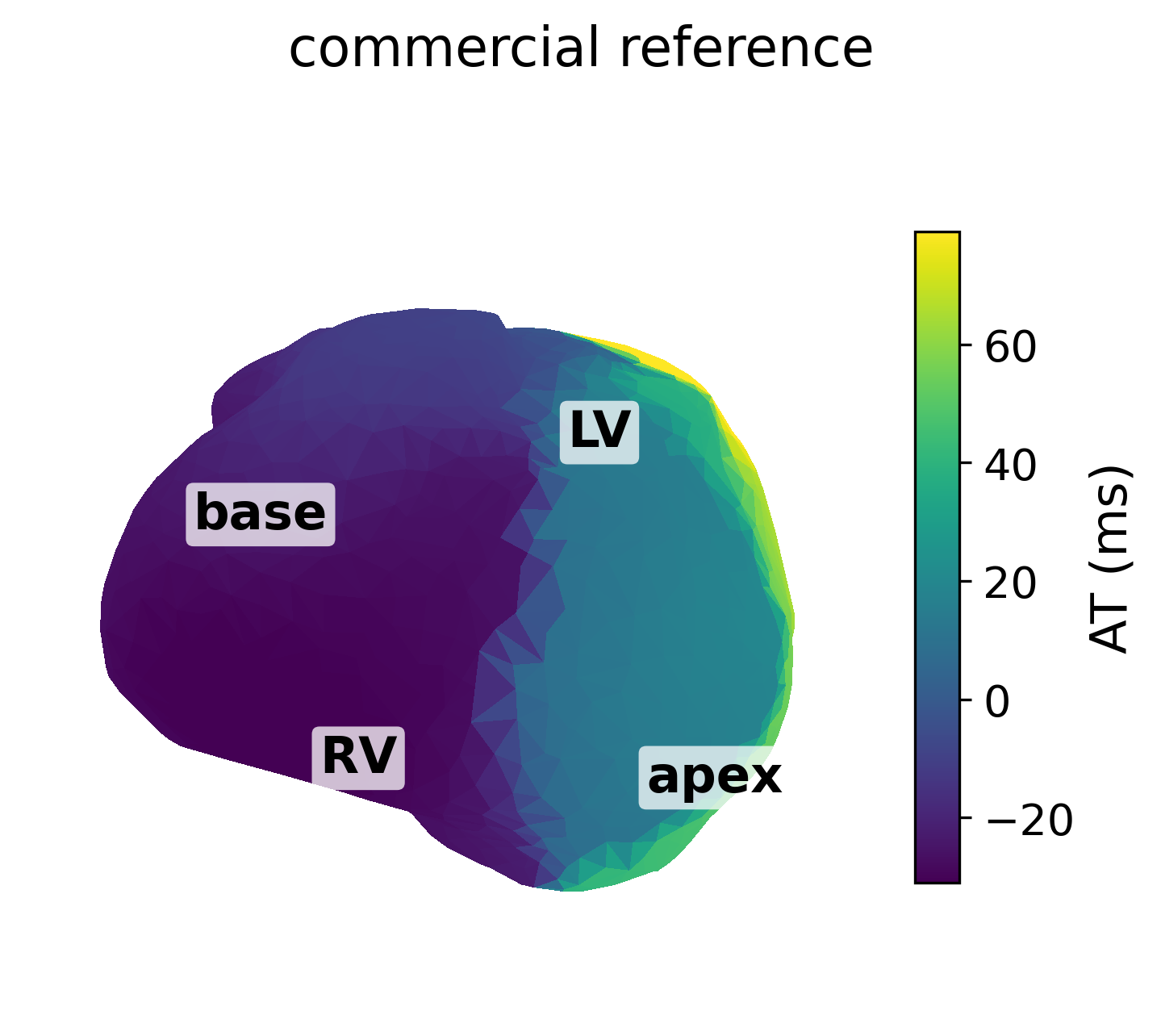}\end{minipage}\hfill
\begin{minipage}{0.24\linewidth}\includegraphics[width=\linewidth]{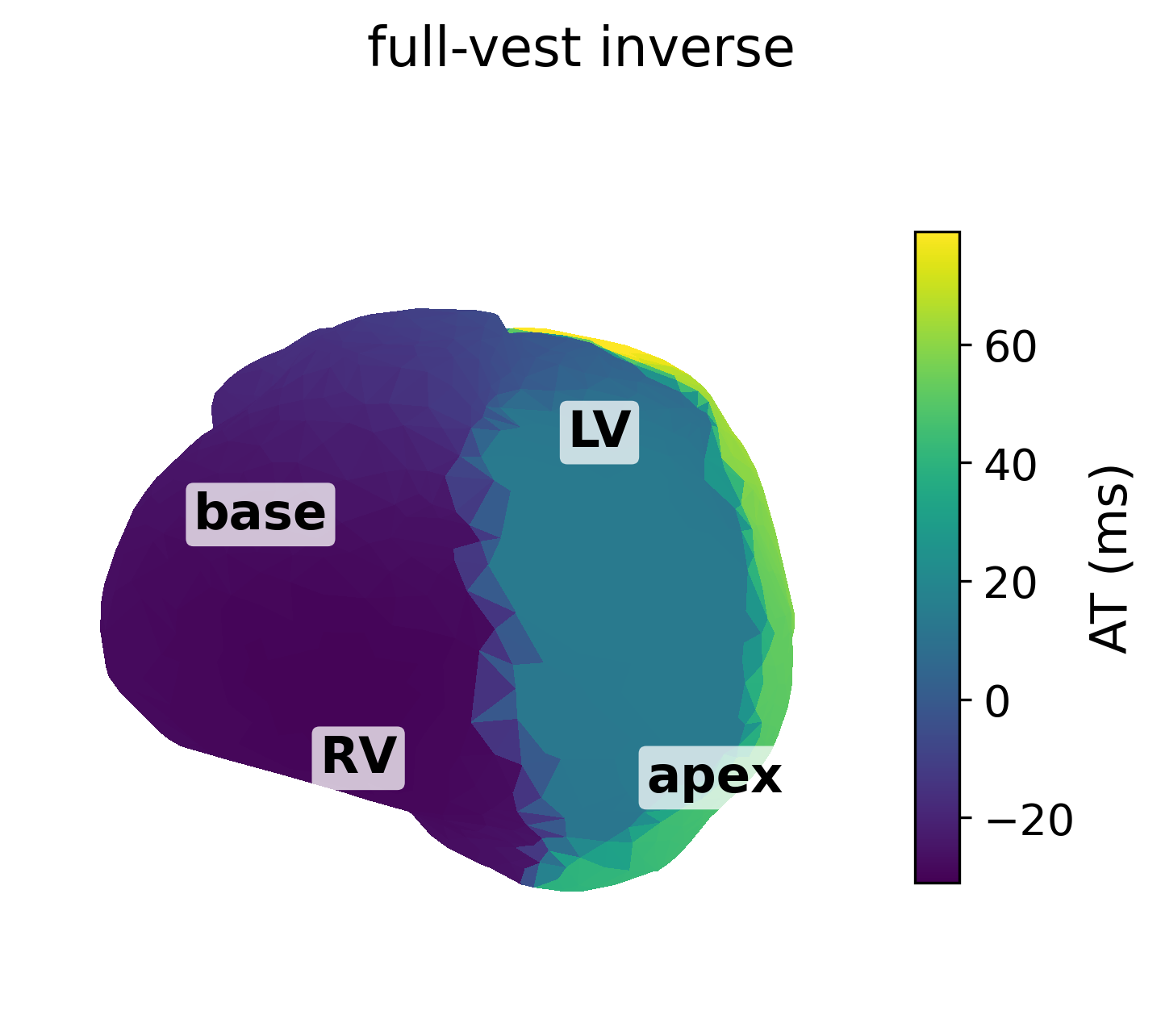}\end{minipage}\hfill
\begin{minipage}{0.24\linewidth}\includegraphics[width=\linewidth]{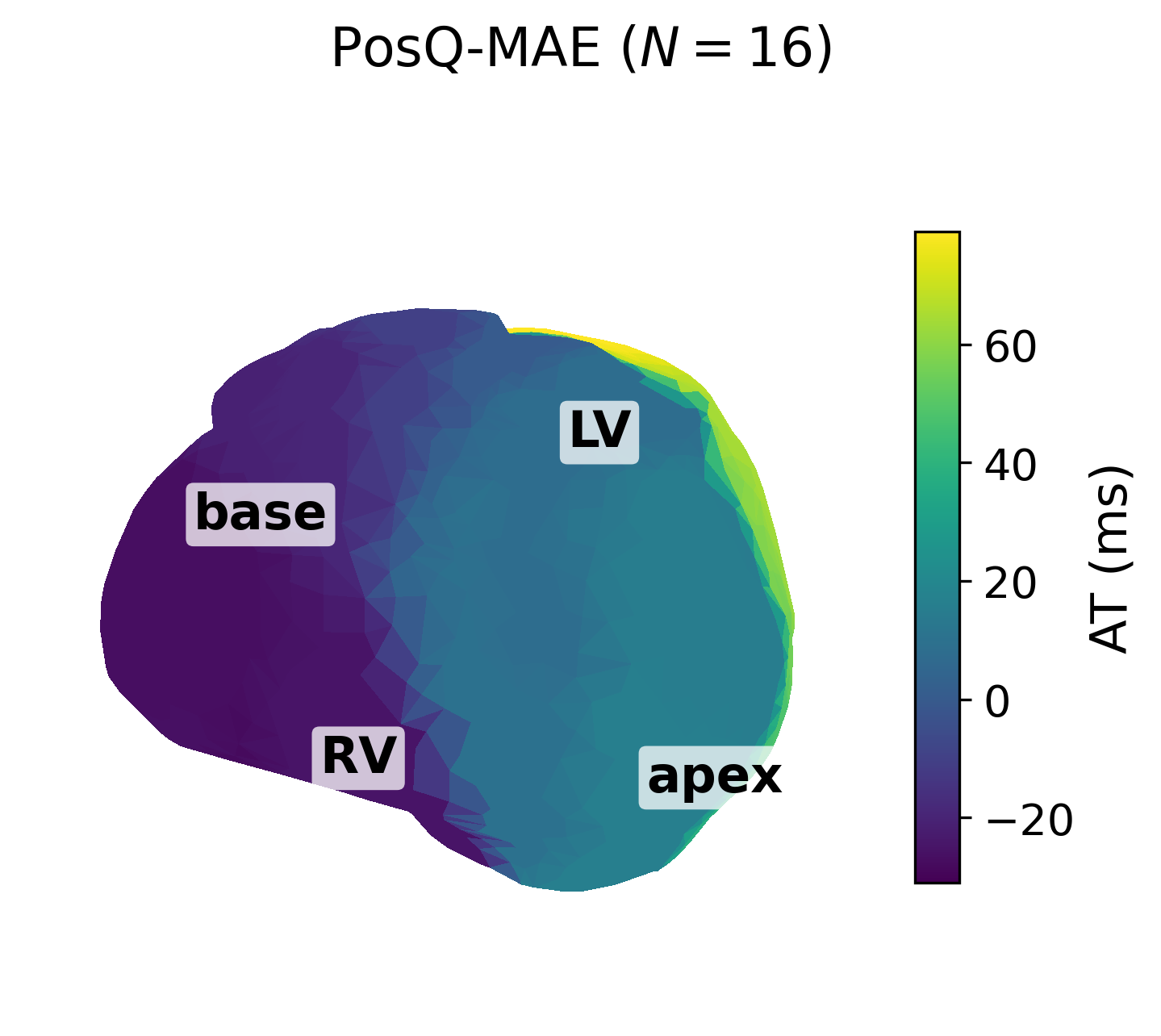}\end{minipage}\hfill
\begin{minipage}{0.24\linewidth}\includegraphics[width=\linewidth]{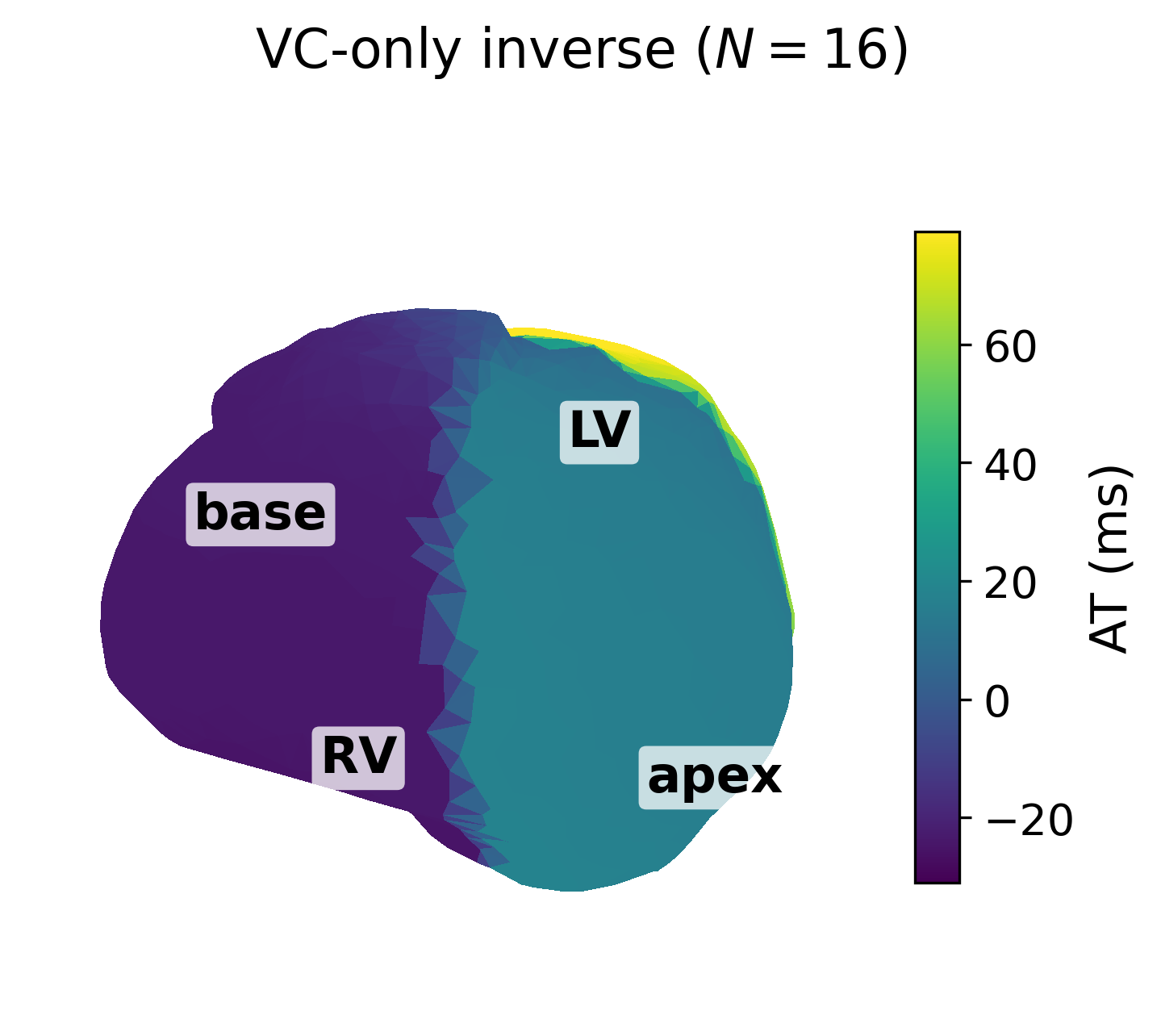}\end{minipage}\\[2pt]
\begin{minipage}{0.24\linewidth}\hfill\end{minipage}\hfill
\begin{minipage}{0.24\linewidth}\hfill\end{minipage}\hfill
\begin{minipage}{0.24\linewidth}\includegraphics[width=\linewidth]{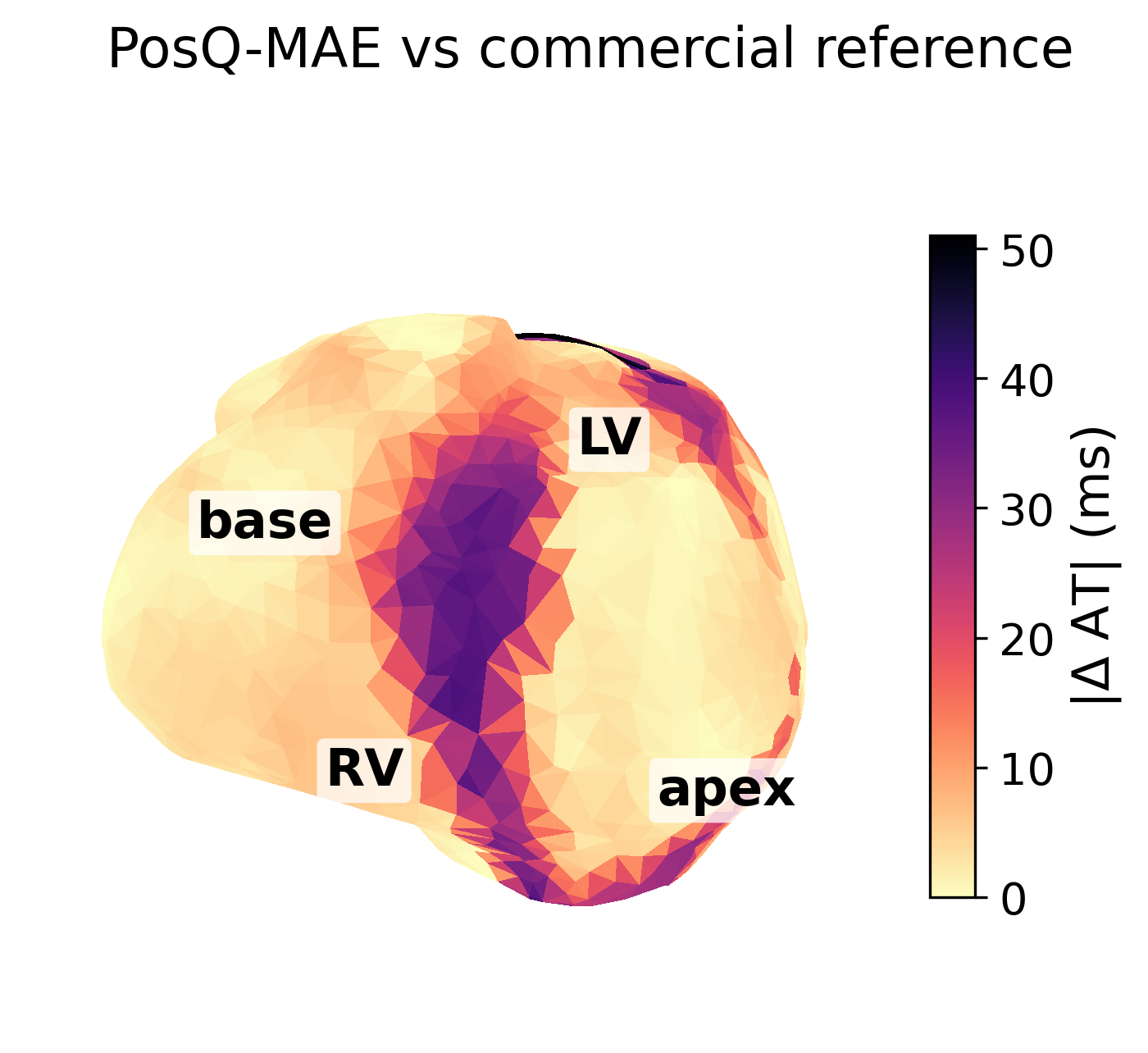}\end{minipage}\hfill
\begin{minipage}{0.24\linewidth}\includegraphics[width=\linewidth]{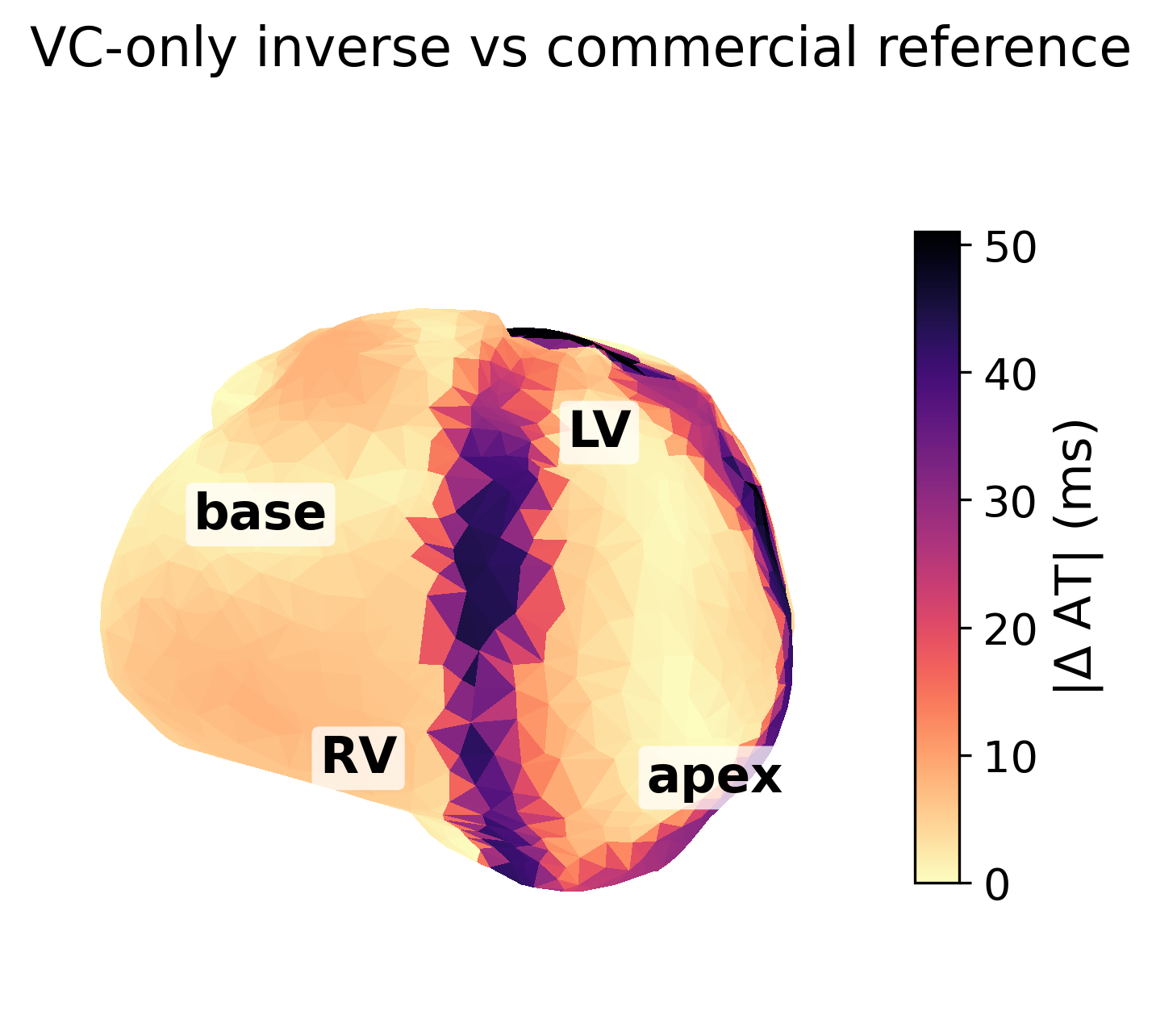}\end{minipage}
\caption{Same external instance, activation-time maps on the
epicardium (one cardiac cycle, signal-averaged), anterior oblique view of the
ventricular mesh (the patient's left is on the viewer's right) with the apex,
the base (valve plane) and the right- and left-ventricular free walls
labelled. Top row, left to right: commercial reference, full-vest inverse,
PosQ-MAE ($N{=}16$), VC-only inverse ($N{=}16$), on a shared colour scale. Bottom
row: absolute AT difference to the commercial reference for PosQ-MAE and the
VC-only inverse, on a shared scale. For this case the AT error against the
commercial reference is $7.7$\,ms for PosQ-MAE and $13.1$\,ms for the VC-only
inverse. The panels show a single recording; the cohort-level statistics are those of Fig.~3 and
Table~2 of the main text.}
\label{fig:ex-ext-at3d}
\end{figure}

The main text illustrates one internal recording with its activation maps (Fig.~4). Supplementary
Fig.~\ref{fig:ex-bsp} shows the completed body-surface signal of that recording on a held-out electrode. The electrode
shown is the one whose $N{=}16$ completion correlation is the median among the candidate electrodes. The completion
reproduces the morphology already at $N{=}4$ (CC $0.982$) and approaches the measurement as $N$ grows (CC $0.9985$ at
$N{=}64$). Over the epicardium of this recording, the full-vest inverse, PosQ-MAE and the VC-only inverse correlate
positively with the commercial beat at $94\%$, $95\%$ and $91\%$ of the vertices (median per-vertex CC $0.92$, $0.94$
and $0.57$). The RT error against the commercial reference is $64.7$\,ms for the VC-only inverse and $21.8$\,ms for
PosQ-MAE. The RT maps (Supplementary Fig.~\ref{fig:ex-rt3d}) show that this difference is located mainly where the
VC-only inverse does not recover the low-amplitude T wave. Supplementary Fig.~\ref{fig:ex-ext-at3d} repeats the
activation-map illustration for one external recording. It was chosen as the external recording whose AT and RT errors
of PosQ-MAE at $N{=}16$ ($7.7$ and $15.0$\,ms) are closest to the external-cohort medians ($7.8$ and $15.4$\,ms), that
is, as a typical and not a favourable case. The AT error is $7.7$\,ms for PosQ-MAE against $13.1$\,ms for the VC-only
inverse, and the RT error is $15.0$\,ms against $18.8$\,ms. The repolarisation difference is smaller than in the
internal example, as it is at the cohort level (median paired RT difference between PosQ-MAE and the VC-only inverse
$-2.3$\,ms externally against $-11.5$\,ms internally).

\section{Amplitude-aware field metrics}
\label{supp:amplitude}
\begin{figure}[htp]
\centering
\begin{minipage}{0.48\linewidth}\centering
\includegraphics[width=\linewidth]{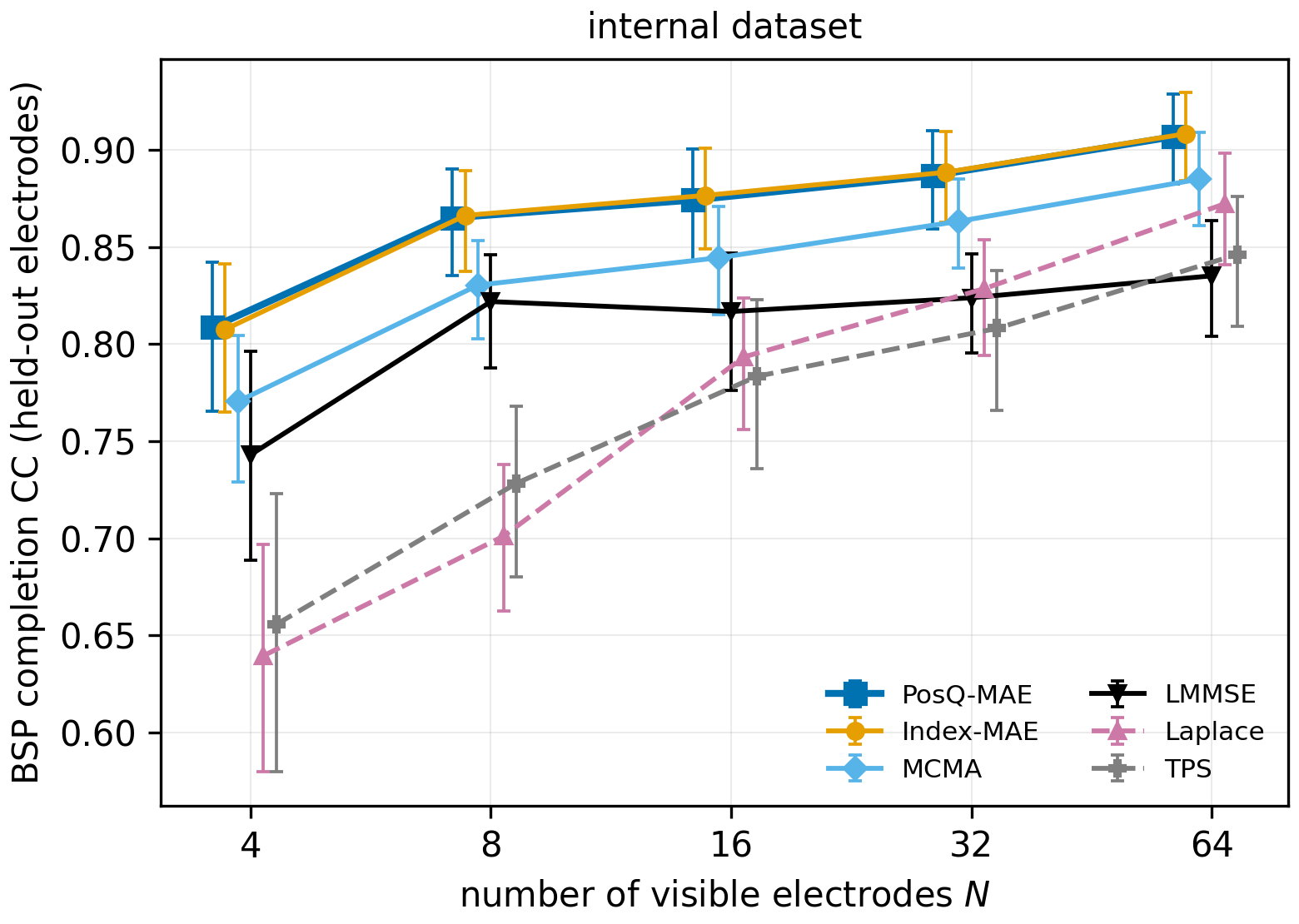}\\[2pt]
{\footnotesize (a) BSP CC --- internal}\end{minipage}\hfill
\begin{minipage}{0.48\linewidth}\centering
\includegraphics[width=\linewidth]{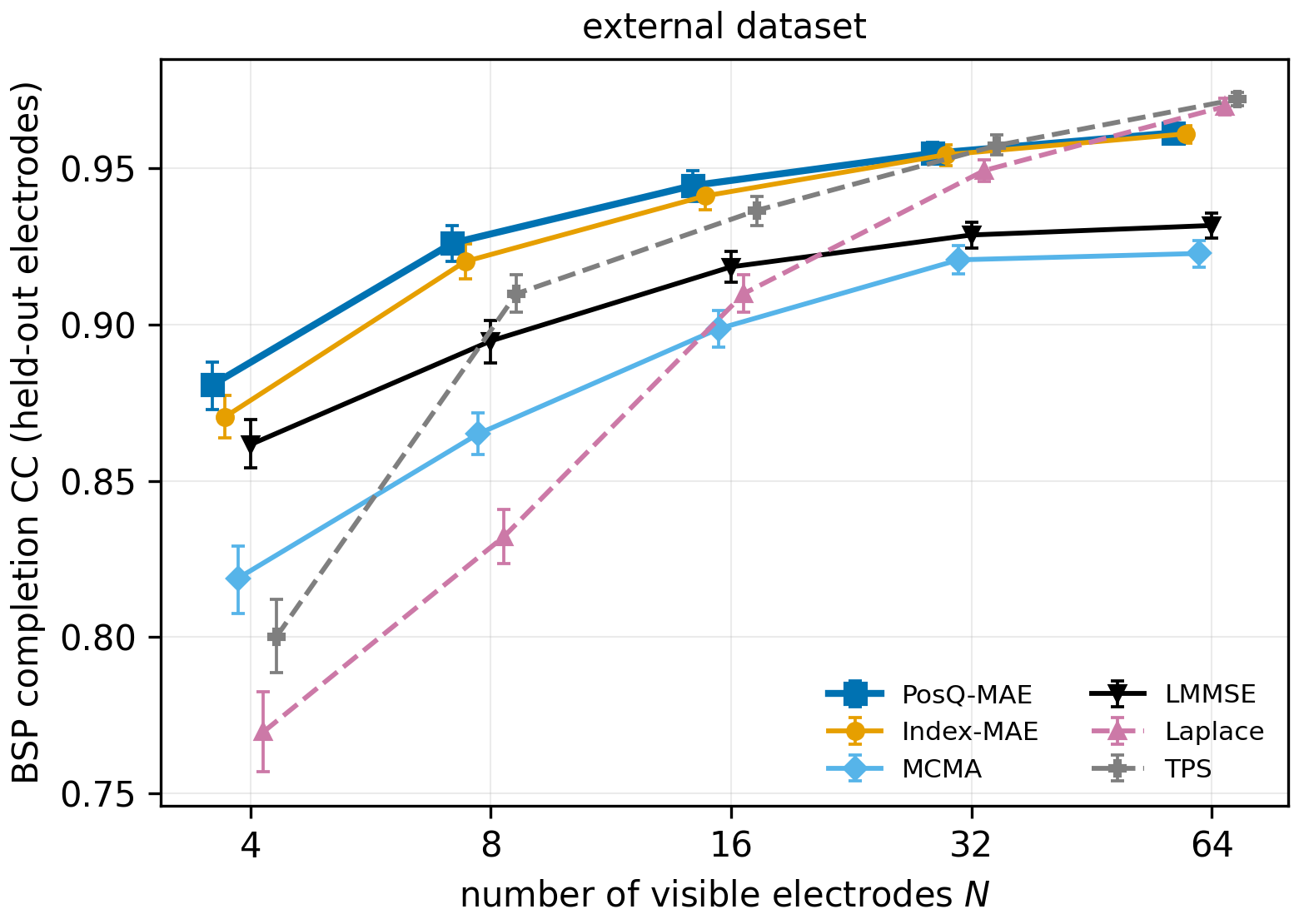}\\[2pt]
{\footnotesize (b) BSP CC --- external}\end{minipage}\\[6pt]
\begin{minipage}{0.48\linewidth}\centering
\includegraphics[width=\linewidth]{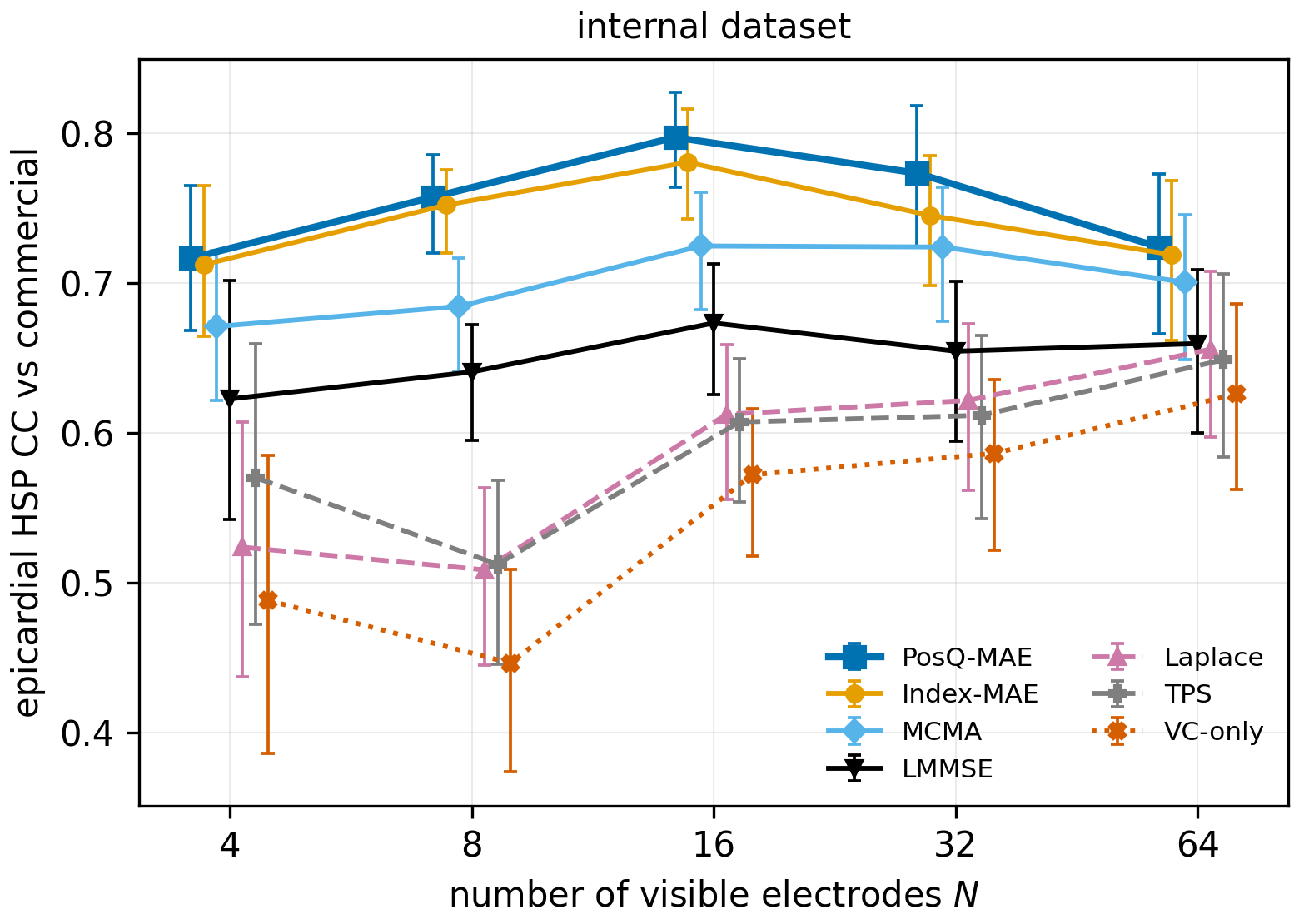}\\[2pt]
{\footnotesize (c) HSP CC --- internal}\end{minipage}\hfill
\begin{minipage}{0.48\linewidth}\centering
\includegraphics[width=\linewidth]{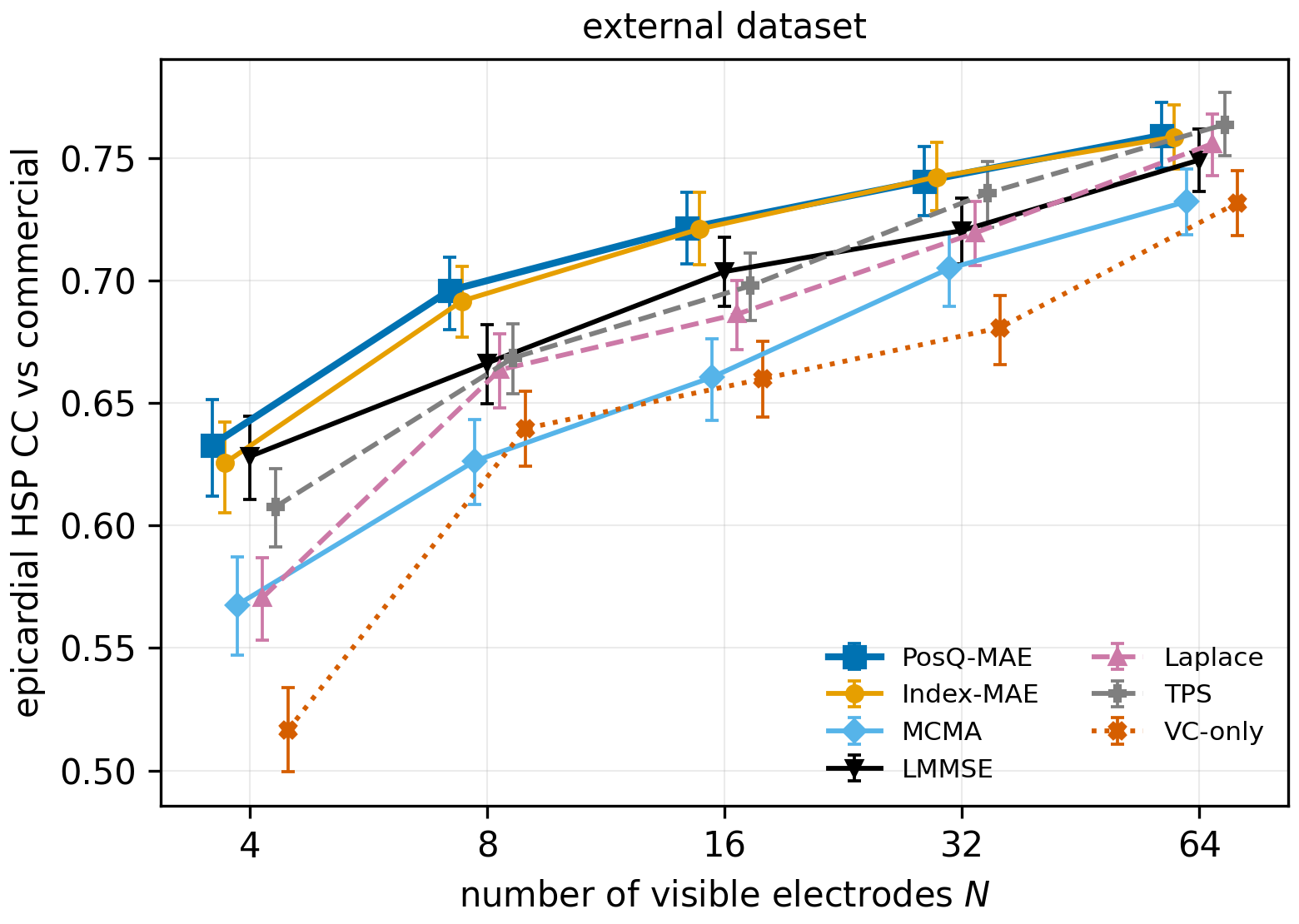}\\[2pt]
{\footnotesize (d) HSP CC --- external}\end{minipage}
\caption{Field-fidelity comparison of \emph{all} methods versus $N$ on the common doubling grid (fixed template layout;
mean--mean). (a,b) BSP completion CC on held-out electrodes for every completion method (the VC-only inverse completes
nothing and has no BSP curve). (c,d) Epicardial HSP CC vs.\ the commercial reference for every method. PosQ-MAE and
Index-MAE are within $0.03$ of each other on both fields at every $N$; the gain of PosQ-MAE appears in the
activation times, not in the field correlation. MCMA and the linear LMMSE (nearly flat internally) are lower. The
interpolations start lower and approach the learned methods as $N$ grows. The VC-only inverse has the lowest or
second-lowest HSP CC. Internally the HSP CC of the learned completions is highest at $N{=}16$ and decreases at larger
$N$, a pattern attributed to more measured channels entering the inverse unchanged (Supplementary Discussion). On the
external cohort, which has few missing channels, the CC of the interpolations increases with $N$, and TPS from
$N{=}32$ and Laplace at $N{=}64$ slightly exceed the learned methods on the body surface. At these $N$ the downstream
advantage of the learned completion is no longer present (Fig.~3 of the main text).}
\label{fig:fidelity}
\end{figure}

Supplementary Fig.~\ref{fig:fidelity} shows the body-surface and heart-surface fidelity of every compared method
versus $N$. The main text reports correlations. The corresponding mean absolute errors are provided in Supplementary
Data~1, and Supplementary Table~\ref{tab:scale-ratio} gives the scale ratio (the ratio of the Frobenius norms of the
recovered and the reference epicardial fields). On the body surface the MAE gives the same ordering as the
correlations. Internally PosQ-MAE and Index-MAE have the lowest error at every $N$ ($0.72\!\to\!0.39$ and
$0.73\!\to\!0.38$, in units of the per-recording scale $g$). MCMA and LMMSE have higher errors, and the error of LMMSE
remains at $0.56$--$0.63$ from $N{=}8$. The interpolations start at $1.01$--$1.22$ and reach $0.49$--$0.59$ at
$N{=}64$, where Laplacian interpolation ($0.49$) has a lower error than LMMSE ($0.56$). Externally PosQ-MAE has the
lowest error up to $N{=}16$, and TPS has a lower error than the learned methods from $N{=}32$. On the heart surface
the VC-only inverse shows the loss of amplitude described in the main text. Its scale ratio is only $0.01$--$0.02$ for
$N{\le}16$ and $0.2$--$0.4$ at $N{=}32$, and it reaches one only at $N{=}64$. Its HSP MAE is nearly constant
($0.46$--$0.47$ for $N{\le}16$ in both cohorts). This is expected when the recovered field is close to zero, because
the error then approaches the mean absolute amplitude of the reference. Every learned completion gives a scale ratio
of order one ($0.6$--$1.6$). The HSP MAE must be interpreted together with the scale ratio. The MFS inverse computed
from all valid electrodes has a larger amplitude than the commercial reference (scale ratio $1.65$ internally and
$1.32$ externally). Its HSP MAE ($0.650$ and $0.374$) is therefore higher than that of the learned completions
internally and within their range externally ($0.37$--$0.47$). Internally the HSP MAE of the completions increases
towards this value as $N$ grows and the assembled field approaches the measured one. The MAE against the commercial
reference thus combines accuracy with the amplitude difference between the two inverse solutions. For this reason the
main text uses the correlation and the activation and repolarisation times, and uses the MAE and the scale ratio only
to show the loss of amplitude of the VC-only inverse. The same results are obtained under the $k$-means layout
(Supplementary Data~1).

\begin{table}[h]
\centering
\caption{Scale ratio
$\lVert\phi^{\text{src}}\rVert_F/\lVert\phi^{\text{com}}\rVert_F$ of the
recovered epicardial potentials versus the number of visible electrodes
$N$ (cohort means; fixed template layout). The last row gives the value of the full-vest inverse.}
\label{tab:scale-ratio}
\footnotesize
\setlength{\tabcolsep}{4pt}
\begin{adjustbox}{max width=\linewidth}
\begin{tabular}{lcccccccc}
\toprule
 & \multicolumn{4}{c}{internal} & \multicolumn{4}{c}{external} \\
\cmidrule(lr){2-5}\cmidrule(lr){6-9}
$N$ & PosQ-MAE & Index-MAE & MCMA & VC-only & PosQ-MAE & Index-MAE & MCMA & VC-only \\
\midrule
4 & 0.81 & 0.93 & 0.62 & 0.009 & 0.93 & 0.99 & 0.79 & 0.008 \\
8 & 1.10 & 1.22 & 1.12 & 0.018 & 1.03 & 1.11 & 1.18 & 0.010 \\
16 & 1.26 & 1.25 & 1.07 & 0.024 & 1.19 & 1.21 & 1.03 & 0.019 \\
32 & 1.36 & 1.34 & 1.25 & 0.415 & 1.19 & 1.20 & 1.14 & 0.206 \\
64 & 1.55 & 1.53 & 1.35 & 1.159 & 1.29 & 1.27 & 1.17 & 0.970 \\
\midrule
full vest & \multicolumn{4}{c}{1.65} & \multicolumn{4}{c}{1.32} \\
\bottomrule
\end{tabular}
\end{adjustbox}
\end{table}

\section{Simulated data: cohort and experiments}
\label{supp:sim}
The simulator, the training protocols and the evaluation against the ground truth are described in the Supplementary
Methods. Supplementary Fig.~\ref{fig:sim-example} compares a simulated and a clinical recording on the same patient
geometry, and Supplementary Table~\ref{tab:sim-stats} lists the composition of the simulated cohort. The missing ratio
found by the detector on the simulated recordings ($0.29$--$0.32$) is slightly higher than that of the internal
clinical recordings ($0.19$--$0.28$). Every result below refers to the fixed template layout. The $k$-means layout
gives the same results (Supplementary Data~1).

\begin{figure}[t]
\centering
\begin{minipage}{0.48\linewidth}\centering
\includegraphics[width=\linewidth]{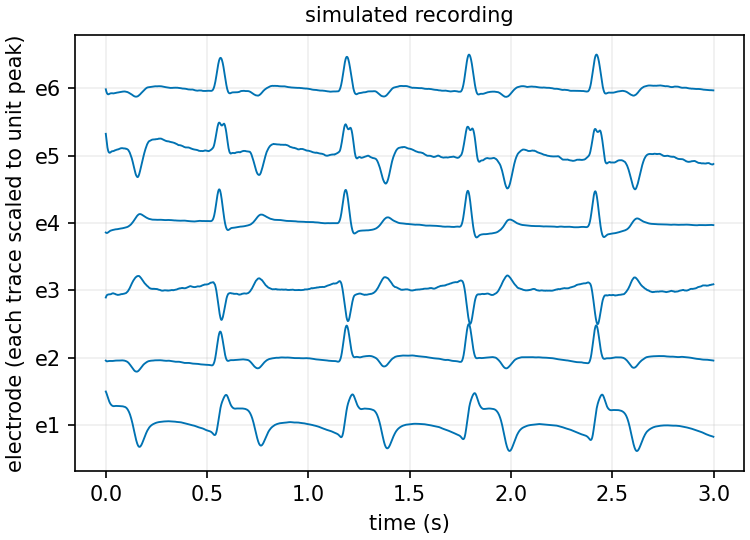}\\[2pt]
{\footnotesize (a) simulated}\end{minipage}\hfill
\begin{minipage}{0.48\linewidth}\centering
\includegraphics[width=\linewidth]{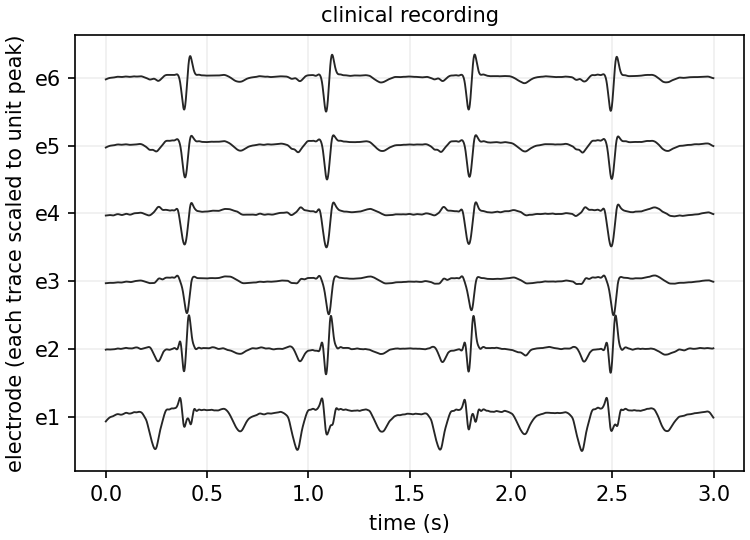}\\[2pt]
{\footnotesize (b) clinical}\end{minipage}
\caption{A simulated sinus-like recording (a) and a clinical
recording (b) on the geometry of the same external patient: preprocessed
signals of the same six electrodes spread over the torso ($3$-s excerpt;
each trace scaled to unit peak for display). The simulated signals
reproduce the QRS and T-wave morphology of body-surface recordings but
contain no P waves, and their T waves tend to be larger relative to the
QRS complex.}
\label{fig:sim-example}
\end{figure}

\begin{table}[h]
\centering
\caption{Composition of the simulated cohort. Scenario types are given as
percentages of the recordings; the activation duration is the range of the
epicardial activation times of a beat; the missing ratio and the number of
valid electrodes are those found by the missing-channel detector (Supplementary Methods).}
\label{tab:sim-stats}
\small
\begin{adjustbox}{max width=\linewidth}
\begin{tabular}{lccc}
\toprule
 & Training & Validation & Test \\
\midrule
Patient geometries & 48 & 5 & 11 internal + 39 external \\
Simulated recordings & 1024 & 120 & 408 \\
Sinus-like (\%) & 34 & 37 & 31 \\
Single-site paced (\%) & 29 & 28 & 28 \\
LBBB-like (\%) & 9 & 10 & 12 \\
RBBB-like (\%) & 7 & 8 & 10 \\
Two ectopic origins (\%) & 11 & 8 & 10 \\
Fast ectopic (VT-like) (\%) & 10 & 9 & 8 \\
With scar (\%) & 24 & 23 & 29 \\
With non-excitable core (\%) & 15 & 14 & 17 \\
Cycle length, ms (median) & 711 & 713 & 710 \\
Epicardial activation duration, ms (median, IQR) & 143 (97--183) & 142 (97--183) & 142 (99--180) \\
Missing ratio (detector) & 0.324 & 0.292 & 0.318 \\
Valid electrodes (range) & 56--245 & 85--236 & 47--239 \\
\bottomrule
\end{tabular}
\end{adjustbox}
\end{table}

\subsection{Comparisons}
\label{supp:sim-results}
\paragraph{Clinical test sets.} Supplementary Table~\ref{tab:sim-domain} gives the accuracy of the four models on the
clinical test sets. The simulated-only model transfers only partly. Its BSP CC is $0.796/0.848$ (internal/external)
against $0.874/0.944$ for the clinical-only model, and its AT MAE is $18.27/12.74$\,ms (paired $+3.68/+2.39$\,ms
against the clinical-only model, $P<10^{-3}$). In activation it is less accurate than Laplacian and TPS interpolation
on both cohorts. It is more accurate than the VC-only inverse internally ($19.77$\,ms; paired $-1.04$\,ms,
$P{=}0.019$) and slightly less accurate externally ($+0.32$\,ms, $P<10^{-2}$). In repolarisation it keeps the internal
advantage discussed in the main text. Its RT MAE of $35.6$\,ms is below that of the VC-only inverse ($44.8$\,ms), of
the interpolations ($42.3$--$43.9$\,ms) and of the full-vest inverse ($38.5$\,ms), although it is $6.62$\,ms (paired)
above that of the clinical-only model. Pre-training on the simulated recordings followed by clinical training, and
joint training, give an accuracy close to that of the clinical-only model on both cohorts. The paired AT and RT
differences are within $\pm0.34$\,ms and of both signs, which is of the order of the variation between deployment
seeds in \ref{supp:robust}.

\begin{table}[h]
\centering
\caption{Training data versus accuracy on the clinical test sets
($N{=}16$, fixed-template protocol; BSP CC on the held-out electrodes; AT and RT MAE in ms against
the commercial reference, mean--mean). $\Delta$ is the median paired
difference to the clinical-only model (negative = better), with a Wilcoxon
signed-rank test; $^{*}P<0.05$, $^{**}P<10^{-2}$, $^{***}P<10^{-3}$, ns =
not significant.}
\label{tab:sim-domain}
\footnotesize
\setlength{\tabcolsep}{3.4pt}
\begin{adjustbox}{max width=\linewidth}
\begin{tabular}{lcccccccccc}
\toprule
 & \multicolumn{5}{c}{internal} & \multicolumn{5}{c}{external} \\
\cmidrule(lr){2-6}\cmidrule(lr){7-11}
Training data & BSP CC & AT & $\Delta$AT & RT & $\Delta$RT & BSP CC & AT & $\Delta$AT & RT & $\Delta$RT \\
\midrule
Clinical only & 0.874 & 13.15 & -- & 27.02 & -- & 0.944 & 9.14 & -- & 20.21 & -- \\
Simulated only & 0.796 & 18.27 & $+3.68$$^{***}$ & 35.55 & $+6.62$$^{***}$ & 0.848 & 12.74 & $+2.39$$^{***}$ & 24.48 & $+1.53$$^{***}$ \\
Simulated $\to$ clinical & 0.874 & 12.85 & $-0.25$$^{**}$ & 28.72 & $+0.27$$^{*}$ & 0.942 & 9.19 & $+0.04$$^{\mathrm{ns}}$ & 20.55 & $+0.23$$^{\mathrm{ns}}$ \\
Simulated + clinical & 0.873 & 12.95 & $-0.08$$^{\mathrm{ns}}$ & 27.14 & $-0.34$$^{\mathrm{ns}}$ & 0.944 & 9.32 & $+0.10$$^{**}$ & 19.94 & $-0.07$$^{\mathrm{ns}}$ \\
\bottomrule
\end{tabular}
\end{adjustbox}
\end{table}

\paragraph{Simulated test set with ground truth.} Supplementary Table~\ref{tab:sim-gt} scores the same sources against
the true epicardial activation and repolarisation times of the $408$ simulated test recordings. The inverse from all
valid electrodes has an AT MAE of $15.81$\,ms, which is the error of the inverse itself. The VC-only inverse has
$19.84$\,ms. The $16$-electrode completion has $17.92$\,ms with the clinical-only model (paired $-1.75$\,ms against
the VC-only inverse and $+1.36$\,ms against the full vest, both $P<10^{-3}$). It has $16.49$--$16.53$\,ms with the
simulated-only and the jointly trained models, which were both trained on simulated recordings (within
$0.36$--$0.43$\,ms of the full vest in the paired comparison). The results for repolarisation are similar ($28.64$\,ms
for the full vest, $32.25$\,ms for the VC-only inverse and $29.73$--$31.20$\,ms for the completions, on the $344$
recordings with at least three ground-truth T-gated vertices). The ordering full vest $<$ completion $<$ VC-only
inverse applies to each of the six scenario types (Supplementary Table~\ref{tab:sim-kinds}). The error is lowest for
sinus-like activation and highest for paced activation. The loss of accuracy between the two domains is asymmetric.
The clinical-only model loses less on simulated recordings (BSP CC $0.865$ against $0.910$ for the simulated-only
model) than the simulated-only model loses on clinical ones. After clinical training, the accuracy of the pre-trained
model on the simulated recordings is close to that of the clinical-only model ($17.67$\,ms). The jointly trained model
is the only one that is accurate in both domains.

\begin{table}[h]
\centering
\caption{Accuracy against the ground truth on the simulated test set
($408$ recordings, RT and ARI on the $344$ whose ground-truth T gate holds at least three vertices; $N{=}16$, fixed-template protocol; cohort means). BSP CC: on the held-out
electrodes, against the simulated noisy signal and against the noise-free
field (clean). AT, RT and ARI: MAE in ms against the markers of the true
epicardial potentials on the ground-truth-gated vertices. HSP CC: against
the true epicardial potentials.}
\label{tab:sim-gt}
\footnotesize
\begin{adjustbox}{max width=\linewidth}
\begin{tabular}{lcccccc}
\toprule
Source of the body-surface field & BSP CC & BSP CC (clean) & AT & RT & ARI & HSP CC \\
\midrule
All valid electrodes (full vest) & -- & -- & 15.81 & 28.64 & 33.55 & 0.622 \\
$16$ electrodes, no completion (VC-only) & -- & -- & 19.84 & 32.25 & 37.04 & 0.489 \\
\midrule
\multicolumn{7}{l}{\emph{$16$ electrodes completed by a model trained on}} \\
Clinical only & 0.865 & 0.877 & 17.92 & 30.97 & 36.92 & 0.563 \\
Simulated only & 0.910 & 0.932 & 16.49 & 29.73 & 34.82 & 0.599 \\
Simulated $\to$ clinical & 0.872 & 0.888 & 17.67 & 31.20 & 36.66 & 0.572 \\
Simulated + clinical & 0.909 & 0.931 & 16.53 & 30.26 & 35.27 & 0.598 \\
\bottomrule
\end{tabular}
\end{adjustbox}
\end{table}

\begin{table}[h]
\centering
\caption{AT MAE (ms) against the ground truth by scenario type (simulated
test set, fixed-template protocol; clinical-only model for PosQ-MAE).}
\label{tab:sim-kinds}
\footnotesize
\begin{adjustbox}{max width=\linewidth}
\begin{tabular}{lcccc}
\toprule
Scenario type & Recordings & All valid electrodes & PosQ-MAE ($N{=}16$) & VC-only ($N{=}16$) \\
\midrule
Sinus-like & 126 & 9.1 & 10.4 & 11.5 \\
Single-site paced & 116 & 20.6 & 23.4 & 26.4 \\
LBBB-like & 49 & 19.4 & 22.8 & 24.2 \\
RBBB-like & 42 & 17.3 & 19.0 & 20.6 \\
Two ectopic origins & 41 & 16.5 & 18.0 & 20.2 \\
Fast ectopic (VT-like) & 34 & 16.4 & 18.6 & 20.5 \\
\bottomrule
\end{tabular}
\end{adjustbox}
\end{table}

\begin{figure}[t]
\centering
\begin{minipage}{0.48\linewidth}\centering
\includegraphics[width=\linewidth]{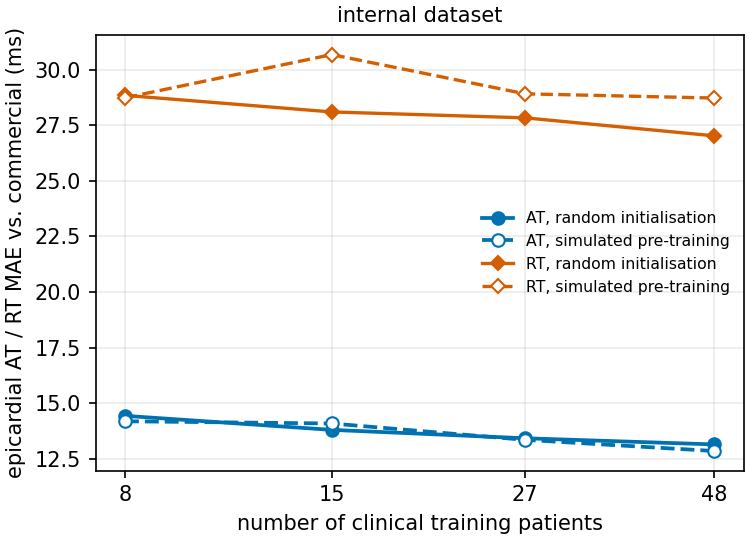}\\[2pt]
{\footnotesize (a) internal dataset}\end{minipage}\hfill
\begin{minipage}{0.48\linewidth}\centering
\includegraphics[width=\linewidth]{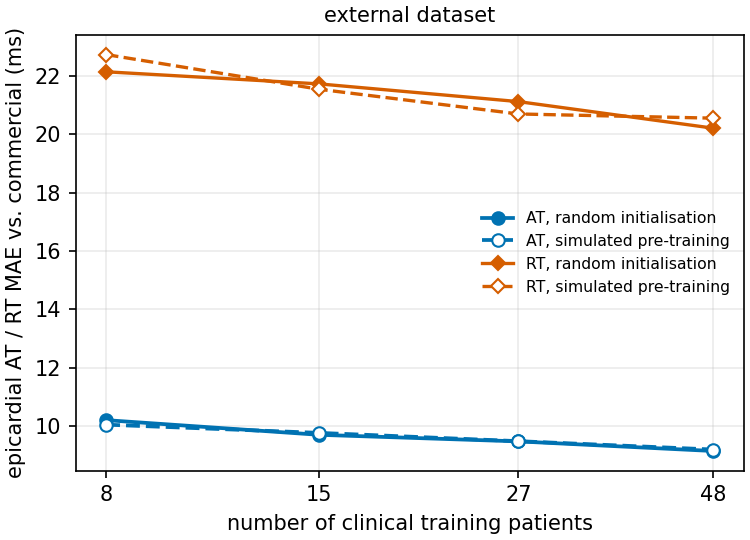}\\[2pt]
{\footnotesize (b) external dataset}\end{minipage}
\caption{Learning curves with and without simulated
pre-training: AT and RT MAE of PosQ-MAE at $N{=}16$ (mean--mean against the
commercial reference, fixed-template protocol) versus the number of
clinical training patients (log axis). Pre-training makes no consistent
difference at any training-set size.}
\label{fig:sim-pretrain}
\end{figure}

\paragraph{Small training sets.} Supplementary Fig.~\ref{fig:sim-pretrain} compares simulated pre-training with random
initialisation for $8$, $15$, $27$ and $48$ clinical training patients (paired statistics in Supplementary Data~1).
Pre-training changes the accuracy only slightly at every training-set size. With $8$ patients the error of the
pre-trained model is lower by $0.12/0.16$\,ms in AT (median paired difference; $P{=}0.14$ and $P<10^{-2}$). On the
learning curve of the randomly initialised models, this corresponds to about two additional patients. With $15$
patients the pre-trained model is slightly less accurate internally ($+0.13$\,ms AT, $P<0.05$), and with $27$ patients
slightly more accurate ($-0.18$\,ms AT internally, $P<0.05$). With all $48$ patients the differences are those of
Supplementary Table~\ref{tab:sim-domain}. In contrast, convergence is faster at every training-set size. The
validation error is within $2\%$ of the optimum of the randomly initialised run after $20$, $20$, $60$ and $160$
epochs instead of $160$, $260$, $320$ and $360$, and the selected checkpoint is earlier ($200$--$620$ instead of
$300$--$780$ epochs).

\paragraph{Added noise against the ground truth.} To test the denoising hypothesis against a known ground truth,
channel-independent white noise at $20$, $10$ and $5$\,dB (as in \ref{supp:sensitivity}) was added to every active
channel of the $408$ simulated test recordings. The raw full-vest inverse, the $16$-electrode completion and the
cross-completion of the two halves of the vest were scored against the true epicardial markers (Supplementary
Table~\ref{tab:review2-simnoise}). In activation, the error of the full-vest inverse increases from $15.8$ to
$17.8$\,ms at $5$\,dB, whereas the errors of the completion ($17.9\to18.2$\,ms) and of the cross-completion
($17.8\to17.7$\,ms) change little. At $5$\,dB the completion therefore does not differ significantly from the full
vest ($+0.4$\,ms), and the cross-completion is $0.1$\,ms more accurate ($P<0.05$), as $J$-invariant denoising
predicts. In repolarisation, the full-vest inverse is not affected at any level ($28.4$--$28.6$\,ms), and the
completion and the cross-completion remain $1.7$--$3.5$\,ms less accurate. The repolarisation advantage seen on the
internal clinical cohort therefore does not appear with channel-independent noise at any of the tested levels. The
correlation of the completed field with the clean body-surface field at the held-out electrodes decreases from $0.88$
to $0.82$ at $5$\,dB.

\begin{table}[htp]
\centering
\caption{Simulated test cohort ($408$ recordings; RT on the $344$ whose ground-truth T gate holds at least three vertices)
scored against the true epicardial markers under channel-independent white noise added to every active channel: cohort
mean MAE (ms) of the raw full-vest inverse, the cross-completion of the two halves of the vest, the $16$-electrode
completion (fixed template layout) and the VC-only inverse. In parentheses: the mean paired difference from the
full-vest inverse at the same noise level (two-sided Wilcoxon signed-rank test).}
\label{tab:review2-simnoise}
\scriptsize
\begin{adjustbox}{max width=\linewidth}
\begin{tabular}{lcccccccc}
\toprule
 & \multicolumn{4}{c}{AT MAE vs.\ ground truth (ms)} & \multicolumn{4}{c}{RT MAE vs.\ ground truth (ms)} \\
\cmidrule(lr){2-5}\cmidrule(lr){6-9}
Added noise & full vest & cross-completion & PosQ-MAE $16$ & VC-only $16$ & full vest & cross-completion & PosQ-MAE $16$ & VC-only $16$ \\
\midrule
none & 15.8 & 17.8 ($+1.95^{***}$) & 17.9 ($+2.11^{***}$) & 19.8 ($+4.03^{***}$) & 28.6 & 31.9 ($+3.28^{***}$) & 31.0 ($+2.33^{***}$) & 32.2 ($+3.61^{***}$) \\
white, 20 dB & 15.8 & 17.8 ($+1.91^{***}$) & 17.8 ($+1.99^{***}$) & 20.0 ($+4.18^{***}$) & 28.4 & 31.9 ($+3.53^{***}$) & 31.1 ($+2.71^{***}$) & 32.0 ($+3.63^{***}$) \\
white, 10 dB & 16.6 & 17.6 ($+1.08^{***}$) & 17.9 ($+1.36^{***}$) & 21.9 ($+5.37^{***}$) & 28.4 & 30.6 ($+2.20^{**}$) & 30.7 ($+2.25^{***}$) & 31.5 ($+3.09^{***}$) \\
white, 5 dB & 17.8 & 17.7 ($-0.12^{*}$) & 18.2 ($+0.40^{\mathrm{ns}}$) & 25.4 ($+7.57^{***}$) & 28.4 & 30.1 ($+1.70^{**}$) & 30.1 ($+1.69^{***}$) & 37.7 ($+9.22^{***}$) \\
\bottomrule
\end{tabular}
\end{adjustbox}
\end{table}

\section{Spatial error structure and wavefront organisation}
\label{supp:spatial}
\begin{figure}[tp]
\centering
\begin{minipage}{0.48\linewidth}\centering
\includegraphics[width=\linewidth]{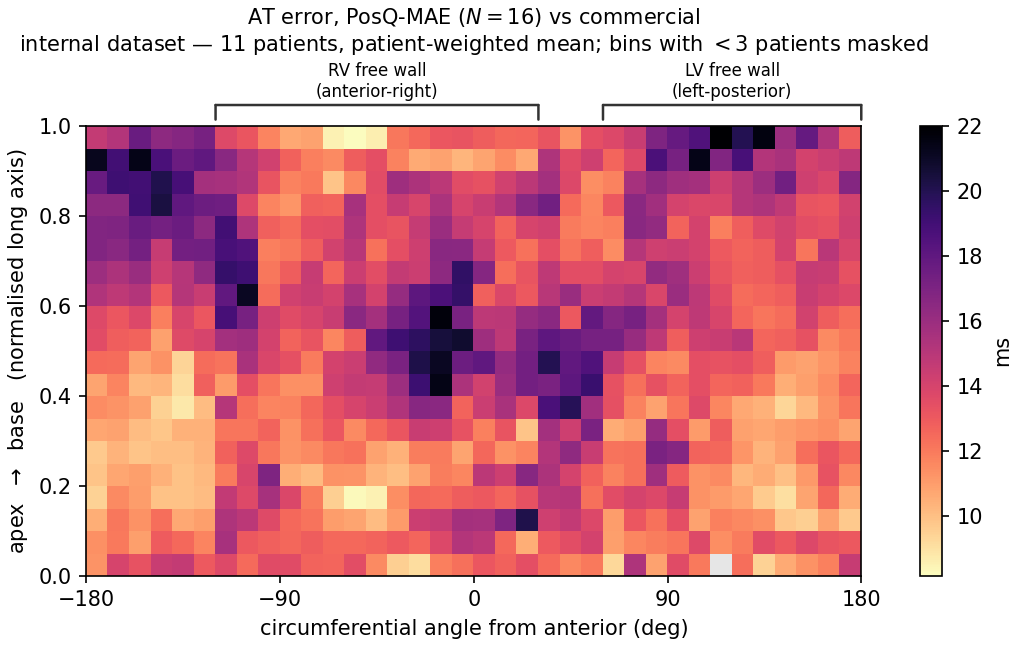}\\[2pt]
{\footnotesize (a) AT error --- internal}\end{minipage}\hfill
\begin{minipage}{0.48\linewidth}\centering
\includegraphics[width=\linewidth]{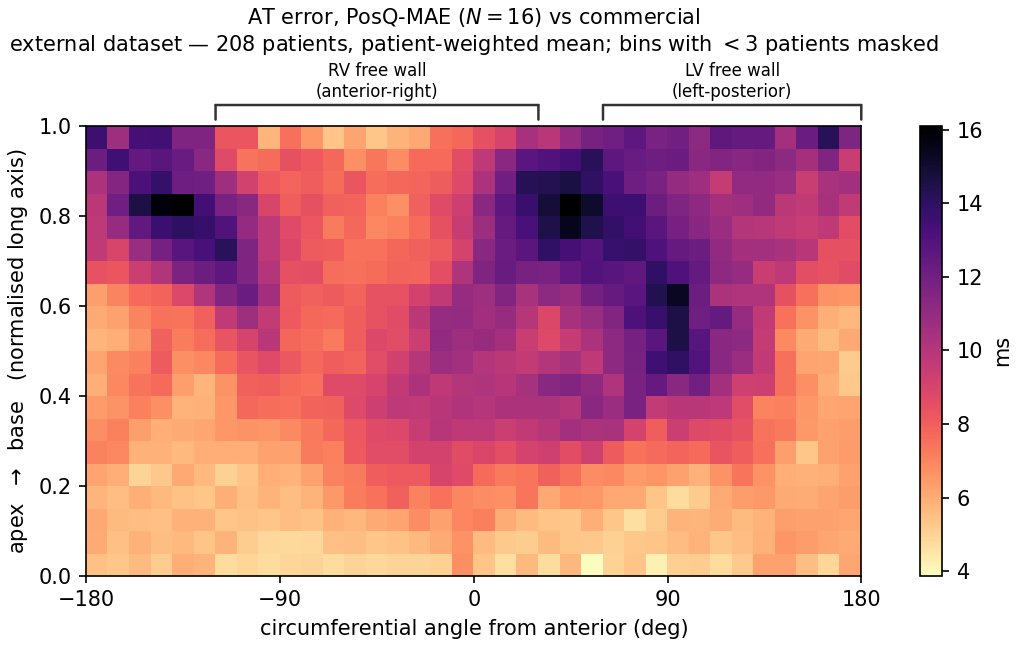}\\[2pt]
{\footnotesize (b) AT error --- external}\end{minipage}\\[6pt]
\begin{minipage}{0.48\linewidth}\centering
\includegraphics[width=\linewidth]{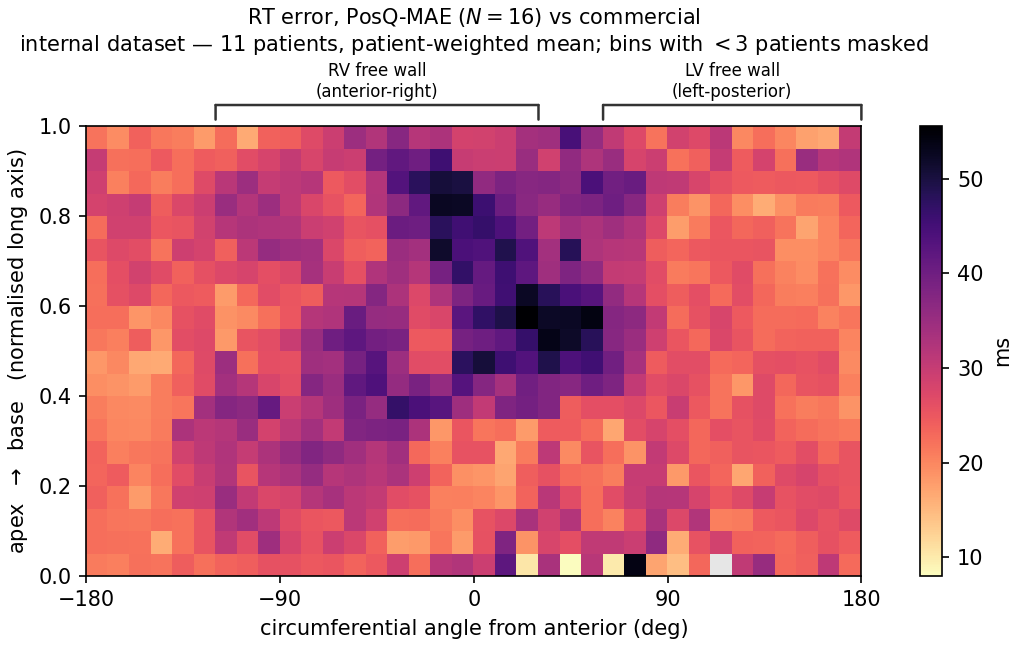}\\[2pt]
{\footnotesize (c) RT error --- internal}\end{minipage}\hfill
\begin{minipage}{0.48\linewidth}\centering
\includegraphics[width=\linewidth]{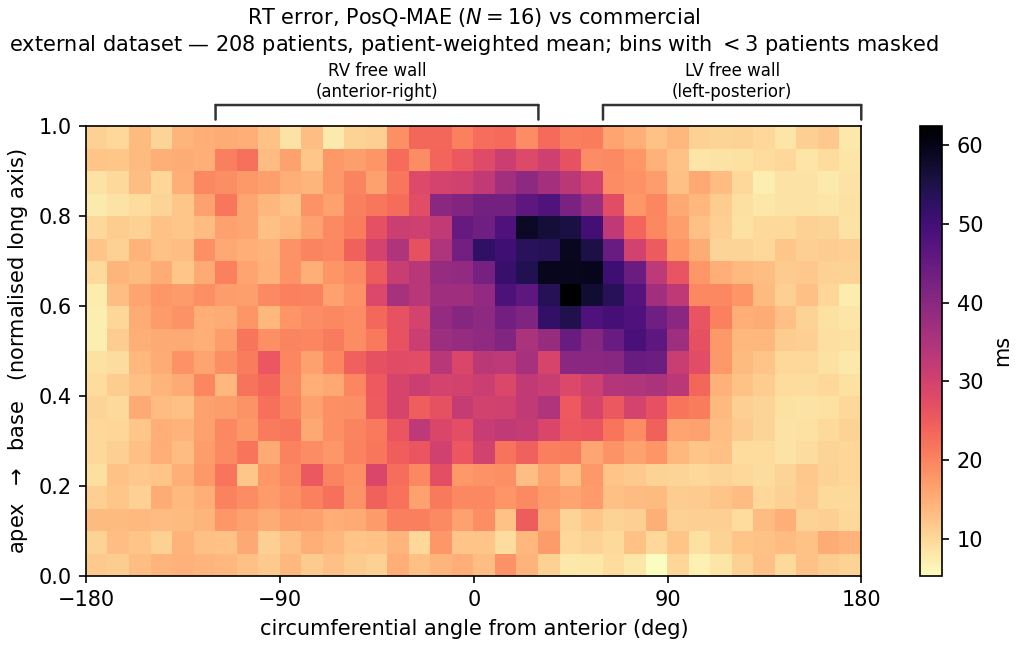}\\[2pt]
{\footnotesize (d) RT error --- external}\end{minipage}
\caption{Cohort-level spatial distribution of the AT (top) and RT (bottom) error of PosQ-MAE (vs.\ the commercial reference) on
the internal (left) and external (right) datasets, in patient-independent epicardial coordinates (circumferential
angle from anterior $\times$ normalised apex-to-base position; the brackets above each map mark the approximate right-
and left-ventricular free-wall sectors; mean aggregation at every level: per-recording binned mean, then recording
$\to$ patient $\to$ cohort means). The apico-basal error gradient (lowest error at the apex) is present externally for
both measures and weaker internally, where the AT error is nearly flat and the RT error increases towards
mid-ventricle and base. The two cohorts share the direction of the regional pattern but not its magnitude.}
\label{fig:spatial}
\end{figure}

\paragraph{Regional sensitivity.} When the per-vertex errors are mapped into the patient-independent epicardial
coordinate system of the Supplementary Methods, the error of the completion is not spatially uniform (Supplementary
Fig.~\ref{fig:spatial}). In both cohorts the error is lowest at the apex. Externally the errors show an apico-basal
gradient (AT $6.4$\,ms over the apical third against $10.6$\,ms over the basal third; RT $15.2$ against $20.9$\,ms,
with the largest RT errors at mid-ventricular level, $23.9$\,ms). Internally the AT pattern is flatter ($12.3$ against
$14.7$\,ms), and the RT error again increases from the apex ($26.0$\,ms) towards mid-ventricle and base
($30.5$/$30.0$\,ms). The gradient thus has the same direction in both cohorts but is weaker on the internal cohort,
which may be related to its higher and spatially structured rate of missing electrodes.

\begin{figure}[tp]
\centering
\begin{minipage}{0.48\linewidth}\centering
\includegraphics[width=\linewidth]{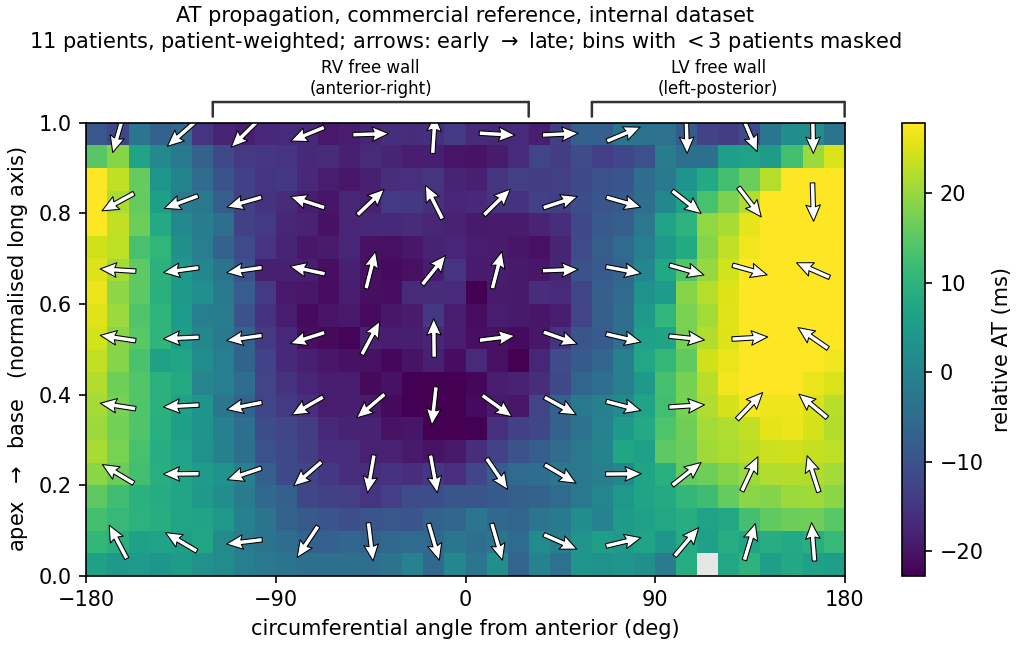}\\[2pt]
{\footnotesize (a) commercial reference --- internal}\end{minipage}\hfill
\begin{minipage}{0.48\linewidth}\centering
\includegraphics[width=\linewidth]{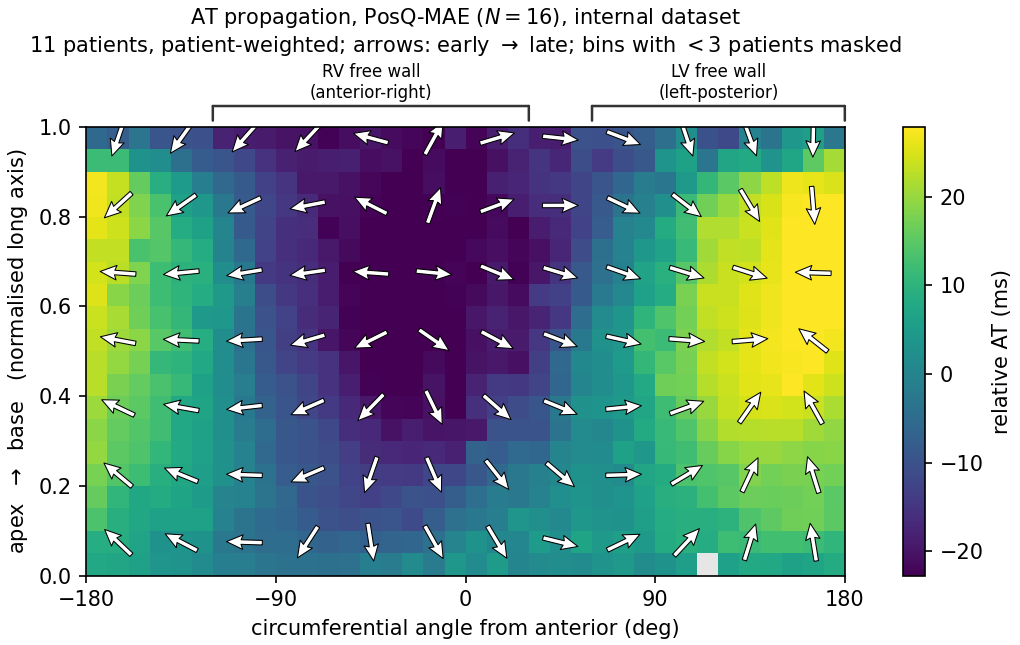}\\[2pt]
{\footnotesize (b) PosQ-MAE ($N{=}16$) --- internal}\end{minipage}\\[6pt]
\begin{minipage}{0.48\linewidth}\centering
\includegraphics[width=\linewidth]{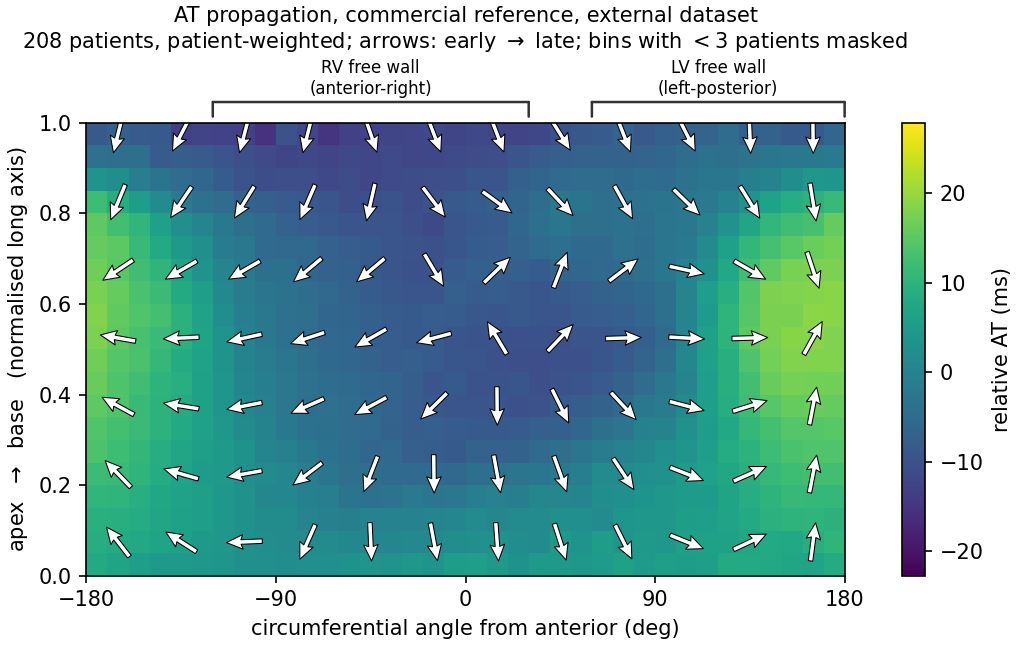}\\[2pt]
{\footnotesize (c) commercial reference --- external}\end{minipage}\hfill
\begin{minipage}{0.48\linewidth}\centering
\includegraphics[width=\linewidth]{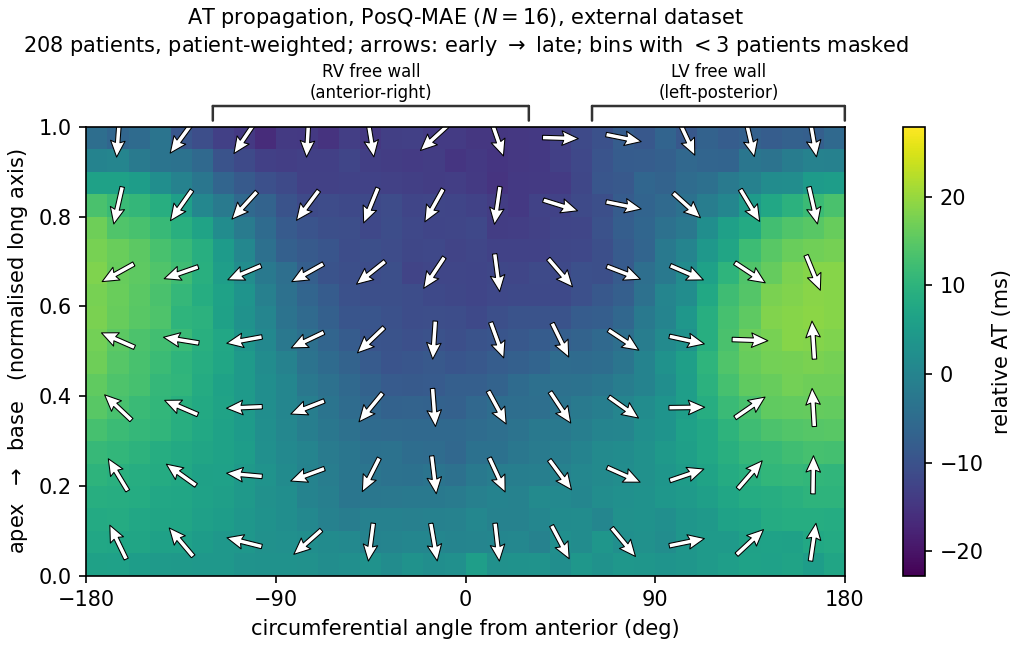}\\[2pt]
{\footnotesize (d) PosQ-MAE ($N{=}16$) --- external}\end{minipage}
\caption{Cohort-mean activation sequences of the commercial reference
(left) and PosQ-MAE (right) on the internal (top) and external (bottom)
datasets: per-recording AT referred to its own spatial mean (relative
timing, ms), binned in patient-independent epicardial coordinates and
averaged recording $\to$ patient $\to$ cohort; arrows point along the
local timing gradient, i.e.\ in the propagation direction (early $\to$
late); the brackets above each map mark the approximate
right- and left-ventricular free-wall sectors (Supplementary Methods).
PosQ-MAE reproduces the activation origin (anterior right ventricle), late
region (posterior left ventricle) and apico-basal component of the
reference in both cohorts (pattern correlation $0.97$ internally, $0.95$
externally).}
\label{fig:prop-at}
\end{figure}

\paragraph{Wavefront organisation.} In both cohorts the commercial reference shows a single dominant activation origin
on the anterior wall of the right ventricle ($\theta\approx-20^\circ$, at mid-to-basal height). Activation spreads
circumferentially towards a late region on the posterior wall of the left ventricle ($\theta\approx156^\circ$
internally and $171^\circ$ externally). This is the classic epicardial sequence, with right-ventricular breakthrough
first and the posterolateral left ventricle last. The apico-basal component is small: the basal third activates
$5$--$7$\,ms before the apical third (Supplementary Fig.~\ref{fig:prop-at}a,c). This right-to-left sequence is
consistent with the composition of the two cohorts. The internal test recordings come from heart-failure patients,
most of them with left bundle-branch block, in whom the left ventricle is activated late from the right. The external
recordings come from patients with hypertrophic cardiomyopathy, in whom intrinsic conduction also produces a
right-ventricular breakthrough followed by late posterolateral left-ventricular activation. The cohort-mean maps thus
describe the dominant activation pattern of each cohort and not individual paced beats. PosQ-MAE reproduces this
organisation from $16$ electrodes. Its late-activating region centroid is within $2^\circ$ of the reference in both
cohorts. Its early-activating centroid is within $2^\circ$ internally ($-23^\circ$ vs.\ $-21^\circ$) and $14^\circ$
externally ($-9^\circ$ vs.\ $-23^\circ$, both on the anterior right ventricle). Its apico-basal component is similar
to that of the reference ($-6.3$ vs.\ $-5.0$\,ms internally, $-8.0$ vs.\ $-7.1$\,ms externally). The spatial pattern
correlation between the PosQ-MAE and reference maps is $0.97$ internally and $0.95$ externally (Supplementary
Fig.~\ref{fig:prop-at}b,d).

\begin{figure}[tp]
\centering
\begin{minipage}{0.48\linewidth}\centering
\includegraphics[width=\linewidth]{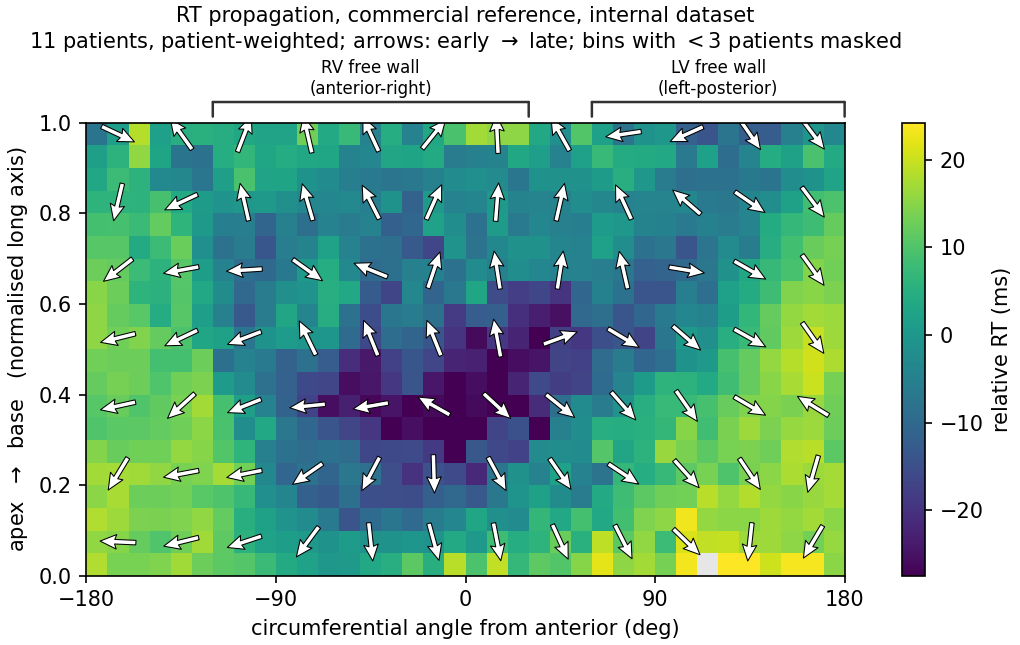}\\[2pt]
{\footnotesize (a) commercial reference --- internal}\end{minipage}\hfill
\begin{minipage}{0.48\linewidth}\centering
\includegraphics[width=\linewidth]{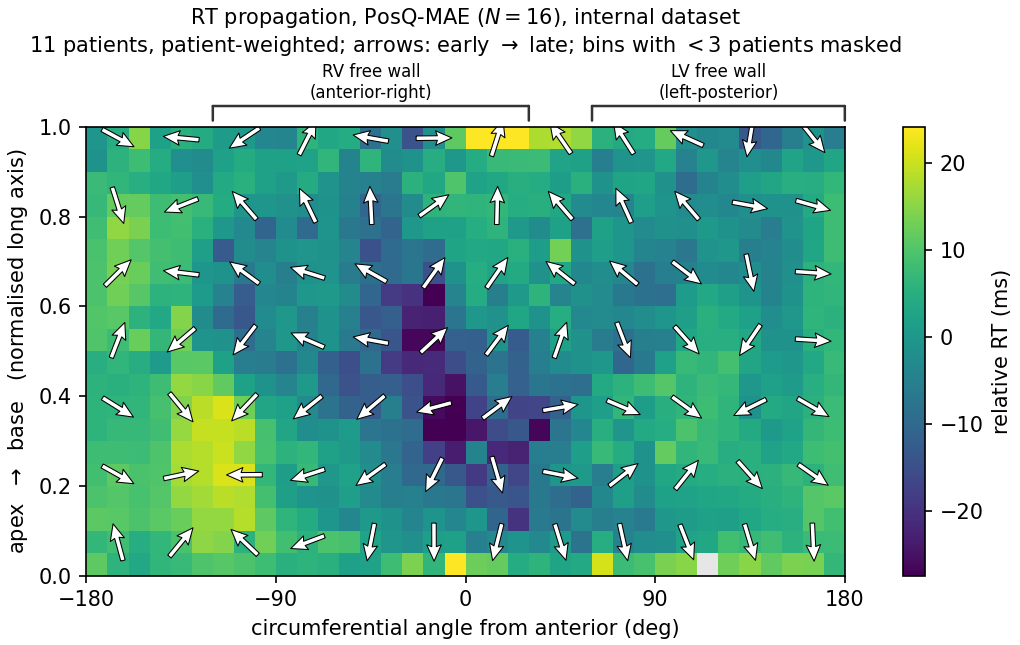}\\[2pt]
{\footnotesize (b) PosQ-MAE ($N{=}16$) --- internal}\end{minipage}\\[6pt]
\begin{minipage}{0.48\linewidth}\centering
\includegraphics[width=\linewidth]{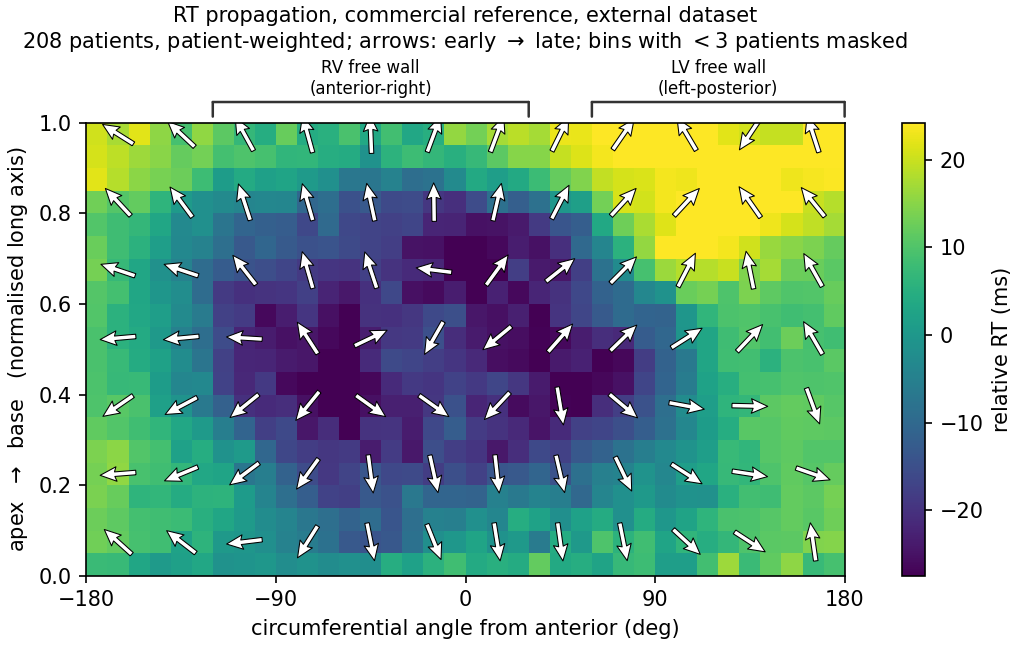}\\[2pt]
{\footnotesize (c) commercial reference --- external}\end{minipage}\hfill
\begin{minipage}{0.48\linewidth}\centering
\includegraphics[width=\linewidth]{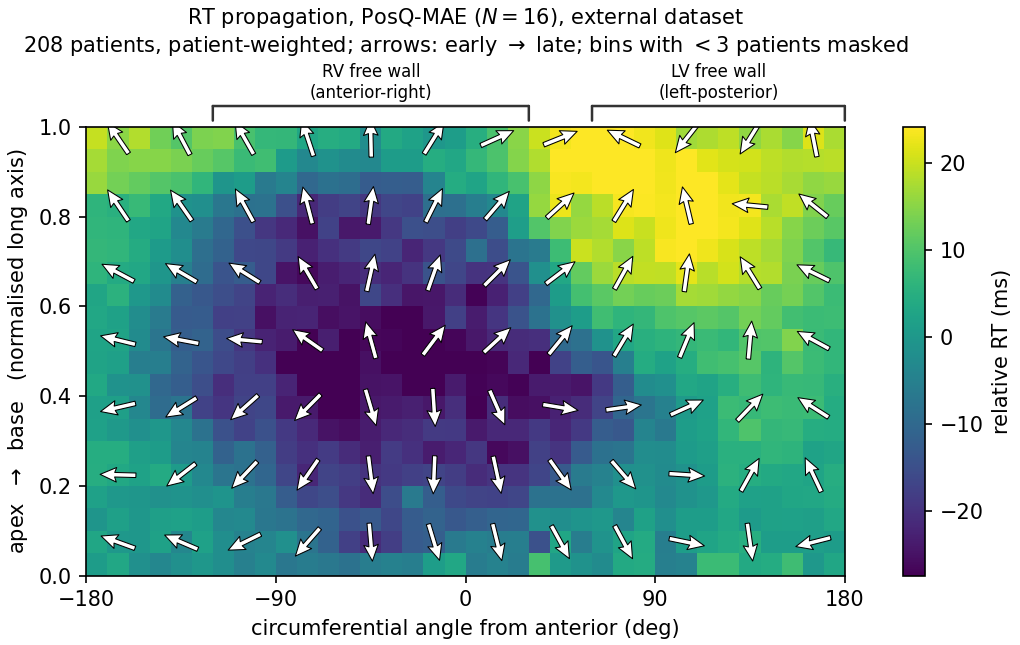}\\[2pt]
{\footnotesize (d) PosQ-MAE ($N{=}16$) --- external}\end{minipage}
\caption{As Supplementary Fig.~\ref{fig:prop-at}, for the repolarisation sequence (RT); ventricular sectors marked as in
Supplementary Fig.~\ref{fig:prop-at}. Repolarisation follows the activation sequence in both cohorts and does not
reverse it. Panel (b) has the lowest pattern correlation of the four propagation comparisons ($0.72$). The internal
reference RT pattern has a smaller spatial amplitude, only eleven patients contribute, and their latest-repolarising
regions are on different walls, so the cohort-mean late region is not well defined. At the patient level PosQ-MAE
places it within $45^\circ$ of the reference in $8$ of $11$ patients. Externally (d) the pattern correlation with the
reference is $0.87$.}
\label{fig:prop-rt}
\end{figure}

In both cohorts repolarisation follows the activation sequence and does not reverse it: the pattern correlation
between the AT map and the RT map of the reference is $+0.66$ internally and $+0.46$ externally (Supplementary
Fig.~\ref{fig:prop-rt}a,c). For the RT maps, the pattern correlation between PosQ-MAE and the reference is $0.87$
externally (early- and late-repolarising centroids within $24^\circ$ and $20^\circ$ in $\theta$ of the reference) but
only $0.72$ internally. Two circumstances limit the internal RT comparison. The internal reference RT pattern has a
smaller spatial amplitude (spatial standard deviation $12.0$\,ms, against $15.4$\,ms externally), and only eleven
patients contribute. The early-repolarising region agrees ($8^\circ$ apart), whereas the cohort-mean late-repolarising
region does not ($66^\circ$ apart). The latest-activating region is at the same wall in every internal patient
(circular SD of its position $22^\circ$). In contrast, the latest-repolarising region of the reference varies around
the circumference between patients (circular SD $97^\circ$). The cohort-mean late region therefore averages over
different walls and does not mark a common site. At the patient level the agreement is better. PosQ-MAE places the
late-repolarising region within $45^\circ$ of the reference in $8$ of $11$ patients (median $22^\circ$), with a median
per-patient pattern correlation of $0.75$. The two cohorts have the same wavefront organisation (early-activation
centroid of the reference at $\theta=-21^\circ$ internally and $-23^\circ$ externally; pattern correlation between the
reference maps of the two cohorts $0.87$ for AT and $0.57$ for RT). For activation, the agreement of the method with
its reference is similar in both cohorts.

\paragraph{Localisation of the earliest- and latest-activating regions.} Supplementary Table~\ref{tab:site-error}
lists the localisation measure (Supplementary Methods): medians over recordings and the patient-level paired tests.
The two full-vest inverse solutions, ours and that of the commercial system, place these regions $14$--$23$\,mm apart,
which sets the scale of this measure. The difference between the $16$-electrode completion and the full vest is small
relative to this scale on both cohorts. Internally the centroids of the completion are $2.1$\,mm further from
(earliest) and $2.9$\,mm closer to (latest) the reference than those of the full vest, and neither difference is
significant over the $11$ patients. Externally they are $0.8$ and $1.2$\,mm further ($P<0.02$). The centroids of the
VC-only inverse are $4$--$10$\,mm further from the reference than those of the completion on both cohorts and for both
regions ($P<10^{-3}$), and internally its total activation time deviates twice as much. The results under
patient-specific placement are similar. There, the latest-activating region of the completion is $2.3$\,mm closer to
the reference than that of the full vest internally ($9$ of $11$ patients, $P{=}0.04$; Supplementary Data~1).

\begin{table}[h]
\centering
\caption{Patient-level localisation measure under the fixed template layout
($N{=}16$; commercial reference, QRS-gated vertices). Earliest- and
latest-activation site: distance (mm) between the centroid of the earliest-
(latest-) activating $10\%$ of the gated vertices of a source and the
corresponding centroid of the commercial map; total activation time:
absolute difference (ms) of the $95$th$-$$5$th percentile range of the
activation times. Medians [interquartile range] over recordings, and the
patient-level paired difference PosQ-MAE $-$ alternative (median over patients,
number of patients in which PosQ-MAE is closer, Wilcoxon signed-rank over
patients; stars as in the Conventions).}
\label{tab:site-error}
\footnotesize
\setlength{\tabcolsep}{4pt}
\begin{adjustbox}{max width=\linewidth}
\begin{tabular}{llccccc}
\toprule
 & & \multicolumn{3}{c}{median [IQR] over recordings} & \multicolumn{2}{c}{paired, patient level (PosQ-MAE $-$ alt.)} \\
\cmidrule(lr){3-5}\cmidrule(lr){6-7}
Cohort & measure & PosQ-MAE ($N{=}16$) & full vest & VC-only & vs.\ full vest & vs.\ VC-only \\
\midrule
internal & earliest-activation site (mm) & 22.8 [12.9, 34.2] & 22.6 [13.3, 33.5] & 29.8 [20.5, 43.1] & $+2.1$ (5/11)$^{\mathrm{ns}}$ & $-7.7$ (11/11)$^{***}$ \\
internal & latest-activation site (mm) & 16.6 [10.6, 30.2] & 19.5 [10.9, 36.5] & 32.6 [19.1, 47.1] & $-2.9$ (8/11)$^{\mathrm{ns}}$ & $-10.3$ (11/11)$^{***}$ \\
internal & total activation time (ms) & 5.0 [2.0, 12.2] & 5.0 [2.0, 15.2] & 10.0 [3.0, 23.2] & $-1.8$ (8/11)$^{\mathrm{ns}}$ & $-6.6$ (9/11)$^{*}$ \\
\midrule
external & earliest-activation site (mm) & 18.2 [11.7, 25.4] & 15.8 [10.5, 23.9] & 22.6 [14.8, 31.2] & $+0.8$ (90/202)$^{*}$ & $-3.9$ (135/202)$^{***}$ \\
external & latest-activation site (mm) & 15.2 [8.7, 23.9] & 13.7 [7.9, 21.6] & 18.9 [11.5, 32.0] & $+1.2$ (84/202)$^{**}$ & $-3.7$ (133/202)$^{***}$ \\
external & total activation time (ms) & 3.0 [1.0, 6.0] & 2.0 [1.0, 5.0] & 3.0 [2.0, 8.0] & $+0.0$ (72/202)$^{**}$ & $+0.0$ (99/202)$^{**}$ \\
\bottomrule
\end{tabular}
\end{adjustbox}
\end{table}

\section{Architecture diagnostics, ablation and pilot study}
\label{supp:pilots}
Supplementary Table~\ref{tab:ablation-full} gives the complete ablation at $N{=}16$ under the fixed template layout,
from the baseline design (a masked autoencoder with a self-attention decoder over all $C\times T$ tokens) to the final
model. Every design decision was taken on the validation cohort. The test cohorts were used only for a pre-defined
check against the baseline design. The same ablation under the patient-specific $k$-means layout gives a similar
ranking (Supplementary Table~\ref{tab:pilots} and Supplementary Data~1).

\begin{table}[t]
\centering
\caption{Ablation study at $N{=}16$ under the fixed template layout (greedy training selection, one training seed). Validation
completion MAE (the model-selection metric); downstream AT/RT MAE and HSP CC on the test cohorts vs.\ the commercial
reference (mean over recordings); training time for $800$ epochs on one RTX 5000 Ada and inference time per $5$-s
recording. Every row changes one factor of the final configuration or, where marked, of the query decoder; the first
block traces the two architectural steps from the baseline self-attention design, and the last block repeats the
training-selection ablation with the final configuration. The two half-torso rows of that block are trained, validated
and tested with the $16$ electrodes confined to that half (half-torso template), so their columns are not comparable
with the other rows; the paired comparison with the full-torso-trained model on the same electrodes is given in
\ref{supp:robust}. The same ablation under patient-specific $k$-means placement gives a similar ranking
(Supplementary Table~\ref{tab:pilots} and Supplementary Data~1). Paired tests are reported in the text.}
\label{tab:ablation-full}
\footnotesize
\setlength{\tabcolsep}{4pt}
\begin{adjustbox}{max width=\linewidth}
\begin{tabular}{lccccccc}
\toprule
 & val MAE $\downarrow$ & \multicolumn{2}{c}{AT MAE (ms) $\downarrow$} & RT MAE $\downarrow$ & HSP CC $\uparrow$ & train & infer \\
\cmidrule(lr){3-4}
Variant & & int. & ext. & int. & int. & (h) & (ms) \\
\midrule
\multicolumn{8}{l}{\emph{Decoder (architecture path)}} \\
self-attention decoder over all tokens (baseline design) & 0.6030 & 13.80 & 9.56 & 26.62 & 0.800 & 28.6 & 376 \\
position-queried cross-attention & 0.6018 & 13.86 & 9.52 & 26.85 & 0.793 & 4.1 & 32 \\
+ local temporal output head (PosQ-MAE, final) & 0.6032 & 13.15 & 9.14 & 27.02 & 0.797 & 7.3 & 39 \\
\midrule
\multicolumn{8}{l}{\emph{Local temporal output head}} \\
attention, one block (final) & 0.6032 & 13.15 & 9.14 & 27.02 & 0.797 & 7.3 & 39 \\
convolutional refinement & 0.6045 & 13.17 & 9.15 & 27.38 & 0.797 & 4.8 & 32 \\
attention, two blocks & 0.6071 & 13.27 & 9.32 & 28.02 & 0.790 & 10.0 & 48 \\
\midrule
\multicolumn{8}{l}{\emph{Temporal-smoothness weight $w_t$}} \\
$w_t{=}0$ & 0.5998 & 13.49 & 9.38 & 27.33 & 0.796 & 7.1 & 38 \\
$w_t{=}1$ & 0.6032 & 12.97 & 9.17 & 27.69 & 0.796 & 7.1 & 39 \\
$w_t{=}3$ (final) & 0.6032 & 13.15 & 9.14 & 27.02 & 0.797 & 7.3 & 39 \\
\midrule
\multicolumn{8}{l}{\emph{Input-side temporal modules (on the query decoder)}} \\
convolutional stem & 0.6049 & 13.96 & 9.54 & 26.81 & 0.794 & 3.9 & 29 \\
intra-patch attention & 0.6080 & 14.21 & 9.56 & 28.33 & 0.796 & 4.6 & 30 \\
\midrule
\multicolumn{8}{l}{\emph{Masking (on the query decoder)}} \\
+ time-patch dropout of visible electrodes & 0.6030 & 13.87 & 9.61 & 26.39 & 0.800 & 3.6 & 28 \\
+ random token masking & 0.6080 & 14.74 & 9.59 & 27.07 & 0.795 & 3.9 & 29 \\
\midrule
\multicolumn{8}{l}{\emph{Time embedding (on the query decoder)}} \\
learned instead of sinusoidal time embedding & 0.6059 & 14.51 & 9.64 & 28.04 & 0.792 & 3.9 & 28 \\
\midrule
\multicolumn{8}{l}{\emph{Position embedding (final configuration; main text, Results)}} \\
index embedding instead of physical positions & 0.6087 & 13.18 & 9.19 & 28.18 & 0.780 & 7.2 & 40 \\
\midrule
\multicolumn{8}{l}{\emph{Capacity (on the query decoder)}} \\
4 decoder heads of 32 dims & 0.6072 & 13.66 & 9.43 & 27.79 & 0.792 & 2.6 & 13 \\
+ temporal self-attention in the decoder & 0.6095 & 13.59 & 9.53 & 27.02 & 0.794 & 5.5 & 33 \\
decoder depth 6 & 0.6053 & 14.16 & 9.58 & 27.23 & 0.796 & 6.8 & 53 \\
decoder width 256 & 0.6070 & 13.94 & 9.45 & 27.56 & 0.790 & 5.1 & 36 \\
encoder depth 9 & 0.6063 & 13.70 & 9.49 & 26.74 & 0.800 & 4.3 & 32 \\
\midrule
\multicolumn{8}{l}{\emph{Query interaction (final configuration)}} \\
none: queries independent (final) & 0.6032 & 13.15 & 9.14 & 27.02 & 0.797 & 7.3 & 39 \\
temporal: queries of one electrode interact & 0.6052 & 13.29 & 9.30 & 28.27 & 0.794 & 9.0 & 42 \\
spatial: queries of one time patch interact & 0.6077 & 13.17 & 9.34 & 28.42 & 0.790 & 9.0 & 44 \\
spatial + temporal (axial) & 0.6131 & 13.58 & 9.42 & 29.29 & 0.785 & 10.6 & 47 \\
\midrule
\multicolumn{8}{l}{\emph{Training}} \\
half of the masked electrodes decoded per step & 0.6061 & 14.48 & 9.61 & 28.78 & 0.793 & 2.5 & 28 \\
1600-epoch schedule (final config) & 0.6061 & 13.52 & 9.39 & 28.99 & 0.787 & 14.6 & 39 \\
\midrule
\multicolumn{8}{l}{\emph{Training-time electrode selection (final config)}} \\
$k$-means instead of farthest-point & 0.6071 & 13.05 & 9.31 & 27.45 & 0.792 & 7.6 & 40 \\
contiguous patch & 0.6792 & 14.36 & 11.10 & 29.14 & 0.775 & 7.6 & 38 \\
random & 0.6084 & 13.27 & 9.33 & 28.08 & 0.804 & 7.1 & 40 \\
anterior half only & 0.5328 & 14.23 & 9.98 & 32.01 & 0.741 & 7.2 & 39 \\
posterior half only & 0.7342 & 16.08 & 11.68 & 29.41 & 0.735 & 7.1 & 39 \\
\bottomrule
\end{tabular}
\end{adjustbox}
\end{table}

\paragraph{Attention structure of the self-attention decoder.} In the baseline design the decoder applies three blocks
of self-attention to all $C\times T{=}25{,}200$ tokens, both visible and masked. We analysed $40$ recordings of each
cohort at $N{=}16$ ($k$-means layout). The attention of the masked queries to the visible tokens was $25\%$, $23\%$
and $18\%$ in blocks $1$--$3$, although the visible tokens are only $6.4\%$ of all tokens. The attention to the masked
tokens of the same electrode ($0.3$--$0.4\%$) and to the masked tokens of the same time patch ($0.8\%$) did not exceed
the uniform values ($0.40\%$ and $0.94\%$). The attention among masked tokens therefore showed no structure. When the
masked queries of the trained model were not allowed to attend to one another, without retraining, the BSP CC
decreased only from $0.896$ to $0.884$ (internal) and from $0.957$ to $0.935$ (external). This result motivated the
position-queried decoder, in which the queries attend to the visible tokens only. The same observation was made
independently for images by CrossMAE\citep{S-fu2025crossmae}.

\paragraph{Discontinuity at patch boundaries.} With a patch-wise linear head the completed signals showed a step at
the boundaries between $50$-sample patches. The mean absolute first difference across a boundary was $2.26$ (internal)
and $2.14$ (external) times the mean absolute first difference inside patches, against $0.99$ for the measured
signals. For a half-width model trained without the temporal-smoothness penalty the ratio was $3.21/3.00$. With the
local temporal output head of the final model the ratio is $1.10$ on the validation recordings ($1.00$ with the
convolutional alternative, $1.73$ without the smoothness penalty). The correlation between the first temporal
differences of the completed and the measured signals increases from $0.853$ to $0.875$.

\paragraph{Pilot study.} Supplementary Table~\ref{tab:pilots} lists every architectural variant trained for the design
of PosQ-MAE at $N{=}16$ with one training seed ($800$ epochs unless stated). Each variant changes one factor of the
base configuration (the query decoder with the training settings of the baseline design) or of LOC3. The variants were
compared on the validation cohort ($106$ recordings of $5$ patients) under both deployment protocols, with
per-recording paired Wilcoxon tests of the downstream activation times. The test columns were computed afterwards and
agree with the validation ranking. The only variants that improve the activation times on both cohorts and under both
protocols are those with a local temporal output head (sub-token attention, its convolutional counterpart, and the
$w_t\in\{1,3\}$ settings). Input-side temporal modules, mixed masking, a learned time embedding, wider heads, temporal
self-attention in the decoder and a larger encoder or decoder capacity give no consistent gain. For the final model
against the query decoder without the head, the median paired difference in activation error is $-0.7$\,ms internally
and $-0.2$\,ms externally under the template ($P<10^{-12}$ and $P{=}5\times10^{-6}$) and $-0.6$ and $-0.2$\,ms under
$k$-means ($P<10^{-9}$ and $P<10^{-5}$). The completion CC on the test cohorts is nearly the same for all variants
($0.872$--$0.875$ internally, $0.942$--$0.945$ externally). The architectural changes therefore affect the temporal
detail that determines the activation times and not the correlation of the completed field.

\paragraph{Query interaction.} To test whether interaction among the queries improves the accuracy, three variants
were trained on the final configuration with the same budget. In temporal interaction, the $T$ queries of one
electrode attend to one another after the cross-attention. In spatial interaction, the queries of one time patch
attend to one another across the decoded electrodes. The third variant uses both. None is more accurate than
independent queries (Supplementary Table~\ref{tab:ablation-full}). Three diagnostics give an explanation. First, when
the interaction sub-layers of the trained models are bypassed at test time, the validation MAE increases by
$0.10$--$1.10$, although the interaction adds no accuracy. Second, the interaction attention is close to uniform (mass
on the query itself $1$--$2\%$, $65$--$85\%$ of the sequence effectively attended). Third, spatial interaction makes
the completed signal depend on the set of electrodes that are decoded together (RMS change $4.7\%$ when the masked
electrodes are decoded in two halves and $32$--$43\%$ when they are decoded one at a time), whereas temporal
interaction and the final model do not depend on the query set.
These diagnostics suggest that
interaction among the queries acts as a global pooling of information that the shared encoder memory already provides.
It requires more computation and, in its spatial form, the completed field is no longer defined independently at each
position.

\paragraph{Masking, embeddings, capacity and training-time selection.} Mixing time-patch masking of the visible
electrodes into the whole-electrode masking gives no consistent gain, and random token masking increases the error
($+0.3$\,ms AT, $P<0.01$). A learned time embedding is less accurate than the sinusoidal one on both cohorts. Four
wider decoder heads, a deeper or wider decoder and a deeper encoder are all equal or less accurate (validation MAE
$+0.003$ to $+0.005$), so capacity does not limit the query decoder. Decoding only half of the masked electrodes per
step reduces the training time by $40\%$ and increases the AT error by $0.6/0.1$\,ms. A $1600$-epoch schedule gives no
gain. Spatially spread training selections give similar results. Replacing the greedy selection by $k$-means or by
random masks changes the validation MAE by $0.004$--$0.005$ and the test AT by at most $0.2$\,ms, does not change RT
significantly ($P>0.2$), and changes the completion and HSP correlations by at most $0.004$ and $0.007$. Training on
contiguous patches reduces generalisation (validation MAE $0.679$). The completion CC of the held-out test electrodes
decreases from $0.874/0.944$ to $0.842/0.898$, and the errors after the inverse increase ($+1.1/+1.4$\,ms AT,
$+0.8/+2.9$\,ms RT; all $P<0.02$). The spatial coverage and the variability of the visible sets during training are
therefore more important than their exact geometry. The last two rows of the ablation train the final configuration
with the $16$ electrodes confined to the anterior or to the posterior torso half (\ref{supp:robust}).

\begin{table}[h]
\centering
\caption{Architectural pilots at $N{=}16$ (one training seed). Validation
completion MAE under the fixed template layout (tmpl) and under
patient-specific $k$-means placement; downstream AT MAE vs.\ the commercial
reference on the two test cohorts under both protocols; patch-boundary step
ratio (validation, template layout; measured signals $0.98$); best validation
epoch; training time and inference time per recording. The base configuration
is DEC1 (row ``base'' is the baseline self-attention design); LOC3 is the final model.}
\label{tab:pilots}
\scriptsize
\setlength{\tabcolsep}{3pt}
\begin{adjustbox}{max width=\linewidth}
\begin{tabular}{llcccccc}
\toprule
 & & val MAE & \multicolumn{2}{c}{test AT MAE (ms)} & boundary & best & train / infer \\
\cmidrule(lr){4-5}
ID & change & tmpl / $k$-means & int.\ tmpl / $k$-m. & ext.\ tmpl / $k$-m. & ratio & epoch & (h / ms) \\
\midrule
base & baseline self-attention decoder & 0.6030 / 0.6407 & 13.80 / 13.96 & 9.56 / 9.45 & 2.69 & 740/800 & 28.6 / 376 \\
DEC1 & position-queried cross-attention decoder (3 blocks); everything else as the baseline & 0.6018 / 0.6390 & 13.86 / 14.11 & 9.52 / 9.54 & 2.27 & 760/800 & 4.1 / 32 \\
DECH & DEC1 with 4 decoder attention heads of 32 dimensions (instead of 16 heads of 8) & 0.6072 / 0.6421 & 13.66 / 14.20 & 9.43 / 9.34 & 2.25 & 700/800 & 2.6 / 13 \\
DEC2 & head winner + temporal self-attention among the queries of one electrode & 0.6095 / 0.6454 & 13.59 / 14.12 & 9.53 / 9.57 & 2.59 & 600/800 & 5.5 / 33 \\
LOC3 & output head: sub-token (5-sample) local attention across patch boundaries & 0.6032 / 0.6380 & 13.15 / 13.30 & 9.14 / 9.23 & 1.10 & 780/800 & 7.3 / 39 \\
LOC2 & tokenizer: self-attention within each patch (5-sample sub-tokens, 2 blocks) & 0.6080 / 0.6434 & 14.21 / 14.33 & 9.56 / 9.44 & 2.59 & 720/800 & 4.6 / 30 \\
LOC1 & tokenizer: 1-D convolutional stem along time & 0.6049 / 0.6422 & 13.96 / 14.74 & 9.54 / 9.46 & 2.59 & 720/800 & 3.9 / 29 \\
MSK1 & mixed masking: 25\% of the visible electrodes' time patches hidden on every second step & 0.6030 / 0.6402 & 13.87 / 14.33 & 9.61 / 9.48 & 2.36 & 740/800 & 3.6 / 28 \\
MSK3 & mixed masking: random token masking over all active electrodes on every second step & 0.6080 / 0.6442 & 14.74 / 14.71 & 9.59 / 9.65 & 2.99 & 560/800 & 3.9 / 29 \\
EMB1 & learned instead of sinusoidal time embedding & 0.6059 / 0.6420 & 14.51 / 14.63 & 9.64 / 9.60 & 2.61 & 780/800 & 3.9 / 28 \\
LOC3B & output head: 1-D convolutional refinement of the assembled series (conv counterpart of LOC3) & 0.6045 / 0.6408 & 13.17 / 13.30 & 9.15 / 9.28 & 1.00 & 700/800 & 4.8 / 32 \\
LOC4 & LOC3 without the temporal-smoothness loss (w\_t = 0): does the output head replace it? & 0.5998 / 0.6395 & 13.49 / 13.54 & 9.38 / 9.34 & 1.73 & 700/800 & 7.1 / 38 \\
LOC3D & LOC3 with two sub-token blocks in the output head & 0.6071 / 0.6411 & 13.27 / 13.42 & 9.32 / 9.36 & 1.20 & 580/800 & 10.0 / 48 \\
LOC5 & LOC3 with w\_t = 1: compromise between the smoothness loss (LOC3, w\_t = 3) and none (LOC4) & 0.6032 / 0.6391 & 12.97 / 13.34 & 9.17 / 9.20 & 1.33 & 620/800 & 7.1 / 39 \\
DEC4 & training cost: half of the masked electrodes decoded per training step & 0.6061 / 0.6411 & 14.48 / 14.53 & 9.61 / 9.52 & 2.46 & 640/800 & 2.5 / 28 \\
EPL3 & LOC3 with a 1600-epoch schedule (LOC3 was still converging at 800 epochs: best epoch 780, last-200-epoch gain 0.0023) & 0.6061 / 0.6444 & 13.52 / 13.45 & 9.39 / 9.25 & 1.21 & 660/1600 & 14.6 / 39 \\
CAPD & capacity: decoder depth 6 instead of 3 & 0.6053 / 0.6405 & 14.16 / 14.20 & 9.58 / 9.54 & 2.47 & 740/800 & 6.8 / 53 \\
CAPW & capacity: decoder width 256 instead of 128 & 0.6070 / 0.6413 & 13.94 / 14.53 & 9.45 / 9.56 & 2.34 & 580/800 & 5.1 / 36 \\
CAPE & capacity: encoder depth 9 instead of 6 & 0.6063 / 0.6420 & 13.70 / 14.22 & 9.49 / 9.36 & 2.61 & 700/800 & 4.3 / 32 \\
\bottomrule
\end{tabular}
\end{adjustbox}
\end{table}

\section{Deployment layouts}
\label{supp:layouts}
\paragraph{Fixed template layout.} At $N{=}16$, $3.28$ of the $16$ template electrodes are substituted per internal
test recording on average ($20.5\%$; only $1\%$ of the recordings need no substitution, and at most $7$ electrodes are
substituted). Per external recording, $0.23$ electrodes are substituted on average ($81\%$ of the recordings need
none). The substitute is at a median distance of $1.0$ electrode spacings (${\approx}3$\,cm) from the template
position, and $90\%$ are within $1.7$ spacings. The other electrode counts give similar values ($18$--$23\%$
substituted internally, below $1.5\%$ externally).

\paragraph{Patient-specific placement is not a fixed pattern.} Per-recording $k$-means on the active electrodes
selects different electrodes from one recording to the next. At $N{=}16$, $226$ (internal) and $207$ (external)
distinct vest electrodes were selected at least once. The $16$ most frequently selected electrodes account for only
$27\%$ and $35\%$ of all selections. The mean Jaccard overlap of the selected sets between patients is $0.07$ and
$0.11$, and the selected positions deviate from the template positions by $2.0$ and $1.8$ electrode spacings on
average. There is therefore no stable ``$k$-means pattern'' that a clinician could place in advance. The protocol
ensures a spatial spread of the electrodes, which the fixed template provides directly.

\paragraph{All methods under both protocols.} Supplementary Table~\ref{tab:layouts} gives the activation error of
every compared method on the doubling grid under the two protocols, with the paired Wilcoxon test between the
protocols on the same recordings. For the three network completions, the cohort means under the two protocols differ
by less than $1$\,ms. Among these three, PosQ-MAE has the lowest error, or is within $0.02$\,ms of the lowest, at
every $N$ under both protocols. For PosQ-MAE at $N{=}16$ the paired difference between the protocols is not
significant on either cohort ($13.1$ vs.\ $13.3$\,ms internally, $9.1$ vs.\ $9.2$\,ms externally, $P\ge0.066$). The
fixed layout therefore does not measurably reduce the accuracy of PosQ-MAE at $N{=}16$, although on average it
replaces $3$ of the $16$ electrodes per internal recording by the nearest available neighbour. LMMSE and the
interpolations are the exception at $N{\le}8$. LMMSE, which uses a population covariance, is more accurate under
patient-specific placement (cohort means $19.9$ vs.\ $16.1$\,ms at $N{=}4$ internally), and the errors of the
interpolations differ by up to $1.2$\,ms between the protocols. The layout-shift test, the learning curves, the
clinical measures, the channel-loss analyses and the simulated-data experiments give the same results under the
$k$-means layout as under the template (Supplementary Data~1). PosQ-MAE is not affected by the layout shift (seed-mean
BSP CC $0.880$ internal / $0.949$ external at every shift), and the CC of the index-embedding variant decreases from
$0.881$ to $0.794$ and from $0.943$ to $0.873$ at ${\approx}3$ spacings. The model trained on the full training set is
more accurate than the model trained on each subset, on both cohorts (median AT differences $+1.23/+0.72$,
$+0.22/+0.45$ and $+0.32/+0.11$\,ms for $8$, $15$ and $27$ patients, all $P<0.05$).

\begin{table}[h]
\centering
\caption{Downstream AT MAE vs.\ the commercial reference (ms, mean over
recordings) of every compared method under the fixed template layout and
under patient-specific $k$-means placement, with the paired Wilcoxon $P$ of
the per-recording difference between the two protocols ($275$ internal and
$251$ external test recordings). Index-MAE, MCMA, LMMSE,
Laplace, TPS and the VC-only inverse are the compared methods of the main
text.}
\label{tab:layouts}
\footnotesize
\setlength{\tabcolsep}{4pt}
\begin{adjustbox}{max width=\linewidth}
\begin{tabular}{llcccccc}
\toprule
 & & \multicolumn{3}{c}{internal AT MAE (ms)} & \multicolumn{3}{c}{external AT MAE (ms)} \\
\cmidrule(lr){3-5}\cmidrule(lr){6-8}
$N$ & method & template & $k$-means & $P$ & template & $k$-means & $P$ \\
\midrule
4 & PosQ-MAE & 17.15 & 16.25 & 0.082 & 11.97 & 11.99 & 0.476 \\
4 & Index-MAE & 19.07 & 18.42 & 0.251 & 13.31 & 13.09 & 0.685 \\
4 & MCMA & 18.82 & 18.77 & 0.961 & 14.33 & 13.92 & 0.014 \\
4 & LMMSE & 19.87 & 16.09 & $<$0.001 & 12.60 & 12.21 & 0.367 \\
4 & Laplace & 22.02 & 23.19 & 0.210 & 13.82 & 13.80 & 0.974 \\
4 & TPS & 22.44 & 22.12 & 0.797 & 13.12 & 14.12 & 0.005 \\
4 & VC-only inverse & 24.01 & 24.75 & 0.743 & 14.94 & 14.63 & 0.147 \\
\midrule
8 & PosQ-MAE & 15.03 & 15.18 & 0.227 & 10.12 & 10.12 & 0.574 \\
8 & Index-MAE & 16.06 & 15.49 & 0.400 & 10.54 & 10.63 & 0.094 \\
8 & MCMA & 17.23 & 16.72 & 0.279 & 12.15 & 12.09 & 0.854 \\
8 & LMMSE & 16.64 & 15.82 & 0.458 & 10.89 & 11.00 & 0.863 \\
8 & Laplace & 21.24 & 20.42 & 0.012 & 11.70 & 11.76 & 0.378 \\
8 & TPS & 21.33 & 20.55 & 0.075 & 11.51 & 11.72 & 0.025 \\
8 & VC-only inverse & 24.64 & 23.68 & 0.210 & 12.36 & 12.74 & 0.007 \\
\midrule
16 & PosQ-MAE & 13.15 & 13.30 & 0.077 & 9.14 & 9.23 & 0.066 \\
16 & Index-MAE & 14.54 & 14.09 & 0.302 & 9.56 & 9.32 & 0.010 \\
16 & MCMA & 15.77 & 16.01 & 0.102 & 11.85 & 11.67 & 0.093 \\
16 & LMMSE & 15.78 & 15.71 & 0.726 & 9.81 & 9.91 & 0.437 \\
16 & Laplace & 16.70 & 17.54 & 0.203 & 10.25 & 10.15 & 0.238 \\
16 & TPS & 17.18 & 17.78 & 0.433 & 9.82 & 9.68 & 0.054 \\
16 & VC-only inverse & 19.77 & 20.22 & 0.306 & 11.45 & 11.88 & 0.516 \\
\midrule
32 & PosQ-MAE & 13.26 & 12.83 & 0.537 & 8.83 & 8.75 & 0.039 \\
32 & Index-MAE & 14.26 & 13.64 & 0.004 & 8.83 & 8.76 & 0.016 \\
32 & MCMA & 14.20 & 14.20 & 0.999 & 10.08 & 10.32 & 0.315 \\
32 & LMMSE & 15.36 & 14.62 & 0.020 & 9.12 & 9.13 & 0.022 \\
32 & Laplace & 15.76 & 15.39 & 0.190 & 9.17 & 9.23 & 0.049 \\
32 & TPS & 16.23 & 16.22 & 0.423 & 8.92 & 8.68 & $<$0.001 \\
32 & VC-only inverse & 17.48 & 18.48 & 0.225 & 10.81 & 10.59 & 0.889 \\
\midrule
64 & PosQ-MAE & 13.88 & 13.58 & 0.750 & 8.43 & 8.30 & 0.111 \\
64 & Index-MAE & 14.28 & 13.62 & 0.224 & 8.43 & 8.28 & 0.244 \\
64 & MCMA & 14.25 & 13.92 & 0.453 & 9.31 & 9.51 & 0.083 \\
64 & LMMSE & 14.83 & 14.65 & 0.305 & 8.51 & 8.32 & 0.071 \\
64 & Laplace & 14.93 & 14.58 & 0.510 & 8.34 & 8.33 & 0.106 \\
64 & TPS & 15.40 & 15.26 & 0.523 & 8.04 & 8.09 & 0.182 \\
64 & VC-only inverse & 16.54 & 16.17 & 0.471 & 9.06 & 9.17 & 0.023 \\
\bottomrule
\end{tabular}
\end{adjustbox}
\end{table}

\paragraph{Layout shift under the fixed template.} The test of the main text (Fig.~6a,b) relabels the channels of each
recording with a rotation-derived permutation of the electrode cloud. It uses $60$ recordings per cohort and all three
training seeds of each model. PosQ-MAE receives the true (permuted) coordinates, so its set of (signal, position)
pairs is unchanged and its accuracy does not change (seed-mean BSP CC $0.875$ internal / $0.945$ external at every
shift; the permutation equivariance holds numerically to eight decimals for every seed). In the index-embedding
variant, the positional information is encoded in the slot statistics of the training layout. Its CC decreases
monotonically with the shift, and similarly for the three seeds (within $0.005$ CC at every shift). A shift of one
electrode spacing lowers the CC by ${\approx}0.02$ on both cohorts ($0.878\to0.856$ internal, $0.938\to0.916$
external), and a shift of ${\approx}2$ spacings by $0.035$--$0.05$. At ${\approx}3$ spacings the CC is $0.793$
internal and $0.869$ external, which is below the CC of PosQ-MAE with only four electrodes ($0.808$ and $0.881$;
Supplementary Fig.~\ref{fig:fidelity}).

\paragraph{Decoding beyond the vest.} Electrode identity enters the network only through the position query, so the
decoder can be queried at arbitrary torso positions. We used $Q{=}512$ or $1{,}024$ approximately uniform torso
points, obtained by farthest-point sampling of the twice midpoint-subdivided torso mesh, with the $16$ measured
electrodes retained. The field is decoded at these points and passed through the same inverse, with the regularisation
floor re-calibrated per density on validation recordings. The test uses $80$ evenly spaced test recordings per cohort.
Querying the held-out electrodes at their true positions reproduces the standard completion exactly
(the two code paths share every weight; max $|\Delta|{=}0$). Under the fixed template, the activation and
repolarisation maps obtained from $512$ or $1{,}024$ decoded points do not differ significantly from those of the
standard $252$-channel decoding on the internal cohort (AT $12.6/13.3$ vs.\ $12.7$\,ms, RT $23.9/24.0$ vs.\
$24.8$\,ms; paired $P\ge0.16$). On the external cohort $Q{=}512$ is slightly less accurate (AT $9.3$ vs.\ $9.1$\,ms,
RT $20.5$ vs.\ $19.2$\,ms; median paired $+0.2$ and $+0.5$\,ms, $P<0.005$), and $Q{=}1{,}024$ does not differ
($P\ge0.25$). Since $Q{=}1{,}024$ gives no further gain, the density of the vest appears to be sufficient.
Thin-plate-spline interpolation of the $16$ electrodes to the same points increases the error of the inverse (median
paired $+4.0$\,ms AT and $+13.3$\,ms RT on the internal cohort, $P<10^{-9}$; $+0.5$\,ms AT on the external cohort,
$P<0.05$). The field of the model between the electrodes therefore contains information that interpolation does not
provide. Under the per-recording $k$-means protocol the densely decoded field lowers the internal RT error
($27.3\to22.9$\,ms RT at $Q{=}512$, median paired $-1.1$\,ms, $P{=}0.002$) and does not change the results on the
external cohort.

\paragraph{Electrodes at positions never used in training.} The layout-shift test moves the channel labels, and the
decoding test queries positions that the vest does not have. Neither test examines whether the position embedding of
the \emph{measured} electrodes is tied to the positions that occurred as inputs during training. A sparse array placed
off the vest grid would require that it is not. To test this on the vest recordings, the $252$ vest positions were
split at random into two interleaved halves A and B of $126$ electrodes each ($68$ and $63$ anterior). A half-B
position is at a median of $1.0$ and at most $2.4$ electrode spacings from its nearest half-A neighbour. The final
configuration was retrained with every visible electrode drawn from half A, during both training and model selection
(same seed, data, schedule and loss; the whole vest remains the reconstruction target). The half-B positions were
therefore never presented to the encoder. This half-A model and the control, which is the final model trained with
electrodes from all positions, were deployed on all test recordings with $16$ electrodes confined to half B. Two
layouts were used: a template built inside the half (nearest-valid substitution also confined to it) and per-recording
$k$-means restricted to the half. The same was done on half A (Supplementary Table~\ref{tab:offgrid-ab}). On the
positions that it never received as inputs, the half-A model differs from the control by at most $+0.25$\,ms in AT and
$+0.71$\,ms in RT on both cohorts under both layouts. None of the eight paired differences is significant except
$+0.08$\,ms AT under external $k$-means ($P{=}0.013$). Its completion correlation at the held-out electrodes is lower
by $0.001$--$0.002$. On its own half A, the half-A model is also within $0.5$\,ms AT and $1.2$\,ms RT of the control,
with the same difference of $0.001$--$0.002$ in correlation. This difference is therefore attributable to the halved
diversity of the training layouts and not to the unseen positions. The accuracy with the half templates is similar to
that with the main template (control $13.2$--$13.4$ vs.\ $13.1$\,ms internal AT). The position embedding of the
measured electrodes thus transfers to positions that were not used in training, to the resolution of this test (about
one electrode spacing from the nearest training position). Positions further from any vest electrode are covered only
by the decoding test above.

\begin{table}[htp]
\centering
\caption{Electrodes at positions never used in training ($N{=}16$; all $275$ internal and $251$ external test recordings).
The $252$ vest positions were split at random into two interleaved halves A and B; the half-A model is the final
configuration retrained with every visible electrode drawn from half A (training and model selection), the control
is the final model, trained with electrodes from all positions. Both are deployed on $16$ electrodes confined to
half B (never seen as inputs by the half-A model) or to half A, under a template built inside the half
(nearest-valid substitution inside the half) and under per-recording $k$-means restricted to the half. BSP CC:
completion correlation at the held-out electrodes; AT and RT MAE: cohort mean of the per-recording mean absolute
error against the commercial reference (ms). In parentheses: mean paired difference from the control over
recordings with a two-sided Wilcoxon signed-rank test ($^{***}$ $P<0.001$, $^{**}$ $P<0.01$, $^{*}$ $P<0.05$, ns
$P\ge0.05$).}
\label{tab:offgrid-ab}
\scriptsize
\begin{adjustbox}{max width=\linewidth}
\begin{tabular}{llcccccc}
\toprule
 & & \multicolumn{3}{c}{internal} & \multicolumn{3}{c}{external} \\
\cmidrule(lr){3-5}\cmidrule(lr){6-8}
Layout & Model & BSP CC & AT MAE & RT MAE & BSP CC & AT MAE & RT MAE \\
\midrule
template, half B & all positions (control) & 0.876 & 13.4 & 26.8 & 0.947 & 9.3 & 19.8 \\
 & half A only & 0.874 ($-0.002^{***}$) & 13.7 ($+0.25^{\mathrm{ns}}$) & 27.0 ($+0.22^{\mathrm{ns}}$) & 0.945 ($-0.002^{***}$) & 9.3 ($+0.03^{\mathrm{ns}}$) & 19.1 ($-0.70^{\mathrm{ns}}$) \\
\midrule
k-means, half B & all positions (control) & 0.874 & 13.6 & 27.4 & 0.942 & 9.4 & 20.8 \\
 & half A only & 0.872 ($-0.001^{**}$) & 13.7 ($+0.12^{\mathrm{ns}}$) & 28.1 ($+0.71^{\mathrm{ns}}$) & 0.941 ($-0.001^{\mathrm{ns}}$) & 9.5 ($+0.08^{*}$) & 20.9 ($+0.12^{\mathrm{ns}}$) \\
\midrule
template, half A & all positions (control) & 0.878 & 13.2 & 28.1 & 0.944 & 9.3 & 19.9 \\
 & half A only & 0.877 ($-0.002^{***}$) & 12.8 ($-0.43^{*}$) & 27.2 ($-0.97^{\mathrm{ns}}$) & 0.944 ($-0.001^{\mathrm{ns}}$) & 9.4 ($+0.16^{\mathrm{ns}}$) & 19.7 ($-0.17^{\mathrm{ns}}$) \\
\midrule
k-means, half A & all positions (control) & 0.876 & 12.9 & 26.4 & 0.946 & 9.2 & 19.8 \\
 & half A only & 0.875 ($-0.001^{***}$) & 13.2 ($+0.32^{\mathrm{ns}}$) & 27.6 ($+1.15^{\mathrm{ns}}$) & 0.945 ($-0.001^{*}$) & 9.3 ($+0.05^{*}$) & 19.8 ($-0.06^{\mathrm{ns}}$) \\
\bottomrule
\end{tabular}
\end{adjustbox}
\end{table}

\section{Physiological plausibility of the activation maps}
\label{supp:plausibility}
Supplementary Table~\ref{tab:plausibility} reports four quantities for every source of activation times on the
commercial QRS-gated vertices (definitions in the Supplementary Methods). These are the fraction of vertices whose
apparent conduction velocity is below $0.2$\,m/s at two scales (slow$_1$, slow$_2$), the median apparent velocity at
the two scales, the fraction of mesh edges across which the activation time changes by more than $10$\,ms, and the
fraction of edges whose two vertices have the same activation sample (plateau). At the finest scale the completed maps
are not as smooth as the full-vest or the commercial maps. They contain more edges with simultaneous activation
($79/75\%$ against $64/56\%$ for the full-vest inverse and $58/50\%$ for the commercial map, internal/external) and a
steeper local gradient of the activation time (median apparent velocity at the $1$-cm scale $0.84/1.25$\,m/s against
$1.9/2.6$ and $1.8/2.1$\,m/s). This staircase pattern of the learned completion is smaller at the $2$-cm scale
($1.5/2.4$ against $2.0/3.5$ and $1.8/2.1$\,m/s). The local temporal head reduces it but does not remove it. In
contrast, the fraction of implausibly slow vertices at the $2$-cm scale is similar to that of the full-vest inverse.
The following comparisons are per-recording paired Wilcoxon tests. At the four-ring scale the completed maps have
fewer slow vertices than the VC-only inverse internally ($-1.6$ percentage points, $P<10^{-9}$) and differ from the
full-vest inverse by less than one point ($-0.5$ internally and $+0.3$ externally). At the two-ring scale they have
more slow vertices than the full-vest inverse ($+2.9$ and $+2.8$ percentage points, $P<10^{-7}$), and the model
without the local temporal head exceeds the full-vest inverse by more ($+6.2$ and $+5.5$ points). The results are
similar under patient-specific $k$-means placement and on the full vertex set. Under $k$-means the baseline
self-attention design shows a more pronounced plateau pattern ($81\%$ simultaneous edges, $29.8\%$ slow vertices at
the two-ring scale internally; the final model has $3.6$ points fewer at the two-ring and $0.7$ points fewer at the
four-ring scale, $P<10^{-4}$).

\begin{table}[h]
\centering
\caption{Reference-free plausibility of the activation maps at $N{=}16$
(fixed template layout; commercial QRS-good vertices; mean over the $275$
internal and $251$ external test recordings). slow$_{1}$ / slow$_{2}$: vertices
whose apparent conduction velocity from a two-ring / four-ring least-squares
fit is below $0.2$\,m/s (\%); jump: mesh edges with an activation-time
difference above $10$\,ms (\%); plateau: mesh edges whose vertices share the
same activation sample (\%).}
\label{tab:plausibility}
\small
\begin{adjustbox}{max width=\linewidth}
\begin{tabular}{lcccccccccccc}
\toprule
 & \multicolumn{6}{c}{internal} & \multicolumn{6}{c}{external} \\
\cmidrule(lr){2-7}\cmidrule(lr){8-13}
Activation map & slow$_{1}$ & slow$_{2}$ & $\tilde v_{1}$ & $\tilde v_{2}$ & jump & plateau & slow$_{1}$ & slow$_{2}$ & $\tilde v_{1}$ & $\tilde v_{2}$ & jump & plateau \\
\midrule
VC-only inverse & 24.7 & 17.5 & 1.73 & 1.93 & 4.6 & 64.3 & 13.6 & 7.6 & 2.33 & 3.11 & 2.9 & 58.5 \\
PosQ-MAE & 25.2 & 14.7 & 0.84 & 1.48 & 4.0 & 78.6 & 14.8 & 7.2 & 1.25 & 2.36 & 2.5 & 75.2 \\
\quad without the local temporal head & 28.5 & 14.9 & 0.72 & 1.26 & 4.7 & 80.9 & 17.7 & 7.5 & 1.05 & 1.98 & 3.1 & 78.0 \\
\quad without the smoothness loss ($w_t{=}0$) & 29.2 & 15.0 & 0.60 & 1.18 & 4.3 & 83.0 & 18.0 & 7.3 & 0.83 & 1.79 & 2.7 & 81.6 \\
Full-vest inverse (all valid electrodes) & 24.2 & 16.4 & 1.88 & 1.99 & 4.3 & 63.6 & 11.6 & 6.8 & 2.62 & 3.51 & 2.5 & 56.1 \\
Commercial reference & 21.6 & 15.0 & 1.83 & 1.80 & 3.8 & 58.2 & 12.7 & 7.8 & 2.14 & 2.12 & 2.6 & 50.4 \\
\bottomrule
\end{tabular}
\end{adjustbox}
\end{table}

\section{Channel loss}
\label{supp:channel-loss}
\paragraph{Observed loss.} The test recordings were stratified by the number of valid electrodes found by the
missing-channel detector (Supplementary Table~\ref{tab:heavy-loss}). Internal quartiles and fixed external cuts were
used, because almost every external recording has at least $241$ valid electrodes. In no internal stratum is the
completion significantly less accurate than the full-vest inverse in activation (paired medians $+0.6$, $-0.7$, $-0.2$
and $-0.5$\,ms over the internal quartiles). The only internal patient-level difference that is significant is in
favour of the completion ($-1.4$\,ms in the second quartile, $P{=}0.03$). In repolarisation the completion is closer
to the reference in every internal stratum ($-2.9$ to $-10.6$\,ms; not significant in the first quartile). The strata
are confounded with patients (each internal quartile contains $6$--$11$ of the $11$ test patients). This may explain
why the cohort means of the full-vest inverse do not vary monotonically with the loss ($12.1$, $17.0$, $13.1$ and
$16.4$\,ms). We also varied the cut-off on the number of valid electrodes. The paired activation difference of the
internal recordings below the cut is $+0.9$\,ms at $\le170$ valid electrodes ($n{=}45$, $P{=}0.09$), $+0.4$ at
$\le180$, $+0.1$ at $\le190$ and between $0.0$ and $-0.2$\,ms from $\le200$ onwards. With no cut-off is the completion
significantly less accurate than the full vest. The $k$-means layout gives the same result (Supplementary Data~1).

\begin{table}[htp]
\centering
\caption{Observed channel loss: downstream accuracy at $N{=}16$ by stratum of the number of valid electrodes of the
recording (fixed template layout; internal quartiles, external fixed cuts). Cohort mean MAE against the commercial
reference of the full-vest inverse, of the completion (PosQ-MAE), of the VC-only inverse and of Laplacian interpolation,
and the paired difference PosQ-MAE $-$ alternative (median over recordings / median over patients, Wilcoxon signed-rank;
stars as in the Conventions); rec./pat.\ = recordings / patients in the stratum.}
\label{tab:heavy-loss}
\scriptsize
\setlength{\tabcolsep}{3pt}
\begin{adjustbox}{max width=\linewidth}
\begin{tabular}{llcccccccc}
\toprule
Cohort & Quartile ($n_{\mathrm{active}}$) & rec./pat. & full vest & PosQ-MAE & VC-only & Laplace & PosQ-MAE $-$ full vest & PosQ-MAE $-$ VC-only & PosQ-MAE $-$ Laplace \\
\midrule
\multicolumn{10}{l}{\emph{AT MAE vs.\ commercial reference (ms); paired median difference, recording / patient level}} \\
internal & Q1 (161--173) & 70/8 & 12.1 & 11.7 & 19.1 & 16.3 & $+0.6$$^{\mathrm{ns}}$ / $+0.5$$^{\mathrm{ns}}$ & $-7.0$$^{***}$ / $-7.5$$^{**}$ & $-3.1$$^{***}$ / $-4.6$$^{*}$ \\
 & Q2 (174--191) & 75/11 & 17.0 & 13.2 & 20.2 & 16.9 & $-0.7$$^{**}$ / $-1.4$$^{*}$ & $-4.2$$^{***}$ / $-4.5$$^{**}$ & $-1.3$$^{***}$ / $-2.8$$^{*}$ \\
 & Q3 (192--202) & 63/7 & 13.1 & 12.5 & 21.5 & 16.0 & $-0.2$$^{\mathrm{ns}}$ / $+0.4$$^{\mathrm{ns}}$ & $-5.6$$^{***}$ / $-11.0$$^{*}$ & $-3.6$$^{***}$ / $-3.9$$^{\mathrm{ns}}$ \\
 & Q4 (204--230) & 67/6 & 16.4 & 15.2 & 18.3 & 17.5 & $-0.5$$^{\mathrm{ns}}$ / $-1.0$$^{\mathrm{ns}}$ & $-3.8$$^{***}$ / $-3.6$$^{*}$ & $-2.4$$^{***}$ / $-2.2$$^{*}$ \\
external & Q1 (180--180) & 1/1 & 8.5 & 8.6 & 16.9 & 15.4 & -- & -- & -- \\
 & Q2 (240--240) & 1/1 & 8.4 & 8.9 & 8.4 & 8.7 & -- & -- & -- \\
 & Q3 (241--251) & 80/67 & 7.2 & 8.5 & 11.2 & 9.7 & $+1.3$$^{***}$ / $+1.3$$^{***}$ & $-1.6$$^{***}$ / $-1.7$$^{***}$ & $-0.6$$^{***}$ / $-0.8$$^{***}$ \\
 & Q4 (252--252) & 169/139 & 8.2 & 9.4 & 11.5 & 10.5 & $+1.1$$^{***}$ / $+1.1$$^{***}$ & $-1.8$$^{***}$ / $-1.8$$^{***}$ & $-0.7$$^{***}$ / $-0.7$$^{***}$ \\
\midrule
\multicolumn{10}{l}{\emph{RT MAE vs.\ commercial reference (ms); paired median difference, recording / patient level}} \\
internal & Q1 (161--173) & 70/8 & 36.4 & 33.3 & 51.7 & 50.2 & $-2.9$$^{\mathrm{ns}}$ / $-1.1$$^{\mathrm{ns}}$ & $-10.7$$^{***}$ / $-20.7$$^{**}$ & $-7.0$$^{***}$ / $-19.0$$^{**}$ \\
 & Q2 (174--191) & 75/11 & 42.5 & 30.7 & 50.5 & 49.0 & $-8.7$$^{***}$ / $-9.3$$^{*}$ & $-19.5$$^{***}$ / $-18.2$$^{***}$ & $-13.0$$^{***}$ / $-17.3$$^{***}$ \\
 & Q3 (192--202) & 63/7 & 39.8 & 21.7 & 40.7 & 33.9 & $-10.6$$^{***}$ / $-16.1$$^{*}$ & $-11.6$$^{***}$ / $-13.6$$^{*}$ & $-9.0$$^{***}$ / $-11.8$$^{*}$ \\
 & Q4 (204--230) & 67/6 & 34.9 & 21.4 & 35.0 & 34.3 & $-6.6$$^{***}$ / $-15.5$$^{*}$ & $-8.2$$^{***}$ / $-7.5$$^{*}$ & $-8.1$$^{***}$ / $-12.6$$^{*}$ \\
external & Q1 (180--180) & 1/1 & 24.0 & 14.0 & 13.7 & 16.4 & -- & -- & -- \\
 & Q2 (240--240) & 1/1 & 14.4 & 15.5 & 16.5 & 17.6 & -- & -- & -- \\
 & Q3 (241--251) & 80/67 & 13.2 & 18.0 & 21.8 & 19.1 & $+2.7$$^{***}$ / $+2.9$$^{***}$ & $-1.8$$^{***}$ / $-2.2$$^{***}$ & $-0.5$$^{\mathrm{ns}}$ / $-0.6$$^{*}$ \\
 & Q4 (252--252) & 169/139 & 17.5 & 21.3 & 24.1 & 22.9 & $+2.5$$^{***}$ / $+2.5$$^{***}$ & $-2.5$$^{***}$ / $-2.5$$^{***}$ & $-1.0$$^{***}$ / $-1.0$$^{***}$ \\
\bottomrule
\end{tabular}
\end{adjustbox}
\end{table}

\begin{figure}[htp]
\centering
\includegraphics[width=0.9\linewidth]{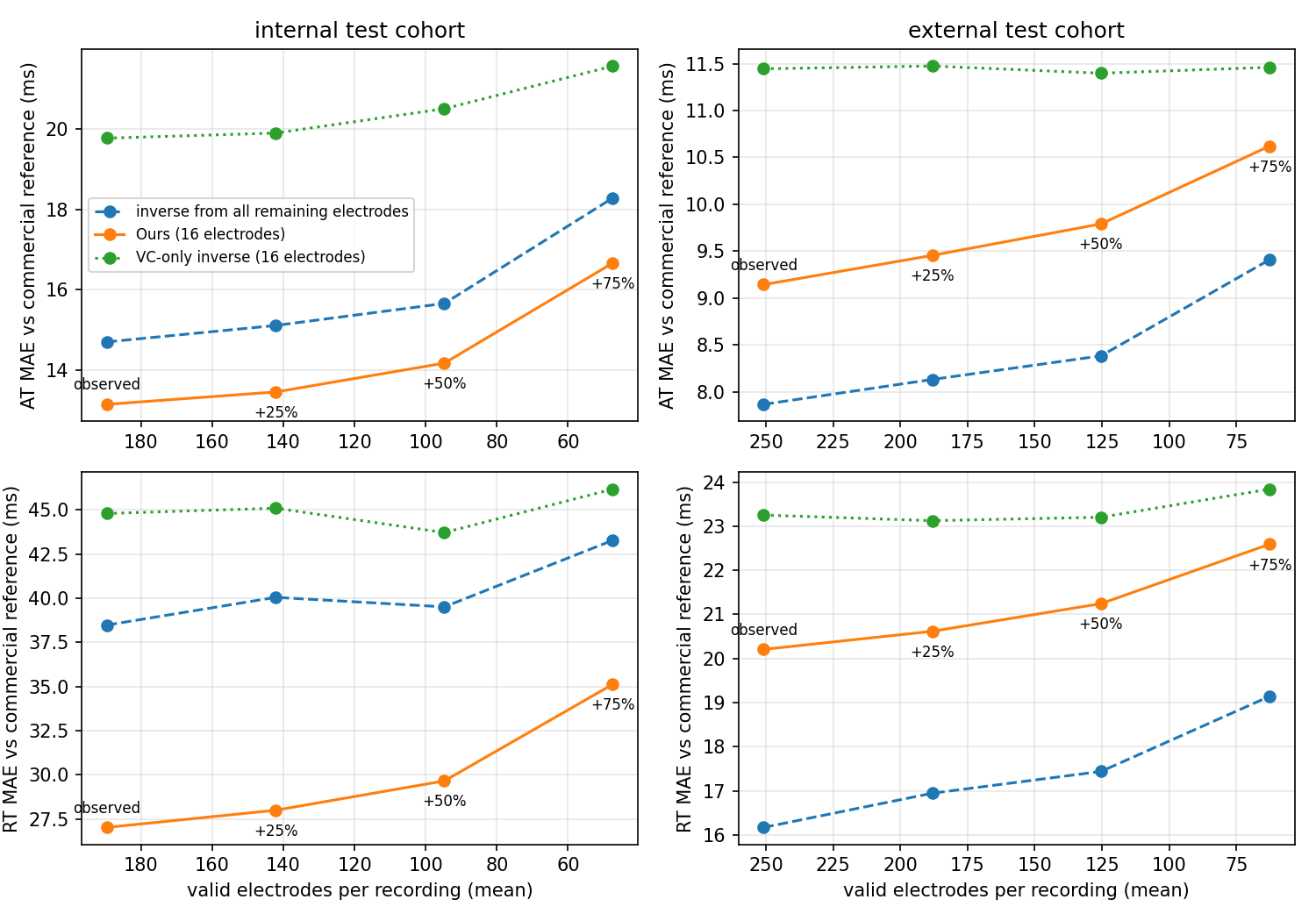}
\caption{Emulated heavy channel loss (fixed template layout, $N{=}16$). For every test recording an additional $25$, $50$ or
$75\%$ of its active channels were flagged as missing before preprocessing and electrode selection, as if the detector
had rejected them. The abscissa is the resulting mean number of valid electrodes per recording (the observed loss of
the test recordings is the leftmost point). Activation-time (top row) and repolarisation-time (bottom row) MAE against
the commercial reference on the internal (left) and external (right) test cohorts for the inverse computed from all
remaining electrodes, the completion from $16$ of them (a template electrode that is missing is replaced by its
nearest remaining neighbour) and the VC-only inverse computed from the same $16$ electrodes. Paired statistics are
given in Supplementary Table~\ref{tab:extra-loss}.}
\label{fig:extra-loss-curves}
\end{figure}

\paragraph{Emulated loss.} Supplementary Fig.~\ref{fig:extra-loss-curves} and Supplementary Table~\ref{tab:extra-loss}
give the emulated heavy-loss experiment (Methods of the main text). In this experiment an additional $25$, $50$ or
$75\%$ of the active channels of every test recording were flagged as missing before preprocessing and electrode
selection. The table lists the resulting mean number of valid electrodes, the cohort means and the paired comparison
of the completion with the inverse computed from all remaining electrodes. On the internal cohort the recording-level
paired activation medians are $-0.27$, $+0.01$ and $-0.14$\,ms at $25$, $50$ and $75\%$ additional loss (none
significant over patients). The repolarisation advantage of the completion is $-7.7$, $-4.7$ and $-2.1$\,ms
($P<10^{-8}$). At $75\%$ loss, $12.8$ of the $16$ template electrodes had to be replaced by their nearest remaining
neighbour. The completion from these $16$ electrodes was still $1.6$\,ms more accurate in the cohort mean than the
inverse computed from all $47$ remaining electrodes. On the external cohort the difference between the completion and
the inverse from all remaining electrodes decreases from $+1.1$ to $+0.7$\,ms ($P<10^{-19}$). The error of the VC-only
inverse remains at $11.4$--$11.5$\,ms, because it always uses $16$ electrodes. The held-out completion correlation of
the model did not change with the loss ($0.87$ internal, $0.94$ external at every level). Under patient-specific
$k$-means placement on the internal cohort, the paired activation difference between the completion and the inverse
from all remaining electrodes is $-0.2$, $0.0$ and $+0.2$\,ms (none significant at either level), and the
repolarisation advantage is $-6.7$, $-6.0$ and $-3.0$\,ms ($P<10^{-9}$).

\begin{table}[htp]
\centering
\caption{Emulated heavy channel loss at $N{=}16$ (fixed template layout unless marked $k$-means): mean number of valid electrodes after the additional loss, cohort
mean AT MAE of the inverse computed from all remaining electrodes (reduced vest), of the completion (PosQ-MAE@16) and of the
VC-only inverse, the paired difference PosQ-MAE $-$ reduced vest (median over recordings / median over patients, Wilcoxon
signed-rank; stars as in the Conventions), and the RT MAE of the reduced vest and of the completion.}
\label{tab:extra-loss}
\scriptsize
\setlength{\tabcolsep}{3pt}
\begin{adjustbox}{max width=\linewidth}
\begin{tabular}{llccccccc}
\toprule
Cohort & extra loss & valid electrodes & \multicolumn{3}{c}{AT MAE (ms)} & PosQ-MAE $-$ reduced vest & \multicolumn{2}{c}{RT MAE (ms)} \\
\cmidrule(lr){4-6}\cmidrule(lr){8-9}
 & & (mean) & reduced vest & PosQ-MAE@16 & VC-only@16 & AT, rec.\ / pat. & reduced vest & PosQ-MAE@16 \\
\midrule
internal & none & 190 & 14.7 & 13.1 & 19.8 & $-0.2$$^{*}$ / $-0.9$$^{\mathrm{ns}}$ & 38.5 & 27.0 \\
 & 25\% & 142 & 15.1 & 13.5 & 19.9 & $-0.3$$^{**}$ / $-0.7$$^{\mathrm{ns}}$ & 40.0 & 28.0 \\
 & 50\% & 95 & 15.7 & 14.2 & 20.5 & $+0.0$$^{\mathrm{ns}}$ / $-0.3$$^{\mathrm{ns}}$ & 39.5 & 29.7 \\
 & 75\% & 47 & 18.3 & 16.7 & 21.6 & $-0.1$$^{*}$ / $-1.6$$^{\mathrm{ns}}$ & 43.3 & 35.1 \\
\midrule
external & none & 251 & 7.9 & 9.1 & 11.4 & $+1.1$$^{***}$ / $+1.1$$^{***}$ & 16.2 & 20.2 \\
 & 25\% & 188 & 8.1 & 9.5 & 11.5 & $+1.0$$^{***}$ / $+1.1$$^{***}$ & 16.9 & 20.6 \\
 & 50\% & 125 & 8.4 & 9.8 & 11.4 & $+1.0$$^{***}$ / $+1.0$$^{***}$ & 17.4 & 21.2 \\
 & 75\% & 63 & 9.4 & 10.6 & 11.5 & $+0.7$$^{***}$ / $+0.7$$^{***}$ & 19.1 & 22.6 \\
\midrule
internal ($k$-means) & none & 190 & 14.7 & 13.3 & 20.2 & $-0.3$$^{*}$ / $-0.7$$^{\mathrm{ns}}$ & 38.5 & 27.9 \\
 & 25\% & 142 & 15.1 & 13.9 & 20.7 & $-0.2$$^{\mathrm{ns}}$ / $-0.2$$^{\mathrm{ns}}$ & 40.0 & 28.9 \\
 & 50\% & 95 & 15.7 & 14.6 & 20.9 & $-0.0$$^{\mathrm{ns}}$ / $+0.5$$^{\mathrm{ns}}$ & 39.5 & 29.8 \\
 & 75\% & 47 & 18.3 & 16.9 & 21.6 & $+0.2$$^{\mathrm{ns}}$ / $-0.9$$^{\mathrm{ns}}$ & 43.3 & 35.8 \\
\bottomrule
\end{tabular}
\end{adjustbox}
\end{table}

\section{Replication split}
\label{supp:replication}
Nine further patients of the internal cohort, reserved for a separate study, were held out after the patient-level
split. All nine belonged to the training set ($129$ unique recordings, $108$ with a usable commercial activation
reference). The final configuration was retrained with unchanged hyper-parameters on the remaining $39$ training
patients ($631$ recordings), and the validation set was unchanged for checkpoint selection. The held-out recordings
were evaluated in the same way as the test cohorts, under both deployment layouts and against both references. The
comparators were the VC-only inverse, Laplacian and TPS interpolation and LMMSE, with the LMMSE covariance refitted
on the reduced training set. Index-MAE and MCMA were not compared on this split, because their training sets include
the held-out patients. The fixed template layout, which was defined from all training geometries before the
hold-out, was not rebuilt. Supplementary Table~\ref{tab:holdout} gives the $N{=}16$ paired comparison at the
recording and the patient level under both deployment layouts. In activation the completion is $0.9$\,ms (fixed
template) and $1.7$\,ms ($k$-means) less accurate than the full-vest inverse in the cohort mean ($14.7$ and $15.5$
against $13.8$\,ms; paired medians $+1.2$ and $+1.4$\,ms over recordings, $P<10^{-5}$, and $+1.3$ and $+1.6$\,ms over
patients, $P{=}0.16$ and $P{=}0.012$). It is $3.0$ and $3.3$\,ms more accurate than the VC-only inverse. In the
patient-level analysis of Table~2 of the main text, the mean paired difference to the full-vest inverse under the
template is $+0.9$\,ms with a $t$-based $95\%$ confidence interval of $-0.9$ to $+2.8$\,ms (nine patients). The point
estimate is within the $2$-ms margin, but the upper bound of the interval is not, so non-inferiority is not shown on
this split. Against interpolation and LMMSE the advantage of PosQ-MAE is smaller than on the internal test set but
has the same sign. Under the template its AT error is $1.0$--$2.0$\,ms lower than those of Laplacian ($15.7$\,ms),
TPS ($16.5$\,ms) and LMMSE ($16.7$\,ms) (patient-level paired medians $-0.2$, $-1.3$ and $-1.2$\,ms; $P{=}0.16$,
$0.027$ and $0.008$), and its RT error is $5$--$7$\,ms lower (patient-level $P\le0.02$). Under $k$-means its AT error
is lower than those of Laplacian and TPS over recordings ($-0.6$ and $-0.9$\,ms, $P{=}0.019$ and $0.002$) but does
not differ from that of LMMSE ($15.5$ against $15.8$\,ms; patient-level $P{=}0.57$). Its RT advantage over all three
remains ($-1.8$ to $-2.4$\,ms over recordings, $P<10^{-3}$). In repolarisation the completion and the full-vest
inverse do not differ at the patient level ($30.0$ against $31.2$\,ms under the template; patient-level
$P{=}0.43$), whereas the VC-only inverse is $11$\,ms less accurate. The completion correlation on the held-out
electrodes is $0.92$ ($0.87$ on the internal test set). With the full-vest inverse as reference, the completion is
closer here than on the internal test set (AT $7.6$ against $10.9$\,ms; heart-surface correlation $0.92$ against
$0.78$). The main difference is the reference. On these recordings the full-vest inverse differs from the
commercial maps by $13.8$\,ms in AT and $31.2$\,ms in RT, against $14.7$ and $38.5$\,ms on the internal test set. In
this respect the split resembles the external cohort, in which the completion follows the full-vest reference to
within $1$--$2$\,ms and has no repolarisation advantage, more than the noisier internal test recordings. Two further
differences are small and act in the same direction. The retrained model was trained on $39$ instead of $48$ patients,
which corresponds to $0.1$--$0.3$\,ms on the learning curve. The held-out recordings also have fewer valid
electrodes (mean $165$ against $190$), so on average $4.6$ instead of $3.3$ of the $16$ template electrodes were
replaced by their nearest valid neighbour.

\begin{table}[htp]
\centering
\caption{Replication split: $N{=}16$ downstream accuracy on the nine held-out patients ($129$ unique recordings,
$108$ with a usable commercial activation reference) under both deployment layouts, for the comparators of Table~2 of the
main text. Cohort mean MAE against the commercial reference of each method and the paired difference PosQ-MAE $-$
alternative (median over recordings; median over patients with the number of patients in favour of PosQ-MAE; Wilcoxon
signed-rank, stars as in the Conventions; --, not applicable). PosQ-MAE is the final configuration retrained without the held-out patients; LMMSE
uses a covariance refitted on the reduced training set. Index-MAE and MCMA are not shown because their training
sets include these patients.}
\label{tab:holdout}
\scriptsize
\setlength{\tabcolsep}{3pt}
\begin{adjustbox}{max width=\linewidth}
\begin{tabular}{lcccccc}
\toprule
 & \multicolumn{3}{c}{fixed template layout} & \multicolumn{3}{c}{patient-specific $k$-means layout} \\
\cmidrule(lr){2-4}\cmidrule(lr){5-7}
Method & MAE & PosQ-MAE $-$ alt.\ (rec.) & PosQ-MAE $-$ alt.\ (pat.) & MAE & PosQ-MAE $-$ alt.\ (rec.) & PosQ-MAE $-$ alt.\ (pat.) \\
\midrule
\multicolumn{7}{l}{\emph{Activation time, ms}} \\
PosQ-MAE (retrained, $16$ electrodes) & 14.7 & -- & -- & 15.5 & -- & -- \\
full-vest inverse (all valid electrodes) & 13.8 & $+1.2$$^{***}$ & $+1.3$ (2/9)$^{\mathrm{ns}}$ & 13.8 & $+1.4$$^{***}$ & $+1.6$ (1/9)$^{*}$ \\
VC-only inverse & 17.7 & $-1.5$$^{***}$ & $-3.1$ (7/9)$^{*}$ & 18.9 & $-2.5$$^{***}$ & $-2.9$ (8/9)$^{**}$ \\
LMMSE & 16.7 & $-0.9$$^{***}$ & $-1.2$ (8/9)$^{**}$ & 15.8 & $-0.5$$^{\mathrm{ns}}$ & $+0.4$ (2/9)$^{\mathrm{ns}}$ \\
Laplace interpolation & 15.7 & $-0.3$$^{\mathrm{ns}}$ & $-0.2$ (6/9)$^{\mathrm{ns}}$ & 16.2 & $-0.6$$^{*}$ & $-0.5$ (6/9)$^{\mathrm{ns}}$ \\
TPS interpolation & 16.5 & $-0.8$$^{**}$ & $-1.3$ (8/9)$^{*}$ & 16.7 & $-0.9$$^{**}$ & $-0.2$ (6/9)$^{\mathrm{ns}}$ \\
\midrule
\multicolumn{7}{l}{\emph{Repolarisation time, ms}} \\
PosQ-MAE (retrained, $16$ electrodes) & 30.0 & -- & -- & 31.5 & -- & -- \\
full-vest inverse (all valid electrodes) & 31.2 & $+1.3$$^{*}$ & $+1.2$ (4/9)$^{\mathrm{ns}}$ & 31.2 & $+1.2$$^{**}$ & $+1.9$ (2/9)$^{\mathrm{ns}}$ \\
VC-only inverse & 41.0 & $-5.4$$^{***}$ & $-15.8$ (9/9)$^{**}$ & 39.8 & $-4.7$$^{***}$ & $-7.0$ (7/9)$^{*}$ \\
LMMSE & 37.1 & $-2.5$$^{***}$ & $-6.8$ (8/9)$^{**}$ & 36.5 & $-2.1$$^{***}$ & $-2.9$ (8/9)$^{*}$ \\
Laplace interpolation & 35.6 & $-2.2$$^{***}$ & $-6.4$ (8/9)$^{*}$ & 38.1 & $-2.4$$^{***}$ & $-1.2$ (7/9)$^{\mathrm{ns}}$ \\
TPS interpolation & 34.8 & $-2.3$$^{***}$ & $-5.8$ (7/9)$^{*}$ & 38.0 & $-1.8$$^{***}$ & $-1.2$ (8/9)$^{*}$ \\
\bottomrule
\end{tabular}
\end{adjustbox}
\end{table}

\section{Clinical measures, equivalence and decision concordance}
\label{supp:clinical}
Supplementary Table~\ref{tab:clinical-endpoints} covers every activation and activation--recovery measure defined in
the Methods of the main text. For each measure it gives the agreement of the completion from $16$ electrodes with the
full-vest inverse and with the commercial reference, and the agreement between the two full-vest solutions, under the
fixed template layout. The $k$-means layout and the agreement of the VC-only inverse are provided in Supplementary
Data~1. Supplementary Table~\ref{tab:agreement-ci} gives the bias, the limits of agreement and the ICC of the five
main measures with patient-cluster bootstrap $95\%$ confidence intervals, as recommended by
GRRAS\citep{S-kottner2011grras}. Supplementary Table~\ref{tab:split-half} gives the split-half repeatability.
Supplementary Tables~\ref{tab:pacing-concordance} and~\ref{tab:pacing-decisions} give the within-patient decision
concordance, without labels and between labelled pacing states. Five observations complement the main text. First, the
right-ventricular activation time is the only activation measure on which the two full-vest solutions themselves
disagree (internal ICC $0.25$, limits of agreement $\pm60$\,ms). The right-ventricular sector is activated early and
is noisy on the internal cohort, and no system measures it reliably there. Second, the dispersion of the
activation--recovery interval of the completion is $6$\,ms smaller than that of the full vest internally and $1.4$\,ms
larger than that of the commercial reference, whereas that of the full vest is $7.4$\,ms larger than that of the
commercial reference. The full-vest inverse thus has a larger repolarisation dispersion, which the completion does not
reproduce. Third, the smallest margin at which equivalence would be declared is the larger absolute bound of the
$90\%$ confidence interval. It is below $6.4$\,ms for every activation measure on the internal cohort except the
right-ventricular one ($9.1$\,ms), and below $1.2$\,ms externally. Fourth, the VC-only inverse agrees less well with
the full vest on every measure (ICC $0.47$--$0.75$ internally and $0.91$--$0.95$ externally for the five main
measures), so the agreement results from the completion and not from the $16$ electrodes alone. Fifth, the limits of
agreement should be compared with the agreement between the two full-vest solutions (the floor). Internally the limits
of the left-ventricular activation time ($-43.5$ to $+38.1$\,ms) are wider than those between the two full-vest
solutions ($-33.4$ to $+31.3$\,ms), and its ICC ($0.72$, $95\%$ CI $0.55$--$0.84$) is below the floor ($0.83$,
$0.72$--$0.90$). For the total activation time, the dyssynchrony index and the uncoupling, the limits and the ICC of
the completion are at the floor. Externally every measure has narrower limits and a higher ICC than the floor. The
equivalence tests therefore show that the mean bias of every activation measure is within its margin, not that
individual readings are interchangeable. The $90\%$ interval of the bias excludes zero for the total activation time
and the activation dispersion internally. On the replication split (nine patients; $108$ of the $129$ unique
recordings have a usable commercial reference), the completion retrained without these patients agrees with the full
vest with an ICC of $0.81$--$0.89$ (two full-vest solutions $0.76$--$0.84$). Every measure except the dispersion of
the activation--recovery interval is within its margin. The within-patient concordance is $0.65$--$0.82$ (deviation
ICC) and $86$--$91\%$ (sign agreement), against $0.63$--$0.75$ and $80$--$91\%$ for the two full-vest solutions.

\begin{table}[htp]
\centering
\caption{Clinical measures, fixed template layout: agreement of the completion from $16$ electrodes with the
full-vest inverse (bias with limits of agreement, ICC(2,1), patient-level bootstrap $90\%$ confidence interval of the
bias against the margin $\delta$; $\checkmark$ = equivalent) and with the commercial reference (bias, ICC), and the
agreement between the two full-vest solutions (floor: bias / ICC). Internal test cohort ($275$ recordings, $11$
patients), external test cohort ($251$ recordings, $202$ patients; repolarisation measures on the recordings with a
usable T gate) and the replication split of \ref{supp:replication}.}
\label{tab:clinical-endpoints}
\scriptsize
\begin{adjustbox}{max width=\linewidth}
\begin{tabular}{llrrrrrrr}
\toprule
Cohort & Measure & Full vest & \multicolumn{3}{c}{PosQ-MAE ($16$) $-$ full vest} & \multicolumn{2}{c}{PosQ-MAE $-$ commercial} & Floor \\
\cmidrule(lr){4-6}\cmidrule(lr){7-8}
 & & mean (SD) & bias [LoA] & ICC & 90\% CI ($\delta$) & bias & ICC & bias / ICC \\
\midrule
internal & LV activation time (95th pct) & 78.9 (28.4) & $-2.7$ [$-43.5$, $+38.1$] & 0.72 & [$-6.3$, $+1.0$] ($\pm10$) $\checkmark$ & $-3.8$ & 0.82 & $-1.1$ / 0.83 \\
 & total activation time & 81.1 (26.9) & $-3.5$ [$-37.4$, $+30.5$] & 0.77 & [$-6.3$, $-0.4$] ($\pm10$) $\checkmark$ & $-4.7$ & 0.82 & $-1.2$ / 0.78 \\
 & RV activation time (95th pct) & 55.9 (27.0) & $-3.4$ [$-51.6$, $+44.9$] & 0.51 & [$-9.1$, $+1.7$] ($\pm10$) $\checkmark$ & $-1.0$ & 0.52 & $+2.4$ / 0.25 \\
 & LV dyssynchrony index (SD) & 22.6 (9.6) & $-0.5$ [$-12.4$, $+11.4$] & 0.81 & [$-1.5$, $+0.6$] ($\pm5$) $\checkmark$ & $-1.8$ & 0.75 & $-1.3$ / 0.77 \\
 & ventricular electrical uncoupling & 30.6 (25.0) & $+0.1$ [$-22.6$, $+22.8$] & 0.88 & [$-1.5$, $+1.6$] ($\pm10$) $\checkmark$ & $+0.3$ & 0.89 & $+0.2$ / 0.88 \\
 & activation dispersion (SD) & 28.9 (8.9) & $-1.2$ [$-10.1$, $+7.6$] & 0.86 & [$-1.9$, $-0.4$] ($\pm5$) $\checkmark$ & $-0.9$ & 0.89 & $+0.4$ / 0.86 \\
 & mean ARI & 239.6 (34.0) & $+5.6$ [$-48.1$, $+59.2$] & 0.68 & [$+1.5$, $+10.3$] ($\pm10$) -- & $+3.6$ & 0.74 & $-1.9$ / 0.61 \\
 & ARI dispersion (SD) & 54.4 (16.4) & $-6.0$ [$-36.8$, $+24.8$] & 0.53 & [$-8.3$, $-3.5$] ($\pm5$) -- & $+1.4$ & 0.67 & $+7.4$ / 0.43 \\
\midrule
external & LV activation time (95th pct) & 53.7 (19.0) & $-0.4$ [$-9.5$, $+8.7$] & 0.97 & [$-0.9$, $+0.1$] ($\pm10$) $\checkmark$ & $-2.2$ & 0.88 & $-1.8$ / 0.90 \\
 & total activation time & 54.7 (18.7) & $+0.1$ [$-7.8$, $+8.0$] & 0.98 & [$-0.4$, $+0.5$] ($\pm10$) $\checkmark$ & $-1.8$ & 0.90 & $-1.9$ / 0.92 \\
 & RV activation time (95th pct) & 41.0 (16.2) & $+0.2$ [$-15.3$, $+15.8$] & 0.88 & [$-0.6$, $+1.1$] ($\pm10$) $\checkmark$ & $-1.3$ & 0.78 & $-1.5$ / 0.84 \\
 & LV dyssynchrony index (SD) & 18.1 (6.8) & $+0.0$ [$-4.0$, $+4.0$] & 0.95 & [$-0.2$, $+0.2$] ($\pm5$) $\checkmark$ & $-0.3$ & 0.84 & $-0.3$ / 0.87 \\
 & ventricular electrical uncoupling & 12.0 (17.0) & $+0.1$ [$-6.8$, $+6.9$] & 0.98 & [$-0.3$, $+0.5$] ($\pm10$) $\checkmark$ & $+0.9$ & 0.92 & $+0.8$ / 0.94 \\
 & activation dispersion (SD) & 18.7 (6.8) & $+0.1$ [$-2.1$, $+2.3$] & 0.99 & [$-0.0$, $+0.3$] ($\pm5$) $\checkmark$ & $-0.0$ & 0.96 & $-0.1$ / 0.97 \\
 & mean ARI & 248.3 (36.1) & $+2.6$ [$-16.0$, $+21.2$] & 0.96 & [$+1.6$, $+3.6$] ($\pm10$) $\checkmark$ & $+5.2$ & 0.87 & $+2.6$ / 0.90 \\
 & ARI dispersion (SD) & 34.8 (13.6) & $+0.8$ [$-14.1$, $+15.6$] & 0.84 & [$-0.1$, $+1.7$] ($\pm5$) $\checkmark$ & $+2.2$ & 0.55 & $+1.4$ / 0.68 \\
\midrule
replication & LV activation time (95th pct) & 72.6 (21.1) & $+0.3$ [$-24.0$, $+24.5$] & 0.83 & [$-1.3$, $+1.3$] ($\pm10$) $\checkmark$ & $-1.8$ & 0.81 & $-2.1$ / 0.84 \\
 & total activation time & 73.7 (19.4) & $+2.4$ [$-21.9$, $+26.8$] & 0.81 & [$+0.4$, $+4.1$] ($\pm10$) $\checkmark$ & $-2.1$ & 0.80 & $-4.5$ / 0.77 \\
 & RV activation time (95th pct) & 56.8 (19.3) & $+0.1$ [$-32.4$, $+32.6$] & 0.68 & [$-2.3$, $+3.0$] ($\pm10$) $\checkmark$ & $-4.6$ & 0.54 & $-4.6$ / 0.63 \\
 & LV dyssynchrony index (SD) & 21.7 (9.5) & $-0.2$ [$-9.8$, $+9.5$] & 0.86 & [$-1.2$, $+0.5$] ($\pm5$) $\checkmark$ & $-1.6$ & 0.79 & $-1.4$ / 0.82 \\
 & ventricular electrical uncoupling & 19.6 (17.7) & $+3.5$ [$-14.0$, $+20.9$] & 0.88 & [$+2.0$, $+5.0$] ($\pm10$) $\checkmark$ & $+7.1$ & 0.79 & $+3.6$ / 0.77 \\
 & activation dispersion (SD) & 24.8 (6.5) & $+1.4$ [$-4.7$, $+7.6$] & 0.87 & [$+0.6$, $+1.9$] ($\pm5$) $\checkmark$ & $+0.5$ & 0.82 & $-1.0$ / 0.85 \\
 & mean ARI & 248.8 (35.1) & $+2.5$ [$-31.4$, $+36.4$] & 0.89 & [$+0.1$, $+6.5$] ($\pm10$) $\checkmark$ & $+0.5$ & 0.83 & $-2.0$ / 0.76 \\
 & ARI dispersion (SD) & 47.7 (15.0) & $-2.6$ [$-31.4$, $+26.2$] & 0.47 & [$-8.4$, $+0.8$] ($\pm5$) -- & $-1.2$ & 0.40 & $+1.4$ / 0.43 \\
\bottomrule
\end{tabular}
\end{adjustbox}
\end{table}

\begin{table}[htp]
\centering
\caption{Agreement statistics with confidence intervals (GRRAS; fixed template layout): bias, lower and upper $95\%$
limits of agreement and ICC(2,1) with patient-cluster bootstrap $95\%$ confidence intervals ($2{,}000$ resamples of
patients), for the completion from $16$ electrodes against the full vest, the VC-only inverse against the
full vest and the floor (full vest against the commercial reference), on the internal and external test cohorts and
the replication split.}
\label{tab:agreement-ci}
\scriptsize
\begin{adjustbox}{max width=\linewidth}
\begin{tabular}{llrrrr}
\toprule
Cohort, measure & Pair & bias [95\% CI] & LoA$_{\mathrm{lo}}$ [95\% CI] & LoA$_{\mathrm{hi}}$ [95\% CI] & ICC(2,1) [95\% CI] \\
\midrule
internal, LV activation time (95th pct) & completion $-$ full vest & $-2.7$ [$-6.9$, $+1.6$] & $-43.5$ [$-51.7$, $-33.4$] & $+38.1$ [$+26.2$, $+49.8$] & 0.72 [0.55, 0.84] \\
 & VC-only inverse $-$ full vest & $-0.4$ [$-3.1$, $+2.0$] & $-44.4$ [$-52.0$, $-36.9$] & $+43.6$ [$+35.7$, $+51.9$] & 0.66 [0.47, 0.80] \\
 & full vest $-$ commercial (floor) & $-1.1$ [$-4.5$, $+1.7$] & $-33.4$ [$-41.6$, $-25.0$] & $+31.3$ [$+22.9$, $+40.7$] & 0.83 [0.72, 0.90] \\
\midrule
internal, total activation time & completion $-$ full vest & $-3.5$ [$-6.9$, $+0.2$] & $-37.4$ [$-44.4$, $-29.2$] & $+30.5$ [$+25.0$, $+36.2$] & 0.77 [0.65, 0.86] \\
 & VC-only inverse $-$ full vest & $-1.1$ [$-4.4$, $+1.9$] & $-43.8$ [$-52.0$, $-34.9$] & $+41.6$ [$+34.4$, $+47.2$] & 0.65 [0.48, 0.79] \\
 & full vest $-$ commercial (floor) & $-1.2$ [$-4.3$, $+1.3$] & $-35.5$ [$-43.2$, $-27.3$] & $+33.0$ [$+24.6$, $+40.7$] & 0.78 [0.65, 0.88] \\
\midrule
internal, LV dyssynchrony index (SD) & completion $-$ full vest & $-0.5$ [$-1.7$, $+0.9$] & $-12.4$ [$-14.6$, $-9.7$] & $+11.4$ [$+9.1$, $+13.3$] & 0.81 [0.64, 0.89] \\
 & VC-only inverse $-$ full vest & $+1.1$ [$-0.4$, $+2.3$] & $-14.4$ [$-15.9$, $-12.2$] & $+16.6$ [$+13.9$, $+18.6$] & 0.68 [0.50, 0.79] \\
 & full vest $-$ commercial (floor) & $-1.3$ [$-2.7$, $+0.0$] & $-13.7$ [$-15.5$, $-11.5$] & $+11.1$ [$+8.6$, $+13.1$] & 0.77 [0.64, 0.85] \\
\midrule
internal, ventricular electrical uncoupling & completion $-$ full vest & $+0.1$ [$-1.8$, $+1.9$] & $-22.6$ [$-26.0$, $-18.6$] & $+22.8$ [$+18.5$, $+26.7$] & 0.88 [0.80, 0.93] \\
 & VC-only inverse $-$ full vest & $-2.5$ [$-5.6$, $+0.4$] & $-36.4$ [$-42.1$, $-28.4$] & $+31.4$ [$+25.5$, $+36.7$] & 0.75 [0.64, 0.83] \\
 & full vest $-$ commercial (floor) & $+0.2$ [$-1.9$, $+2.9$] & $-24.4$ [$-29.4$, $-19.7$] & $+24.8$ [$+19.7$, $+29.9$] & 0.88 [0.81, 0.92] \\
\midrule
internal, mean ARI & completion $-$ full vest & $+5.6$ [$+0.8$, $+11.3$] & $-48.1$ [$-58.3$, $-36.7$] & $+59.2$ [$+44.1$, $+76.3$] & 0.68 [0.55, 0.78] \\
 & VC-only inverse $-$ full vest & $+0.5$ [$-4.1$, $+5.0$] & $-69.9$ [$-85.1$, $-56.4$] & $+70.9$ [$+57.0$, $+87.5$] & 0.47 [0.31, 0.58] \\
 & full vest $-$ commercial (floor) & $-1.9$ [$-8.3$, $+3.5$] & $-62.6$ [$-80.4$, $-44.8$] & $+58.8$ [$+48.1$, $+68.1$] & 0.61 [0.42, 0.76] \\
\midrule
external, LV activation time (95th pct) & completion $-$ full vest & $-0.4$ [$-1.0$, $+0.2$] & $-9.5$ [$-11.1$, $-7.8$] & $+8.7$ [$+7.3$, $+9.9$] & 0.97 [0.95, 0.98] \\
 & VC-only inverse $-$ full vest & $-0.8$ [$-1.7$, $+0.2$] & $-13.8$ [$-16.9$, $-11.0$] & $+12.3$ [$+9.3$, $+15.2$] & 0.94 [0.89, 0.96] \\
 & full vest $-$ commercial (floor) & $-1.8$ [$-3.1$, $-0.6$] & $-19.0$ [$-25.3$, $-12.6$] & $+15.4$ [$+10.5$, $+19.7$] & 0.90 [0.82, 0.95] \\
\midrule
external, total activation time & completion $-$ full vest & $+0.1$ [$-0.5$, $+0.6$] & $-7.8$ [$-9.3$, $-6.2$] & $+8.0$ [$+6.8$, $+9.2$] & 0.98 [0.96, 0.98] \\
 & VC-only inverse $-$ full vest & $-1.2$ [$-2.2$, $-0.3$] & $-15.1$ [$-18.7$, $-11.6$] & $+12.7$ [$+9.5$, $+15.8$] & 0.92 [0.86, 0.96] \\
 & full vest $-$ commercial (floor) & $-1.9$ [$-3.1$, $-0.8$] & $-16.8$ [$-23.6$, $-10.4$] & $+13.0$ [$+7.9$, $+17.7$] & 0.92 [0.84, 0.97] \\
\midrule
external, LV dyssynchrony index (SD) & completion $-$ full vest & $+0.0$ [$-0.2$, $+0.3$] & $-4.0$ [$-4.7$, $-3.2$] & $+4.0$ [$+3.3$, $+4.6$] & 0.95 [0.93, 0.97] \\
 & VC-only inverse $-$ full vest & $+0.6$ [$+0.2$, $+1.0$] & $-5.0$ [$-5.8$, $-4.1$] & $+6.2$ [$+5.0$, $+7.4$] & 0.91 [0.86, 0.94] \\
 & full vest $-$ commercial (floor) & $-0.3$ [$-0.8$, $+0.2$] & $-7.1$ [$-9.4$, $-5.2$] & $+6.5$ [$+4.9$, $+8.0$] & 0.87 [0.79, 0.93] \\
\midrule
external, ventricular electrical uncoupling & completion $-$ full vest & $+0.1$ [$-0.4$, $+0.5$] & $-6.8$ [$-7.9$, $-5.7$] & $+6.9$ [$+5.7$, $+8.1$] & 0.98 [0.97, 0.99] \\
 & VC-only inverse $-$ full vest & $-0.6$ [$-1.4$, $+0.0$] & $-11.0$ [$-12.4$, $-9.5$] & $+9.7$ [$+8.3$, $+11.1$] & 0.95 [0.93, 0.96] \\
 & full vest $-$ commercial (floor) & $+0.8$ [$-0.0$, $+1.7$] & $-10.7$ [$-12.0$, $-9.3$] & $+12.3$ [$+10.4$, $+14.0$] & 0.94 [0.91, 0.95] \\
\midrule
external, mean ARI & completion $-$ full vest & $+2.6$ [$+1.4$, $+3.8$] & $-16.0$ [$-18.9$, $-12.8$] & $+21.2$ [$+17.3$, $+24.8$] & 0.96 [0.95, 0.98] \\
 & VC-only inverse $-$ full vest & $+3.2$ [$+1.8$, $+4.6$] & $-19.4$ [$-22.8$, $-15.6$] & $+25.8$ [$+21.5$, $+30.0$] & 0.95 [0.92, 0.96] \\
 & full vest $-$ commercial (floor) & $+2.6$ [$+0.7$, $+4.4$] & $-27.7$ [$-34.5$, $-21.2$] & $+32.8$ [$+25.8$, $+39.2$] & 0.90 [0.86, 0.94] \\
\midrule
replication, LV activation time (95th pct) & completion $-$ full vest & $+0.3$ [$-1.5$, $+1.5$] & $-24.0$ [$-34.1$, $-14.0$] & $+24.5$ [$+15.7$, $+33.4$] & 0.83 [0.69, 0.89] \\
 & VC-only inverse $-$ full vest & $-1.2$ [$-3.9$, $+2.1$] & $-32.1$ [$-50.2$, $-17.1$] & $+29.8$ [$+17.0$, $+43.3$] & 0.71 [0.43, 0.86] \\
 & full vest $-$ commercial (floor) & $-2.1$ [$-5.4$, $+2.1$] & $-25.6$ [$-34.8$, $-15.5$] & $+21.3$ [$+13.0$, $+31.2$] & 0.84 [0.71, 0.90] \\
\midrule
replication, total activation time & completion $-$ full vest & $+2.4$ [$-0.0$, $+4.5$] & $-21.9$ [$-32.9$, $-13.3$] & $+26.8$ [$+17.0$, $+39.5$] & 0.81 [0.60, 0.89] \\
 & VC-only inverse $-$ full vest & $+0.0$ [$-1.7$, $+2.8$] & $-25.7$ [$-35.4$, $-19.2$] & $+25.7$ [$+18.2$, $+36.4$] & 0.80 [0.63, 0.87] \\
 & full vest $-$ commercial (floor) & $-4.5$ [$-7.2$, $-1.9$] & $-29.4$ [$-40.1$, $-18.9$] & $+20.5$ [$+12.9$, $+30.2$] & 0.77 [0.55, 0.85] \\
\midrule
replication, LV dyssynchrony index (SD) & completion $-$ full vest & $-0.2$ [$-1.3$, $+0.6$] & $-9.8$ [$-11.6$, $-7.6$] & $+9.5$ [$+5.5$, $+11.3$] & 0.86 [0.76, 0.91] \\
 & VC-only inverse $-$ full vest & $-0.1$ [$-2.3$, $+0.9$] & $-13.1$ [$-21.4$, $-4.7$] & $+12.8$ [$+5.9$, $+17.6$] & 0.76 [0.45, 0.92] \\
 & full vest $-$ commercial (floor) & $-1.4$ [$-2.8$, $+0.9$] & $-11.4$ [$-13.0$, $-8.9$] & $+8.6$ [$+4.7$, $+12.6$] & 0.82 [0.72, 0.86] \\
\midrule
replication, ventricular electrical uncoupling & completion $-$ full vest & $+3.5$ [$+1.9$, $+5.4$] & $-14.0$ [$-18.4$, $-9.5$] & $+20.9$ [$+16.7$, $+25.3$] & 0.88 [0.82, 0.91] \\
 & VC-only inverse $-$ full vest & $-3.8$ [$-5.8$, $-2.0$] & $-31.7$ [$-48.4$, $-17.5$] & $+24.2$ [$+11.7$, $+37.9$] & 0.71 [0.51, 0.86] \\
 & full vest $-$ commercial (floor) & $+3.6$ [$-1.5$, $+7.3$] & $-21.5$ [$-33.7$, $-10.3$] & $+28.7$ [$+20.9$, $+36.0$] & 0.77 [0.64, 0.87] \\
\midrule
replication, mean ARI & completion $-$ full vest & $+2.5$ [$-0.2$, $+7.0$] & $-31.4$ [$-39.9$, $-20.8$] & $+36.4$ [$+22.2$, $+51.1$] & 0.89 [0.81, 0.94] \\
 & VC-only inverse $-$ full vest & $+0.8$ [$-3.4$, $+5.7$] & $-50.3$ [$-74.0$, $-24.3$] & $+51.9$ [$+27.6$, $+77.4$] & 0.76 [0.57, 0.91] \\
 & full vest $-$ commercial (floor) & $-2.0$ [$-9.4$, $+3.6$] & $-52.0$ [$-80.4$, $-32.2$] & $+48.1$ [$+31.2$, $+64.5$] & 0.76 [0.53, 0.89] \\
\bottomrule
\end{tabular}
\end{adjustbox}
\end{table}

\paragraph{Repeatability.} Supplementary Table~\ref{tab:split-half} gives the split-half repeatability. With a median
of $8$ beats per recording, the SD of the odd-minus-even difference divided by $\sqrt{2}$ is the expected disagreement
between two independent measurements of the same recording by the same system. On the internal cohort this floor is
$12$--$13$\,ms for the left-ventricular and total activation times and $4$--$5$\,ms for the dyssynchrony index for the
full vest. It is similar for the completion and larger for the VC-only inverse. On the same shared beats, the
disagreement between the completion and the full vest on the full recordings is at this level for the total activation
time, the dyssynchrony index, the uncoupling and the activation dispersion. It exceeds this level by about $40\%$ for
the left-ventricular activation time. It is below this level for the mean activation--recovery interval, whose
beat-to-beat repeatability ($29$\,ms) is the lowest of all measures. On the external cohort the floor of the four main
activation measures is $0.7$--$2.6$\,ms for the full vest ($1.0$--$2.8$\,ms for the completion), and the disagreement
between the completion and the full vest is $1.9$--$4.4$\,ms. When each source detects its own beats, as in Extended
Data Table~1, the internal SD of the difference between the completion and the full vest is $20.8$, $17.3$, $6.1$ and
$11.6$\,ms for the left-ventricular and the total activation time, the dyssynchrony index and the uncoupling. These
values are $25$--$64\%$ above the floor.

\begin{table}[htp]
\centering
\caption{Split-half repeatability of the clinical measures (fixed template layout). For each source: the SD over recordings of
the odd-minus-even-beat difference of the measure divided by $\sqrt{2}$, which is the expected SD of the difference
between two independent measurements of the same recording. Also given are the SD of the difference between the
completion and the full vest on the full recordings with the same shared beats, and the number of recordings.}
\label{tab:split-half}
\scriptsize
\begin{adjustbox}{max width=\linewidth}
\begin{tabular}{llrrrrr}
\toprule
Cohort & Measure & \multicolumn{3}{c}{odd $-$ even beats, SD$/\sqrt{2}$ (ms)} & \multicolumn{2}{c}{full recordings, SD (ms)} \\
\cmidrule(lr){3-5}\cmidrule(lr){6-7}
 & & completion & full vest & VC-only & completion $-$ full vest & $n$ \\
\midrule
internal & LV activation time (95th pct) & 13.3 & 12.7 & 16.1 & 17.5 & 275 \\
 & total activation time & 11.4 & 12.0 & 14.4 & 12.7 & 275 \\
 & LV dyssynchrony index (SD) & 4.0 & 4.5 & 5.4 & 5.1 & 275 \\
 & ventricular electrical uncoupling & 9.1 & 9.3 & 11.7 & 9.5 & 275 \\
 & activation dispersion (SD) & 3.2 & 3.5 & 4.3 & 3.2 & 275 \\
 & mean ARI & 29.0 & 28.6 & 33.6 & 17.7 & 273 \\
\midrule
external & LV activation time (95th pct) & 2.8 & 2.6 & 1.9 & 4.4 & 251 \\
 & total activation time & 2.6 & 2.3 & 2.3 & 3.6 & 251 \\
 & LV dyssynchrony index (SD) & 1.0 & 0.7 & 0.7 & 1.9 & 251 \\
 & ventricular electrical uncoupling & 1.3 & 1.2 & 1.6 & 3.2 & 251 \\
 & activation dispersion (SD) & 0.6 & 0.4 & 0.5 & 0.9 & 251 \\
 & mean ARI & 14.6 & 13.2 & 13.8 & 9.3 & 240 \\
\bottomrule
\end{tabular}
\end{adjustbox}
\end{table}

\paragraph{Decision concordance.} Supplementary Table~\ref{tab:pacing-concordance} gives the label-free within-patient
concordance of the main text for the four activation measures on the internal test cohort and on the replication
split. The pacing state of every recording was taken from the procedure logs of the device studies (intrinsic or
atrially paced rhythm; conduction-system, right-ventricular and biventricular or left-ventricular pacing;
\ref{supp:subgroups}). It is available for $150$ of the $275$ internal test recordings and $120$ of the $129$
replication recordings ($31$ with an uncertain site, left out). The measures were averaged per patient and state. For
each pair of states of a patient whose reference difference exceeds the equivalence margin, the sign of the difference
was compared between sources, as was the state with the best value (Supplementary Table~\ref{tab:pacing-decisions};
$14$ patients with at least two labelled states, $6$ of the internal test set and $8$ of the replication split). From
$16$ electrodes, the completion reproduces the ordering of the states in the commercial map almost as often as the
full-vest inverse (sign agreement $29/37$, $32/34$, $22/26$ and $31/32$ for TAT, LVAT$_{95}$, LVDI and VEU against
$29/37$, $32/34$, $23/26$ and $31/32$; best state in $9$--$11$ of the $14$ patients for both; regret
$1.7$--$3.8$\,ms). The VC-only inverse agrees less often on the dispersion index ($19/26$; best state in $7$
patients).

\begin{table}[htp]
\centering
\caption{Within-patient decision concordance, fixed template layout. For each measure and each pair of sources: the ICC of the
deviations of the recordings from their patient's mean; the number of patients in which both sources select the same
best (lowest) recording; the regret, the reference value of the recording chosen from the first source minus the
reference's own minimum (median over patients, maximum in brackets; ms); the number of within-patient recording pairs
whose reference measures differ by at least the margin and the fraction of them ranked in the same order by the two
sources. Internal test cohort ($11$ patients, $10$--$38$ recordings each) and the replication split of
\ref{supp:replication} ($9$ patients).}
\label{tab:pacing-concordance}
\scriptsize
\begin{adjustbox}{max width=\linewidth}
\begin{tabular}{llrrrrrr}
\toprule
Cohort & Measure & Reference & within-patient ICC & best recording & regret (ms) & pairs $\ge\delta$ & sign agreement \\
\midrule
internal & LV activation time (95th pct) & full vest & 0.71 & 3/11 & 10.8 [max 40.0] & 2710 & 81\% \\
 &  & commercial & 0.81 & 3/11 & 1.8 [max 27.0] & 2626 & 87\% \\
 &  & full vest (VC-only) & 0.61 & 2/11 & 24.0 [max 73.0] & 2710 & 74\% \\
 &  & floor: full vest vs commercial & 0.82 & 2/11 & 1.7 [max 74.0] & 2626 & 88\% \\
 & total activation time & full vest & 0.76 & 0/11 & 13.0 [max 37.0] & 2604 & 83\% \\
 &  & commercial & 0.80 & 0/11 & 14.0 [max 64.0] & 2533 & 81\% \\
 &  & full vest (VC-only) & 0.59 & 1/11 & 10.0 [max 60.0] & 2604 & 74\% \\
 &  & floor: full vest vs commercial & 0.74 & 4/11 & 1.0 [max 28.0] & 2533 & 81\% \\
 & LV dyssynchrony index (SD) & full vest & 0.75 & 0/11 & 4.1 [max 27.4] & 2253 & 85\% \\
 &  & commercial & 0.70 & 4/11 & 0.1 [max 19.6] & 2330 & 86\% \\
 &  & full vest (VC-only) & 0.57 & 0/11 & 4.5 [max 14.4] & 2253 & 78\% \\
 &  & floor: full vest vs commercial & 0.72 & 0/11 & 2.5 [max 12.6] & 2330 & 84\% \\
 & ventricular electrical uncoupling & full vest & 0.92 & 1/11 & 5.5 [max 18.7] & 2437 & 92\% \\
 &  & commercial & 0.91 & 3/11 & 5.3 [max 27.9] & 2289 & 93\% \\
 &  & full vest (VC-only) & 0.81 & 0/11 & 8.0 [max 40.4] & 2437 & 89\% \\
 &  & floor: full vest vs commercial & 0.90 & 0/11 & 7.7 [max 34.7] & 2289 & 94\% \\
\midrule
replication & LV activation time (95th pct) & full vest & 0.65 & 4/9 & 10.0 [max 57.0] & 658 & 86\% \\
 &  & commercial & 0.64 & 4/9 & 4.0 [max 30.0] & 605 & 86\% \\
 &  & full vest (VC-only) & 0.48 & 4/9 & 2.0 [max 59.0] & 658 & 80\% \\
 &  & floor: full vest vs commercial & 0.70 & 5/9 & 0.0 [max 50.0] & 605 & 87\% \\
 & total activation time & full vest & 0.68 & 6/9 & 0.0 [max 14.0] & 636 & 89\% \\
 &  & commercial & 0.64 & 4/9 & 0.0 [max 49.0] & 625 & 86\% \\
 &  & full vest (VC-only) & 0.65 & 3/9 & 8.0 [max 42.0] & 636 & 85\% \\
 &  & floor: full vest vs commercial & 0.63 & 4/9 & 3.0 [max 49.0] & 625 & 84\% \\
 & LV dyssynchrony index (SD) & full vest & 0.72 & 7/9 & 0.0 [max 0.6] & 492 & 88\% \\
 &  & commercial & 0.66 & 3/9 & 2.3 [max 8.6] & 359 & 79\% \\
 &  & full vest (VC-only) & 0.60 & 1/9 & 3.8 [max 12.4] & 492 & 88\% \\
 &  & floor: full vest vs commercial & 0.75 & 4/9 & 3.1 [max 8.6] & 359 & 91\% \\
 & ventricular electrical uncoupling & full vest & 0.82 & 4/9 & 0.7 [max 10.7] & 406 & 91\% \\
 &  & commercial & 0.69 & 3/9 & 3.5 [max 19.1] & 593 & 77\% \\
 &  & full vest (VC-only) & 0.63 & 3/9 & 3.2 [max 28.5] & 406 & 91\% \\
 &  & floor: full vest vs commercial & 0.66 & 4/9 & 2.1 [max 42.7] & 593 & 80\% \\
\bottomrule
\end{tabular}
\end{adjustbox}
\end{table}

\begin{table}[htp]
\centering
\caption{Decision concordance between labelled pacing states (fixed template layout, commercial reference). For each
patient the measures are averaged per pacing state; sign agreement: pairs of states of a patient whose reference
difference exceeds the equivalence margin ($10$\,ms for TAT, LVAT$_{95}$ and VEU, $5$\,ms for LVDI) in which the
source reproduces the sign of the reference difference; best state: patients in whom the source selects the state
with the best reference value; regret: reference value of the selected state minus the reference's best value
(ms, mean over patients). The replication split is evaluated with the model retrained without its patients.}
\label{tab:pacing-decisions}
\scriptsize
\begin{adjustbox}{max width=\linewidth}
\begin{tabular}{llccccccccc}
\toprule
 & & & \multicolumn{3}{c}{PosQ-MAE, $16$ electrodes} & \multicolumn{3}{c}{VC-only inverse, $16$ electrodes} & \multicolumn{2}{c}{full-vest inverse} \\
\cmidrule(lr){4-6}\cmidrule(lr){7-9}\cmidrule(lr){10-11}
Cohort & Measure & patients & sign agreement & best state & regret (ms) & sign agreement & best state & regret (ms) & sign agreement & best state \\
\midrule
both splits pooled & TAT & 14 & 29/37 & 9/14 & 3.6 & 29/37 & 10/14 & 4.4 & 29/37 & 9/14 \\
 & LVAT$_{95}$ & 14 & 32/34 & 11/14 & 3.8 & 30/34 & 11/14 & 2.7 & 32/34 & 11/14 \\
 & LVDI & 14 & 22/26 & 10/14 & 1.7 & 19/26 & 7/14 & 2.9 & 23/26 & 10/14 \\
 & VEU & 14 & 31/32 & 11/14 & 2.4 & 28/32 & 10/14 & 4.3 & 31/32 & 11/14 \\
\midrule
internal test & TAT & 6 & 12/18 & 3/6 & 7.1 & 12/18 & 4/6 & 8.1 & 13/18 & 5/6 \\
 & LVAT$_{95}$ & 6 & 16/18 & 4/6 & 8.6 & 15/18 & 4/6 & 6.2 & 17/18 & 5/6 \\
 & LVDI & 6 & 11/13 & 4/6 & 3.0 & 9/13 & 4/6 & 4.2 & 12/13 & 5/6 \\
 & VEU & 6 & 16/16 & 5/6 & 1.0 & 16/16 & 5/6 & 1.0 & 16/16 & 6/6 \\
\midrule
replication split & TAT & 8 & 17/19 & 6/8 & 1.0 & 17/19 & 6/8 & 1.6 & 16/19 & 4/8 \\
 & LVAT$_{95}$ & 8 & 16/16 & 7/8 & 0.2 & 15/16 & 7/8 & 0.2 & 15/16 & 6/8 \\
 & LVDI & 8 & 11/13 & 6/8 & 0.7 & 10/13 & 3/8 & 2.0 & 11/13 & 5/8 \\
 & VEU & 8 & 15/16 & 6/8 & 3.5 & 12/16 & 5/8 & 6.8 & 15/16 & 5/8 \\
\bottomrule
\end{tabular}
\end{adjustbox}
\end{table}

\section{Electrode-position error and seed disagreement}
\label{supp:jitter-reliability}
\paragraph{Electrode-position error.} In a sparse deployment the positions of the measured electrodes are themselves
measured, with an error that depends on the localisation method. Supplementary Table~\ref{tab:position-jitter} gives
the accuracy of the completion when the position of every visible electrode given to the model is displaced by $5$,
$10$, $20$ or $40$\,mm in a random direction (Methods of the main text; $80$ evenly spaced recordings per cohort; one
electrode spacing ${\approx}3$\,cm, so $20$\,mm is two thirds of a spacing). The query positions, the inverse and the
gating are unchanged, so the test isolates the position embedding of the measured electrodes. Up to $10$\,mm the
accuracy does not change measurably (median paired activation difference within $\pm0.03$\,ms, not significant;
completion correlation within $0.001$). At $20$\,mm the activation error increases by $0.1$\,ms and the repolarisation
error by $0.2$--$0.3$\,ms on both cohorts ($P<0.05$). At $40$\,mm, more than an electrode spacing, the activation
error increases by $0.7$ and $0.3$\,ms (internal, external), and the completion correlation is lower by
$0.006$--$0.009$. Position errors of up to $10$\,mm therefore have no measurable effect. This range is expected to
cover the errors of photogrammetric or CT-based electrode localisation. An index-embedding model does not use the
positions and is therefore not affected by position errors, but it is less accurate when the layout changes
(\ref{supp:layouts}).

\begin{table}[htp]
\centering
\caption{Electrode-position error (fixed template layout; $80$ evenly spaced recordings per cohort). For each jitter
level (fixed displacement of every measured electrode's position in a random direction; in mm and in electrode
spacings): mean body-surface completion correlation on the held-out electrodes, mean AT and RT error against the
commercial reference, and the median paired difference to the unperturbed positions with the Wilcoxon test
($^{*}P<0.05$, $^{**}P<10^{-2}$, $^{***}P<10^{-3}$, ns = not significant).}
\label{tab:position-jitter}
\scriptsize
\begin{adjustbox}{max width=\linewidth}
\begin{tabular}{lrrrrrrr}
\toprule
Cohort & jitter (mm) & spacings & BSP CC & AT MAE (ms) & $\Delta$AT & RT MAE (ms) & $\Delta$RT \\
\midrule
internal & 0 & 0.00 & 0.873 & 12.50 & -- & 25.84 & -- \\
 & 5 & 0.16 & 0.872 & 12.22 & $-0.03$$^{\mathrm{ns}}$ & 25.39 & $-0.05$$^{\mathrm{ns}}$ \\
 & 10 & 0.33 & 0.872 & 12.51 & $-0.01$$^{\mathrm{ns}}$ & 25.58 & $-0.01$$^{\mathrm{ns}}$ \\
 & 20 & 0.65 & 0.871 & 13.05 & $+0.11$$^{*}$ & 26.71 & $+0.26$$^{*}$ \\
 & 40 & 1.31 & 0.865 & 13.16 & $+0.66$$^{**}$ & 25.39 & $+0.35$$^{\mathrm{ns}}$ \\
\midrule
external & 0 & 0.00 & 0.941 & 9.05 & -- & 19.17 & -- \\
 & 5 & 0.17 & 0.941 & 9.03 & $+0.00$$^{\mathrm{ns}}$ & 19.39 & $+0.03$$^{\mathrm{ns}}$ \\
 & 10 & 0.34 & 0.940 & 9.08 & $+0.02$$^{\mathrm{ns}}$ & 19.53 & $+0.08$$^{\mathrm{ns}}$ \\
 & 20 & 0.68 & 0.938 & 9.18 & $+0.11$$^{*}$ & 20.25 & $+0.18$$^{*}$ \\
 & 40 & 1.35 & 0.932 & 9.51 & $+0.25$$^{*}$ & 19.37 & $+0.37$$^{\mathrm{ns}}$ \\
\bottomrule
\end{tabular}
\end{adjustbox}
\end{table}

\paragraph{Seed disagreement.} The three training seeds of the final configuration (\ref{supp:robust}) were each used
to complete every test recording. Where their activation maps disagree, the completion tends to be less accurate. For
every recording, the seed disagreement $\sigma_{\mathrm{seed}}$ is the mean over the commercial-gated vertices of the
standard deviation of the activation times of the three seeds (median $3.0$\,ms internally, $1.8$\,ms externally;
Supplementary Table~\ref{tab:seed-reliability}). $\sigma_{\mathrm{seed}}$ correlates with the activation error of the
seed-$42$ map against the commercial reference (Spearman $\rho=0.63$ and $0.56$, internal and external) and against
the full-vest inverse ($0.61$ and $0.62$). We flagged the $20\%$ of recordings with the largest
$\sigma_{\mathrm{seed}}$ ($\sigma_{\mathrm{seed}}>5.0$\,ms internally, $>2.9$\,ms externally). Internally the flagged
recordings have a median activation error against the commercial reference of $22.6$\,ms, against $10.0$\,ms for the
remaining recordings ($12.4$ against $7.4$\,ms externally; Mann--Whitney $P<10^{-11}$ on both cohorts). Against the
full vest the medians are $18.5$ against $6.9$\,ms and $6.0$ against $2.8$\,ms. The area under the ROC curve of
$\sigma_{\mathrm{seed}}$ for identifying the recordings in the decile with the largest error against the commercial
reference is $0.80$ and $0.84$. The flagged internal recordings also have a larger deviation of the left-ventricular
activation time from the full vest (median $18$ against $4$\,ms; $\rho=0.37$; AUC $0.70$ for a deviation above
$10$\,ms), whereas externally the deviations are small in both groups ($3$ against $2$\,ms). An absolute rule
($\sigma_{\mathrm{seed}}>5$\,ms) flags about the same $20\%$ internally but only $4\%$ externally, where the seed
disagreement is generally lower, so the percentile rule is more practical. There are two caveats. First,
$\sigma_{\mathrm{seed}}$ also correlates with the error of the full-vest inverse itself against the commercial
reference ($\rho=0.56$ and $0.52$). It therefore identifies difficult recordings (noisy leads, atypical anatomy) and
not failures specific to the completion. Second, the three seeds agree less on repolarisation (the same disagreement
computed for RT on the T-gated vertices: median $5.7$ and $3.9$\,ms, $\rho$ with the RT error $0.49$ and $0.57$).
Averaging the maps of the three seeds lowers the activation error from $13.15$ to $12.68$\,ms internally and from
$9.14$ to $9.02$\,ms externally (repolarisation $27.0\to26.7$ and $20.2\to19.7$\,ms). This requires three times the
inference cost, which for three completions and inverses is about $5.4$\,s per $5$-s recording with a GPU
(\ref{supp:cost}).

\begin{table}[htp]
\centering
\caption{Seed disagreement and completion error (fixed template layout, $N{=}16$). $\sigma_{\mathrm{seed}}$ (seed disagreement): mean over the commercial-gated
vertices of the SD of the activation times of the three training seeds (median [IQR] over recordings); $\rho$: Spearman
correlation of $\sigma_{\mathrm{seed}}$ with the activation error of the seed-$42$ map against the commercial reference ($E_{\mathrm{com}}$)
and against the full-vest inverse ($E_{\mathrm{vest}}$); flagged $20\%$: median $E_{\mathrm{com}}$ of the recordings
above the $80$th percentile of $\sigma_{\mathrm{seed}}$ against the rest; AUC: area under the ROC curve of $\sigma_{\mathrm{seed}}$ for identifying the
recordings in the worst decile of $E_{\mathrm{com}}$; $\rho(\sigma_{\mathrm{seed}},\Delta\mathrm{LVAT})$: correlation with the absolute
difference in left-ventricular activation time between the completion and the full vest (\ref{supp:clinical}).}
\label{tab:seed-reliability}
\scriptsize
\begin{adjustbox}{max width=\linewidth}
\begin{tabular}{lrrrrrrr}
\toprule
Cohort & $n$ & $\sigma_{\mathrm{seed}}$ median [IQR] (ms) & $\rho(\sigma_{\mathrm{seed}}, E_{\mathrm{com}})$ & $\rho(\sigma_{\mathrm{seed}}, E_{\mathrm{vest}})$ & flagged $20\%$: $E_{\mathrm{com}}$ flagged / rest & AUC (top decile $E_{\mathrm{com}}$) & $\rho(\sigma_{\mathrm{seed}}, \Delta$LVAT$)$ \\
\midrule
internal & 275 & 3.0 [2.2, 4.4] & 0.63 & 0.61 & 22.6 / 10.0 & 0.80 & 0.37 \\
external & 251 & 1.8 [1.4, 2.6] & 0.56 & 0.62 & 12.4 / 7.4 & 0.84 & 0.17 \\
\bottomrule
\end{tabular}
\end{adjustbox}
\end{table}

\section{Sensitivity analyses of the inverse and of the marker extraction}
\label{supp:sensitivity}
Every analysis of this Note repeats the stored evaluation of the fixed template layout at $N{=}16$ (the completion
model of the main text, one training seed) on the same test recordings, with one element of the pipeline changed at a
time. The first row of each cohort in Supplementary Table~\ref{tab:sens-variants} reproduces the evaluation of the
main text. The reproduction is exact for the full-vest inverse and the completion, and within $0.02$\,ms in the cohort
means for the VC-only inverse, which was computed again. The sources are the VC-only inverse (the $16$ visible
channels passed to the inverse without completion), the full-vest inverse and the completion (PosQ-MAE), all scored
against the commercial reference. Changes are mean paired differences over the recordings evaluated under both
settings, with a two-sided Wilcoxon signed-rank test over recordings. All comparisons are exploratory. They bound the
influence of a choice and do not establish an effect. Where a variant changes the filter, the search window or the
time base, the markers of the commercial reference are extracted again with the same setting, so that the sources and
the reference are always processed in the same way.

\paragraph{Boundary rows of the inverse.} In the method-of-fundamental-solutions system each active electrode
contributes a Dirichlet row and a homogeneous Neumann (zero-flux) row, and an unmeasured torso node contributes no
row. The zero-flux condition holds at every torso node, whether or not it is measured. The variant therefore imposes
it at all $252$ torso nodes for every source and keeps the Dirichlet rows at the active electrodes. The errors change
by less than $0.3$\,ms at $N{=}16$ (Supplementary Table~\ref{tab:sens-variants}). For the VC-only inverse across
$N{=}4$--$64$, they change by at most $0.4$\,ms in activation and $1.1$\,ms in repolarisation time (Supplementary
Table~\ref{tab:sens-vconly-n}). The errors of the completion change by at most $0.04$\,ms. The additional rows also do
not restore the amplitude of the VC-only inverse. The ratio of its epicardial amplitude to that of the commercial
reference increases only from $0.02$ to $0.03$ (internal) and from $0.02$ to $0.06$ (external). Its temporal
correlation with the reference potentials (median over vertices) is unchanged ($0.64$ and $0.84$), and the L-curve
selects the same regularisation ($\lambda$ median $0.62$ with and without the rows, against $0.013$ and $0.008$ for
the full-vest inverse). The lower accuracy of the VC-only inverse is therefore not caused by the missing zero-flux
rows. It is consistent with the small number of potential constraints that this inverse receives.

\paragraph{Regularisation of the VC-only inverse.} The L-curve selects the largest admissible weight ($0.62$) for the
VC-only inverse at $N{=}16$ in every recording, against a median of $0.013$ (internal) and $0.008$ (external) for the
full-vest inverse. The resulting epicardial field has $2\%$ of the reference amplitude. Three alternatives were
examined ((ii) and (iii) in Supplementary Table~\ref{tab:review2-lamcal}; (i) in Supplementary Data~1). (i) The floor
$\lambda_{\text{floor}}$ was re-calibrated per electrode count for the VC-only inverse itself, by grid search over
$\{10^{-3},3\times10^{-3},10^{-2},3\times10^{-2},10^{-1}\}$ on $20$ validation recordings. Where this improves the
cohort means, it does so by at most $0.9$\,ms in activation and $2.0$\,ms in repolarisation ($N{=}32$, external: AT
$10.8\!\to\!9.9$\,ms, RT $21.6\!\to\!19.6$\,ms). At $N{=}64$ it increases the errors of the VC-only inverse (internal
AT $16.5\to17.5$\,ms; external AT $9.1\to10.8$\,ms, RT $18.6\to21.7$\,ms), and at $N{=}32$ it increases the internal
repolarisation error ($44.1\to45.0$\,ms). The errors at $N{=}16$ remain $19.9$\,ms (internal) and $11.4$\,ms
(external). (ii) The best $\lambda$ for each recording was chosen on the $13$-point grid to minimise the activation
error against the commercial reference. This is a bound that no deployable rule can reach. It lowers the VC-only
activation error from $19.8$ to $15.5$\,ms internally and from $11.4$ to $9.3$\,ms externally (repolarisation
$44.8\to43.2$ and $23.3\to21.1$\,ms). These errors are still higher than those of the completion with the standard
rule ($13.1$ and $9.1$\,ms; $27.0$ and $20.2$\,ms). (iii) A deployable calibrated weight was defined as one fixed
value per $N$, chosen on the validation recordings as the weight of the $13$-point grid with the lowest mean
activation error against the commercial reference ($0.003$ at $N{=}4$, $0.0079$ at $8$ and $16$, $0.0049$ at $32$ and
$0.003$ at $64$). It restores the amplitude of the VC-only field (scale ratio $0.8$--$2.1$ internally and $0.5$--$1.3$
externally, against $0.01$--$0.02$ under the L-curve for $N\le16$) and lowers its activation error by $0.4$--$1.9$\,ms
internally and $0.8$--$1.5$\,ms externally. The completion is still more accurate at every $N$ internally ($-1.7$ to
$-9.3$\,ms, patient-level means, one-sided $t$-test $P\le0.014$) and up to $N{=}32$ externally ($-0.5$ to $-1.7$\,ms,
$P<10^{-3}$). At $N{=}64$ the error of the calibrated VC-only inverse is $0.2$\,ms lower than that of the completion
externally, as is that of TPS interpolation. The comparison of the completion with this tuned baseline at $N{=}16$ is
a sensitivity analysis of the primary superiority comparison. The difference is $-4.8$\,ms ($95\%$ CI $-6.8$ to
$-2.8$) internally and $-1.1$\,ms ($-1.5$ to $-0.6$) externally (Table~2 of the main text). Internally the calibrated
VC-only inverse reaches $16.0$\,ms only with $64$ electrodes, which is higher than the error of the completion from
eight electrodes. The loss of amplitude of the VC-only inverse under the L-curve is therefore a consequence of that
rule and not of the few-electrode inverse itself. Its lower accuracy is not explained by the rule.

\begin{table}[htp]
\centering
\caption{The VC-only inverse with the L-curve rule, with the regularisation weight calibrated per $N$ on the validation split
(value in the row label), with the best weight for each recording, chosen against the reference ($N{=}16$ only), and
PosQ-MAE: cohort mean AT and RT MAE against the commercial reference (ms) and the ratio of the epicardial amplitude
to that of the reference (scale ratio), fixed template layout.}
\label{tab:review2-lamcal}
\scriptsize
\begin{adjustbox}{max width=\linewidth}
\begin{tabular}{llcccccc}
\toprule
 & & \multicolumn{3}{c}{internal} & \multicolumn{3}{c}{external} \\
\cmidrule(lr){3-5}\cmidrule(lr){6-8}
$N$ & Source & AT MAE & RT MAE & scale ratio & AT MAE & RT MAE & scale ratio \\
\midrule
4 & VC-only, L-curve $\lambda$ & 24.0 & 44.1 & 0.01 & 14.9 & 30.3 & 0.01 \\
 & VC-only, calibrated $\lambda{=}0.003$ & 23.1 & 42.6 & 0.83 & 13.9 & 28.2 & 0.66 \\
 & PosQ-MAE & 17.2 & 31.7 & 0.81 & 12.0 & 27.6 & 0.93 \\
\midrule
8 & VC-only, L-curve $\lambda$ & 24.6 & 52.3 & 0.02 & 12.4 & 25.3 & 0.01 \\
 & VC-only, calibrated $\lambda{=}0.0079$ & 23.5 & 50.5 & 0.91 & 11.6 & 24.1 & 0.49 \\
 & PosQ-MAE & 15.0 & 30.4 & 1.10 & 10.1 & 22.7 & 1.03 \\
\midrule
16 & VC-only, L-curve $\lambda$ & 19.8 & 44.8 & 0.02 & 11.4 & 23.3 & 0.02 \\
 & VC-only, calibrated $\lambda{=}0.0079$ & 17.9 & 43.7 & 0.99 & 10.2 & 21.7 & 0.72 \\
 & VC-only, best $\lambda$ per recording & 15.5 & 43.2 & 1.03 & 9.3 & 21.1 & 0.77 \\
 & PosQ-MAE & 13.1 & 27.0 & 1.26 & 9.1 & 20.2 & 1.19 \\
\midrule
32 & VC-only, L-curve $\lambda$ & 17.5 & 44.1 & 0.42 & 10.8 & 21.6 & 0.21 \\
 & VC-only, calibrated $\lambda{=}0.004868$ & 17.1 & 44.3 & 1.68 & 9.3 & 19.7 & 1.07 \\
 & PosQ-MAE & 13.3 & 29.7 & 1.36 & 8.8 & 18.7 & 1.19 \\
\midrule
64 & VC-only, L-curve $\lambda$ & 16.5 & 41.8 & 1.16 & 9.1 & 18.6 & 0.97 \\
 & VC-only, calibrated $\lambda{=}0.003$ & 16.0 & 44.4 & 2.10 & 8.2 & 16.8 & 1.32 \\
 & PosQ-MAE & 13.9 & 35.0 & 1.55 & 8.4 & 17.4 & 1.29 \\
\bottomrule
\end{tabular}
\end{adjustbox}
\end{table}

\paragraph{Substitution of failed template electrodes.} In the fixed template layout a template electrode that is
flagged as missing is replaced by its nearest active electrode. A physically sparse array cannot do this. Without
substitution the failed electrodes are omitted and the model completes the field from the remaining ones
($N_{\mathrm{eff}}$ mean $12.7$ internally, where $3.3$ of the $16$ template electrodes fail on average, and $16.0$
externally, where the selection fills $47$ of the $57$ failed positions with active channels that lack a registered
position). The internal activation error of the completion increases from $13.1$ to $14.5$\,ms ($+1.3$\,ms,
$P<0.001$). It is then similar to that of the full-vest inverse ($14.7$\,ms) and lower than that of the VC-only
inverse ($19.6$\,ms). Its repolarisation error does not increase ($27.0\to26.1$\,ms, n.s.). Non-inferiority to the
full vest within $2$\,ms holds externally ($+1.2$\,ms, $+0.8$ to $+1.6$; $P<10^{-3}$) but is not established
internally, where the confidence interval of the $-0.4$-ms mean difference reaches $+2.0$\,ms ($P{=}0.026$). The
activation error of the VC-only inverse with the same reduced electrode set changes by $-0.2$\,ms (n.s.). Its mean
repolarisation error decreases by $5.8$\,ms ($P{=}0.04$), but the median change is $-0.1$\,ms and the per-recording
changes exceed $10$\,ms in either direction in $123$ of $275$ recordings. This indicates that its repolarisation maps
are unstable and not that the reduced set gives a systematic improvement. The external cohort, where $0.2$ electrodes
per recording are substituted, is unchanged.

\paragraph{Signal reference.} The channels of the vest share the manufacturer's reference, which a sparse device
cannot reproduce. Two variants re-reference the $16$ visible channels before they are passed to the model and to the
VC-only inverse: to their own mean (common average) or to one of them (the first template electrode). The held-out
channels, the full-vest inverse and the reference are not changed. The VC-only inverse is invariant, because the
inverse removes the spatial mean of its active electrodes at every sample before solving. The completion was trained
with the reference of the vest and is affected. Internally its activation error increases by $0.4$\,ms (n.s.) with the
common average and by $0.8$\,ms ($P<0.001$) with the single-electrode reference, and its repolarisation error by $1.7$
and $4.8$\,ms ($P<0.001$). Externally the changes are within $0.1$\,ms in activation and between $-0.7$ and $+0.5$\,ms
in repolarisation time. Under the single-electrode reference the completion is still more accurate than the VC-only
inverse ($13.9$ vs.\ $19.8$\,ms and $31.8$ vs.\ $44.8$\,ms internally). The variant trained with the visible-set
reference (below) does not depend on the reference of the vest by construction.

\paragraph{High-pass cut-off, QRS search window and time base.} The preprocessing chain was repeated with a $0.5$-Hz
instead of the $1$-Hz high-pass cut-off for every source and the commercial reference. The errors change by at most
$0.7$\,ms in activation and $0.8$\,ms in repolarisation time, and the ordering of the sources does not change. The
mean gated activation time of each source shifts by at most $0.7$\,ms and the mean repolarisation time by $0.7$ to
$2.3$\,ms (earlier with the lower cut-off), the commercial reference included. The filter-dependent bias of absolute
repolarisation values is therefore of the order of $1$--$2$\,ms and is shared by every source. Widening the activation
search window from $[R-50,\,R+80]$ to $[R-50,\,R+120]$\,ms increases the internal activation error of every source, by
$2.7$\,ms (VC-only inverse), $1.8$\,ms (full vest) and $1.1$\,ms (completion). This is consistent with the wider
window including later deflections of the broad paced and bundle-branch-block complexes of this cohort. The external
changes are within $0.05$\,ms and the ordering of the sources is unchanged. A ceiling or floor effect would appear as
activation times at a boundary of the window. The fraction of gated vertices with such activation times is
$2.5$--$3.5\%$ at the start and $0.5$--$1.6\%$ at the end internally and below $1\%$ externally, the commercial
reference included. It is lowest for the completion except at the end of the window externally. Moving the start of
the window to $R-80$ or $R-100$\,ms removes most of this floor effect (the 5th percentile of the commercial activation
times lies on the window start in $6\%$ and $4\%$ of the internal recordings instead of $20\%$, and in none
externally). However, it increases the internal activation error of every source: the completion from $13.1$ to $14.8$
and $16.1$\,ms, the full-vest inverse from $14.7$ to $16.7$ and $18.0$\,ms and the VC-only inverse from $19.8$ to
$22.8$ and $24.9$\,ms. The increase is concentrated in the paced and unlabelled recordings (at $R-100$\,ms $+2.7$ to
$+6.5$\,ms, against at most $+0.6$\,ms in intrinsic rhythm). This is consistent with the earlier window including the
pacing stimulus, which is not blanked. Externally the errors change by at most $0.2$\,ms. The ordering of the sources
is unchanged, and the completion remains within the non-inferiority margin of the full vest (patient-level mean
difference $-1.7$ [$-4.2$, $+0.8$] and $-1.5$ [$-4.6$, $+1.7$]\,ms internally, $+1.3$ [$+0.9$, $+1.7$]\,ms
externally). The internal clinical activation measures are longer with the earlier window (left-ventricular activation
time of the full-vest maps $78.9$, $86.2$ and $89.8$\,ms; total activation time $81.1$, $88.3$ and $92.0$\,ms). The
limits of agreement of the left-ventricular activation time widen from $\pm41$ to $\pm48$ and $\pm49$\,ms, and those
between the two full-vest solutions from $\pm32$ to $\pm41$ and $\pm46$\,ms. The four activation measures remain
equivalent within the margins on both cohorts, and the mean activation--recovery interval remains at the margin
internally (upper bound of the $90\%$ confidence interval $10.3$, $10.0$ and $10.7$\,ms). On the replication split the
onset lies on the window start in $30\%$ of the recordings. The earlier windows reduce this to $19\%$ and $12\%$ and
increase every error (completion $14.7$ to $18.5$ and $20.7$\,ms, full-vest inverse $13.8$ to $17.1$ and $19.8$\,ms).
The point estimate of the difference between the completion and the full vest remains within the margin ($+1.5$ and
$+1.0$\,ms), and the four activation measures remain equivalent. The beats of each source are detected on its own
epicardial field. The resulting per-recording time-base offsets to the commercial reference are small ($+1.6$\,ms for
the full-vest inverse, $+0.6$\,ms for the completion and $-0.3$\,ms for the VC-only inverse internally; $+0.3$ to
$+0.7$\,ms externally), and removing them lowers the errors of every source by $0.4$--$1.0$\,ms. With a shared time
base, the beats are detected once on the measured body-surface field and the same R peaks are used for every source
and for the reference. This lowers every error (Supplementary Data~1). When the beats are detected on the $16$ visible
electrodes only, which is possible in a sparse deployment, the errors decrease by $0.7$--$1.6$\,ms in activation and
$5.4$--$10.1$\,ms in repolarisation time internally ($12.5$\,ms for the completion against $13.5$ and $18.2$\,ms;
$21.6$ against $28.6$ and $34.7$\,ms) and by $0.8$--$1.6$ and $0.9$--$2.0$\,ms externally. When they are detected on
all active channels, the errors decrease by $2.3$--$4.3$ and $4.5$--$8.6$\,ms internally. The ordering of the sources
is unchanged in every case. The main analysis keeps per-source detection because it treats every source identically
and because the reference maps were extracted in the same way.

\begin{table}[htp]
\centering
\caption{Sensitivity of the $N{=}16$ errors to one change of the pipeline at a time (fixed template layout; cohort mean over
recordings of the per-recording mean absolute error against the commercial reference, ms). In parentheses: mean paired
change relative to the evaluation of the main text (first row of each cohort) over the recordings evaluated under both
settings, with a two-sided Wilcoxon signed-rank test over recordings ($^{***}$ $P<0.001$, $^{**}$ $P<0.01$, $^{*}$
$P<0.05$, ns $P\ge0.05$). `--': not evaluated because the variant leaves that source unchanged (the best $\lambda$ per
recording applies to the VC-only inverse; substitution and re-referencing act on the $16$ visible channels only). In
the row with all valid electrodes visible no VC-only source exists, and the PosQ-MAE column is the full-vest field
with the missing electrodes completed. The last row of each cohort is the fourth cell of the $2\times2$ design of the
text: the PosQ-MAE column is the $16$-electrode completion with the completed missing electrodes added as rows of the
inverse (internal activation change: mean $-0.22$\,ms, median $+0.21$\,ms). $N_{\mathrm{eff}}$: mean number of visible
electrodes without substitution; $N$: mean number of visible electrodes when all valid electrodes are visible.}
\label{tab:sens-variants}
\scriptsize
\begin{adjustbox}{max width=\linewidth}
\begin{tabular}{llcccccc}
\toprule
 & & \multicolumn{3}{c}{AT MAE (ms)} & \multicolumn{3}{c}{RT MAE (ms)} \\
\cmidrule(lr){3-5}\cmidrule(lr){6-8}
Cohort & Evaluation & VC-only & full vest & PosQ-MAE & VC-only & full vest & PosQ-MAE \\
\midrule
internal & paper evaluation & 19.8 & 14.7 & 13.1 & 44.8 & 38.5 & 27.0 \\
 & zero-flux rows at all torso nodes & 19.8 ($-0.01^{***}$) & 14.6 ($-0.11^{*}$) & 13.2 ($+0.04^{\mathrm{ns}}$) & 44.7 ($-0.06^{***}$) & 38.3 ($-0.15^{***}$) & 27.0 ($+0.00^{*}$) \\
 & best $\lambda$ per recording (VC-only) & 15.5 ($-4.29^{***}$) & -- & -- & 43.2 ($-1.55^{*}$) & -- & -- \\
 & no substitution of failed template electrodes ($N_{\mathrm{eff}}$ 12.7) & 19.6 ($-0.17^{\mathrm{ns}}$) & -- & 14.5 ($+1.34^{***}$) & 39.0 ($-5.77^{*}$) & -- & 26.1 ($-0.94^{\mathrm{ns}}$) \\
 & visible channels re-referenced to their mean & 19.8 ($+0.00^{\mathrm{ns}}$) & -- & 13.6 ($+0.44^{\mathrm{ns}}$) & 44.8 ($-0.00^{\mathrm{ns}}$) & -- & 28.7 ($+1.70^{***}$) \\
 & visible channels referenced to one electrode & 19.8 ($-0.00^{\mathrm{ns}}$) & -- & 13.9 ($+0.77^{***}$) & 44.8 ($-0.00^{\mathrm{ns}}$) & -- & 31.8 ($+4.75^{***}$) \\
 & high-pass cut-off $0.5$\,Hz, reference alike & 20.4 ($+0.58^{\mathrm{ns}}$) & 15.4 ($+0.73^{***}$) & 13.4 ($+0.28^{*}$) & 44.2 ($-0.15^{\mathrm{ns}}$) & 38.9 ($+0.60^{\mathrm{ns}}$) & 27.0 ($+0.37^{\mathrm{ns}}$) \\
 & QRS window $[R-50,\,R+120]$\,ms & 22.4 ($+2.66^{***}$) & 16.5 ($+1.80^{***}$) & 14.2 ($+1.07^{***}$) & 44.8 ($+0.05^{\mathrm{ns}}$) & 38.6 ($+0.16^{\mathrm{ns}}$) & 26.9 ($-0.16^{\mathrm{ns}}$) \\
 & shared time base (R peaks from the body surface) & 15.5 ($-4.27^{***}$) & 11.5 ($-3.16^{***}$) & 10.8 ($-2.33^{***}$) & 36.2 ($-8.64^{***}$) & 30.9 ($-7.61^{***}$) & 22.5 ($-4.51^{**}$) \\
 & all valid electrodes visible, only missing ones completed ($N$ 190) & -- & 14.7 ($+0.00^{\mathrm{ns}}$) & 13.4 ($+0.29^{\mathrm{ns}}$) & -- & 38.5 ($+0.00^{\mathrm{ns}}$) & 32.9 ($+5.91^{***}$) \\
 & $16$ electrodes visible, completed missing electrodes added as rows & -- & -- & 12.9 ($-0.22^{**}$) & -- & -- & 26.1 ($-0.90^{\mathrm{ns}}$) \\
\midrule
external & paper evaluation & 11.4 & 7.9 & 9.1 & 23.2 & 16.2 & 20.2 \\
 & zero-flux rows at all torso nodes & 11.3 ($-0.17^{***}$) & 7.9 ($-0.00^{\mathrm{ns}}$) & 9.1 ($-0.00^{\mathrm{ns}}$) & 23.0 ($-0.23^{**}$) & 16.2 ($+0.00^{\mathrm{ns}}$) & 20.2 ($-0.00^{\mathrm{ns}}$) \\
 & best $\lambda$ per recording (VC-only) & 9.3 ($-2.16^{***}$) & -- & -- & 21.1 ($-2.12^{***}$) & -- & -- \\
 & no substitution of failed template electrodes ($N_{\mathrm{eff}}$ 16.0) & 11.4 ($-0.02^{\mathrm{ns}}$) & -- & 9.1 ($-0.02^{\mathrm{ns}}$) & 23.2 ($-0.02^{\mathrm{ns}}$) & -- & 20.1 ($-0.10^{\mathrm{ns}}$) \\
 & visible channels re-referenced to their mean & 11.4 ($+0.00^{\mathrm{ns}}$) & -- & 9.0 ($-0.11^{\mathrm{ns}}$) & 23.2 ($-0.00^{\mathrm{ns}}$) & -- & 19.6 ($-0.65^{\mathrm{ns}}$) \\
 & visible channels referenced to one electrode & 11.4 ($+0.00^{\mathrm{ns}}$) & -- & 9.2 ($+0.08^{\mathrm{ns}}$) & 23.2 ($-0.00^{\mathrm{ns}}$) & -- & 20.7 ($+0.47^{*}$) \\
 & high-pass cut-off $0.5$\,Hz, reference alike & 11.4 ($+0.00^{\mathrm{ns}}$) & 8.0 ($+0.16^{***}$) & 9.2 ($+0.02^{\mathrm{ns}}$) & 23.2 ($-0.02^{\mathrm{ns}}$) & 16.1 ($-0.06^{\mathrm{ns}}$) & 19.4 ($-0.79^{\mathrm{ns}}$) \\
 & QRS window $[R-50,\,R+120]$\,ms & 11.5 ($+0.05^{**}$) & 7.9 ($+0.02^{**}$) & 9.2 ($+0.03^{*}$) & 23.3 ($+0.01^{\mathrm{ns}}$) & 16.2 ($+0.01^{\mathrm{ns}}$) & 20.2 ($+0.01^{\mathrm{ns}}$) \\
 & shared time base (R peaks from the body surface) & 9.8 ($-1.64^{***}$) & 7.0 ($-0.83^{***}$) & 8.2 ($-0.92^{***}$) & 21.2 ($-2.02^{***}$) & 15.4 ($-0.80^{***}$) & 19.4 ($-0.79^{**}$) \\
 & all valid electrodes visible, only missing ones completed ($N$ 249) & -- & 7.9 ($+0.00^{\mathrm{ns}}$) & 7.9 ($-1.27^{***}$) & -- & 16.2 ($+0.00^{\mathrm{ns}}$) & 16.2 ($-4.03^{***}$) \\
 & $16$ electrodes visible, completed missing electrodes added as rows & -- & -- & 9.1 ($-0.01^{\mathrm{ns}}$) & -- & -- & 20.2 ($-0.03^{\mathrm{ns}}$) \\
\bottomrule
\end{tabular}
\end{adjustbox}
\end{table}

\begin{table}[htp]
\centering
\caption{Zero-flux rows at the active electrodes only (paper) and at all $252$ torso nodes: VC-only inverse at
$N{=}4$--$64$, cohort mean of the per-recording mean absolute error against the commercial reference (ms) and mean
paired change with its Wilcoxon signed-rank test (symbols as in Supplementary Table~\ref{tab:sens-variants}).}
\label{tab:sens-vconly-n}
\scriptsize
\begin{adjustbox}{max width=\linewidth}
\begin{tabular}{lccccccc}
\toprule
 & & \multicolumn{3}{c}{AT MAE (ms)} & \multicolumn{3}{c}{RT MAE (ms)} \\
\cmidrule(lr){3-5}\cmidrule(lr){6-8}
Cohort & $N$ & active rows & all nodes & change & active rows & all nodes & change \\
\midrule
internal & 4 & 24.0 & 24.0 & $-0.04^{***}$ & 44.1 & 43.9 & $-0.18^{***}$ \\
 & 8 & 24.6 & 24.6 & $-0.00^{**}$ & 52.3 & 52.2 & $-0.04^{*}$ \\
 & 16 & 19.8 & 19.8 & $-0.01^{***}$ & 44.8 & 44.7 & $-0.06^{***}$ \\
 & 32 & 17.5 & 17.1 & $-0.40^{***}$ & 44.1 & 44.0 & $-0.05^{*}$ \\
 & 64 & 16.5 & 16.4 & $-0.16^{**}$ & 41.8 & 41.7 & $-0.09^{\mathrm{ns}}$ \\
\midrule
external & 4 & 14.9 & 14.9 & $-0.02^{***}$ & 30.3 & 30.2 & $-0.06^{**}$ \\
 & 8 & 12.4 & 12.3 & $-0.05^{***}$ & 25.3 & 24.9 & $-0.45^{\mathrm{ns}}$ \\
 & 16 & 11.4 & 11.3 & $-0.17^{***}$ & 23.2 & 23.0 & $-0.23^{**}$ \\
 & 32 & 10.8 & 10.4 & $-0.37^{***}$ & 21.6 & 20.5 & $-1.06^{***}$ \\
 & 64 & 9.1 & 8.8 & $-0.24^{***}$ & 18.6 & 18.1 & $-0.52^{***}$ \\
\bottomrule
\end{tabular}
\end{adjustbox}
\end{table}

\paragraph{Completing only the missing electrodes.} This analysis tests directly whether the advantage arises when the
measured channels are replaced by the model output (re-synthesis; main text). The model was given all valid electrodes
as visible ($N$ mean $190$ internally and $249$ externally) and completed only the electrodes flagged as missing. The
inverse thus receives the measured value at every valid electrode and a completed value at every missing one (all
$252$ rows). Internally this field has lower errors than the full-vest inverse ($13.4$ vs.\ $14.7$\,ms in activation
and $32.9$ vs.\ $38.5$\,ms in repolarisation time). The completion from $16$ electrodes has a still lower
repolarisation error ($27.0$\,ms; $-5.9$\,ms, $P<0.001$) at the same activation accuracy ($13.1$\,ms, n.s.). The
fourth cell of this $2\times2$ design is the $16$-electrode re-synthesis with the completed missing electrodes added
as rows (last row of each cohort in Supplementary Table~\ref{tab:sens-variants}). It gives $26.1$\,ms in
repolarisation ($-0.9$\,ms against the main-text completion, n.s.) and $12.9$\,ms in activation. The activation change
is $-0.2$\,ms in the mean but $+0.2$\,ms at the median ($P{=}0.004$). The error is higher in $165$ of the $275$
recordings, and six recordings that improve by more than $10$\,ms lower the mean. The repolarisation gain therefore
comes mainly from the re-synthesis of the measured valid channels ($38.5\to27.0$\,ms without and $32.9\to26.1$\,ms
with the missing rows). Adding the completed missing electrodes lowers the error only when the measured channels are
kept ($38.5\to32.9$\,ms). Externally only $1.2$ electrodes per recording are missing on average (and $1.8$ lack a
registered position), and the errors of this field are the same as those of the full-vest inverse ($7.9$ and
$16.2$\,ms).

\paragraph{Noise on the measured electrodes.} Noise was added to every active channel of the preprocessed field, after
the filter chain and before any source is formed. It therefore affects the inputs of the VC-only inverse, the
full-vest inverse and the completion in the same way. The commercial reference is not changed. Three kinds of noise
were used, each at a fixed signal-to-noise ratio (SNR) relative to the median root-mean-square amplitude of the active
channels over the $5$-s window and independent across channels: white Gaussian noise at $20$, $10$ and $5$\,dB; white
noise band-passed to $5$--$45$\,Hz at $10$\,dB, as a surrogate of electromyographic (EMG) noise inside the passband;
and a sum of three sinusoids at $0.2$--$0.8$\,Hz at $0$\,dB, as baseline wander that remains after the $1$-Hz
high-pass (Supplementary Table~\ref{tab:sens-noise}). At $20$\,dB every error changes by less than $1.5$\,ms and the
errors of the completion by at most $0.4$\,ms. With stronger white noise the activation error of the completion is the
least sensitive of the three sources ($+0.9$ and $+1.8$\,ms internally at $10$ and $5$\,dB, against $+2.1$ and
$+5.0$\,ms for the full-vest inverse and $+6.5$ and $+10.8$\,ms for the VC-only inverse; externally $+0.3$ and
$+0.6$\,ms against $+1.3$ and $+2.3$\,ms and $+3.5$ and $+7.9$\,ms). At $5$\,dB the completion therefore has the
lowest activation error of the three sources on both cohorts ($15.0$ vs.\ $19.6$\,ms and $9.8$ vs.\ $10.1$\,ms;
externally $-0.4$\,ms, n.s.). This is the only change of ordering in any condition. In contrast, its repolarisation
error is the most sensitive internally ($+6.5$ and $+11.5$\,ms, against $+1.0$ and $+1.2$\,ms for the full-vest
inverse). Its internal advantage over the full-vest inverse ($27.0$ vs.\ $38.5$\,ms) decreases to $38.5$ vs.\
$39.7$\,ms at $5$\,dB (not significant; Supplementary Table~\ref{tab:review2-noisecross}). Externally its error
remains between those of the full-vest and the VC-only inverse ($26.9$ vs.\ $19.2$ and $41.1$\,ms). EMG-band noise at
$10$\,dB changes the activation errors by at most $1.2$\,ms but increases the repolarisation error of the completion
by $9.4$ and $9.1$\,ms (full-vest inverse $+0.7$ and $+2.7$\,ms). Baseline wander at $0$\,dB changes the activation
errors by at most $0.8$\,ms and the repolarisation error of the completion by $+3.5$ and $+1.0$\,ms. The correlation
of the completed field with the clean measured field at the held-out electrodes decreases from $0.87$ to $0.77$ and
from $0.94$ to $0.85$, which is consistent with the wander on the $16$ inputs being reproduced in the completed
channels. A likely explanation of this pattern is the following. The full-vest inverse averages independent noise over
all its valid channels ($190$ internally on average). The completion reconstructs $252$ channels from $16$ noisy ones
and was trained on filtered recordings, so in-band noise on its inputs is treated as signal and propagated to every
completed electrode. The low-amplitude T wave, whose SNR is lower than the overall SNR set by the QRS complex, is
affected first.

\begin{table}[htp]
\centering
\caption{Sensitivity of the $N{=}16$ errors to noise added to every active channel of the preprocessed body-surface field
(fixed template layout; cohort mean over recordings of the per-recording mean absolute error against the commercial
reference, ms; the reference is not changed). SNR: signal-to-noise ratio relative to the median root-mean-square
amplitude of the active channels over the $5$-s window, with independent noise per channel; EMG band: white noise
band-passed to $5$--$45$\,Hz; baseline wander: three sinusoids at $0.2$--$0.8$\,Hz with random phases, added after the
$1$-Hz high-pass. In parentheses: mean paired change relative to the noise-free evaluation of the main text (first row
of each cohort) with a two-sided Wilcoxon signed-rank test over recordings (symbols as in Supplementary
Table~\ref{tab:sens-variants}). BSP CC: correlation of the completed field with the clean measured field at the
held-out electrodes.}
\label{tab:sens-noise}
\scriptsize
\begin{adjustbox}{max width=\linewidth}
\begin{tabular}{llccccccc}
\toprule
 & & \multicolumn{3}{c}{AT MAE (ms)} & \multicolumn{3}{c}{RT MAE (ms)} & BSP CC \\
\cmidrule(lr){3-5}\cmidrule(lr){6-8}
Cohort & Added noise & VC-only & full vest & PosQ-MAE & VC-only & full vest & PosQ-MAE & PosQ-MAE \\
\midrule
internal & none (paper evaluation) & 19.8 & 14.7 & 13.1 & 44.8 & 38.5 & 27.0 & 0.874 \\
 & white, SNR $20$\,dB & 21.2 ($+1.40^{***}$) & 15.1 ($+0.39^{***}$) & 13.3 ($+0.13^{**}$) & 45.4 ($+0.62^{\mathrm{ns}}$) & 38.7 ($+0.27^{\mathrm{ns}}$) & 27.2 ($+0.18^{***}$) & 0.873 \\
 & white, SNR $10$\,dB & 26.3 ($+6.51^{***}$) & 16.8 ($+2.08^{***}$) & 14.0 ($+0.86^{***}$) & 46.7 ($+1.95^{**}$) & 39.5 ($+0.99^{\mathrm{ns}}$) & 33.5 ($+6.46^{***}$) & 0.856 \\
 & white, SNR $5$\,dB & 30.6 ($+10.81^{***}$) & 19.6 ($+4.95^{***}$) & 15.0 ($+1.82^{***}$) & 47.8 ($+2.96^{***}$) & 39.7 ($+1.18^{\mathrm{ns}}$) & 38.5 ($+11.45^{***}$) & 0.830 \\
 & EMG band ($5$--$45$\,Hz), SNR $10$\,dB & 20.1 ($+0.32^{***}$) & 15.1 ($+0.38^{***}$) & 14.4 ($+1.24^{***}$) & 47.5 ($+2.73^{***}$) & 39.2 ($+0.71^{**}$) & 36.5 ($+9.44^{***}$) & 0.844 \\
 & baseline wander ($0.2$--$0.8$\,Hz), SNR $0$\,dB & 20.1 ($+0.31^{\mathrm{ns}}$) & 14.8 ($+0.09^{*}$) & 13.3 ($+0.15^{***}$) & 45.4 ($+0.62^{\mathrm{ns}}$) & 38.4 ($-0.07^{\mathrm{ns}}$) & 30.5 ($+3.51^{***}$) & 0.766 \\
\midrule
external & none (paper evaluation) & 11.4 & 7.9 & 9.1 & 23.2 & 16.2 & 20.2 & 0.944 \\
 & white, SNR $20$\,dB & 12.2 ($+0.74^{***}$) & 8.2 ($+0.29^{***}$) & 9.2 ($+0.01^{**}$) & 24.4 ($+1.13^{***}$) & 16.6 ($+0.47^{***}$) & 20.6 ($+0.36^{**}$) & 0.943 \\
 & white, SNR $10$\,dB & 14.9 ($+3.50^{***}$) & 9.1 ($+1.25^{***}$) & 9.5 ($+0.31^{***}$) & 32.4 ($+9.12^{***}$) & 17.5 ($+1.29^{***}$) & 23.1 ($+2.88^{***}$) & 0.927 \\
 & white, SNR $5$\,dB & 19.4 ($+7.94^{***}$) & 10.1 ($+2.28^{***}$) & 9.8 ($+0.64^{***}$) & 41.1 ($+17.88^{***}$) & 19.2 ($+3.05^{***}$) & 26.9 ($+6.72^{***}$) & 0.901 \\
 & EMG band ($5$--$45$\,Hz), SNR $10$\,dB & 11.8 ($+0.36^{*}$) & 8.2 ($+0.31^{***}$) & 9.5 ($+0.34^{***}$) & 30.6 ($+7.30^{***}$) & 18.8 ($+2.68^{***}$) & 29.3 ($+9.12^{***}$) & 0.915 \\
 & baseline wander ($0.2$--$0.8$\,Hz), SNR $0$\,dB & 11.6 ($+0.13^{\mathrm{ns}}$) & 8.7 ($+0.80^{***}$) & 9.3 ($+0.20^{\mathrm{ns}}$) & 23.2 ($-0.07^{\mathrm{ns}}$) & 18.1 ($+1.94^{***}$) & 21.2 ($+1.03^{***}$) & 0.853 \\
\bottomrule
\end{tabular}
\end{adjustbox}
\end{table}

\paragraph{Added noise with cross-completion.} If the repolarisation advantage of the re-synthesis were due to the
removal of channel-independent noise, it should increase when such noise is added to every electrode, because the
commercial reference is not affected by the added noise. Supplementary Table~\ref{tab:review2-noisecross} repeats the
white-noise levels with the cross-completion of the two halves of the vest, in which every channel is re-synthesised
from the noisy other half. In activation the prediction holds. Internally the advantage of the cross-completion over
the raw full-vest inverse increases from $0.9$\,ms (not significant) to $1.4$, $3.1$ and $5.7$\,ms at $20$, $10$ and
$5$\,dB ($P<0.001$). Externally the cross-completion is $1.1$\,ms less accurate without added noise, does not differ
from the full-vest inverse at $10$\,dB and is $1.1$\,ms more accurate at $5$\,dB. In repolarisation the prediction
does not hold. The error of the full-vest inverse itself increases by only $1.2$\,ms at $5$\,dB internally and by
$3.0$\,ms externally, whereas that of the cross-completion increases by $10.2$ and $1.9$\,ms. Its internal advantage
therefore decreases from $14.8$ to $5.8$\,ms, and its external disadvantage decreases only from $3.1$ to $2.0$\,ms.
These results argue against the removal of channel-independent noise as the explanation of the internal repolarisation
advantage (see also the simulated noise levels of \ref{supp:sim}).

\begin{table}[htp]
\centering
\caption{White noise added to every active channel (SNR relative to the median RMS amplitude of the active channels; the
commercial reference untouched) with the cross-completion of the two halves of the vest ($N{=}16$, fixed template
layout): cohort mean MAE against the commercial reference (ms) of the raw full-vest inverse, the cross-completion,
the $16$-electrode completion and the VC-only inverse; in parentheses the mean paired difference from the full-vest
inverse at the same noise level (two-sided Wilcoxon signed-rank test).}
\label{tab:review2-noisecross}
\scriptsize
\begin{adjustbox}{max width=\linewidth}
\begin{tabular}{llcccccccc}
\toprule
 & & \multicolumn{4}{c}{AT MAE (ms)} & \multicolumn{4}{c}{RT MAE (ms)} \\
\cmidrule(lr){3-6}\cmidrule(lr){7-10}
Cohort & Added noise & full vest & cross-completion & PosQ-MAE $16$ & VC-only $16$ & full vest & cross-completion & PosQ-MAE $16$ & VC-only $16$ \\
\midrule
internal & none & 14.7 & 13.8 ($-0.94^{\mathrm{ns}}$) & 13.1 ($-1.55^{*}$) & 19.8 ($+5.08^{***}$) & 38.5 & 23.7 ($-14.76^{***}$) & 27.0 ($-11.46^{***}$) & 44.8 ($+6.32^{***}$) \\
 & white, 20 dB & 15.1 & 13.7 ($-1.42^{***}$) & 13.3 ($-1.81^{***}$) & 21.2 ($+6.09^{***}$) & 38.7 & 24.0 ($-14.74^{***}$) & 27.2 ($-11.55^{***}$) & 45.4 ($+6.67^{***}$) \\
 & white, 10 dB & 16.8 & 13.7 ($-3.12^{***}$) & 14.0 ($-2.77^{***}$) & 26.3 ($+9.52^{***}$) & 39.5 & 28.2 ($-11.23^{***}$) & 33.5 ($-5.99^{***}$) & 46.7 ($+7.28^{***}$) \\
 & white, 5 dB & 19.6 & 13.9 ($-5.72^{***}$) & 15.0 ($-4.68^{***}$) & 30.6 ($+10.95^{***}$) & 39.7 & 33.9 ($-5.80^{***}$) & 38.5 ($-1.19^{\mathrm{ns}}$) & 47.8 ($+8.10^{***}$) \\
\midrule
external & none & 7.9 & 8.9 ($+1.08^{***}$) & 9.1 ($+1.28^{***}$) & 11.4 ($+3.58^{***}$) & 16.2 & 19.3 ($+3.10^{***}$) & 20.2 ($+4.04^{***}$) & 23.2 ($+7.08^{***}$) \\
 & white, 20 dB & 8.2 & 8.9 ($+0.79^{***}$) & 9.2 ($+1.00^{***}$) & 12.2 ($+4.02^{***}$) & 16.6 & 19.1 ($+2.42^{***}$) & 20.6 ($+3.92^{***}$) & 24.4 ($+7.74^{***}$) \\
 & white, 10 dB & 9.1 & 9.1 ($-0.01^{\mathrm{ns}}$) & 9.5 ($+0.34^{***}$) & 14.9 ($+5.83^{***}$) & 17.5 & 19.7 ($+2.27^{***}$) & 23.1 ($+5.62^{***}$) & 32.4 ($+14.91^{***}$) \\
 & white, 5 dB & 10.1 & 9.1 ($-1.05^{***}$) & 9.8 ($-0.36^{\mathrm{ns}}$) & 19.4 ($+9.24^{***}$) & 19.2 & 21.2 ($+1.95^{***}$) & 26.9 ($+7.70^{***}$) & 41.1 ($+21.91^{***}$) \\
\bottomrule
\end{tabular}
\end{adjustbox}
\end{table}

\paragraph{Denoising of the full-vest field.} If the internal repolarisation advantage of the completion over the
full-vest inverse is a denoising effect, a denoised full-vest field should show it too. Supplementary
Table~\ref{tab:sens-denoise} applies three denoisers to the full-vest field before the inverse. The first is a generic
low-rank smoother: the singular-value decomposition of the active-channel-by-time matrix is truncated to rank $8$,
$16$ or $32$. It does not reproduce the gain. Rank $32$ leaves both cohorts unchanged, rank $16$ increases the
internal errors by $0.3$ and $1.6$\,ms and rank $8$ by $1.9$ and $5.9$\,ms. Taking the $16$ template electrodes from
the rank-$16$ field does not improve the completion either ($13.8$ and $29.7$ vs.\ $13.1$ and $27.0$\,ms internally;
unchanged externally), nor the VC-only inverse. The model itself, used as a denoiser, does reproduce the gain. Every
valid registered electrode was made visible and every electrode position was queried through the position-queried
decoder, so that the inverse receives a re-synthesised value at each measured channel and no electrode is added. The
internal repolarisation error then decreases to $24.2$\,ms ($-14.3$\,ms against the raw full-vest inverse, $P<0.001$),
which is lower than that of the $16$-electrode completion ($27.0$\,ms; mean paired difference $-2.8$\,ms, median
$-1.1$\,ms, $P<0.001$). The activation error is $14.0$\,ms ($-0.7$\,ms against the full-vest inverse, n.s.). The
cross-completion of two random halves of the valid electrodes, each half re-synthesised from the other, gives $13.8$
and $23.7$\,ms internally and $8.9$ and $19.3$\,ms externally. On the external cohort the all-visible re-synthesis
increases the error by $1.0$ and $3.1$\,ms against the raw full-vest inverse (both $P<0.001$). This is close to the
increase with the $16$-electrode completion ($1.3$ and $4.0$\,ms). The external change in error is therefore mostly
due to the learned model and not to the sub-sampling to $16$ electrodes ($0.2$ and $0.9$\,ms, $P<0.001$). The internal
gain is thus obtained with the learned model and not with low-rank smoothing of the measured field. Whether the model
removes noise or reproduces the smoothness of the commercial maps remains open.

\begin{table}[htp]
\centering
\caption{Denoising of the full-vest field before the inverse (fixed template layout, $N{=}16$ where a $16$-electrode
source is involved; cohort mean over recordings of the per-recording mean absolute error against the commercial
reference, ms). SVD rank $k$: the active-channel-by-time matrix is truncated to its $k$ leading singular
components. Re-synthesis by PosQ-MAE: the model receives valid registered electrodes as visible and the inverse
receives the model's output at every valid electrode, no electrode being added; with all electrodes visible, every
electrode position is queried through the position-queried decoder, and in the cross-completion the valid
electrodes are split into two random halves, each re-synthesised from the other. Rank-$16$ field: the $16$
template electrodes are taken from the rank-$16$ field before the completion or the VC-only inverse. In
parentheses: mean paired change relative to the raw full-vest inverse with a two-sided Wilcoxon signed-rank test
over recordings (symbols as in Supplementary Table~\ref{tab:sens-variants}).}
\label{tab:sens-denoise}
\scriptsize
\begin{adjustbox}{max width=\linewidth}
\begin{tabular}{lcccc}
\toprule
 & \multicolumn{2}{c}{internal} & \multicolumn{2}{c}{external} \\
\cmidrule(lr){2-3}\cmidrule(lr){4-5}
Field passed to the inverse & AT MAE & RT MAE & AT MAE & RT MAE \\
\midrule
full-vest inverse, raw (reference row) & 14.7 & 38.5 & 7.9 & 16.2 \\
full vest, SVD rank $8$ & 16.6 ($+1.85^{***}$) & 44.4 ($+5.93^{***}$) & 7.9 ($+0.08^{***}$) & 16.8 ($+0.63^{***}$) \\
full vest, SVD rank $16$ & 15.0 ($+0.34^{***}$) & 40.1 ($+1.63^{***}$) & 7.9 ($+0.02^{\mathrm{ns}}$) & 16.3 ($+0.13^{***}$) \\
full vest, SVD rank $32$ & 14.8 ($+0.09^{*}$) & 38.5 ($+0.05^{\mathrm{ns}}$) & 7.9 ($+0.00^{\mathrm{ns}}$) & 16.2 ($+0.05^{***}$) \\
full vest re-synthesised by PosQ-MAE (cross-completion of two halves) & 13.8 ($-0.94^{\mathrm{ns}}$) & 23.7 ($-14.76^{***}$) & 8.9 ($+1.08^{***}$) & 19.3 ($+3.10^{***}$) \\
full vest re-synthesised by PosQ-MAE (all electrodes visible, every position queried) & 14.0 ($-0.73^{\mathrm{ns}}$) & 24.2 ($-14.30^{***}$) & 8.9 ($+1.04^{***}$) & 19.3 ($+3.12^{***}$) \\
PosQ-MAE from $16$ electrodes (paper) & 13.1 ($-1.55^{*}$) & 27.0 ($-11.46^{***}$) & 9.1 ($+1.28^{***}$) & 20.2 ($+4.04^{***}$) \\
PosQ-MAE from $16$ electrodes of the rank-$16$ field & 13.8 ($-0.91^{\mathrm{ns}}$) & 29.7 ($-8.82^{***}$) & 9.1 ($+1.26^{***}$) & 20.1 ($+3.96^{***}$) \\
VC-only inverse from $16$ electrodes of the rank-$16$ field & 20.1 ($+5.39^{***}$) & 46.5 ($+7.99^{***}$) & 11.4 ($+3.51^{***}$) & 23.3 ($+7.11^{***}$) \\
\bottomrule
\end{tabular}
\end{adjustbox}
\end{table}

\paragraph{Training with the visible-set reference and noise augmentation.} Two of the sensitivities above, to the
signal reference and to in-band noise, can be attributed to the training settings of the final model, which was
trained with the reference of the vest and with filtered recordings. A variant was trained with the same settings and
two changes (Methods of the main text). First, its input and its targets are re-referenced to the mean of the visible
electrodes, which makes the pipeline invariant to the recording reference by construction. Second, white or
$5$--$45$-Hz band-limited noise at $5$--$30$\,dB is added to the visible channels of half of the training samples,
while the targets remain clean. Supplementary Table~\ref{tab:review2-carnz} compares it with the final model. On clean
recordings the two models do not differ significantly ($12.6$ vs.\ $13.1$\,ms AT and $26.8$ vs.\ $27.0$\,ms RT
internally, $9.2$ vs.\ $9.1$ and $19.8$ vs.\ $20.2$\,ms externally; under the $k$-means layout $13.2$ vs.\ $13.3$ and
$29.3$ vs.\ $27.9$\,ms internally and $9.4$ vs.\ $9.2$ and $19.9$ vs.\ $19.9$\,ms externally). Under a common-average
or a single-electrode reference its errors are unchanged, whereas those of the final model increase by
$0.4$--$0.8$\,ms in AT and $1.7$--$4.8$\,ms in RT internally. Under white noise at $10$ and $5$\,dB and EMG-band noise
at $10$\,dB its internal repolarisation error is $27.8$--$30.4$\,ms against $33.5$--$38.5$\,ms for the final model
($-5.6$ to $-9.6$\,ms, $P<0.001$), and its activation error is $12.9$--$13.7$\,ms against $14.0$--$15.0$\,ms.
Externally its repolarisation error under noise is $20.8$--$23.2$\,ms against $23.1$--$29.3$\,ms. The two
sensitivities therefore result from the training settings and not from the approach itself. The main results are
reported for the final model, and the weights of both models are released with the code.

\begin{table}[htp]
\centering
\caption{PosQ-MAE trained with the visible-set reference and noise augmentation (PosQ-MAE-CAR+noise) against the final model
and the full-vest inverse under the conditions of this Note ($N{=}16$, fixed template layout; cohort mean MAE against
the commercial reference, ms). In parentheses: mean paired difference from the final model (two-sided Wilcoxon
signed-rank test).}
\label{tab:review2-carnz}
\scriptsize
\begin{adjustbox}{max width=\linewidth}
\begin{tabular}{llcccccc}
\toprule
 & & \multicolumn{3}{c}{AT MAE (ms)} & \multicolumn{3}{c}{RT MAE (ms)} \\
\cmidrule(lr){3-5}\cmidrule(lr){6-8}
Cohort & Condition & full vest & PosQ-MAE & PosQ-MAE-CAR+noise & full vest & PosQ-MAE & PosQ-MAE-CAR+noise \\
\midrule
internal & none (template layout) & 14.7 & 13.1 & 12.6 ($-0.53^{\mathrm{ns}}$) & 38.5 & 27.0 & 26.8 ($-0.25^{\mathrm{ns}}$) \\
 & common-average reference & 14.7 & 13.6 & 12.6 ($-0.96^{**}$) & 38.5 & 28.7 & 26.8 ($-1.96^{***}$) \\
 & single-electrode reference & 14.7 & 13.9 & 12.6 ($-1.29^{***}$) & 38.5 & 31.8 & 26.8 ($-5.00^{***}$) \\
 & EMG-band noise, $10$ dB & 15.1 & 14.4 & 12.9 ($-1.47^{***}$) & 39.2 & 36.5 & 30.4 ($-6.03^{***}$) \\
 & white noise, $10$ dB & 16.8 & 14.0 & 13.1 ($-0.89^{***}$) & 39.5 & 33.5 & 27.8 ($-5.65^{***}$) \\
 & white noise, $5$ dB & 19.6 & 15.0 & 13.7 ($-1.23^{***}$) & 39.7 & 38.5 & 28.8 ($-9.62^{***}$) \\
\midrule
external & none (template layout) & 7.9 & 9.1 & 9.2 ($+0.08^{\mathrm{ns}}$) & 16.2 & 20.2 & 19.8 ($-0.43^{\mathrm{ns}}$) \\
 & common-average reference & 7.9 & 9.0 & 9.2 ($+0.19^{*}$) & 16.2 & 19.6 & 19.8 ($+0.22^{\mathrm{ns}}$) \\
 & single-electrode reference & 7.9 & 9.2 & 9.2 ($+0.00^{\mathrm{ns}}$) & 16.2 & 20.7 & 19.8 ($-0.90^{\mathrm{ns}}$) \\
 & EMG-band noise, $10$ dB & 8.2 & 9.5 & 9.4 ($-0.11^{**}$) & 18.8 & 29.3 & 23.2 ($-6.17^{***}$) \\
 & white noise, $10$ dB & 9.1 & 9.5 & 9.3 ($-0.17^{*}$) & 17.5 & 23.1 & 20.8 ($-2.30^{***}$) \\
 & white noise, $5$ dB & 10.1 & 9.8 & 9.3 ($-0.45^{***}$) & 19.2 & 26.9 & 21.5 ($-5.45^{***}$) \\
\bottomrule
\end{tabular}
\end{adjustbox}
\end{table}

\paragraph{A single model for every electrode count.} In the main text one model is trained per electrode count, and
the $N{=}16$ model is used wherever the number of visible electrodes differs from $16$. A single model trained with
the number of visible electrodes drawn log-uniformly between $4$ and $64$ in every batch (validation at $N{=}16$;
Methods of the main text) removes this mismatch. Supplementary Table~\ref{tab:review2-varn} compares it with the
per-$N$ models. At $N{=}16$ its activation error equals that of the final model internally ($13.1$ vs.\ $13.1$\,ms)
and is $0.2$\,ms higher externally ($9.3$ vs.\ $9.1$\,ms, $P{=}0.003$; repolarisation $28.1$ vs.\ $27.0$ and $20.3$
vs.\ $20.2$\,ms, not significant). Internally it is less accurate than the dedicated models at $N{=}4$ and $8$ ($+1.3$
and $+0.4$\,ms AT) and more accurate at $N{=}32$ and $64$ ($-0.2$\,ms, n.s., and $-0.8$\,ms AT; $-2.9$ and $-3.4$\,ms
RT). Externally it is within $0.3$\,ms of every dedicated model. Under the variants in which the number of visible
electrodes differs from $16$, its results are similar to those of the $N{=}16$ model. With every valid electrode
visible, completing the missing electrodes gives $13.7$ and $34.7$\,ms internally (the $N{=}16$ model: $13.4$ and
$32.9$\,ms). The cross-completion of the two halves gives $13.0$ and $26.2$\,ms internally ($13.8$ and $23.7$\,ms) and
$8.6$ and $17.5$\,ms externally ($8.9$ and $19.3$\,ms). Without electrode substitution the errors are $14.6$ and
$27.1$\,ms internally ($14.5$ and $26.1$\,ms). One model therefore covers the electrode counts and the failure pattern
examined here, with an accuracy similar to that of the dedicated models from $N{=}16$ upwards.

\begin{table}[htp]
\centering
\caption{A single model trained with a random number of visible electrodes ($4$--$64$) against the model trained for each
electrode count (fixed template layout unless stated; cohort mean MAE against the commercial reference, ms;
$\Delta$: variable-$N$ $-$ per-$N$, mean paired difference with a two-sided Wilcoxon signed-rank test). The rows
below the $N$ grid give the variants of this Note evaluated with the variable-$N$ model in place of the $N{=}16$
model.}
\label{tab:review2-varn}
\scriptsize
\begin{adjustbox}{max width=\linewidth}
\begin{tabular}{llcccccc}
\toprule
 & & \multicolumn{3}{c}{AT MAE (ms)} & \multicolumn{3}{c}{RT MAE (ms)} \\
\cmidrule(lr){3-5}\cmidrule(lr){6-8}
Cohort & Condition & per-$N$ model & variable-$N$ model & $\Delta$ & per-$N$ model & variable-$N$ model & $\Delta$ \\
\midrule
internal & $N{=}4$, template & 17.2 & 18.5 & $+1.31^{***}$ & 31.7 & 32.3 & $+0.53^{\mathrm{ns}}$ \\
 & $N{=}8$, template & 15.0 & 15.4 & $+0.41^{***}$ & 30.4 & 31.4 & $+0.98^{\mathrm{ns}}$ \\
 & $N{=}16$, template & 13.1 & 13.1 & $+0.00^{\mathrm{ns}}$ & 27.0 & 28.1 & $+1.13^{\mathrm{ns}}$ \\
 & $N{=}32$, template & 13.3 & 13.0 & $-0.21^{\mathrm{ns}}$ & 29.7 & 26.8 & $-2.89^{***}$ \\
 & $N{=}64$, template & 13.9 & 13.0 & $-0.85^{***}$ & 35.0 & 31.6 & $-3.42^{***}$ \\
 & $N{=}16$, $k$-means & 13.3 & 13.2 & $-0.09^{\mathrm{ns}}$ & 27.9 & 27.2 & $-0.66^{*}$ \\
 & all valid electrodes visible (missing only) & 13.4 & 13.7 & $+0.29^{\mathrm{ns}}$ & 32.9 & 34.7 & $+1.82^{***}$ \\
 & cross-completion of two halves & 13.8 & 13.0 & $-0.77^{***}$ & 23.7 & 26.2 & $+2.53^{**}$ \\
 & no electrode substitution & 14.5 & 14.6 & $+0.12^{\mathrm{ns}}$ & 26.1 & 27.1 & $+1.04^{\mathrm{ns}}$ \\
\midrule
external & $N{=}4$, template & 12.0 & 12.2 & $+0.26^{\mathrm{ns}}$ & 27.6 & 27.4 & $-0.16^{\mathrm{ns}}$ \\
 & $N{=}8$, template & 10.1 & 10.0 & $-0.08^{\mathrm{ns}}$ & 22.7 & 22.5 & $-0.17^{\mathrm{ns}}$ \\
 & $N{=}16$, template & 9.1 & 9.3 & $+0.19^{**}$ & 20.2 & 20.3 & $+0.09^{\mathrm{ns}}$ \\
 & $N{=}32$, template & 8.8 & 8.9 & $+0.03^{\mathrm{ns}}$ & 18.7 & 18.4 & $-0.33^{**}$ \\
 & $N{=}64$, template & 8.4 & 8.4 & $-0.07^{\mathrm{ns}}$ & 17.4 & 17.6 & $+0.23^{\mathrm{ns}}$ \\
 & $N{=}16$, $k$-means & 9.2 & 9.2 & $-0.07^{\mathrm{ns}}$ & 19.9 & 19.6 & $-0.28^{\mathrm{ns}}$ \\
 & all valid electrodes visible (missing only) & 7.9 & 7.9 & $-0.00^{\mathrm{ns}}$ & 16.2 & 16.2 & $-0.00^{\mathrm{ns}}$ \\
 & cross-completion of two halves & 8.9 & 8.6 & $-0.39^{***}$ & 19.3 & 17.5 & $-1.76^{***}$ \\
 & no electrode substitution & 9.1 & 9.4 & $+0.23^{**}$ & 20.1 & 20.4 & $+0.28^{\mathrm{ns}}$ \\
\bottomrule
\end{tabular}
\end{adjustbox}
\end{table}

\section{Change in error by sex, age and pacing state}
\label{supp:subgroups}
Sex and age were taken from the study records (available for $190$ of the $202$ external patients, $238$ recordings).
For each group, Supplementary Table~\ref{tab:subgroup-sex-age} gives the patient-level activation and repolarisation
errors of the $16$-electrode completion and of the full-vest inverse against the commercial reference. It also gives
the mean of the per-patient paired differences with its $t$-based $95\%$ confidence interval, that is, the change in
error relative to the full vest. In the external cohort this change does not differ detectably between men and women
($+1.5$ and $+1.0$\,ms in activation, $+4.7$ and $+2.8$\,ms in repolarisation time) or across the age tertiles ($+1.2$
to $+1.5$ and $+4.1$ to $+4.8$\,ms); the confidence intervals overlap throughout. The absolute errors of both the
completion and the full-vest inverse are lower in women and, in activation, in the middle tertile. The differences
between groups are therefore present for both methods and are not specific to the completion. The internal test set
($11$ patients) is too small for comparisons between groups and is not tabulated. These comparisons are post hoc and
exploratory.

\begin{table}[htp]
\centering
\caption{Change in error by sex and age ($N{=}16$, fixed template layout). Patient-level mean absolute error against
the commercial reference of the completion (PosQ-MAE) and of the full-vest inverse (ms; mean over patients of the
per-patient mean over recordings), and the mean of the per-patient paired differences (completion minus full vest)
with its $t$-based $95\%$ confidence interval. External cohort only: the $11$ internal test patients are too few to
form groups. Age groups are tertiles; sex and age were available for $190$ of the $202$ external patients.}
\label{tab:subgroup-sex-age}
\scriptsize
\begin{adjustbox}{max width=\linewidth}
\begin{tabular}{llcccccccc}
\toprule
 & & & \multicolumn{3}{c}{AT MAE (ms)} & \multicolumn{3}{c}{RT MAE (ms)} \\
\cmidrule(lr){4-6}\cmidrule(lr){7-9}
Cohort & Group & patients (recordings) & PosQ-MAE & full vest & $\Delta$ [95\% CI] & PosQ-MAE & full vest & $\Delta$ [95\% CI] \\
\midrule
external & men & 152 (191) & 9.4 & 7.9 & $+1.5$ [$+1.0$, $+1.9$] & 20.9 & 16.2 & $+4.7$ [$+3.5$, $+6.0$] \\
 & women & 38 (47) & 7.8 & 6.9 & $+1.0$ [$+0.2$, $+1.8$] & 16.5 & 13.7 & $+2.8$ [$+0.8$, $+4.9$] \\
 & age $<48$ & 62 (69) & 9.7 & 8.2 & $+1.5$ [$+0.6$, $+2.4$] & 18.5 & 14.2 & $+4.4$ [$+2.5$, $+6.2$] \\
 & age 48--60 & 70 (86) & 8.4 & 7.2 & $+1.2$ [$+0.6$, $+1.8$] & 18.9 & 14.8 & $+4.1$ [$+2.2$, $+6.0$] \\
 & age $>60$ & 58 (83) & 9.1 & 7.7 & $+1.5$ [$+0.9$, $+2.0$] & 23.1 & 18.4 & $+4.8$ [$+2.8$, $+6.8$] \\
\bottomrule
\end{tabular}
\end{adjustbox}
\end{table}

\paragraph{Pacing state.} The pacing state of each internal recording was taken from the procedure logs of the two
device studies. The states were grouped as intrinsic rhythm (including atrial pacing and ventricular ectopy),
conduction-system pacing (His-bundle and left-bundle-branch-area pacing, the latter including the recordings logged
only with the implanted lead), right-ventricular pacing (septal, mid-septal and other), biventricular or
left-ventricular pacing, and paced recordings whose site is uncertain in the log (intermediate lead positions,
threshold and polarity tests, programmed-interval protocols). A log entry exists for $150$ of the $275$ internal test
recordings ($9$ of the $11$ patients) and for $120$ of the $129$ replication recordings. Supplementary
Table~\ref{tab:pacing-strata} gives the activation and repolarisation errors of the VC-only inverse, the full-vest
inverse and the completion by state. On the internal test set the repolarisation error of the completion is lower than
that of the full-vest inverse in every state. The difference is significant in intrinsic rhythm (median paired
difference $-8.3$\,ms), conduction-system pacing ($-6.7$\,ms) and biventricular pacing ($-10.4$\,ms), and not
significant under right-ventricular pacing ($-2.1$\,ms). The advantage is therefore not specific to paced beats or to
the pacing artefact. In activation the median paired difference is between $-4.1$ and $0.0$\,ms in every state and is
significant only in intrinsic rhythm ($-0.8$\,ms). On the replication split the activation error of the completion is
higher in every state ($+0.2$ to $+2.1$\,ms; not significant where the pacing site is uncertain). The repolarisation
error of the completion is not lower in any state ($+0.1$ to $+1.6$\,ms). It is significantly higher under
conduction-system pacing ($+1.1$\,ms) and right-ventricular pacing ($+1.6$\,ms), as for the split as a whole.

\begin{table}[htp]
\centering
\caption{Accuracy by pacing state ($N{=}16$, fixed template layout; cohort mean of the per-recording MAE against the commercial
reference, ms). $\Delta$: median paired difference PosQ-MAE $-$ full-vest inverse over recordings, with a two-sided
Wilcoxon signed-rank test ($^{***}$ $P<0.001$, $^{**}$ $P<0.01$, $^{*}$ $P<0.05$, ns $P\ge0.05$). Paced (any): all
labelled paced states; labelled (all): all recordings with a log entry; unlabelled: recordings without one. The
replication split is evaluated with the model retrained without its patients; states with fewer than five recordings
(biventricular or left-ventricular pacing on the replication split, $4$ recordings) are not shown.}
\label{tab:pacing-strata}
\scriptsize
\begin{adjustbox}{max width=\linewidth}
\begin{tabular}{llcccccccccc}
\toprule
 & & & \multicolumn{4}{c}{AT MAE (ms)} & \multicolumn{4}{c}{RT MAE (ms)} \\
\cmidrule(lr){4-7}\cmidrule(lr){8-11}
Cohort & Pacing state & recordings (patients) & VC-only & full vest & PosQ-MAE & $\Delta$ & VC-only & full vest & PosQ-MAE & $\Delta$ \\
\midrule
internal test & intrinsic & 26 (4) & 22.2 & 14.0 & 12.7 & $-0.83^{*}$ & 43.2 & 36.8 & 20.4 & $-8.29^{***}$ \\
internal test & conduction-system pacing & 90 (9) & 20.6 & 16.3 & 15.0 & $+0.01^{\mathrm{ns}}$ & 40.6 & 38.3 & 26.2 & $-6.70^{***}$ \\
internal test & RV pacing & 14 (4) & 23.6 & 18.7 & 22.0 & $-0.01^{\mathrm{ns}}$ & 61.6 & 47.2 & 38.5 & $-2.13^{\mathrm{ns}}$ \\
internal test & BiV / LV pacing & 20 (4) & 27.9 & 22.3 & 16.3 & $-4.08^{\mathrm{ns}}$ & 52.2 & 42.7 & 28.7 & $-10.43^{*}$ \\
internal test & paced (any) & 124 (9) & 22.1 & 17.5 & 16.0 & $-0.07^{\mathrm{ns}}$ & 44.8 & 40.0 & 28.0 & $-7.01^{***}$ \\
internal test & labelled (all) & 150 (9) & 22.1 & 16.9 & 15.4 & $-0.39^{\mathrm{ns}}$ & 44.6 & 39.5 & 26.7 & $-7.71^{***}$ \\
internal test & unlabelled & 125 (6) & 17.0 & 12.1 & 10.4 & $-0.02^{\mathrm{ns}}$ & 45.1 & 37.3 & 27.4 & $-8.52^{***}$ \\
\midrule
replication split & intrinsic & 11 (8) & 14.0 & 11.8 & 13.5 & $+2.06^{*}$ & 47.5 & 38.6 & 33.1 & $+0.12^{\mathrm{ns}}$ \\
replication split & conduction-system pacing & 26 (9) & 20.6 & 16.4 & 17.7 & $+1.22^{*}$ & 35.9 & 21.5 & 23.6 & $+1.08^{*}$ \\
replication split & RV pacing & 48 (9) & 18.8 & 13.8 & 15.7 & $+2.06^{***}$ & 45.9 & 36.3 & 36.5 & $+1.61^{*}$ \\
replication split & paced, site uncertain & 31 (5) & 13.5 & 10.5 & 11.7 & $+0.16^{\mathrm{ns}}$ & 34.7 & 25.5 & 27.3 & $+1.13^{\mathrm{ns}}$ \\
replication split & paced (any) & 109 (9) & 17.7 & 13.6 & 14.9 & $+1.28^{***}$ & 39.4 & 29.5 & 29.7 & $+1.42^{**}$ \\
replication split & labelled (all) & 120 (9) & 17.3 & 13.4 & 14.8 & $+1.32^{***}$ & 40.2 & 30.5 & 30.1 & $+1.21^{*}$ \\
replication split & unlabelled & 9 (5) & 21.7 & 17.5 & 15.1 & $-1.46^{\mathrm{ns}}$ & 62.5 & 40.8 & 36.6 & $+5.52^{\mathrm{ns}}$ \\
\bottomrule
\end{tabular}
\end{adjustbox}
\end{table}

\clearpage
\section*{Supplementary Discussion}
\addcontentsline{toc}{section}{Supplementary Discussion}

\paragraph{The change in error relative to the range of the maps.} The main text compares the change in activation
error with the disagreement between the two full-vest inverse solutions and with the accuracy of ECGi itself. A third
reference point is the range of the maps. The median per-vertex activation difference between the completion and the
commercial reference is $4.0$ and $4.0$\,ms (against $4.0$ and $3.0$\,ms for the full-vest inverse). This is
$5$--$7\%$ of the spread of activation times over the epicardium in the commercial reference maps ($82$ and $57$\,ms
between the 5th and 95th percentiles; $81$ and $55$\,ms for the full-vest inverse, Extended Data Table~1).

\paragraph{Within-patient comparisons.} When a measure differs between two recordings of a patient, the $16$-electrode
maps rank them in the same order as the full-vest maps about as often as the two full-vest solutions agree with each
other ($81$--$92\%$ against $81$--$94\%$ of the pairs). The choice of the single best recording of a patient is
unstable for every pair of systems. Several recordings of a patient differ by only a few milliseconds, so no two
systems, the two full-vest solutions included, select the same recording in more than $4$ of the $11$ patients for any
measure. In the maps of the reference, the recording chosen from the $16$-electrode maps is a median of
$0.1$--$14.0$\,ms above the best recording of the reference across the four measures ($1.8$\,ms for the
left-ventricular activation time), against $1.0$--$7.7$\,ms ($1.7$\,ms) for the recording chosen from our full-vest
inverse (\ref{supp:clinical}). This instability is therefore not specific to the completion and is consistent with the
limited measurement precision of ECGi. For the total activation time, however, the recording chosen from the
$16$-electrode maps is further above the best recording of the reference ($14.0$\,ms) than the recording chosen from
the full-vest inverse ($1.0$\,ms). Between the pacing states labelled in the procedure logs the choice is more stable.
The ordering of the states agrees with that of the commercial map in $78$--$97\%$ of the state pairs, almost as often
as for the full-vest inverse, and the completion and the full vest both select the state preferred by the commercial
map in $9$--$11$ of $14$ patients. Beat-to-beat repeatability sets a floor for any such comparison. The expected
disagreement between two measurements of the same recording by the full vest, estimated from its odd and its even
beats, is $12$--$13$\,ms for the left-ventricular and total activation times internally. With the same beats, the
disagreement between the completion and the full vest is at or below the corresponding level for every measure except
the left-ventricular activation time (SD $17.5$ against $12.7$\,ms). The mean activation--recovery interval, whose
equivalence with the full vest is not established internally, agrees better with the commercial reference than the
full vest does (ICC $0.74$ against $0.61$).

\paragraph{Repolarisation advantage on the internal cohort.} The internal repolarisation advantage over the full vest
is consistent with a denoising effect of the learned completion, but also with a reference bias, because the output of
a learned model may resemble the smoother commercial repolarisation maps more closely than the noisier full-vest
inverse does (\ref{supp:sim}, \ref{supp:replication} and \ref{supp:sensitivity}). The advantage is obtained mainly
when the measured channels are also replaced by the model output (re-synthesis). Passing every measured channel
through the model lowers the internal RT error from $38.5$ to $24.2$\,ms, whereas a truncated-SVD denoiser gives no
gain. The advantage is unlikely to be a removal of channel-independent noise, which a network that predicts each
electrode from the others would suppress\citep{S-batson2019noise2self,S-krull2019noise2void}, because it does not increase
when white noise is added to every electrode. It is obtained with the learned model and not with low-rank smoothing.
The present data cannot decide whether it is explained by structured noise that the full-vest inverse does not average
out or by the smoothness of the commercial reference maps. Beyond $N{=}16$ the internal repolarisation error of the
completion increases again although its body-surface fidelity still improves (Supplementary Fig.~\ref{fig:fidelity}).
This is consistent with the re-synthesis explanation, because more measured channels then enter the inverse unchanged.

\paragraph{Interpolation, the position embedding and deployment.} Interpolation removes part of the error of the
VC-only inverse. A likely reason is that the completed body-surface potentials restore the boundary constraints and
impose a smoothness prior, which is a gain of regularisation and not of data. On a fixed, registered vest an index
embedding can reach the average activation accuracy of the physical position embedding, whereas the latter gives a
lower internal repolarisation error for each of three training seeds (median $0.4$--$1.1$\,ms; \ref{supp:robust}). The
physical position embedding is needed where the layout changes, as with sparse reusable hardware, and it allows the
completed field to be queried at any torso position. Under a coherent shift of three electrode spacings the completion
correlation of the index-embedding variant is lower than that of PosQ-MAE with only four electrodes (Fig.~6a,b of the
main text). The final model propagates in-band noise on its inputs into every completed channel and depends on the
signal reference of the vest (internally, re-referencing increases the activation error by up to $0.8$\,ms and the
repolarisation error by up to $4.8$\,ms; $5$-dB white noise adds $11.5$\,ms of repolarisation error). These
sensitivities are not inherent to the approach, because a variant trained with the visible-set reference and noise
augmentation reduces both without loss of accuracy on clean recordings. A single model trained with the number of
visible electrodes drawn at random between $4$ and $64$ in every batch has an accuracy similar to that of the
dedicated models from $N{=}16$ upwards (\ref{supp:sensitivity}). The disagreement between the activation maps of the
three training seeds is larger for less accurate completions and can help to identify them without a reference. The
$20\%$ of recordings with the largest disagreement have a median activation error of $22.6$\,ms against $10.0$\,ms for
the remaining recordings internally ($12.4$ against $7.4$\,ms externally), and the disagreement identifies the decile
with the largest error with an AUC of $0.80$ and $0.84$ (\ref{supp:jitter-reliability}).

\paragraph{Further limitations.} These limitations add to those stated in the main text. The reference-bias analysis
and the simulated ground truth bound the consequences of the missing invasive ground truth but do not remove them. The
limited power of the patient-level tests on the $11$ internal test patients is only partly offset by the replication
split and the $202$ external patients. In the emulated few-electrode condition a failed template electrode was
replaced by its nearest valid neighbour (the variant without substitution increases the internal activation error by
$1.3$\,ms), and the heavier channel loss was emulated at random. The ventricular sectors of the clinical measures are
geometric approximations, because the vendor mesh has no ventricle labels. The pacing state of a recording is known
for only $150$ of the $275$ internal test recordings and supports only a secondary state-level analysis. Neither the
completion nor the full vest was evaluated for local, electrogram-based substrate characterisation. Scar location and
antiarrhythmic medication were not analysed. In scarred regions fragmented electrograms and ambiguous T waves make the
markers less reliable and are partly excluded by the vertex gate. Repolarisation conclusions are based on $1$-Hz
high-pass-filtered potentials. The activation search window is fixed relative to the R peak and truncates the onset of
broad paced complexes in a fifth of the internal recordings. An earlier window lengthens the internal activation
measures and increases every error without changing the result of any comparison (\ref{supp:sensitivity}). Fairness
across sociodemographic groups was examined only post hoc. In this analysis the change in error did not differ
detectably between men and women or across age tertiles in the external cohort (\ref{supp:subgroups}).

\clearpage
\section*{Supplementary Data 1}
\textbf{Supplementary Data 1. Exact $P$ values and aggregate values underlying every table and figure.} An Excel
workbook with six sheets. README gives the conventions and key names. ``Table 2'' gives the paired comparisons of
Table~2 of the main text with the exact two-sided Wilcoxon signed-rank $P$ values at the recording and at the patient
level, and the patient-level mean differences with their $95\%$ confidence intervals shown in Table~2. ``Table S5 NI
by method'' gives the non-inferiority test of every compared method against the full-vest inverse (Supplementary
Table~\ref{tab:noninferiority}, continued). ``ED Table 1 clinical measures'' gives the agreement statistics of every
clinical measure (Extended Data Table~1 and \ref{supp:clinical}) with their bootstrap confidence intervals. ``Decision
concordance'' gives the within-patient concordance statistics of \ref{supp:clinical}. ``all statistics'' gives the
aggregate values of the result files of the analysis, one row per value with its source file and hierarchical key:
means, medians, counts, fractions, correlations and the $P$ value of every comparison reported in the main text and in
this Supplementary Information. It includes every result under the patient-specific $k$-means layout and the per-seed
and per-template means of \ref{supp:robust}. Results by sex and age group are not included; they appear only as the
group summaries of Supplementary Table~\ref{tab:subgroup-sex-age}. The file contains aggregate values only.

\renewcommand{\refname}{Supplementary References}

\end{document}